\documentclass[10pt,twocolumn,letterpaper]{article}
\def\ArxivVersion{}

\newif\iffinalversion
\ifdefined\ArxivVersion\finalversiontrue\else\finalversionfalse\fi
\iffinalversion
  \usepackage[pagenumbers]{cvpr}
\else
  \usepackage[review]{cvpr}
\fi
\usepackage{graphicx,booktabs,amsmath,amssymb,xcolor,multirow,pifont,array}
\usepackage{colortbl}
\definecolor{backboneEight}{HTML}{F7D9D9}
\definecolor{backboneThirtyTwo}{HTML}{D6EBD8}
\definecolor{backboneTwentySeven}{HTML}{D7E4F8}

\newcommand{\compactpapertable}{%
  \renewcommand{\arraystretch}{0.90}%
  \setlength{\aboverulesep}{0.30ex}%
  \setlength{\belowrulesep}{0.45ex}%
  \setlength{\defaultaddspace}{1pt}%
}
\AddToHook{env/table/begin}{\compactpapertable}
\AddToHook{env/table*/begin}{\compactpapertable}
\definecolor{cvprblue}{rgb}{0.21,0.49,0.74}
\usepackage[pagebackref,breaklinks,colorlinks,allcolors=cvprblue]{hyperref}
\newcommand{\bench}{\textsc{HayStream}}
\newcommand{\agent}{\textsc{Evi-Seeker}}
\newcommand{\res}[1]{\ifcsname res@#1\endcsname\csname res@#1\endcsname\else{\color{red}??}\fi}
\newcommand{\runstatus}[1]{\ifcsname st@#1\endcsname\csname st@#1\endcsname\else{\color{red}??}\fi}
\expandafter\def\csname res@abl/lr3e5/H100/N\endcsname{974}
\expandafter\def\csname res@abl/lr3e5/H100/acc\endcsname{14.6}
\expandafter\def\csname res@abl/lr3e5/H100/by/L1\endcsname{15.9}
\expandafter\def\csname res@abl/lr3e5/H100/by/L2\endcsname{14.2}
\expandafter\def\csname res@abl/lr3e5/H100/by/L3\endcsname{27.4}
\expandafter\def\csname res@abl/lr3e5/H100/by/L4\endcsname{1.1}
\expandafter\def\csname res@abl/lr3e5/H100/by/mstream\endcsname{17.6}
\expandafter\def\csname res@abl/lr3e5/H100/by/mvideo\endcsname{19.1}
\expandafter\def\csname res@abl/lr3e5/H100/by/neg\endcsname{11.9}
\expandafter\def\csname res@abl/lr3e5/H100/by/nonrgb\endcsname{17.8}
\expandafter\def\csname res@abl/lr3e5/H100/frames\endcsname{5.2}
\expandafter\def\csname res@abl/lr3e5/H100/invalid\endcsname{319}
\expandafter\def\csname res@abl/lr3e5/H100/joint\endcsname{14.2}
\expandafter\def\csname res@abl/lr3e5/H100/lookframes\endcsname{3.5}
\expandafter\def\csname res@abl/lr3e5/H100/looks\endcsname{0.96}
\expandafter\def\csname res@abl/lr3e5/H100/recall\endcsname{82.7}
\expandafter\def\csname res@abl/lr3e5/H100/valid\endcsname{67.2}
\expandafter\def\csname res@abl/lr3e5/H1000/N\endcsname{974}
\expandafter\def\csname res@abl/lr3e5/H1000/acc\endcsname{19.0}
\expandafter\def\csname res@abl/lr3e5/H1000/by/L1\endcsname{17.4}
\expandafter\def\csname res@abl/lr3e5/H1000/by/L2\endcsname{19.2}
\expandafter\def\csname res@abl/lr3e5/H1000/by/L3\endcsname{32.2}
\expandafter\def\csname res@abl/lr3e5/H1000/by/L4\endcsname{6.7}
\expandafter\def\csname res@abl/lr3e5/H1000/by/mstream\endcsname{21.3}
\expandafter\def\csname res@abl/lr3e5/H1000/by/mvideo\endcsname{23.8}
\expandafter\def\csname res@abl/lr3e5/H1000/by/neg\endcsname{18.7}
\expandafter\def\csname res@abl/lr3e5/H1000/by/nonrgb\endcsname{22.6}
\expandafter\def\csname res@abl/lr3e5/H1000/joint\endcsname{18.5}
\expandafter\def\csname res@abl/lr3e5/H1000/recall\endcsname{87.6}
\expandafter\def\csname res@abl/lr3e5/H1000/valid\endcsname{96.7}
\expandafter\def\csname res@abl/lr3e5/H300/N\endcsname{974}
\expandafter\def\csname res@abl/lr3e5/H300/acc\endcsname{16.1}
\expandafter\def\csname res@abl/lr3e5/H300/by/L1\endcsname{17.9}
\expandafter\def\csname res@abl/lr3e5/H300/by/L2\endcsname{15.5}
\expandafter\def\csname res@abl/lr3e5/H300/by/L3\endcsname{27.8}
\expandafter\def\csname res@abl/lr3e5/H300/by/L4\endcsname{3.7}
\expandafter\def\csname res@abl/lr3e5/H300/by/mstream\endcsname{19.6}
\expandafter\def\csname res@abl/lr3e5/H300/by/mvideo\endcsname{20.4}
\expandafter\def\csname res@abl/lr3e5/H300/by/neg\endcsname{14.2}
\expandafter\def\csname res@abl/lr3e5/H300/by/nonrgb\endcsname{19.5}
\expandafter\def\csname res@abl/lr3e5/H300/frames\endcsname{5.3}
\expandafter\def\csname res@abl/lr3e5/H300/invalid\endcsname{250}
\expandafter\def\csname res@abl/lr3e5/H300/joint\endcsname{15.7}
\expandafter\def\csname res@abl/lr3e5/H300/lookframes\endcsname{3.9}
\expandafter\def\csname res@abl/lr3e5/H300/looks\endcsname{1.06}
\expandafter\def\csname res@abl/lr3e5/H300/recall\endcsname{82.1}
\expandafter\def\csname res@abl/lr3e5/H300/valid\endcsname{74.3}
\expandafter\def\csname res@abl/lr3e5/H400/N\endcsname{974}
\expandafter\def\csname res@abl/lr3e5/H400/acc\endcsname{17.0}
\expandafter\def\csname res@abl/lr3e5/H400/by/L1\endcsname{18.5}
\expandafter\def\csname res@abl/lr3e5/H400/by/L2\endcsname{18.4}
\expandafter\def\csname res@abl/lr3e5/H400/by/L3\endcsname{27.8}
\expandafter\def\csname res@abl/lr3e5/H400/by/L4\endcsname{4.1}
\expandafter\def\csname res@abl/lr3e5/H400/by/mstream\endcsname{19.6}
\expandafter\def\csname res@abl/lr3e5/H400/by/mvideo\endcsname{20.0}
\expandafter\def\csname res@abl/lr3e5/H400/by/neg\endcsname{16.4}
\expandafter\def\csname res@abl/lr3e5/H400/by/nonrgb\endcsname{20.1}
\expandafter\def\csname res@abl/lr3e5/H400/joint\endcsname{16.6}
\expandafter\def\csname res@abl/lr3e5/H400/recall\endcsname{82.8}
\expandafter\def\csname res@abl/lr3e5/H400/valid\endcsname{81.4}
\expandafter\def\csname res@abl/lr3e5/vs-default/H300/acc\endcsname{$-5.0^{*}$}
\expandafter\def\csname res@abl/lr3e5/vs-default/H300/acc/ci\endcsname{[-7.5, -2.6]}
\expandafter\def\csname res@abl/lr3e5/vs-default/H300/acc/pts\endcsname{5.0}
\expandafter\def\csname res@abl/lr3e5/vs-default/H300/joint\endcsname{$-4.4^{*}$}
\expandafter\def\csname res@abl/lr3e5/vs-default/H300/joint/ci\endcsname{[-6.8, -2.1]}
\expandafter\def\csname res@abl/lr3e5/vs-default/H300/joint/pts\endcsname{4.4}
\expandafter\def\csname res@abl/r32/H100/N\endcsname{974}
\expandafter\def\csname res@abl/r32/H100/acc\endcsname{21.9}
\expandafter\def\csname res@abl/r32/H100/by/L1\endcsname{22.1}
\expandafter\def\csname res@abl/r32/H100/by/L2\endcsname{18.8}
\expandafter\def\csname res@abl/r32/H100/by/L3\endcsname{38.5}
\expandafter\def\csname res@abl/r32/H100/by/L4\endcsname{7.8}
\expandafter\def\csname res@abl/r32/H100/by/mstream\endcsname{28.7}
\expandafter\def\csname res@abl/r32/H100/by/mvideo\endcsname{34.9}
\expandafter\def\csname res@abl/r32/H100/by/neg\endcsname{14.2}
\expandafter\def\csname res@abl/r32/H100/by/nonrgb\endcsname{29.7}
\expandafter\def\csname res@abl/r32/H100/frames\endcsname{5.2}
\expandafter\def\csname res@abl/r32/H100/invalid\endcsname{184}
\expandafter\def\csname res@abl/r32/H100/joint\endcsname{21.6}
\expandafter\def\csname res@abl/r32/H100/lookframes\endcsname{4.6}
\expandafter\def\csname res@abl/r32/H100/looks\endcsname{1.33}
\expandafter\def\csname res@abl/r32/H100/recall\endcsname{82.8}
\expandafter\def\csname res@abl/r32/H100/valid\endcsname{81.1}
\expandafter\def\csname res@abl/r32/H1000/N\endcsname{974}
\expandafter\def\csname res@abl/r32/H1000/acc\endcsname{21.3}
\expandafter\def\csname res@abl/r32/H1000/by/L1\endcsname{16.9}
\expandafter\def\csname res@abl/r32/H1000/by/L2\endcsname{22.2}
\expandafter\def\csname res@abl/r32/H1000/by/L3\endcsname{37.8}
\expandafter\def\csname res@abl/r32/H1000/by/L4\endcsname{7.0}
\expandafter\def\csname res@abl/r32/H1000/by/mstream\endcsname{31.2}
\expandafter\def\csname res@abl/r32/H1000/by/mvideo\endcsname{38.7}
\expandafter\def\csname res@abl/r32/H1000/by/neg\endcsname{14.2}
\expandafter\def\csname res@abl/r32/H1000/by/nonrgb\endcsname{31.9}
\expandafter\def\csname res@abl/r32/H1000/joint\endcsname{21.0}
\expandafter\def\csname res@abl/r32/H1000/recall\endcsname{81.6}
\expandafter\def\csname res@abl/r32/H1000/valid\endcsname{84.2}
\expandafter\def\csname res@abl/r32/H300/N\endcsname{974}
\expandafter\def\csname res@abl/r32/H300/acc\endcsname{20.9}
\expandafter\def\csname res@abl/r32/H300/by/L1\endcsname{18.5}
\expandafter\def\csname res@abl/r32/H300/by/L2\endcsname{18.0}
\expandafter\def\csname res@abl/r32/H300/by/L3\endcsname{38.5}
\expandafter\def\csname res@abl/r32/H300/by/L4\endcsname{7.8}
\expandafter\def\csname res@abl/r32/H300/by/mstream\endcsname{28.3}
\expandafter\def\csname res@abl/r32/H300/by/mvideo\endcsname{35.7}
\expandafter\def\csname res@abl/r32/H300/by/neg\endcsname{13.4}
\expandafter\def\csname res@abl/r32/H300/by/nonrgb\endcsname{28.8}
\expandafter\def\csname res@abl/r32/H300/frames\endcsname{5.3}
\expandafter\def\csname res@abl/r32/H300/invalid\endcsname{136}
\expandafter\def\csname res@abl/r32/H300/joint\endcsname{20.7}
\expandafter\def\csname res@abl/r32/H300/lookframes\endcsname{4.7}
\expandafter\def\csname res@abl/r32/H300/looks\endcsname{1.41}
\expandafter\def\csname res@abl/r32/H300/recall\endcsname{83.5}
\expandafter\def\csname res@abl/r32/H300/valid\endcsname{86.0}
\expandafter\def\csname res@abl/r32/H400/N\endcsname{974}
\expandafter\def\csname res@abl/r32/H400/acc\endcsname{22.5}
\expandafter\def\csname res@abl/r32/H400/by/L1\endcsname{20.0}
\expandafter\def\csname res@abl/r32/H400/by/L2\endcsname{20.9}
\expandafter\def\csname res@abl/r32/H400/by/L3\endcsname{40.0}
\expandafter\def\csname res@abl/r32/H400/by/L4\endcsname{8.1}
\expandafter\def\csname res@abl/r32/H400/by/mstream\endcsname{31.4}
\expandafter\def\csname res@abl/r32/H400/by/mvideo\endcsname{40.9}
\expandafter\def\csname res@abl/r32/H400/by/neg\endcsname{17.2}
\expandafter\def\csname res@abl/r32/H400/by/nonrgb\endcsname{31.9}
\expandafter\def\csname res@abl/r32/H400/joint\endcsname{22.0}
\expandafter\def\csname res@abl/r32/H400/recall\endcsname{84.0}
\expandafter\def\csname res@abl/r32/H400/valid\endcsname{88.5}
\expandafter\def\csname res@abl/r32/vs-default/H300/acc\endcsname{$-0.2$}
\expandafter\def\csname res@abl/r32/vs-default/H300/acc/ci\endcsname{[-2.7, 2.3]}
\expandafter\def\csname res@abl/r32/vs-default/H300/acc/pts\endcsname{0.2}
\expandafter\def\csname res@abl/r32/vs-default/H300/joint\endcsname{$+0.6$}
\expandafter\def\csname res@abl/r32/vs-default/H300/joint/ci\endcsname{[-1.8, 2.9]}
\expandafter\def\csname res@abl/r32/vs-default/H300/joint/pts\endcsname{0.6}
\expandafter\def\csname res@abl/r32lr2e4/H100/N\endcsname{974}
\expandafter\def\csname res@abl/r32lr2e4/H100/acc\endcsname{3.5}
\expandafter\def\csname res@abl/r32lr2e4/H100/by/L1\endcsname{15.9}
\expandafter\def\csname res@abl/r32lr2e4/H100/by/L2\endcsname{0.4}
\expandafter\def\csname res@abl/r32lr2e4/H100/by/L3\endcsname{0.7}
\expandafter\def\csname res@abl/r32lr2e4/H100/by/L4\endcsname{0.0}
\expandafter\def\csname res@abl/r32lr2e4/H100/by/mstream\endcsname{1.0}
\expandafter\def\csname res@abl/r32lr2e4/H100/by/mvideo\endcsname{1.3}
\expandafter\def\csname res@abl/r32lr2e4/H100/by/neg\endcsname{2.2}
\expandafter\def\csname res@abl/r32lr2e4/H100/by/nonrgb\endcsname{1.1}
\expandafter\def\csname res@abl/r32lr2e4/H100/joint\endcsname{3.4}
\expandafter\def\csname res@abl/r32lr2e4/H100/recall\endcsname{55.7}
\expandafter\def\csname res@abl/r32lr2e4/H100/valid\endcsname{17.8}
\expandafter\def\csname res@abl/r32lr2e4/H1000/N\endcsname{974}
\expandafter\def\csname res@abl/r32lr2e4/H1000/acc\endcsname{6.9}
\expandafter\def\csname res@abl/r32lr2e4/H1000/by/L1\endcsname{13.3}
\expandafter\def\csname res@abl/r32lr2e4/H1000/by/L2\endcsname{2.5}
\expandafter\def\csname res@abl/r32lr2e4/H1000/by/L3\endcsname{12.2}
\expandafter\def\csname res@abl/r32lr2e4/H1000/by/L4\endcsname{0.7}
\expandafter\def\csname res@abl/r32lr2e4/H1000/by/mstream\endcsname{4.6}
\expandafter\def\csname res@abl/r32lr2e4/H1000/by/mvideo\endcsname{3.0}
\expandafter\def\csname res@abl/r32lr2e4/H1000/by/neg\endcsname{3.0}
\expandafter\def\csname res@abl/r32lr2e4/H1000/by/nonrgb\endcsname{3.4}
\expandafter\def\csname res@abl/r32lr2e4/H1000/joint\endcsname{6.8}
\expandafter\def\csname res@abl/r32lr2e4/H1000/recall\endcsname{64.8}
\expandafter\def\csname res@abl/r32lr2e4/H1000/valid\endcsname{28.6}
\expandafter\def\csname res@abl/r32lr2e4/H300/N\endcsname{974}
\expandafter\def\csname res@abl/r32lr2e4/H300/acc\endcsname{4.2}
\expandafter\def\csname res@abl/r32lr2e4/H300/by/L1\endcsname{17.4}
\expandafter\def\csname res@abl/r32lr2e4/H300/by/L2\endcsname{1.7}
\expandafter\def\csname res@abl/r32lr2e4/H300/by/L3\endcsname{1.1}
\expandafter\def\csname res@abl/r32lr2e4/H300/by/L4\endcsname{0.0}
\expandafter\def\csname res@abl/r32lr2e4/H300/by/mstream\endcsname{2.2}
\expandafter\def\csname res@abl/r32lr2e4/H300/by/mvideo\endcsname{2.1}
\expandafter\def\csname res@abl/r32lr2e4/H300/by/neg\endcsname{4.5}
\expandafter\def\csname res@abl/r32lr2e4/H300/by/nonrgb\endcsname{2.0}
\expandafter\def\csname res@abl/r32lr2e4/H300/frames\endcsname{3.1}
\expandafter\def\csname res@abl/r32lr2e4/H300/invalid\endcsname{794}
\expandafter\def\csname res@abl/r32lr2e4/H300/joint\endcsname{4.2}
\expandafter\def\csname res@abl/r32lr2e4/H300/lookframes\endcsname{0.1}
\expandafter\def\csname res@abl/r32lr2e4/H300/looks\endcsname{0.04}
\expandafter\def\csname res@abl/r32lr2e4/H300/recall\endcsname{55.9}
\expandafter\def\csname res@abl/r32lr2e4/H300/valid\endcsname{18.5}
\expandafter\def\csname res@abl/r32lr2e4/H400/N\endcsname{974}
\expandafter\def\csname res@abl/r32lr2e4/H400/acc\endcsname{4.8}
\expandafter\def\csname res@abl/r32lr2e4/H400/by/L1\endcsname{19.0}
\expandafter\def\csname res@abl/r32lr2e4/H400/by/L2\endcsname{1.7}
\expandafter\def\csname res@abl/r32lr2e4/H400/by/L3\endcsname{1.9}
\expandafter\def\csname res@abl/r32lr2e4/H400/by/L4\endcsname{0.4}
\expandafter\def\csname res@abl/r32lr2e4/H400/by/mstream\endcsname{2.7}
\expandafter\def\csname res@abl/r32lr2e4/H400/by/mvideo\endcsname{2.6}
\expandafter\def\csname res@abl/r32lr2e4/H400/by/neg\endcsname{3.7}
\expandafter\def\csname res@abl/r32lr2e4/H400/by/nonrgb\endcsname{2.5}
\expandafter\def\csname res@abl/r32lr2e4/H400/joint\endcsname{4.8}
\expandafter\def\csname res@abl/r32lr2e4/H400/recall\endcsname{55.9}
\expandafter\def\csname res@abl/r32lr2e4/H400/valid\endcsname{18.4}
\expandafter\def\csname res@abl/r32lr2e4/vs-default/H300/acc\endcsname{$-16.9^{*}$}
\expandafter\def\csname res@abl/r32lr2e4/vs-default/H300/acc/ci\endcsname{[-19.5, -14.4]}
\expandafter\def\csname res@abl/r32lr2e4/vs-default/H300/acc/pts\endcsname{16.9}
\expandafter\def\csname res@abl/r32lr2e4/vs-default/H300/joint\endcsname{$-15.9^{*}$}
\expandafter\def\csname res@abl/r32lr2e4/vs-default/H300/joint/ci\endcsname{[-18.5, -13.4]}
\expandafter\def\csname res@abl/r32lr2e4/vs-default/H300/joint/pts\endcsname{15.9}
\expandafter\def\csname res@ag/longvt/H100/N\endcsname{974}
\expandafter\def\csname res@ag/longvt/H100/acc\endcsname{8.2}
\expandafter\def\csname res@ag/longvt/H100/by/L1\endcsname{8.7}
\expandafter\def\csname res@ag/longvt/H100/by/L2\endcsname{4.2}
\expandafter\def\csname res@ag/longvt/H100/by/L3\endcsname{19.3}
\expandafter\def\csname res@ag/longvt/H100/by/L4\endcsname{0.4}
\expandafter\def\csname res@ag/longvt/H100/by/mstream\endcsname{9.2}
\expandafter\def\csname res@ag/longvt/H100/by/mvideo\endcsname{11.5}
\expandafter\def\csname res@ag/longvt/H100/by/neg\endcsname{10.4}
\expandafter\def\csname res@ag/longvt/H100/by/nonrgb\endcsname{9.3}
\expandafter\def\csname res@ag/longvt/H100/joint\endcsname{2.5}
\expandafter\def\csname res@ag/longvt/H100/recall\endcsname{25.6}
\expandafter\def\csname res@ag/longvt/H100/valid\endcsname{68.5}
\expandafter\def\csname res@ag/longvt/H1000/N\endcsname{974}
\expandafter\def\csname res@ag/longvt/H1000/acc\endcsname{1.1}
\expandafter\def\csname res@ag/longvt/H1000/by/L1\endcsname{5.1}
\expandafter\def\csname res@ag/longvt/H1000/by/L2\endcsname{0.0}
\expandafter\def\csname res@ag/longvt/H1000/by/L3\endcsname{0.4}
\expandafter\def\csname res@ag/longvt/H1000/by/L4\endcsname{0.0}
\expandafter\def\csname res@ag/longvt/H1000/by/mstream\endcsname{0.2}
\expandafter\def\csname res@ag/longvt/H1000/by/mvideo\endcsname{0.4}
\expandafter\def\csname res@ag/longvt/H1000/by/neg\endcsname{0.7}
\expandafter\def\csname res@ag/longvt/H1000/by/nonrgb\endcsname{0.3}
\expandafter\def\csname res@ag/longvt/H1000/joint\endcsname{0.8}
\expandafter\def\csname res@ag/longvt/H1000/recall\endcsname{10.8}
\expandafter\def\csname res@ag/longvt/H1000/valid\endcsname{17.4}
\expandafter\def\csname res@ag/longvt/H300/N\endcsname{974}
\expandafter\def\csname res@ag/longvt/H300/acc\endcsname{3.6}
\expandafter\def\csname res@ag/longvt/H300/by/L1\endcsname{7.2}
\expandafter\def\csname res@ag/longvt/H300/by/L2\endcsname{0.8}
\expandafter\def\csname res@ag/longvt/H300/by/L3\endcsname{7.0}
\expandafter\def\csname res@ag/longvt/H300/by/L4\endcsname{0.0}
\expandafter\def\csname res@ag/longvt/H300/by/mstream\endcsname{2.2}
\expandafter\def\csname res@ag/longvt/H300/by/mvideo\endcsname{3.0}
\expandafter\def\csname res@ag/longvt/H300/by/neg\endcsname{6.7}
\expandafter\def\csname res@ag/longvt/H300/by/nonrgb\endcsname{2.8}
\expandafter\def\csname res@ag/longvt/H300/joint\endcsname{1.2}
\expandafter\def\csname res@ag/longvt/H300/recall\endcsname{10.9}
\expandafter\def\csname res@ag/longvt/H300/valid\endcsname{48.2}
\expandafter\def\csname res@ag/longvt/H400/N\endcsname{974}
\expandafter\def\csname res@ag/longvt/H400/acc\endcsname{2.8}
\expandafter\def\csname res@ag/longvt/H400/by/L1\endcsname{7.2}
\expandafter\def\csname res@ag/longvt/H400/by/L2\endcsname{0.8}
\expandafter\def\csname res@ag/longvt/H400/by/L3\endcsname{4.1}
\expandafter\def\csname res@ag/longvt/H400/by/L4\endcsname{0.0}
\expandafter\def\csname res@ag/longvt/H400/by/mstream\endcsname{1.7}
\expandafter\def\csname res@ag/longvt/H400/by/mvideo\endcsname{1.7}
\expandafter\def\csname res@ag/longvt/H400/by/neg\endcsname{7.5}
\expandafter\def\csname res@ag/longvt/H400/by/nonrgb\endcsname{2.8}
\expandafter\def\csname res@ag/longvt/H400/joint\endcsname{0.9}
\expandafter\def\csname res@ag/longvt/H400/recall\endcsname{10.9}
\expandafter\def\csname res@ag/longvt/H400/valid\endcsname{54.5}
\expandafter\def\csname res@ag/longvt/delta/acc\endcsname{$-7.1^{*}$}
\expandafter\def\csname res@ag/longvt/delta/acc/ci\endcsname{[-8.9, -5.3]}
\expandafter\def\csname res@ag/longvt/delta/acc/pts\endcsname{-7.1}
\expandafter\def\csname res@ag/longvt/delta/joint\endcsname{$-1.7^{*}$}
\expandafter\def\csname res@ag/longvt/delta/joint/ci\endcsname{[-2.7, -0.8]}
\expandafter\def\csname res@ag/longvt/delta/joint/pts\endcsname{-1.7}
\expandafter\def\csname res@ag/longvt/delta/recall\endcsname{$-14.9^{*}$}
\expandafter\def\csname res@ag/longvt/delta/recall/ci\endcsname{[-17.0, -12.8]}
\expandafter\def\csname res@ag/longvt/delta/recall/pts\endcsname{-14.9}
\expandafter\def\csname res@ag/omniagent/H100/N\endcsname{974}
\expandafter\def\csname res@ag/omniagent/H100/acc\endcsname{4.6}
\expandafter\def\csname res@ag/omniagent/H100/by/L1\endcsname{6.7}
\expandafter\def\csname res@ag/omniagent/H100/by/L2\endcsname{5.9}
\expandafter\def\csname res@ag/omniagent/H100/by/L3\endcsname{6.7}
\expandafter\def\csname res@ag/omniagent/H100/by/L4\endcsname{0.0}
\expandafter\def\csname res@ag/omniagent/H100/by/mstream\endcsname{5.1}
\expandafter\def\csname res@ag/omniagent/H100/by/mvideo\endcsname{3.8}
\expandafter\def\csname res@ag/omniagent/H100/by/neg\endcsname{2.2}
\expandafter\def\csname res@ag/omniagent/H100/by/nonrgb\endcsname{5.6}
\expandafter\def\csname res@ag/omniagent/H100/joint\endcsname{--}
\expandafter\def\csname res@ag/omniagent/H100/recall\endcsname{--}
\expandafter\def\csname res@ag/omniagent/H100/valid\endcsname{61.5}
\expandafter\def\csname res@ag/omniagent/H1000/N\endcsname{974}
\expandafter\def\csname res@ag/omniagent/H1000/acc\endcsname{1.5}
\expandafter\def\csname res@ag/omniagent/H1000/by/L1\endcsname{1.0}
\expandafter\def\csname res@ag/omniagent/H1000/by/L2\endcsname{1.3}
\expandafter\def\csname res@ag/omniagent/H1000/by/L3\endcsname{3.7}
\expandafter\def\csname res@ag/omniagent/H1000/by/L4\endcsname{0.0}
\expandafter\def\csname res@ag/omniagent/H1000/by/mstream\endcsname{1.9}
\expandafter\def\csname res@ag/omniagent/H1000/by/mvideo\endcsname{3.0}
\expandafter\def\csname res@ag/omniagent/H1000/by/neg\endcsname{0.7}
\expandafter\def\csname res@ag/omniagent/H1000/by/nonrgb\endcsname{2.8}
\expandafter\def\csname res@ag/omniagent/H1000/joint\endcsname{--}
\expandafter\def\csname res@ag/omniagent/H1000/recall\endcsname{--}
\expandafter\def\csname res@ag/omniagent/H1000/valid\endcsname{24.7}
\expandafter\def\csname res@ag/omniagent/H300/N\endcsname{974}
\expandafter\def\csname res@ag/omniagent/H300/acc\endcsname{3.5}
\expandafter\def\csname res@ag/omniagent/H300/by/L1\endcsname{5.1}
\expandafter\def\csname res@ag/omniagent/H300/by/L2\endcsname{3.8}
\expandafter\def\csname res@ag/omniagent/H300/by/L3\endcsname{5.6}
\expandafter\def\csname res@ag/omniagent/H300/by/L4\endcsname{0.0}
\expandafter\def\csname res@ag/omniagent/H300/by/mstream\endcsname{5.3}
\expandafter\def\csname res@ag/omniagent/H300/by/mvideo\endcsname{5.1}
\expandafter\def\csname res@ag/omniagent/H300/by/neg\endcsname{3.7}
\expandafter\def\csname res@ag/omniagent/H300/by/nonrgb\endcsname{4.8}
\expandafter\def\csname res@ag/omniagent/H300/invalid\endcsname{484}
\expandafter\def\csname res@ag/omniagent/H300/joint\endcsname{--}
\expandafter\def\csname res@ag/omniagent/H300/recall\endcsname{--}
\expandafter\def\csname res@ag/omniagent/H300/valid\endcsname{50.3}
\expandafter\def\csname res@ag/omniagent/H400/N\endcsname{974}
\expandafter\def\csname res@ag/omniagent/H400/acc\endcsname{3.0}
\expandafter\def\csname res@ag/omniagent/H400/by/L1\endcsname{3.1}
\expandafter\def\csname res@ag/omniagent/H400/by/L2\endcsname{4.2}
\expandafter\def\csname res@ag/omniagent/H400/by/L3\endcsname{4.8}
\expandafter\def\csname res@ag/omniagent/H400/by/L4\endcsname{0.0}
\expandafter\def\csname res@ag/omniagent/H400/by/mstream\endcsname{4.8}
\expandafter\def\csname res@ag/omniagent/H400/by/mvideo\endcsname{4.7}
\expandafter\def\csname res@ag/omniagent/H400/by/neg\endcsname{2.2}
\expandafter\def\csname res@ag/omniagent/H400/by/nonrgb\endcsname{5.1}
\expandafter\def\csname res@ag/omniagent/H400/invalid\endcsname{511}
\expandafter\def\csname res@ag/omniagent/H400/joint\endcsname{--}
\expandafter\def\csname res@ag/omniagent/H400/recall\endcsname{--}
\expandafter\def\csname res@ag/omniagent/H400/valid\endcsname{47.5}
\expandafter\def\csname res@ag/paravt/H100/N\endcsname{974}
\expandafter\def\csname res@ag/paravt/H100/acc\endcsname{15.1}
\expandafter\def\csname res@ag/paravt/H100/by/L1\endcsname{24.1}
\expandafter\def\csname res@ag/paravt/H100/by/L2\endcsname{12.1}
\expandafter\def\csname res@ag/paravt/H100/by/L3\endcsname{21.5}
\expandafter\def\csname res@ag/paravt/H100/by/L4\endcsname{4.8}
\expandafter\def\csname res@ag/paravt/H100/by/mstream\endcsname{14.5}
\expandafter\def\csname res@ag/paravt/H100/by/mvideo\endcsname{17.0}
\expandafter\def\csname res@ag/paravt/H100/by/neg\endcsname{25.4}
\expandafter\def\csname res@ag/paravt/H100/by/nonrgb\endcsname{15.3}
\expandafter\def\csname res@ag/paravt/H100/frames\endcsname{54}
\expandafter\def\csname res@ag/paravt/H100/invalid\endcsname{70}
\expandafter\def\csname res@ag/paravt/H100/joint\endcsname{5.3}
\expandafter\def\csname res@ag/paravt/H100/recall\endcsname{26.7}
\expandafter\def\csname res@ag/paravt/H100/valid\endcsname{92.8}
\expandafter\def\csname res@ag/paravt/H1000/N\endcsname{974}
\expandafter\def\csname res@ag/paravt/H1000/acc\endcsname{11.4}
\expandafter\def\csname res@ag/paravt/H1000/by/L1\endcsname{16.4}
\expandafter\def\csname res@ag/paravt/H1000/by/L2\endcsname{10.9}
\expandafter\def\csname res@ag/paravt/H1000/by/L3\endcsname{16.7}
\expandafter\def\csname res@ag/paravt/H1000/by/L4\endcsname{3.0}
\expandafter\def\csname res@ag/paravt/H1000/by/mstream\endcsname{13.5}
\expandafter\def\csname res@ag/paravt/H1000/by/mvideo\endcsname{14.0}
\expandafter\def\csname res@ag/paravt/H1000/by/neg\endcsname{20.9}
\expandafter\def\csname res@ag/paravt/H1000/by/nonrgb\endcsname{14.4}
\expandafter\def\csname res@ag/paravt/H1000/invalid\endcsname{82}
\expandafter\def\csname res@ag/paravt/H1000/joint\endcsname{3.1}
\expandafter\def\csname res@ag/paravt/H1000/recall\endcsname{19.2}
\expandafter\def\csname res@ag/paravt/H1000/valid\endcsname{91.6}
\expandafter\def\csname res@ag/paravt/H300/N\endcsname{974}
\expandafter\def\csname res@ag/paravt/H300/acc\endcsname{13.9}
\expandafter\def\csname res@ag/paravt/H300/by/L1\endcsname{23.1}
\expandafter\def\csname res@ag/paravt/H300/by/L2\endcsname{11.7}
\expandafter\def\csname res@ag/paravt/H300/by/L3\endcsname{19.6}
\expandafter\def\csname res@ag/paravt/H300/by/L4\endcsname{3.3}
\expandafter\def\csname res@ag/paravt/H300/by/mstream\endcsname{13.3}
\expandafter\def\csname res@ag/paravt/H300/by/mvideo\endcsname{14.5}
\expandafter\def\csname res@ag/paravt/H300/by/neg\endcsname{21.6}
\expandafter\def\csname res@ag/paravt/H300/by/nonrgb\endcsname{14.4}
\expandafter\def\csname res@ag/paravt/H300/invalid\endcsname{87}
\expandafter\def\csname res@ag/paravt/H300/joint\endcsname{4.7}
\expandafter\def\csname res@ag/paravt/H300/recall\endcsname{26.4}
\expandafter\def\csname res@ag/paravt/H300/valid\endcsname{91.1}
\expandafter\def\csname res@ag/paravt/H400/N\endcsname{974}
\expandafter\def\csname res@ag/paravt/H400/acc\endcsname{14.2}
\expandafter\def\csname res@ag/paravt/H400/by/L1\endcsname{25.1}
\expandafter\def\csname res@ag/paravt/H400/by/L2\endcsname{12.1}
\expandafter\def\csname res@ag/paravt/H400/by/L3\endcsname{18.5}
\expandafter\def\csname res@ag/paravt/H400/by/L4\endcsname{3.7}
\expandafter\def\csname res@ag/paravt/H400/by/mstream\endcsname{14.3}
\expandafter\def\csname res@ag/paravt/H400/by/mvideo\endcsname{15.7}
\expandafter\def\csname res@ag/paravt/H400/by/neg\endcsname{22.4}
\expandafter\def\csname res@ag/paravt/H400/by/nonrgb\endcsname{14.1}
\expandafter\def\csname res@ag/paravt/H400/frames\endcsname{55}
\expandafter\def\csname res@ag/paravt/H400/invalid\endcsname{85}
\expandafter\def\csname res@ag/paravt/H400/joint\endcsname{4.5}
\expandafter\def\csname res@ag/paravt/H400/recall\endcsname{24.5}
\expandafter\def\csname res@ag/paravt/H400/valid\endcsname{91.3}
\expandafter\def\csname res@ag/paravt/delta/acc\endcsname{$-3.7^{*}$}
\expandafter\def\csname res@ag/paravt/delta/acc/ci\endcsname{[-5.8, -1.5]}
\expandafter\def\csname res@ag/paravt/delta/acc/pts\endcsname{-3.7}
\expandafter\def\csname res@ag/paravt/delta/joint\endcsname{$-4.3^{*}$}
\expandafter\def\csname res@ag/paravt/delta/joint/ci\endcsname{[-6.4, -2.2]}
\expandafter\def\csname res@ag/paravt/delta/joint/pts\endcsname{-4.3}
\expandafter\def\csname res@ag/paravt/delta/recall\endcsname{$-14.2^{*}$}
\expandafter\def\csname res@ag/paravt/delta/recall/ci\endcsname{[-16.0, -12.6]}
\expandafter\def\csname res@ag/paravt/delta/recall/pts\endcsname{-14.2}
\expandafter\def\csname res@ag/videochat/H100/N\endcsname{974}
\expandafter\def\csname res@ag/videochat/H100/acc\endcsname{9.1}
\expandafter\def\csname res@ag/videochat/H100/by/L1\endcsname{19.5}
\expandafter\def\csname res@ag/videochat/H100/by/L2\endcsname{1.3}
\expandafter\def\csname res@ag/videochat/H100/by/L3\endcsname{17.8}
\expandafter\def\csname res@ag/videochat/H100/by/L4\endcsname{0.0}
\expandafter\def\csname res@ag/videochat/H100/by/mstream\endcsname{7.5}
\expandafter\def\csname res@ag/videochat/H100/by/mvideo\endcsname{10.2}
\expandafter\def\csname res@ag/videochat/H100/by/neg\endcsname{17.2}
\expandafter\def\csname res@ag/videochat/H100/by/nonrgb\endcsname{7.3}
\expandafter\def\csname res@ag/videochat/H100/invalid\endcsname{266}
\expandafter\def\csname res@ag/videochat/H100/joint\endcsname{6.0}
\expandafter\def\csname res@ag/videochat/H100/recall\endcsname{42.6}
\expandafter\def\csname res@ag/videochat/H100/valid\endcsname{72.7}
\expandafter\def\csname res@ag/videochat/H1000/N\endcsname{974}
\expandafter\def\csname res@ag/videochat/H1000/acc\endcsname{6.9}
\expandafter\def\csname res@ag/videochat/H1000/by/L1\endcsname{15.9}
\expandafter\def\csname res@ag/videochat/H1000/by/L2\endcsname{0.0}
\expandafter\def\csname res@ag/videochat/H1000/by/L3\endcsname{13.3}
\expandafter\def\csname res@ag/videochat/H1000/by/L4\endcsname{0.0}
\expandafter\def\csname res@ag/videochat/H1000/by/mstream\endcsname{3.6}
\expandafter\def\csname res@ag/videochat/H1000/by/mvideo\endcsname{4.7}
\expandafter\def\csname res@ag/videochat/H1000/by/neg\endcsname{23.1}
\expandafter\def\csname res@ag/videochat/H1000/by/nonrgb\endcsname{4.2}
\expandafter\def\csname res@ag/videochat/H1000/joint\endcsname{3.8}
\expandafter\def\csname res@ag/videochat/H1000/recall\endcsname{27.8}
\expandafter\def\csname res@ag/videochat/H1000/valid\endcsname{65.3}
\expandafter\def\csname res@ag/videochat/H300/N\endcsname{974}
\expandafter\def\csname res@ag/videochat/H300/acc\endcsname{6.2}
\expandafter\def\csname res@ag/videochat/H300/by/L1\endcsname{16.9}
\expandafter\def\csname res@ag/videochat/H300/by/L2\endcsname{0.0}
\expandafter\def\csname res@ag/videochat/H300/by/L3\endcsname{10.0}
\expandafter\def\csname res@ag/videochat/H300/by/L4\endcsname{0.0}
\expandafter\def\csname res@ag/videochat/H300/by/mstream\endcsname{4.6}
\expandafter\def\csname res@ag/videochat/H300/by/mvideo\endcsname{6.0}
\expandafter\def\csname res@ag/videochat/H300/by/neg\endcsname{18.7}
\expandafter\def\csname res@ag/videochat/H300/by/nonrgb\endcsname{4.8}
\expandafter\def\csname res@ag/videochat/H300/frames\endcsname{0}
\expandafter\def\csname res@ag/videochat/H300/invalid\endcsname{346}
\expandafter\def\csname res@ag/videochat/H300/joint\endcsname{4.5}
\expandafter\def\csname res@ag/videochat/H300/recall\endcsname{37.7}
\expandafter\def\csname res@ag/videochat/H300/valid\endcsname{64.5}
\expandafter\def\csname res@ag/videochat/H400/N\endcsname{974}
\expandafter\def\csname res@ag/videochat/H400/acc\endcsname{6.5}
\expandafter\def\csname res@ag/videochat/H400/by/L1\endcsname{15.9}
\expandafter\def\csname res@ag/videochat/H400/by/L2\endcsname{0.0}
\expandafter\def\csname res@ag/videochat/H400/by/L3\endcsname{11.9}
\expandafter\def\csname res@ag/videochat/H400/by/L4\endcsname{0.0}
\expandafter\def\csname res@ag/videochat/H400/by/mstream\endcsname{4.6}
\expandafter\def\csname res@ag/videochat/H400/by/mvideo\endcsname{5.1}
\expandafter\def\csname res@ag/videochat/H400/by/neg\endcsname{18.7}
\expandafter\def\csname res@ag/videochat/H400/by/nonrgb\endcsname{5.1}
\expandafter\def\csname res@ag/videochat/H400/frames\endcsname{0}
\expandafter\def\csname res@ag/videochat/H400/invalid\endcsname{379}
\expandafter\def\csname res@ag/videochat/H400/joint\endcsname{4.9}
\expandafter\def\csname res@ag/videochat/H400/recall\endcsname{37.2}
\expandafter\def\csname res@ag/videochat/H400/valid\endcsname{61.1}
\expandafter\def\csname res@ag/videor2/H100/acc\endcsname{0.0}
\expandafter\def\csname res@ag/videor2/H100/invalid\endcsname{973}
\expandafter\def\csname res@ag/videor2/H100/joint\endcsname{0.0}
\expandafter\def\csname res@ag/videor2/H100/recall\endcsname{0.0}
\expandafter\def\csname res@ag/videor2/H100/valid\endcsname{0.1}
\expandafter\def\csname res@ag/videor2/H400/acc\endcsname{0.0}
\expandafter\def\csname res@ag/videor2/H400/invalid\endcsname{959}
\expandafter\def\csname res@ag/videor2/H400/joint\endcsname{0.0}
\expandafter\def\csname res@ag/videor2/H400/recall\endcsname{0.0}
\expandafter\def\csname res@ag/videor2/H400/valid\endcsname{1.5}
\expandafter\def\csname res@ag/videozoomer/H100/N\endcsname{974}
\expandafter\def\csname res@ag/videozoomer/H100/acc\endcsname{7.8}
\expandafter\def\csname res@ag/videozoomer/H100/by/L1\endcsname{8.2}
\expandafter\def\csname res@ag/videozoomer/H100/by/L2\endcsname{6.3}
\expandafter\def\csname res@ag/videozoomer/H100/by/L3\endcsname{16.3}
\expandafter\def\csname res@ag/videozoomer/H100/by/L4\endcsname{0.4}
\expandafter\def\csname res@ag/videozoomer/H100/by/mstream\endcsname{8.7}
\expandafter\def\csname res@ag/videozoomer/H100/by/mvideo\endcsname{9.4}
\expandafter\def\csname res@ag/videozoomer/H100/by/neg\endcsname{19.4}
\expandafter\def\csname res@ag/videozoomer/H100/by/nonrgb\endcsname{8.5}
\expandafter\def\csname res@ag/videozoomer/H100/frames\endcsname{26}
\expandafter\def\csname res@ag/videozoomer/H100/invalid\endcsname{41}
\expandafter\def\csname res@ag/videozoomer/H100/joint\endcsname{1.4}
\expandafter\def\csname res@ag/videozoomer/H100/recall\endcsname{14.9}
\expandafter\def\csname res@ag/videozoomer/H100/valid\endcsname{95.8}
\expandafter\def\csname res@ag/videozoomer/H1000/N\endcsname{974}
\expandafter\def\csname res@ag/videozoomer/H1000/acc\endcsname{5.5}
\expandafter\def\csname res@ag/videozoomer/H1000/by/L1\endcsname{7.7}
\expandafter\def\csname res@ag/videozoomer/H1000/by/L2\endcsname{3.8}
\expandafter\def\csname res@ag/videozoomer/H1000/by/L3\endcsname{11.1}
\expandafter\def\csname res@ag/videozoomer/H1000/by/L4\endcsname{0.0}
\expandafter\def\csname res@ag/videozoomer/H1000/by/mstream\endcsname{5.1}
\expandafter\def\csname res@ag/videozoomer/H1000/by/mvideo\endcsname{6.8}
\expandafter\def\csname res@ag/videozoomer/H1000/by/neg\endcsname{19.4}
\expandafter\def\csname res@ag/videozoomer/H1000/by/nonrgb\endcsname{6.2}
\expandafter\def\csname res@ag/videozoomer/H1000/joint\endcsname{1.1}
\expandafter\def\csname res@ag/videozoomer/H1000/recall\endcsname{10.3}
\expandafter\def\csname res@ag/videozoomer/H1000/valid\endcsname{77.9}
\expandafter\def\csname res@ag/videozoomer/H300/N\endcsname{974}
\expandafter\def\csname res@ag/videozoomer/H300/acc\endcsname{8.4}
\expandafter\def\csname res@ag/videozoomer/H300/by/L1\endcsname{9.7}
\expandafter\def\csname res@ag/videozoomer/H300/by/L2\endcsname{10.9}
\expandafter\def\csname res@ag/videozoomer/H300/by/L3\endcsname{13.7}
\expandafter\def\csname res@ag/videozoomer/H300/by/L4\endcsname{0.0}
\expandafter\def\csname res@ag/videozoomer/H300/by/mstream\endcsname{10.6}
\expandafter\def\csname res@ag/videozoomer/H300/by/mvideo\endcsname{14.5}
\expandafter\def\csname res@ag/videozoomer/H300/by/neg\endcsname{17.9}
\expandafter\def\csname res@ag/videozoomer/H300/by/nonrgb\endcsname{11.6}
\expandafter\def\csname res@ag/videozoomer/H300/ds/4D-OR\endcsname{3.1}
\expandafter\def\csname res@ag/videozoomer/H300/ds/Assembly101\endcsname{9.4}
\expandafter\def\csname res@ag/videozoomer/H300/ds/CaptainCook4D\endcsname{0.0}
\expandafter\def\csname res@ag/videozoomer/H300/ds/Drive-Act\endcsname{6.8}
\expandafter\def\csname res@ag/videozoomer/H300/ds/EPIC-KITCHENS\endcsname{9.8}
\expandafter\def\csname res@ag/videozoomer/H300/ds/Ego-Exo4D\endcsname{13.9}
\expandafter\def\csname res@ag/videozoomer/H300/ds/FLIR-ADAS\endcsname{20.0}
\expandafter\def\csname res@ag/videozoomer/H300/ds/HoloAssist\endcsname{6.5}
\expandafter\def\csname res@ag/videozoomer/H300/ds/IndEgo\endcsname{10.8}
\expandafter\def\csname res@ag/videozoomer/H300/ds/LasHeR\endcsname{2.7}
\expandafter\def\csname res@ag/videozoomer/H300/ds/MECCANO\endcsname{12.1}
\expandafter\def\csname res@ag/videozoomer/H300/ds/MMHA-28\endcsname{15.0}
\expandafter\def\csname res@ag/videozoomer/H300/ds/MVOR\endcsname{8.3}
\expandafter\def\csname res@ag/videozoomer/H300/ds/NTU-RGB-D\endcsname{11.7}
\expandafter\def\csname res@ag/videozoomer/H300/ds/PKU-MMD\endcsname{0.0}
\expandafter\def\csname res@ag/videozoomer/H300/ds/ThermEval\endcsname{7.7}
\expandafter\def\csname res@ag/videozoomer/H300/ds/Thermal-IM\endcsname{1.8}
\expandafter\def\csname res@ag/videozoomer/H300/ds/TimeRFT\endcsname{3.6}
\expandafter\def\csname res@ag/videozoomer/H300/ds/Toyota-Smarthome\endcsname{12.7}
\expandafter\def\csname res@ag/videozoomer/H300/ds/VTUAV\endcsname{3.7}
\expandafter\def\csname res@ag/videozoomer/H300/ds/VidChapters\endcsname{3.6}
\expandafter\def\csname res@ag/videozoomer/H300/ds/multi-source\endcsname{0.0}
\expandafter\def\csname res@ag/videozoomer/H300/ds/nuScenes\endcsname{9.4}
\expandafter\def\csname res@ag/videozoomer/H300/ds/unlabeled\endcsname{0.0}
\expandafter\def\csname res@ag/videozoomer/H300/frames\endcsname{26}
\expandafter\def\csname res@ag/videozoomer/H300/invalid\endcsname{74}
\expandafter\def\csname res@ag/videozoomer/H300/joint\endcsname{1.6}
\expandafter\def\csname res@ag/videozoomer/H300/recall\endcsname{14.3}
\expandafter\def\csname res@ag/videozoomer/H300/valid\endcsname{92.4}
\expandafter\def\csname res@ag/videozoomer/H400/N\endcsname{974}
\expandafter\def\csname res@ag/videozoomer/H400/acc\endcsname{7.7}
\expandafter\def\csname res@ag/videozoomer/H400/by/L1\endcsname{8.2}
\expandafter\def\csname res@ag/videozoomer/H400/by/L2\endcsname{9.6}
\expandafter\def\csname res@ag/videozoomer/H400/by/L3\endcsname{13.3}
\expandafter\def\csname res@ag/videozoomer/H400/by/L4\endcsname{0.0}
\expandafter\def\csname res@ag/videozoomer/H400/by/mstream\endcsname{9.9}
\expandafter\def\csname res@ag/videozoomer/H400/by/mvideo\endcsname{11.9}
\expandafter\def\csname res@ag/videozoomer/H400/by/neg\endcsname{20.9}
\expandafter\def\csname res@ag/videozoomer/H400/by/nonrgb\endcsname{10.5}
\expandafter\def\csname res@ag/videozoomer/H400/frames\endcsname{27}
\expandafter\def\csname res@ag/videozoomer/H400/invalid\endcsname{53}
\expandafter\def\csname res@ag/videozoomer/H400/joint\endcsname{1.4}
\expandafter\def\csname res@ag/videozoomer/H400/recall\endcsname{13.1}
\expandafter\def\csname res@ag/videozoomer/H400/valid\endcsname{94.6}
\expandafter\def\csname res@ag/videozoomer/delta/acc\endcsname{$+0.2$}
\expandafter\def\csname res@ag/videozoomer/delta/acc/ci\endcsname{[-1.8, +2.3]}
\expandafter\def\csname res@ag/videozoomer/delta/acc/pts\endcsname{+0.2}
\expandafter\def\csname res@ag/videozoomer/delta/joint\endcsname{$-0.4$}
\expandafter\def\csname res@ag/videozoomer/delta/joint/ci\endcsname{[-2.2, +1.4]}
\expandafter\def\csname res@ag/videozoomer/delta/joint/pts\endcsname{-0.4}
\expandafter\def\csname res@ag/videozoomer/delta/recall\endcsname{$-11.2^{*}$}
\expandafter\def\csname res@ag/videozoomer/delta/recall/ci\endcsname{[-12.4, -10.1]}
\expandafter\def\csname res@ag/videozoomer/delta/recall/pts\endcsname{-11.2}
\expandafter\def\csname res@claude974/H100/N\endcsname{974}
\expandafter\def\csname res@claude974/H100/acc\endcsname{66.1}
\expandafter\def\csname res@claude974/H100/joint\endcsname{29.1}
\expandafter\def\csname res@claude974/H100/recall\endcsname{38.7}
\expandafter\def\csname res@claude974/H300/N\endcsname{974}
\expandafter\def\csname res@claude974/H300/acc\endcsname{67.2}
\expandafter\def\csname res@claude974/H300/joint\endcsname{27.5}
\expandafter\def\csname res@claude974/H300/recall\endcsname{36.7}
\expandafter\def\csname res@claude974/H400/N\endcsname{974}
\expandafter\def\csname res@claude974/H400/acc\endcsname{61.2}
\expandafter\def\csname res@claude974/H400/joint\endcsname{23.0}
\expandafter\def\csname res@claude974/H400/recall\endcsname{31.0}
\expandafter\def\csname res@diag/grpo203/H300/N\endcsname{974}
\expandafter\def\csname res@diag/grpo203/H300/acc\endcsname{16.7}
\expandafter\def\csname res@diag/grpo203/H300/by/L1\endcsname{10.3}
\expandafter\def\csname res@diag/grpo203/H300/by/L2\endcsname{14.2}
\expandafter\def\csname res@diag/grpo203/H300/by/L3\endcsname{31.5}
\expandafter\def\csname res@diag/grpo203/H300/by/L4\endcsname{8.9}
\expandafter\def\csname res@diag/grpo203/H300/by/mstream\endcsname{18.4}
\expandafter\def\csname res@diag/grpo203/H300/by/mvideo\endcsname{24.7}
\expandafter\def\csname res@diag/grpo203/H300/by/neg\endcsname{22.4}
\expandafter\def\csname res@diag/grpo203/H300/by/nonrgb\endcsname{23.7}
\expandafter\def\csname res@diag/grpo203/H300/joint\endcsname{15.6}
\expandafter\def\csname res@diag/grpo203/H300/recall\endcsname{90.5}
\expandafter\def\csname res@diag/grpo203/H300/valid\endcsname{95.2}
\expandafter\def\csname res@ds/4D-OR\endcsname{32}
\expandafter\def\csname res@ds/Assembly101\endcsname{32}
\expandafter\def\csname res@ds/CaptainCook4D\endcsname{35}
\expandafter\def\csname res@ds/Drive-Act\endcsname{59}
\expandafter\def\csname res@ds/EPIC-KITCHENS\endcsname{41}
\expandafter\def\csname res@ds/Ego-Exo4D\endcsname{36}
\expandafter\def\csname res@ds/FLIR-ADAS\endcsname{35}
\expandafter\def\csname res@ds/HoloAssist\endcsname{46}
\expandafter\def\csname res@ds/IndEgo\endcsname{37}
\expandafter\def\csname res@ds/LasHeR\endcsname{37}
\expandafter\def\csname res@ds/MECCANO\endcsname{33}
\expandafter\def\csname res@ds/MMHA-28\endcsname{40}
\expandafter\def\csname res@ds/MVOR\endcsname{12}
\expandafter\def\csname res@ds/NTU-RGB-D\endcsname{128}
\expandafter\def\csname res@ds/PKU-MMD\endcsname{36}
\expandafter\def\csname res@ds/ThermEval\endcsname{65}
\expandafter\def\csname res@ds/Thermal-IM\endcsname{56}
\expandafter\def\csname res@ds/TimeRFT\endcsname{28}
\expandafter\def\csname res@ds/Toyota-Smarthome\endcsname{55}
\expandafter\def\csname res@ds/VTUAV\endcsname{54}
\expandafter\def\csname res@ds/VidChapters\endcsname{28}
\expandafter\def\csname res@ds/multi-source\endcsname{2}
\expandafter\def\csname res@ds/nuScenes\endcsname{32}
\expandafter\def\csname res@ds/unlabeled\endcsname{15}
\expandafter\def\csname res@gemini200/H100/N\endcsname{200}
\expandafter\def\csname res@gemini200/H100/acc\endcsname{54.5}
\expandafter\def\csname res@gemini200/H100/gateway_failures\endcsname{4}
\expandafter\def\csname res@gemini200/H100/joint\endcsname{35.5}
\expandafter\def\csname res@gemini200/H100/recall\endcsname{60.1}
\expandafter\def\csname res@gemini200/H100/strict_acc\endcsname{0.0}
\expandafter\def\csname res@gemini200/H100/strict_recall\endcsname{0.0}
\expandafter\def\csname res@gemini200/H1000/N\endcsname{200}
\expandafter\def\csname res@gemini200/H1000/acc\endcsname{21.0}
\expandafter\def\csname res@gemini200/H1000/gateway_failures\endcsname{97}
\expandafter\def\csname res@gemini200/H1000/joint\endcsname{17.7}
\expandafter\def\csname res@gemini200/H1000/recall\endcsname{35.9}
\expandafter\def\csname res@gemini200/H1000/strict_acc\endcsname{0.0}
\expandafter\def\csname res@gemini200/H1000/strict_recall\endcsname{0.0}
\expandafter\def\csname res@gemini200/H300/N\endcsname{200}
\expandafter\def\csname res@gemini200/H300/acc\endcsname{38.5}
\expandafter\def\csname res@gemini200/H300/gateway_failures\endcsname{22}
\expandafter\def\csname res@gemini200/H300/joint\endcsname{28.8}
\expandafter\def\csname res@gemini200/H300/recall\endcsname{56.9}
\expandafter\def\csname res@gemini200/H300/strict_acc\endcsname{0.0}
\expandafter\def\csname res@gemini200/H300/strict_recall\endcsname{0.1}
\expandafter\def\csname res@gemini200/H400/N\endcsname{200}
\expandafter\def\csname res@gemini200/H400/acc\endcsname{36.5}
\expandafter\def\csname res@gemini200/H400/gateway_failures\endcsname{36}
\expandafter\def\csname res@gemini200/H400/joint\endcsname{25.9}
\expandafter\def\csname res@gemini200/H400/recall\endcsname{51.9}
\expandafter\def\csname res@gemini200/H400/strict_acc\endcsname{0.0}
\expandafter\def\csname res@gemini200/H400/strict_recall\endcsname{0.0}
\expandafter\def\csname res@hay/H100/frames\endcsname{100}
\expandafter\def\csname res@hay/H100/pairs\endcsname{11.3}
\expandafter\def\csname res@hay/H100/videos\endcsname{9.2}
\expandafter\def\csname res@hay/H1000/frames\endcsname{1000}
\expandafter\def\csname res@hay/H1000/pairs\endcsname{34.4}
\expandafter\def\csname res@hay/H1000/videos\endcsname{18.3}
\expandafter\def\csname res@hay/H300/frames\endcsname{300}
\expandafter\def\csname res@hay/H300/pairs\endcsname{11.4}
\expandafter\def\csname res@hay/H300/videos\endcsname{9.2}
\expandafter\def\csname res@hay/H400/frames\endcsname{400}
\expandafter\def\csname res@hay/H400/pairs\endcsname{15.4}
\expandafter\def\csname res@hay/H400/videos\endcsname{11.6}
\expandafter\def\csname res@luna/H100/L1\endcsname{78.1}
\expandafter\def\csname res@luna/H100/L2\endcsname{59.2}
\expandafter\def\csname res@luna/H100/L3\endcsname{62.0}
\expandafter\def\csname res@luna/H100/L4\endcsname{49.3}
\expandafter\def\csname res@luna/H100/acc\endcsname{62.2}
\expandafter\def\csname res@luna/H100/joint\endcsname{44.1}
\expandafter\def\csname res@luna/H100/mstream\endcsname{57.1}
\expandafter\def\csname res@luna/H100/mvideo\endcsname{65.0}
\expandafter\def\csname res@luna/H100/neg\endcsname{60.5}
\expandafter\def\csname res@luna/H100/nonrgb\endcsname{64.3}
\expandafter\def\csname res@luna/H100/prec\endcsname{99.7}
\expandafter\def\csname res@luna/H100/recall\endcsname{68.9}
\expandafter\def\csname res@luna/H100/valid\endcsname{284}
\expandafter\def\csname res@luna/H1000/L1\endcsname{67.1}
\expandafter\def\csname res@luna/H1000/L2\endcsname{39.4}
\expandafter\def\csname res@luna/H1000/L3\endcsname{57.7}
\expandafter\def\csname res@luna/H1000/L4\endcsname{43.7}
\expandafter\def\csname res@luna/H1000/acc\endcsname{52.1}
\expandafter\def\csname res@luna/H1000/joint\endcsname{38.3}
\expandafter\def\csname res@luna/H1000/mstream\endcsname{45.5}
\expandafter\def\csname res@luna/H1000/mvideo\endcsname{55.0}
\expandafter\def\csname res@luna/H1000/neg\endcsname{60.5}
\expandafter\def\csname res@luna/H1000/nonrgb\endcsname{53.1}
\expandafter\def\csname res@luna/H1000/prec\endcsname{99.0}
\expandafter\def\csname res@luna/H1000/recall\endcsname{68.5}
\expandafter\def\csname res@luna/H1000/valid\endcsname{282}
\expandafter\def\csname res@luna/H300/L1\endcsname{74.0}
\expandafter\def\csname res@luna/H300/L2\endcsname{46.5}
\expandafter\def\csname res@luna/H300/L3\endcsname{59.2}
\expandafter\def\csname res@luna/H300/L4\endcsname{40.8}
\expandafter\def\csname res@luna/H300/acc\endcsname{55.2}
\expandafter\def\csname res@luna/H300/correct\endcsname{158}
\expandafter\def\csname res@luna/H300/incomplete\endcsname{61}
\expandafter\def\csname res@luna/H300/joint\endcsname{40.4}
\expandafter\def\csname res@luna/H300/mstream\endcsname{52.7}
\expandafter\def\csname res@luna/H300/mvideo\endcsname{61.7}
\expandafter\def\csname res@luna/H300/neg\endcsname{47.4}
\expandafter\def\csname res@luna/H300/nonrgb\endcsname{59.2}
\expandafter\def\csname res@luna/H300/prec\endcsname{99.3}
\expandafter\def\csname res@luna/H300/recall\endcsname{68.1}
\expandafter\def\csname res@luna/H300/valid\endcsname{283}
\expandafter\def\csname res@luna/H400/L1\endcsname{76.7}
\expandafter\def\csname res@luna/H400/L2\endcsname{50.7}
\expandafter\def\csname res@luna/H400/L3\endcsname{63.4}
\expandafter\def\csname res@luna/H400/L4\endcsname{49.3}
\expandafter\def\csname res@luna/H400/acc\endcsname{60.1}
\expandafter\def\csname res@luna/H400/joint\endcsname{43.1}
\expandafter\def\csname res@luna/H400/mstream\endcsname{56.2}
\expandafter\def\csname res@luna/H400/mvideo\endcsname{65.0}
\expandafter\def\csname res@luna/H400/neg\endcsname{60.5}
\expandafter\def\csname res@luna/H400/nonrgb\endcsname{63.3}
\expandafter\def\csname res@luna/H400/prec\endcsname{97.9}
\expandafter\def\csname res@luna/H400/recall\endcsname{68.5}
\expandafter\def\csname res@luna/H400/valid\endcsname{283}
\expandafter\def\csname res@luna/delta/acc\endcsname{$-10.1^{*}$}
\expandafter\def\csname res@luna/delta/joint\endcsname{$-5.8^{*}$}
\expandafter\def\csname res@luna/delta/recall\endcsname{$-0.5$}
\expandafter\def\csname res@luna974/H100/N\endcsname{974}
\expandafter\def\csname res@luna974/H100/acc\endcsname{60.4}
\expandafter\def\csname res@luna974/H100/joint\endcsname{41.7}
\expandafter\def\csname res@luna974/H100/prec\endcsname{99.4}
\expandafter\def\csname res@luna974/H100/recall\endcsname{65.3}
\expandafter\def\csname res@luna974/H1000/N\endcsname{974}
\expandafter\def\csname res@luna974/H1000/acc\endcsname{52.8}
\expandafter\def\csname res@luna974/H1000/joint\endcsname{37.0}
\expandafter\def\csname res@luna974/H1000/prec\endcsname{98.6}
\expandafter\def\csname res@luna974/H1000/recall\endcsname{65.2}
\expandafter\def\csname res@luna974/H300/N\endcsname{974}
\expandafter\def\csname res@luna974/H300/acc\endcsname{56.2}
\expandafter\def\csname res@luna974/H300/joint\endcsname{39.7}
\expandafter\def\csname res@luna974/H300/prec\endcsname{98.8}
\expandafter\def\csname res@luna974/H300/recall\endcsname{65.7}
\expandafter\def\csname res@luna974/H400/N\endcsname{974}
\expandafter\def\csname res@luna974/H400/acc\endcsname{55.9}
\expandafter\def\csname res@luna974/H400/joint\endcsname{39.7}
\expandafter\def\csname res@luna974/H400/prec\endcsname{98.4}
\expandafter\def\csname res@luna974/H400/recall\endcsname{65.6}
\expandafter\def\csname res@luna974/delta/acc\endcsname{$-7.6^{*}$}
\expandafter\def\csname res@luna974/delta/acc/ci\endcsname{[-10.8, -4.4]}
\expandafter\def\csname res@luna974/delta/acc/pts\endcsname{-7.6}
\expandafter\def\csname res@luna974/delta/joint\endcsname{$-4.8^{*}$}
\expandafter\def\csname res@luna974/delta/joint/ci\endcsname{[-7.0, -2.5]}
\expandafter\def\csname res@luna974/delta/joint/pts\endcsname{-4.8}
\expandafter\def\csname res@luna974/delta/recall\endcsname{$-0.1$}
\expandafter\def\csname res@luna974/delta/recall/ci\endcsname{[-1.5, +1.3]}
\expandafter\def\csname res@luna974/delta/recall/pts\endcsname{-0.1}
\expandafter\def\csname res@n/L1\endcsname{73}
\expandafter\def\csname res@n/L2\endcsname{71}
\expandafter\def\csname res@n/L3\endcsname{71}
\expandafter\def\csname res@n/L4\endcsname{71}
\expandafter\def\csname res@n/all\endcsname{286}
\expandafter\def\csname res@n/mstream\endcsname{112}
\expandafter\def\csname res@n/mvideo\endcsname{60}
\expandafter\def\csname res@n/neg\endcsname{38}
\expandafter\def\csname res@n/nonrgb\endcsname{98}
\expandafter\def\csname res@n974/L1\endcsname{195}
\expandafter\def\csname res@n974/L2\endcsname{239}
\expandafter\def\csname res@n974/L3\endcsname{270}
\expandafter\def\csname res@n974/L4\endcsname{270}
\expandafter\def\csname res@n974/mstream\endcsname{414}
\expandafter\def\csname res@n974/mvideo\endcsname{235}
\expandafter\def\csname res@n974/neg\endcsname{134}
\expandafter\def\csname res@n974/nonrgb\endcsname{354}
\expandafter\def\csname res@os/internvl35/H100/N\endcsname{974}
\expandafter\def\csname res@os/internvl35/H100/acc\endcsname{9.0}
\expandafter\def\csname res@os/internvl35/H100/by/L1\endcsname{1.0}
\expandafter\def\csname res@os/internvl35/H100/by/L2\endcsname{10.0}
\expandafter\def\csname res@os/internvl35/H100/by/L3\endcsname{23.0}
\expandafter\def\csname res@os/internvl35/H100/by/L4\endcsname{0.0}
\expandafter\def\csname res@os/internvl35/H100/by/mstream\endcsname{13.0}
\expandafter\def\csname res@os/internvl35/H100/by/mvideo\endcsname{19.1}
\expandafter\def\csname res@os/internvl35/H100/by/neg\endcsname{16.4}
\expandafter\def\csname res@os/internvl35/H100/by/nonrgb\endcsname{13.3}
\expandafter\def\csname res@os/internvl35/H100/invalid\endcsname{2}
\expandafter\def\csname res@os/internvl35/H100/joint\endcsname{0.1}
\expandafter\def\csname res@os/internvl35/H100/recall\endcsname{0.4}
\expandafter\def\csname res@os/internvl35/H100/valid\endcsname{99.8}
\expandafter\def\csname res@os/qwen38/H100/N\endcsname{974}
\expandafter\def\csname res@os/qwen38/H100/acc\endcsname{37.2}
\expandafter\def\csname res@os/qwen38/H100/by/L1\endcsname{36.4}
\expandafter\def\csname res@os/qwen38/H100/by/L2\endcsname{33.9}
\expandafter\def\csname res@os/qwen38/H100/by/L3\endcsname{53.3}
\expandafter\def\csname res@os/qwen38/H100/by/L4\endcsname{24.4}
\expandafter\def\csname res@os/qwen38/H100/by/mstream\endcsname{36.5}
\expandafter\def\csname res@os/qwen38/H100/by/mvideo\endcsname{37.4}
\expandafter\def\csname res@os/qwen38/H100/by/neg\endcsname{21.6}
\expandafter\def\csname res@os/qwen38/H100/by/nonrgb\endcsname{34.5}
\expandafter\def\csname res@os/qwen38/H100/invalid\endcsname{0}
\expandafter\def\csname res@os/qwen38/H100/joint\endcsname{23.8}
\expandafter\def\csname res@os/qwen38/H100/recall\endcsname{66.0}
\expandafter\def\csname res@os/qwen38/H100/valid\endcsname{100.0}
\expandafter\def\csname res@os/qwen3vl32b/H100/N\endcsname{974}
\expandafter\def\csname res@os/qwen3vl32b/H100/acc\endcsname{19.0}
\expandafter\def\csname res@os/qwen3vl32b/H100/by/L1\endcsname{17.4}
\expandafter\def\csname res@os/qwen3vl32b/H100/by/L2\endcsname{13.0}
\expandafter\def\csname res@os/qwen3vl32b/H100/by/L3\endcsname{37.8}
\expandafter\def\csname res@os/qwen3vl32b/H100/by/L4\endcsname{6.7}
\expandafter\def\csname res@os/qwen3vl32b/H100/by/mstream\endcsname{19.6}
\expandafter\def\csname res@os/qwen3vl32b/H100/by/mvideo\endcsname{25.5}
\expandafter\def\csname res@os/qwen3vl32b/H100/by/neg\endcsname{22.4}
\expandafter\def\csname res@os/qwen3vl32b/H100/by/nonrgb\endcsname{20.1}
\expandafter\def\csname res@os/qwen3vl32b/H100/joint\endcsname{11.4}
\expandafter\def\csname res@os/qwen3vl32b/H100/recall\endcsname{58.8}
\expandafter\def\csname res@os/qwen3vl32b/H100/valid\endcsname{100.0}
\expandafter\def\csname res@os/qwen3vl32b/H1000/N\endcsname{974}
\expandafter\def\csname res@os/qwen3vl32b/H1000/acc\endcsname{8.8}
\expandafter\def\csname res@os/qwen3vl32b/H1000/by/L1\endcsname{6.7}
\expandafter\def\csname res@os/qwen3vl32b/H1000/by/L2\endcsname{12.6}
\expandafter\def\csname res@os/qwen3vl32b/H1000/by/L3\endcsname{13.7}
\expandafter\def\csname res@os/qwen3vl32b/H1000/by/L4\endcsname{2.2}
\expandafter\def\csname res@os/qwen3vl32b/H1000/by/mstream\endcsname{10.1}
\expandafter\def\csname res@os/qwen3vl32b/H1000/by/mvideo\endcsname{12.8}
\expandafter\def\csname res@os/qwen3vl32b/H1000/by/neg\endcsname{30.6}
\expandafter\def\csname res@os/qwen3vl32b/H1000/by/nonrgb\endcsname{9.9}
\expandafter\def\csname res@os/qwen3vl32b/H1000/joint\endcsname{4.0}
\expandafter\def\csname res@os/qwen3vl32b/H1000/recall\endcsname{48.3}
\expandafter\def\csname res@os/qwen3vl32b/H1000/valid\endcsname{90.6}
\expandafter\def\csname res@os/qwen3vl32b/H300/N\endcsname{974}
\expandafter\def\csname res@os/qwen3vl32b/H300/acc\endcsname{15.6}
\expandafter\def\csname res@os/qwen3vl32b/H300/by/L1\endcsname{15.4}
\expandafter\def\csname res@os/qwen3vl32b/H300/by/L2\endcsname{10.5}
\expandafter\def\csname res@os/qwen3vl32b/H300/by/L3\endcsname{30.7}
\expandafter\def\csname res@os/qwen3vl32b/H300/by/L4\endcsname{5.2}
\expandafter\def\csname res@os/qwen3vl32b/H300/by/mstream\endcsname{15.5}
\expandafter\def\csname res@os/qwen3vl32b/H300/by/mvideo\endcsname{17.9}
\expandafter\def\csname res@os/qwen3vl32b/H300/by/neg\endcsname{29.9}
\expandafter\def\csname res@os/qwen3vl32b/H300/by/nonrgb\endcsname{15.5}
\expandafter\def\csname res@os/qwen3vl32b/H300/invalid\endcsname{1}
\expandafter\def\csname res@os/qwen3vl32b/H300/joint\endcsname{8.7}
\expandafter\def\csname res@os/qwen3vl32b/H300/recall\endcsname{56.4}
\expandafter\def\csname res@os/qwen3vl32b/H300/valid\endcsname{99.9}
\expandafter\def\csname res@os/qwen3vl32b/H400/N\endcsname{974}
\expandafter\def\csname res@os/qwen3vl32b/H400/acc\endcsname{13.0}
\expandafter\def\csname res@os/qwen3vl32b/H400/by/L1\endcsname{11.8}
\expandafter\def\csname res@os/qwen3vl32b/H400/by/L2\endcsname{10.9}
\expandafter\def\csname res@os/qwen3vl32b/H400/by/L3\endcsname{25.9}
\expandafter\def\csname res@os/qwen3vl32b/H400/by/L4\endcsname{3.0}
\expandafter\def\csname res@os/qwen3vl32b/H400/by/mstream\endcsname{12.6}
\expandafter\def\csname res@os/qwen3vl32b/H400/by/mvideo\endcsname{15.3}
\expandafter\def\csname res@os/qwen3vl32b/H400/by/neg\endcsname{30.6}
\expandafter\def\csname res@os/qwen3vl32b/H400/by/nonrgb\endcsname{14.1}
\expandafter\def\csname res@os/qwen3vl32b/H400/joint\endcsname{6.7}
\expandafter\def\csname res@os/qwen3vl32b/H400/recall\endcsname{52.2}
\expandafter\def\csname res@os/qwen3vl32b/H400/valid\endcsname{100.0}
\expandafter\def\csname res@os/qwen3vl32b/delta/acc\endcsname{$-10.2^{*}$}
\expandafter\def\csname res@os/qwen3vl32b/delta/acc/ci\endcsname{[-12.7, -7.6]}
\expandafter\def\csname res@os/qwen3vl32b/delta/acc/pts\endcsname{-10.2}
\expandafter\def\csname res@os/qwen3vl32b/delta/joint\endcsname{$-7.3^{*}$}
\expandafter\def\csname res@os/qwen3vl32b/delta/joint/ci\endcsname{[-9.3, -5.4]}
\expandafter\def\csname res@os/qwen3vl32b/delta/joint/pts\endcsname{-7.3}
\expandafter\def\csname res@os/qwen3vl32b/delta/recall\endcsname{$-10.5^{*}$}
\expandafter\def\csname res@os/qwen3vl32b/delta/recall/ci\endcsname{[-13.5, -7.4]}
\expandafter\def\csname res@os/qwen3vl32b/delta/recall/pts\endcsname{-10.5}
\expandafter\def\csname res@os/qwen3vl8b/H100/N\endcsname{974}
\expandafter\def\csname res@os/qwen3vl8b/H100/acc\endcsname{14.7}
\expandafter\def\csname res@os/qwen3vl8b/H100/by/L1\endcsname{8.2}
\expandafter\def\csname res@os/qwen3vl8b/H100/by/L2\endcsname{13.0}
\expandafter\def\csname res@os/qwen3vl8b/H100/by/L3\endcsname{29.3}
\expandafter\def\csname res@os/qwen3vl8b/H100/by/L4\endcsname{6.3}
\expandafter\def\csname res@os/qwen3vl8b/H100/by/mstream\endcsname{18.8}
\expandafter\def\csname res@os/qwen3vl8b/H100/by/mvideo\endcsname{23.0}
\expandafter\def\csname res@os/qwen3vl8b/H100/by/neg\endcsname{20.1}
\expandafter\def\csname res@os/qwen3vl8b/H100/by/nonrgb\endcsname{20.3}
\expandafter\def\csname res@os/qwen3vl8b/H100/invalid\endcsname{0}
\expandafter\def\csname res@os/qwen3vl8b/H100/joint\endcsname{3.6}
\expandafter\def\csname res@os/qwen3vl8b/H100/recall\endcsname{37.4}
\expandafter\def\csname res@os/qwen3vl8b/H100/valid\endcsname{100.0}
\expandafter\def\csname res@os/qwen3vl8b/H1000/N\endcsname{974}
\expandafter\def\csname res@os/qwen3vl8b/H1000/acc\endcsname{7.0}
\expandafter\def\csname res@os/qwen3vl8b/H1000/by/L1\endcsname{3.1}
\expandafter\def\csname res@os/qwen3vl8b/H1000/by/L2\endcsname{4.2}
\expandafter\def\csname res@os/qwen3vl8b/H1000/by/L3\endcsname{19.3}
\expandafter\def\csname res@os/qwen3vl8b/H1000/by/L4\endcsname{0.0}
\expandafter\def\csname res@os/qwen3vl8b/H1000/by/mstream\endcsname{10.6}
\expandafter\def\csname res@os/qwen3vl8b/H1000/by/mvideo\endcsname{12.3}
\expandafter\def\csname res@os/qwen3vl8b/H1000/by/neg\endcsname{4.5}
\expandafter\def\csname res@os/qwen3vl8b/H1000/by/nonrgb\endcsname{11.6}
\expandafter\def\csname res@os/qwen3vl8b/H1000/invalid\endcsname{164}
\expandafter\def\csname res@os/qwen3vl8b/H1000/joint\endcsname{0.4}
\expandafter\def\csname res@os/qwen3vl8b/H1000/recall\endcsname{19.3}
\expandafter\def\csname res@os/qwen3vl8b/H1000/valid\endcsname{83.2}
\expandafter\def\csname res@os/qwen3vl8b/H300/N\endcsname{974}
\expandafter\def\csname res@os/qwen3vl8b/H300/acc\endcsname{11.2}
\expandafter\def\csname res@os/qwen3vl8b/H300/by/L1\endcsname{6.7}
\expandafter\def\csname res@os/qwen3vl8b/H300/by/L2\endcsname{12.6}
\expandafter\def\csname res@os/qwen3vl8b/H300/by/L3\endcsname{20.0}
\expandafter\def\csname res@os/qwen3vl8b/H300/by/L4\endcsname{4.4}
\expandafter\def\csname res@os/qwen3vl8b/H300/by/mstream\endcsname{13.0}
\expandafter\def\csname res@os/qwen3vl8b/H300/by/mvideo\endcsname{13.6}
\expandafter\def\csname res@os/qwen3vl8b/H300/by/neg\endcsname{19.4}
\expandafter\def\csname res@os/qwen3vl8b/H300/by/nonrgb\endcsname{13.6}
\expandafter\def\csname res@os/qwen3vl8b/H300/ds/4D-OR\endcsname{6.2}
\expandafter\def\csname res@os/qwen3vl8b/H300/ds/Assembly101\endcsname{12.5}
\expandafter\def\csname res@os/qwen3vl8b/H300/ds/CaptainCook4D\endcsname{2.9}
\expandafter\def\csname res@os/qwen3vl8b/H300/ds/Drive-Act\endcsname{22.0}
\expandafter\def\csname res@os/qwen3vl8b/H300/ds/EPIC-KITCHENS\endcsname{12.2}
\expandafter\def\csname res@os/qwen3vl8b/H300/ds/Ego-Exo4D\endcsname{16.7}
\expandafter\def\csname res@os/qwen3vl8b/H300/ds/FLIR-ADAS\endcsname{20.0}
\expandafter\def\csname res@os/qwen3vl8b/H300/ds/HoloAssist\endcsname{17.4}
\expandafter\def\csname res@os/qwen3vl8b/H300/ds/IndEgo\endcsname{10.8}
\expandafter\def\csname res@os/qwen3vl8b/H300/ds/LasHeR\endcsname{5.4}
\expandafter\def\csname res@os/qwen3vl8b/H300/ds/MECCANO\endcsname{6.1}
\expandafter\def\csname res@os/qwen3vl8b/H300/ds/MMHA-28\endcsname{0.0}
\expandafter\def\csname res@os/qwen3vl8b/H300/ds/MVOR\endcsname{16.7}
\expandafter\def\csname res@os/qwen3vl8b/H300/ds/NTU-RGB-D\endcsname{13.3}
\expandafter\def\csname res@os/qwen3vl8b/H300/ds/PKU-MMD\endcsname{11.1}
\expandafter\def\csname res@os/qwen3vl8b/H300/ds/ThermEval\endcsname{3.1}
\expandafter\def\csname res@os/qwen3vl8b/H300/ds/Thermal-IM\endcsname{10.7}
\expandafter\def\csname res@os/qwen3vl8b/H300/ds/TimeRFT\endcsname{14.3}
\expandafter\def\csname res@os/qwen3vl8b/H300/ds/Toyota-Smarthome\endcsname{7.3}
\expandafter\def\csname res@os/qwen3vl8b/H300/ds/VTUAV\endcsname{13.0}
\expandafter\def\csname res@os/qwen3vl8b/H300/ds/VidChapters\endcsname{17.9}
\expandafter\def\csname res@os/qwen3vl8b/H300/ds/multi-source\endcsname{50.0}
\expandafter\def\csname res@os/qwen3vl8b/H300/ds/nuScenes\endcsname{9.4}
\expandafter\def\csname res@os/qwen3vl8b/H300/ds/unlabeled\endcsname{0.0}
\expandafter\def\csname res@os/qwen3vl8b/H300/invalid\endcsname{6}
\expandafter\def\csname res@os/qwen3vl8b/H300/joint\endcsname{2.1}
\expandafter\def\csname res@os/qwen3vl8b/H300/recall\endcsname{26.3}
\expandafter\def\csname res@os/qwen3vl8b/H300/valid\endcsname{99.4}
\expandafter\def\csname res@os/qwen3vl8b/H400/N\endcsname{974}
\expandafter\def\csname res@os/qwen3vl8b/H400/acc\endcsname{12.5}
\expandafter\def\csname res@os/qwen3vl8b/H400/by/L1\endcsname{6.2}
\expandafter\def\csname res@os/qwen3vl8b/H400/by/L2\endcsname{14.2}
\expandafter\def\csname res@os/qwen3vl8b/H400/by/L3\endcsname{24.4}
\expandafter\def\csname res@os/qwen3vl8b/H400/by/L4\endcsname{3.7}
\expandafter\def\csname res@os/qwen3vl8b/H400/by/mstream\endcsname{16.4}
\expandafter\def\csname res@os/qwen3vl8b/H400/by/mvideo\endcsname{16.2}
\expandafter\def\csname res@os/qwen3vl8b/H400/by/neg\endcsname{19.4}
\expandafter\def\csname res@os/qwen3vl8b/H400/by/nonrgb\endcsname{16.9}
\expandafter\def\csname res@os/qwen3vl8b/H400/invalid\endcsname{11}
\expandafter\def\csname res@os/qwen3vl8b/H400/joint\endcsname{2.0}
\expandafter\def\csname res@os/qwen3vl8b/H400/recall\endcsname{26.0}
\expandafter\def\csname res@os/qwen3vl8b/H400/valid\endcsname{98.9}
\expandafter\def\csname res@os/qwen3vl8b/delta/acc\endcsname{$-7.7^{*}$}
\expandafter\def\csname res@os/qwen3vl8b/delta/acc/ci\endcsname{[-10.0, -5.4]}
\expandafter\def\csname res@os/qwen3vl8b/delta/acc/pts\endcsname{-7.7}
\expandafter\def\csname res@os/qwen3vl8b/delta/joint\endcsname{$-3.2^{*}$}
\expandafter\def\csname res@os/qwen3vl8b/delta/joint/ci\endcsname{[-4.4, -2.2]}
\expandafter\def\csname res@os/qwen3vl8b/delta/joint/pts\endcsname{-3.2}
\expandafter\def\csname res@os/qwen3vl8b/delta/recall\endcsname{$-18.1^{*}$}
\expandafter\def\csname res@os/qwen3vl8b/delta/recall/ci\endcsname{[-21.6, -14.6]}
\expandafter\def\csname res@os/qwen3vl8b/delta/recall/pts\endcsname{-18.1}
\expandafter\def\csname res@ours/grpo150/H300/acc\endcsname{22.0}
\expandafter\def\csname res@ours/grpo150/H300/frames\endcsname{6.5}
\expandafter\def\csname res@ours/grpo150/H300/invalid\endcsname{26}
\expandafter\def\csname res@ours/grpo150/H300/joint\endcsname{21.5}
\expandafter\def\csname res@ours/grpo150/H300/lookframes\endcsname{6.0}
\expandafter\def\csname res@ours/grpo150/H300/looks\endcsname{1.70}
\expandafter\def\csname res@ours/grpo150/H300/recall\endcsname{93.4}
\expandafter\def\csname res@ours/grpo150/H300/valid\endcsname{97.3}
\expandafter\def\csname res@ours/grpo150/vs-sft/H300/acc\endcsname{$+0.8$}
\expandafter\def\csname res@ours/grpo150/vs-sft/H300/acc/ci\endcsname{[-0.3, 2.1]}
\expandafter\def\csname res@ours/grpo150/vs-sft/H300/acc/pts\endcsname{0.8}
\expandafter\def\csname res@ours/grpo150/vs-sft/H300/joint\endcsname{$+1.3^{*}$}
\expandafter\def\csname res@ours/grpo150/vs-sft/H300/joint/ci\endcsname{[0.2, 2.5]}
\expandafter\def\csname res@ours/grpo150/vs-sft/H300/joint/pts\endcsname{1.3}
\expandafter\def\csname res@ours/grpo150/vs-sft/H300/recall\endcsname{$+3.6^{*}$}
\expandafter\def\csname res@ours/grpo150/vs-sft/H300/recall/ci\endcsname{[2.6, 4.7]}
\expandafter\def\csname res@ours/grpo150/vs-sft/H300/recall/pts\endcsname{3.6}
\expandafter\def\csname res@ours/grpo16/H100/N\endcsname{974}
\expandafter\def\csname res@ours/grpo16/H100/acc\endcsname{23.4}
\expandafter\def\csname res@ours/grpo16/H100/by/L1\endcsname{21.0}
\expandafter\def\csname res@ours/grpo16/H100/by/L2\endcsname{23.4}
\expandafter\def\csname res@ours/grpo16/H100/by/L3\endcsname{39.3}
\expandafter\def\csname res@ours/grpo16/H100/by/L4\endcsname{9.3}
\expandafter\def\csname res@ours/grpo16/H100/by/mstream\endcsname{26.8}
\expandafter\def\csname res@ours/grpo16/H100/by/mvideo\endcsname{32.8}
\expandafter\def\csname res@ours/grpo16/H100/by/neg\endcsname{23.9}
\expandafter\def\csname res@ours/grpo16/H100/by/nonrgb\endcsname{26.8}
\expandafter\def\csname res@ours/grpo16/H100/joint\endcsname{23.2}
\expandafter\def\csname res@ours/grpo16/H100/recall\endcsname{94.8}
\expandafter\def\csname res@ours/grpo16/H100/valid\endcsname{97.6}
\expandafter\def\csname res@ours/grpo16/H1000/N\endcsname{974}
\expandafter\def\csname res@ours/grpo16/H1000/acc\endcsname{21.1}
\expandafter\def\csname res@ours/grpo16/H1000/by/L1\endcsname{17.4}
\expandafter\def\csname res@ours/grpo16/H1000/by/L2\endcsname{23.8}
\expandafter\def\csname res@ours/grpo16/H1000/by/L3\endcsname{35.2}
\expandafter\def\csname res@ours/grpo16/H1000/by/L4\endcsname{7.4}
\expandafter\def\csname res@ours/grpo16/H1000/by/mstream\endcsname{24.4}
\expandafter\def\csname res@ours/grpo16/H1000/by/mvideo\endcsname{29.8}
\expandafter\def\csname res@ours/grpo16/H1000/by/neg\endcsname{24.6}
\expandafter\def\csname res@ours/grpo16/H1000/by/nonrgb\endcsname{26.0}
\expandafter\def\csname res@ours/grpo16/H1000/joint\endcsname{20.5}
\expandafter\def\csname res@ours/grpo16/H1000/recall\endcsname{94.4}
\expandafter\def\csname res@ours/grpo16/H1000/valid\endcsname{99.0}
\expandafter\def\csname res@ours/grpo16/H300/N\endcsname{974}
\expandafter\def\csname res@ours/grpo16/H300/acc\endcsname{22.7}
\expandafter\def\csname res@ours/grpo16/H300/by/L1\endcsname{19.5}
\expandafter\def\csname res@ours/grpo16/H300/by/L2\endcsname{25.1}
\expandafter\def\csname res@ours/grpo16/H300/by/L3\endcsname{35.2}
\expandafter\def\csname res@ours/grpo16/H300/by/L4\endcsname{10.4}
\expandafter\def\csname res@ours/grpo16/H300/by/mstream\endcsname{25.8}
\expandafter\def\csname res@ours/grpo16/H300/by/mvideo\endcsname{30.2}
\expandafter\def\csname res@ours/grpo16/H300/by/neg\endcsname{23.9}
\expandafter\def\csname res@ours/grpo16/H300/by/nonrgb\endcsname{26.0}
\expandafter\def\csname res@ours/grpo16/H300/joint\endcsname{22.4}
\expandafter\def\csname res@ours/grpo16/H300/recall\endcsname{94.8}
\expandafter\def\csname res@ours/grpo16/H300/valid\endcsname{97.8}
\expandafter\def\csname res@ours/grpo16/H400/N\endcsname{974}
\expandafter\def\csname res@ours/grpo16/H400/acc\endcsname{23.1}
\expandafter\def\csname res@ours/grpo16/H400/by/L1\endcsname{21.5}
\expandafter\def\csname res@ours/grpo16/H400/by/L2\endcsname{23.8}
\expandafter\def\csname res@ours/grpo16/H400/by/L3\endcsname{36.3}
\expandafter\def\csname res@ours/grpo16/H400/by/L4\endcsname{10.4}
\expandafter\def\csname res@ours/grpo16/H400/by/mstream\endcsname{23.9}
\expandafter\def\csname res@ours/grpo16/H400/by/mvideo\endcsname{29.8}
\expandafter\def\csname res@ours/grpo16/H400/by/neg\endcsname{25.4}
\expandafter\def\csname res@ours/grpo16/H400/by/nonrgb\endcsname{24.0}
\expandafter\def\csname res@ours/grpo16/H400/joint\endcsname{22.8}
\expandafter\def\csname res@ours/grpo16/H400/recall\endcsname{95.2}
\expandafter\def\csname res@ours/grpo16/H400/valid\endcsname{98.9}
\expandafter\def\csname res@ours/grpo16/delta/acc\endcsname{$-2.3^{*}$}
\expandafter\def\csname res@ours/grpo16/delta/acc/ci\endcsname{[-4.2, -0.3]}
\expandafter\def\csname res@ours/grpo16/delta/acc/pts\endcsname{-2.3}
\expandafter\def\csname res@ours/grpo16/delta/joint\endcsname{$-2.7^{*}$}
\expandafter\def\csname res@ours/grpo16/delta/joint/ci\endcsname{[-4.6, -0.7]}
\expandafter\def\csname res@ours/grpo16/delta/joint/pts\endcsname{-2.7}
\expandafter\def\csname res@ours/grpo16/delta/recall\endcsname{$-0.4$}
\expandafter\def\csname res@ours/grpo16/delta/recall/ci\endcsname{[-1.9, +1.1]}
\expandafter\def\csname res@ours/grpo16/delta/recall/pts\endcsname{-0.4}
\expandafter\def\csname res@ours/grpo16/vs-grpo8/H100/acc\endcsname{$+0.1$}
\expandafter\def\csname res@ours/grpo16/vs-grpo8/H100/acc/ci\endcsname{[-1.1, +1.3]}
\expandafter\def\csname res@ours/grpo16/vs-grpo8/H100/acc/pts\endcsname{+0.1}
\expandafter\def\csname res@ours/grpo16/vs-grpo8/H100/joint\endcsname{$+0.1$}
\expandafter\def\csname res@ours/grpo16/vs-grpo8/H100/joint/ci\endcsname{[-1.1, +1.3]}
\expandafter\def\csname res@ours/grpo16/vs-grpo8/H100/joint/pts\endcsname{+0.1}
\expandafter\def\csname res@ours/grpo16/vs-grpo8/H100/recall\endcsname{$+1.0$}
\expandafter\def\csname res@ours/grpo16/vs-grpo8/H100/recall/ci\endcsname{[-0.0, +2.1]}
\expandafter\def\csname res@ours/grpo16/vs-grpo8/H100/recall/pts\endcsname{+1.0}
\expandafter\def\csname res@ours/grpo16/vs-grpo8/H1000/acc\endcsname{$+0.1$}
\expandafter\def\csname res@ours/grpo16/vs-grpo8/H1000/acc/ci\endcsname{[-1.1, +1.3]}
\expandafter\def\csname res@ours/grpo16/vs-grpo8/H1000/acc/pts\endcsname{+0.1}
\expandafter\def\csname res@ours/grpo16/vs-grpo8/H1000/joint\endcsname{$+0.0$}
\expandafter\def\csname res@ours/grpo16/vs-grpo8/H1000/joint/ci\endcsname{[-1.2, +1.2]}
\expandafter\def\csname res@ours/grpo16/vs-grpo8/H1000/joint/pts\endcsname{+0.0}
\expandafter\def\csname res@ours/grpo16/vs-grpo8/H1000/recall\endcsname{$+1.2^{*}$}
\expandafter\def\csname res@ours/grpo16/vs-grpo8/H1000/recall/ci\endcsname{[+0.3, +2.2]}
\expandafter\def\csname res@ours/grpo16/vs-grpo8/H1000/recall/pts\endcsname{+1.2}
\expandafter\def\csname res@ours/grpo16/vs-grpo8/H300/acc\endcsname{$+0.6$}
\expandafter\def\csname res@ours/grpo16/vs-grpo8/H300/acc/ci\endcsname{[-0.6, +1.8]}
\expandafter\def\csname res@ours/grpo16/vs-grpo8/H300/acc/pts\endcsname{+0.6}
\expandafter\def\csname res@ours/grpo16/vs-grpo8/H300/joint\endcsname{$+0.5$}
\expandafter\def\csname res@ours/grpo16/vs-grpo8/H300/joint/ci\endcsname{[-0.7, +1.7]}
\expandafter\def\csname res@ours/grpo16/vs-grpo8/H300/joint/pts\endcsname{+0.5}
\expandafter\def\csname res@ours/grpo16/vs-grpo8/H300/recall\endcsname{$+0.2$}
\expandafter\def\csname res@ours/grpo16/vs-grpo8/H300/recall/ci\endcsname{[-0.4, +0.8]}
\expandafter\def\csname res@ours/grpo16/vs-grpo8/H300/recall/pts\endcsname{+0.2}
\expandafter\def\csname res@ours/grpo16/vs-grpo8/H400/acc\endcsname{$+0.8$}
\expandafter\def\csname res@ours/grpo16/vs-grpo8/H400/acc/ci\endcsname{[-0.3, +2.0]}
\expandafter\def\csname res@ours/grpo16/vs-grpo8/H400/acc/pts\endcsname{+0.8}
\expandafter\def\csname res@ours/grpo16/vs-grpo8/H400/joint\endcsname{$+0.9$}
\expandafter\def\csname res@ours/grpo16/vs-grpo8/H400/joint/ci\endcsname{[-0.2, +2.0]}
\expandafter\def\csname res@ours/grpo16/vs-grpo8/H400/joint/pts\endcsname{+0.9}
\expandafter\def\csname res@ours/grpo16/vs-grpo8/H400/recall\endcsname{$+0.4$}
\expandafter\def\csname res@ours/grpo16/vs-grpo8/H400/recall/ci\endcsname{[-0.2, +1.1]}
\expandafter\def\csname res@ours/grpo16/vs-grpo8/H400/recall/pts\endcsname{+0.4}
\expandafter\def\csname res@ours/grpo16/vs-paravt/H100/acc\endcsname{$+8.3^{*}$}
\expandafter\def\csname res@ours/grpo16/vs-paravt/H100/acc/ci\endcsname{[+5.5, +11.1]}
\expandafter\def\csname res@ours/grpo16/vs-paravt/H100/acc/pts\endcsname{+8.3}
\expandafter\def\csname res@ours/grpo16/vs-paravt/H100/joint\endcsname{$+8.3^{*}$}
\expandafter\def\csname res@ours/grpo16/vs-paravt/H100/joint/ci\endcsname{[+5.5, +11.1]}
\expandafter\def\csname res@ours/grpo16/vs-paravt/H100/joint/pts\endcsname{+8.3}
\expandafter\def\csname res@ours/grpo16/vs-paravt/H100/recall\endcsname{$-1.4^{*}$}
\expandafter\def\csname res@ours/grpo16/vs-paravt/H100/recall/ci\endcsname{[-2.7, -0.0]}
\expandafter\def\csname res@ours/grpo16/vs-paravt/H100/recall/pts\endcsname{-1.4}
\expandafter\def\csname res@ours/grpo16/vs-paravt/H1000/acc\endcsname{$+9.8^{*}$}
\expandafter\def\csname res@ours/grpo16/vs-paravt/H1000/acc/ci\endcsname{[+7.1, +12.4]}
\expandafter\def\csname res@ours/grpo16/vs-paravt/H1000/acc/pts\endcsname{+9.8}
\expandafter\def\csname res@ours/grpo16/vs-paravt/H1000/joint\endcsname{$+10.0^{*}$}
\expandafter\def\csname res@ours/grpo16/vs-paravt/H1000/joint/ci\endcsname{[+7.4, +12.5]}
\expandafter\def\csname res@ours/grpo16/vs-paravt/H1000/joint/pts\endcsname{+10.0}
\expandafter\def\csname res@ours/grpo16/vs-paravt/H1000/recall\endcsname{$+12.5^{*}$}
\expandafter\def\csname res@ours/grpo16/vs-paravt/H1000/recall/ci\endcsname{[+10.3, +14.8]}
\expandafter\def\csname res@ours/grpo16/vs-paravt/H1000/recall/pts\endcsname{+12.5}
\expandafter\def\csname res@ours/grpo16/vs-paravt/H300/acc\endcsname{$+8.8^{*}$}
\expandafter\def\csname res@ours/grpo16/vs-paravt/H300/acc/ci\endcsname{[+6.2, +11.5]}
\expandafter\def\csname res@ours/grpo16/vs-paravt/H300/acc/pts\endcsname{+8.8}
\expandafter\def\csname res@ours/grpo16/vs-paravt/H300/joint\endcsname{$+8.7^{*}$}
\expandafter\def\csname res@ours/grpo16/vs-paravt/H300/joint/ci\endcsname{[+6.1, +11.4]}
\expandafter\def\csname res@ours/grpo16/vs-paravt/H300/joint/pts\endcsname{+8.7}
\expandafter\def\csname res@ours/grpo16/vs-paravt/H300/recall\endcsname{$-1.0$}
\expandafter\def\csname res@ours/grpo16/vs-paravt/H300/recall/ci\endcsname{[-2.4, +0.3]}
\expandafter\def\csname res@ours/grpo16/vs-paravt/H300/recall/pts\endcsname{-1.0}
\expandafter\def\csname res@ours/grpo16/vs-paravt/H400/acc\endcsname{$+8.9^{*}$}
\expandafter\def\csname res@ours/grpo16/vs-paravt/H400/acc/ci\endcsname{[+6.2, +11.7]}
\expandafter\def\csname res@ours/grpo16/vs-paravt/H400/acc/pts\endcsname{+8.9}
\expandafter\def\csname res@ours/grpo16/vs-paravt/H400/joint\endcsname{$+9.0^{*}$}
\expandafter\def\csname res@ours/grpo16/vs-paravt/H400/joint/ci\endcsname{[+6.3, +11.7]}
\expandafter\def\csname res@ours/grpo16/vs-paravt/H400/joint/pts\endcsname{+9.0}
\expandafter\def\csname res@ours/grpo16/vs-paravt/H400/recall\endcsname{$+2.7^{*}$}
\expandafter\def\csname res@ours/grpo16/vs-paravt/H400/recall/ci\endcsname{[+1.2, +4.2]}
\expandafter\def\csname res@ours/grpo16/vs-paravt/H400/recall/pts\endcsname{+2.7}
\expandafter\def\csname res@ours/grpo16/vs-qwen8b/H100/acc\endcsname{$+8.7^{*}$}
\expandafter\def\csname res@ours/grpo16/vs-qwen8b/H100/acc/ci\endcsname{[+6.1, +11.6]}
\expandafter\def\csname res@ours/grpo16/vs-qwen8b/H100/acc/pts\endcsname{+8.7}
\expandafter\def\csname res@ours/grpo16/vs-qwen8b/H100/joint\endcsname{$+19.5^{*}$}
\expandafter\def\csname res@ours/grpo16/vs-qwen8b/H100/joint/ci\endcsname{[+16.9, +22.1]}
\expandafter\def\csname res@ours/grpo16/vs-qwen8b/H100/joint/pts\endcsname{+19.5}
\expandafter\def\csname res@ours/grpo16/vs-qwen8b/H100/recall\endcsname{$+57.3^{*}$}
\expandafter\def\csname res@ours/grpo16/vs-qwen8b/H100/recall/ci\endcsname{[+54.4, +60.2]}
\expandafter\def\csname res@ours/grpo16/vs-qwen8b/H100/recall/pts\endcsname{+57.3}
\expandafter\def\csname res@ours/grpo16/vs-qwen8b/H1000/acc\endcsname{$+14.2^{*}$}
\expandafter\def\csname res@ours/grpo16/vs-qwen8b/H1000/acc/ci\endcsname{[+11.4, +16.8]}
\expandafter\def\csname res@ours/grpo16/vs-qwen8b/H1000/acc/pts\endcsname{+14.2}
\expandafter\def\csname res@ours/grpo16/vs-qwen8b/H1000/joint\endcsname{$+20.1^{*}$}
\expandafter\def\csname res@ours/grpo16/vs-qwen8b/H1000/joint/ci\endcsname{[+17.6, +22.6]}
\expandafter\def\csname res@ours/grpo16/vs-qwen8b/H1000/joint/pts\endcsname{+20.1}
\expandafter\def\csname res@ours/grpo16/vs-qwen8b/H1000/recall\endcsname{$+75.1^{*}$}
\expandafter\def\csname res@ours/grpo16/vs-qwen8b/H1000/recall/ci\endcsname{[+72.2, +77.9]}
\expandafter\def\csname res@ours/grpo16/vs-qwen8b/H1000/recall/pts\endcsname{+75.1}
\expandafter\def\csname res@ours/grpo16/vs-qwen8b/H300/acc\endcsname{$+11.5^{*}$}
\expandafter\def\csname res@ours/grpo16/vs-qwen8b/H300/acc/ci\endcsname{[+8.8, +14.3]}
\expandafter\def\csname res@ours/grpo16/vs-qwen8b/H300/acc/pts\endcsname{+11.5}
\expandafter\def\csname res@ours/grpo16/vs-qwen8b/H300/joint\endcsname{$+20.3^{*}$}
\expandafter\def\csname res@ours/grpo16/vs-qwen8b/H300/joint/ci\endcsname{[+17.8, +22.8]}
\expandafter\def\csname res@ours/grpo16/vs-qwen8b/H300/joint/pts\endcsname{+20.3}
\expandafter\def\csname res@ours/grpo16/vs-qwen8b/H300/recall\endcsname{$+68.4^{*}$}
\expandafter\def\csname res@ours/grpo16/vs-qwen8b/H300/recall/ci\endcsname{[+65.6, +71.3]}
\expandafter\def\csname res@ours/grpo16/vs-qwen8b/H300/recall/pts\endcsname{+68.4}
\expandafter\def\csname res@ours/grpo16/vs-qwen8b/H400/acc\endcsname{$+10.6^{*}$}
\expandafter\def\csname res@ours/grpo16/vs-qwen8b/H400/acc/ci\endcsname{[+7.8, +13.3]}
\expandafter\def\csname res@ours/grpo16/vs-qwen8b/H400/acc/pts\endcsname{+10.6}
\expandafter\def\csname res@ours/grpo16/vs-qwen8b/H400/joint\endcsname{$+20.8^{*}$}
\expandafter\def\csname res@ours/grpo16/vs-qwen8b/H400/joint/ci\endcsname{[+18.1, +23.5]}
\expandafter\def\csname res@ours/grpo16/vs-qwen8b/H400/joint/pts\endcsname{+20.8}
\expandafter\def\csname res@ours/grpo16/vs-qwen8b/H400/recall\endcsname{$+69.2^{*}$}
\expandafter\def\csname res@ours/grpo16/vs-qwen8b/H400/recall/ci\endcsname{[+66.3, +72.1]}
\expandafter\def\csname res@ours/grpo16/vs-qwen8b/H400/recall/pts\endcsname{+69.2}
\expandafter\def\csname res@ours/grpo16/vs-qwen8b/mean/joint/pts\endcsname{20.2}
\expandafter\def\csname res@ours/grpo16/vs-qwen8b/mean4/joint/pts\endcsname{20.2}
\expandafter\def\csname res@ours/grpo203/H300/acc\endcsname{16.7}
\expandafter\def\csname res@ours/grpo203/H300/active/acc\endcsname{18.7}
\expandafter\def\csname res@ours/grpo203/H300/active/frames\endcsname{7.6}
\expandafter\def\csname res@ours/grpo203/H300/active/joint\endcsname{17.2}
\expandafter\def\csname res@ours/grpo203/H300/active/looks\endcsname{2.5}
\expandafter\def\csname res@ours/grpo203/H300/active/n\endcsname{750}
\expandafter\def\csname res@ours/grpo203/H300/active/recall\endcsname{87.9}
\expandafter\def\csname res@ours/grpo203/H300/frames\endcsname{6.7}
\expandafter\def\csname res@ours/grpo203/H300/joint\endcsname{15.6}
\expandafter\def\csname res@ours/grpo203/H300/lookframes\endcsname{6.2}
\expandafter\def\csname res@ours/grpo203/H300/looks\endcsname{2.08}
\expandafter\def\csname res@ours/grpo203/H300/recall\endcsname{90.5}
\expandafter\def\csname res@ours/grpo203/H300/supplied/acc\endcsname{7.7}
\expandafter\def\csname res@ours/grpo203/H300/supplied/n\endcsname{168}
\expandafter\def\csname res@ours/grpo203/H300/valid\endcsname{94.5}
\expandafter\def\csname res@ours/grpo203/vs-sftv5/acc\endcsname{$-4.3^{*}$}
\expandafter\def\csname res@ours/grpo203/vs-sftv5/acc/ci\endcsname{[-6.9, -1.6]}
\expandafter\def\csname res@ours/grpo203/vs-sftv5/acc/pts\endcsname{4.3}
\expandafter\def\csname res@ours/grpo203/vs-sftv5/joint\endcsname{$-3.8^{*}$}
\expandafter\def\csname res@ours/grpo203/vs-sftv5/joint/ci\endcsname{[-6.4, -1.3]}
\expandafter\def\csname res@ours/grpo203/vs-sftv5/joint/pts\endcsname{3.8}
\expandafter\def\csname res@ours/grpofinal/H100/N\endcsname{974}
\expandafter\def\csname res@ours/grpofinal/H100/acc\endcsname{23.3}
\expandafter\def\csname res@ours/grpofinal/H100/by/L1\endcsname{22.1}
\expandafter\def\csname res@ours/grpofinal/H100/by/L2\endcsname{23.0}
\expandafter\def\csname res@ours/grpofinal/H100/by/L3\endcsname{38.1}
\expandafter\def\csname res@ours/grpofinal/H100/by/L4\endcsname{9.6}
\expandafter\def\csname res@ours/grpofinal/H100/by/mstream\endcsname{25.8}
\expandafter\def\csname res@ours/grpofinal/H100/by/mvideo\endcsname{31.1}
\expandafter\def\csname res@ours/grpofinal/H100/by/neg\endcsname{22.4}
\expandafter\def\csname res@ours/grpofinal/H100/by/nonrgb\endcsname{26.3}
\expandafter\def\csname res@ours/grpofinal/H100/joint\endcsname{23.1}
\expandafter\def\csname res@ours/grpofinal/H100/recall\endcsname{93.7}
\expandafter\def\csname res@ours/grpofinal/H100/valid\endcsname{97.5}
\expandafter\def\csname res@ours/grpofinal/H1000/N\endcsname{974}
\expandafter\def\csname res@ours/grpofinal/H1000/acc\endcsname{21.0}
\expandafter\def\csname res@ours/grpofinal/H1000/by/L1\endcsname{17.4}
\expandafter\def\csname res@ours/grpofinal/H1000/by/L2\endcsname{22.6}
\expandafter\def\csname res@ours/grpofinal/H1000/by/L3\endcsname{35.2}
\expandafter\def\csname res@ours/grpofinal/H1000/by/L4\endcsname{8.1}
\expandafter\def\csname res@ours/grpofinal/H1000/by/mstream\endcsname{23.4}
\expandafter\def\csname res@ours/grpofinal/H1000/by/mvideo\endcsname{27.2}
\expandafter\def\csname res@ours/grpofinal/H1000/by/neg\endcsname{24.6}
\expandafter\def\csname res@ours/grpofinal/H1000/by/nonrgb\endcsname{24.3}
\expandafter\def\csname res@ours/grpofinal/H1000/joint\endcsname{20.5}
\expandafter\def\csname res@ours/grpofinal/H1000/recall\endcsname{93.2}
\expandafter\def\csname res@ours/grpofinal/H1000/valid\endcsname{97.2}
\expandafter\def\csname res@ours/grpofinal/H300/N\endcsname{974}
\expandafter\def\csname res@ours/grpofinal/H300/acc\endcsname{22.1}
\expandafter\def\csname res@ours/grpofinal/H300/by/L1\endcsname{21.0}
\expandafter\def\csname res@ours/grpofinal/H300/by/L2\endcsname{21.8}
\expandafter\def\csname res@ours/grpofinal/H300/by/L3\endcsname{36.3}
\expandafter\def\csname res@ours/grpofinal/H300/by/L4\endcsname{8.9}
\expandafter\def\csname res@ours/grpofinal/H300/by/mstream\endcsname{24.9}
\expandafter\def\csname res@ours/grpofinal/H300/by/mvideo\endcsname{30.6}
\expandafter\def\csname res@ours/grpofinal/H300/by/neg\endcsname{23.9}
\expandafter\def\csname res@ours/grpofinal/H300/by/nonrgb\endcsname{25.1}
\expandafter\def\csname res@ours/grpofinal/H300/joint\endcsname{21.9}
\expandafter\def\csname res@ours/grpofinal/H300/recall\endcsname{94.6}
\expandafter\def\csname res@ours/grpofinal/H300/valid\endcsname{96.7}
\expandafter\def\csname res@ours/grpofinal/H400/N\endcsname{974}
\expandafter\def\csname res@ours/grpofinal/H400/acc\endcsname{22.3}
\expandafter\def\csname res@ours/grpofinal/H400/by/L1\endcsname{19.5}
\expandafter\def\csname res@ours/grpofinal/H400/by/L2\endcsname{24.7}
\expandafter\def\csname res@ours/grpofinal/H400/by/L3\endcsname{35.2}
\expandafter\def\csname res@ours/grpofinal/H400/by/L4\endcsname{9.3}
\expandafter\def\csname res@ours/grpofinal/H400/by/mstream\endcsname{24.4}
\expandafter\def\csname res@ours/grpofinal/H400/by/mvideo\endcsname{30.2}
\expandafter\def\csname res@ours/grpofinal/H400/by/neg\endcsname{22.4}
\expandafter\def\csname res@ours/grpofinal/H400/by/nonrgb\endcsname{24.6}
\expandafter\def\csname res@ours/grpofinal/H400/joint\endcsname{21.8}
\expandafter\def\csname res@ours/grpofinal/H400/recall\endcsname{94.8}
\expandafter\def\csname res@ours/grpofinal/H400/valid\endcsname{97.7}
\expandafter\def\csname res@ours/grpofinal/delta/acc\endcsname{$-2.3^{*}$}
\expandafter\def\csname res@ours/grpofinal/delta/acc/ci\endcsname{[-4.1, -0.4]}
\expandafter\def\csname res@ours/grpofinal/delta/acc/pts\endcsname{-2.3}
\expandafter\def\csname res@ours/grpofinal/delta/joint\endcsname{$-2.6^{*}$}
\expandafter\def\csname res@ours/grpofinal/delta/joint/ci\endcsname{[-4.5, -0.8]}
\expandafter\def\csname res@ours/grpofinal/delta/joint/pts\endcsname{-2.6}
\expandafter\def\csname res@ours/grpofinal/delta/recall\endcsname{$-0.6$}
\expandafter\def\csname res@ours/grpofinal/delta/recall/ci\endcsname{[-2.1, +0.9]}
\expandafter\def\csname res@ours/grpofinal/delta/recall/pts\endcsname{-0.6}
\expandafter\def\csname res@ours/grpofinal/vs-sft/H100/acc\endcsname{$+0.7$}
\expandafter\def\csname res@ours/grpofinal/vs-sft/H100/acc/ci\endcsname{[-0.6, +2.1]}
\expandafter\def\csname res@ours/grpofinal/vs-sft/H100/acc/pts\endcsname{+0.7}
\expandafter\def\csname res@ours/grpofinal/vs-sft/H100/joint\endcsname{$+1.4^{*}$}
\expandafter\def\csname res@ours/grpofinal/vs-sft/H100/joint/ci\endcsname{[+0.1, +2.7]}
\expandafter\def\csname res@ours/grpofinal/vs-sft/H100/joint/pts\endcsname{+1.4}
\expandafter\def\csname res@ours/grpofinal/vs-sft/H100/recall\endcsname{$+4.2^{*}$}
\expandafter\def\csname res@ours/grpofinal/vs-sft/H100/recall/ci\endcsname{[+3.2, +5.3]}
\expandafter\def\csname res@ours/grpofinal/vs-sft/H100/recall/pts\endcsname{+4.2}
\expandafter\def\csname res@ours/grpofinal/vs-sft/H1000/acc\endcsname{$+0.4$}
\expandafter\def\csname res@ours/grpofinal/vs-sft/H1000/acc/ci\endcsname{[-0.9, +1.7]}
\expandafter\def\csname res@ours/grpofinal/vs-sft/H1000/acc/pts\endcsname{+0.4}
\expandafter\def\csname res@ours/grpofinal/vs-sft/H1000/joint\endcsname{$+1.3^{*}$}
\expandafter\def\csname res@ours/grpofinal/vs-sft/H1000/joint/ci\endcsname{[+0.0, +2.5]}
\expandafter\def\csname res@ours/grpofinal/vs-sft/H1000/joint/pts\endcsname{+1.3}
\expandafter\def\csname res@ours/grpofinal/vs-sft/H1000/recall\endcsname{$+4.8^{*}$}
\expandafter\def\csname res@ours/grpofinal/vs-sft/H1000/recall/ci\endcsname{[+3.8, +6.0]}
\expandafter\def\csname res@ours/grpofinal/vs-sft/H1000/recall/pts\endcsname{+4.8}
\expandafter\def\csname res@ours/grpofinal/vs-sft/H300/acc\endcsname{$+0.9$}
\expandafter\def\csname res@ours/grpofinal/vs-sft/H300/acc/ci\endcsname{[-0.4, +2.3]}
\expandafter\def\csname res@ours/grpofinal/vs-sft/H300/acc/pts\endcsname{+0.9}
\expandafter\def\csname res@ours/grpofinal/vs-sft/H300/joint\endcsname{$+1.7^{*}$}
\expandafter\def\csname res@ours/grpofinal/vs-sft/H300/joint/ci\endcsname{[+0.5, +3.0]}
\expandafter\def\csname res@ours/grpofinal/vs-sft/H300/joint/pts\endcsname{+1.7}
\expandafter\def\csname res@ours/grpofinal/vs-sft/H300/recall\endcsname{$+4.7^{*}$}
\expandafter\def\csname res@ours/grpofinal/vs-sft/H300/recall/ci\endcsname{[+3.6, +5.9]}
\expandafter\def\csname res@ours/grpofinal/vs-sft/H300/recall/pts\endcsname{+4.7}
\expandafter\def\csname res@ours/grpofinal/vs-sft/H400/acc\endcsname{$+2.0^{*}$}
\expandafter\def\csname res@ours/grpofinal/vs-sft/H400/acc/ci\endcsname{[+0.6, +3.3]}
\expandafter\def\csname res@ours/grpofinal/vs-sft/H400/acc/pts\endcsname{+2.0}
\expandafter\def\csname res@ours/grpofinal/vs-sft/H400/joint\endcsname{$+2.4^{*}$}
\expandafter\def\csname res@ours/grpofinal/vs-sft/H400/joint/ci\endcsname{[+1.1, +3.7]}
\expandafter\def\csname res@ours/grpofinal/vs-sft/H400/joint/pts\endcsname{+2.4}
\expandafter\def\csname res@ours/grpofinal/vs-sft/H400/recall\endcsname{$+4.6^{*}$}
\expandafter\def\csname res@ours/grpofinal/vs-sft/H400/recall/ci\endcsname{[+3.5, +5.7]}
\expandafter\def\csname res@ours/grpofinal/vs-sft/H400/recall/pts\endcsname{+4.6}
\expandafter\def\csname res@ours/rft/H100/N\endcsname{974}
\expandafter\def\csname res@ours/rft/H100/acc\endcsname{23.7}
\expandafter\def\csname res@ours/rft/H100/by/L1\endcsname{22.6}
\expandafter\def\csname res@ours/rft/H100/by/L2\endcsname{23.4}
\expandafter\def\csname res@ours/rft/H100/by/L3\endcsname{39.3}
\expandafter\def\csname res@ours/rft/H100/by/L4\endcsname{9.3}
\expandafter\def\csname res@ours/rft/H100/by/mstream\endcsname{26.3}
\expandafter\def\csname res@ours/rft/H100/by/mvideo\endcsname{31.9}
\expandafter\def\csname res@ours/rft/H100/by/neg\endcsname{22.4}
\expandafter\def\csname res@ours/rft/H100/by/nonrgb\endcsname{26.3}
\expandafter\def\csname res@ours/rft/H100/joint\endcsname{23.3}
\expandafter\def\csname res@ours/rft/H100/recall\endcsname{92.7}
\expandafter\def\csname res@ours/rft/H100/valid\endcsname{97.8}
\expandafter\def\csname res@ours/rft/H1000/N\endcsname{974}
\expandafter\def\csname res@ours/rft/H1000/acc\endcsname{21.8}
\expandafter\def\csname res@ours/rft/H1000/by/L1\endcsname{18.5}
\expandafter\def\csname res@ours/rft/H1000/by/L2\endcsname{23.4}
\expandafter\def\csname res@ours/rft/H1000/by/L3\endcsname{36.7}
\expandafter\def\csname res@ours/rft/H1000/by/L4\endcsname{7.8}
\expandafter\def\csname res@ours/rft/H1000/by/mstream\endcsname{23.7}
\expandafter\def\csname res@ours/rft/H1000/by/mvideo\endcsname{28.1}
\expandafter\def\csname res@ours/rft/H1000/by/neg\endcsname{26.1}
\expandafter\def\csname res@ours/rft/H1000/by/nonrgb\endcsname{24.6}
\expandafter\def\csname res@ours/rft/H1000/joint\endcsname{20.8}
\expandafter\def\csname res@ours/rft/H1000/recall\endcsname{92.3}
\expandafter\def\csname res@ours/rft/H1000/valid\endcsname{99.3}
\expandafter\def\csname res@ours/rft/H300/N\endcsname{974}
\expandafter\def\csname res@ours/rft/H300/acc\endcsname{23.5}
\expandafter\def\csname res@ours/rft/H300/by/L1\endcsname{21.0}
\expandafter\def\csname res@ours/rft/H300/by/L2\endcsname{23.4}
\expandafter\def\csname res@ours/rft/H300/by/L3\endcsname{39.3}
\expandafter\def\csname res@ours/rft/H300/by/L4\endcsname{9.6}
\expandafter\def\csname res@ours/rft/H300/by/mstream\endcsname{26.6}
\expandafter\def\csname res@ours/rft/H300/by/mvideo\endcsname{31.1}
\expandafter\def\csname res@ours/rft/H300/by/neg\endcsname{26.9}
\expandafter\def\csname res@ours/rft/H300/by/nonrgb\endcsname{26.6}
\expandafter\def\csname res@ours/rft/H300/joint\endcsname{22.8}
\expandafter\def\csname res@ours/rft/H300/recall\endcsname{93.8}
\expandafter\def\csname res@ours/rft/H300/valid\endcsname{98.3}
\expandafter\def\csname res@ours/rft/H400/N\endcsname{974}
\expandafter\def\csname res@ours/rft/H400/acc\endcsname{22.2}
\expandafter\def\csname res@ours/rft/H400/by/L1\endcsname{17.9}
\expandafter\def\csname res@ours/rft/H400/by/L2\endcsname{24.3}
\expandafter\def\csname res@ours/rft/H400/by/L3\endcsname{36.7}
\expandafter\def\csname res@ours/rft/H400/by/L4\endcsname{8.9}
\expandafter\def\csname res@ours/rft/H400/by/mstream\endcsname{24.9}
\expandafter\def\csname res@ours/rft/H400/by/mvideo\endcsname{30.6}
\expandafter\def\csname res@ours/rft/H400/by/neg\endcsname{22.4}
\expandafter\def\csname res@ours/rft/H400/by/nonrgb\endcsname{24.9}
\expandafter\def\csname res@ours/rft/H400/joint\endcsname{21.6}
\expandafter\def\csname res@ours/rft/H400/recall\endcsname{94.0}
\expandafter\def\csname res@ours/rft/H400/valid\endcsname{98.7}
\expandafter\def\csname res@ours/rft/delta/acc\endcsname{$-2.0$}
\expandafter\def\csname res@ours/rft/delta/acc/ci\endcsname{[-3.8, +0.0]}
\expandafter\def\csname res@ours/rft/delta/acc/pts\endcsname{-2.0}
\expandafter\def\csname res@ours/rft/delta/joint\endcsname{$-2.6^{*}$}
\expandafter\def\csname res@ours/rft/delta/joint/ci\endcsname{[-4.4, -0.7]}
\expandafter\def\csname res@ours/rft/delta/joint/pts\endcsname{-2.6}
\expandafter\def\csname res@ours/rft/delta/recall\endcsname{$-0.5$}
\expandafter\def\csname res@ours/rft/delta/recall/ci\endcsname{[-1.8, +0.9]}
\expandafter\def\csname res@ours/rft/delta/recall/pts\endcsname{-0.5}
\expandafter\def\csname res@ours/rft/vs-grpo/H100/acc\endcsname{$+0.4$}
\expandafter\def\csname res@ours/rft/vs-grpo/H100/acc/ci\endcsname{[-0.3, +1.1]}
\expandafter\def\csname res@ours/rft/vs-grpo/H100/acc/pts\endcsname{+0.4}
\expandafter\def\csname res@ours/rft/vs-grpo/H100/joint\endcsname{$+0.2$}
\expandafter\def\csname res@ours/rft/vs-grpo/H100/joint/ci\endcsname{[-0.5, +1.0]}
\expandafter\def\csname res@ours/rft/vs-grpo/H100/joint/pts\endcsname{+0.2}
\expandafter\def\csname res@ours/rft/vs-grpo/H100/recall\endcsname{$-1.0^{*}$}
\expandafter\def\csname res@ours/rft/vs-grpo/H100/recall/ci\endcsname{[-1.8, -0.2]}
\expandafter\def\csname res@ours/rft/vs-grpo/H100/recall/pts\endcsname{-1.0}
\expandafter\def\csname res@ours/rft/vs-grpo/H1000/acc\endcsname{$+0.7$}
\expandafter\def\csname res@ours/rft/vs-grpo/H1000/acc/ci\endcsname{[-0.2, +1.6]}
\expandafter\def\csname res@ours/rft/vs-grpo/H1000/acc/pts\endcsname{+0.7}
\expandafter\def\csname res@ours/rft/vs-grpo/H1000/joint\endcsname{$+0.3$}
\expandafter\def\csname res@ours/rft/vs-grpo/H1000/joint/ci\endcsname{[-0.5, +1.2]}
\expandafter\def\csname res@ours/rft/vs-grpo/H1000/joint/pts\endcsname{+0.3}
\expandafter\def\csname res@ours/rft/vs-grpo/H1000/recall\endcsname{$-0.9^{*}$}
\expandafter\def\csname res@ours/rft/vs-grpo/H1000/recall/ci\endcsname{[-1.6, -0.2]}
\expandafter\def\csname res@ours/rft/vs-grpo/H1000/recall/pts\endcsname{-0.9}
\expandafter\def\csname res@ours/rft/vs-grpo/H300/acc\endcsname{$+1.4^{*}$}
\expandafter\def\csname res@ours/rft/vs-grpo/H300/acc/ci\endcsname{[+0.4, +2.5]}
\expandafter\def\csname res@ours/rft/vs-grpo/H300/acc/pts\endcsname{+1.4}
\expandafter\def\csname res@ours/rft/vs-grpo/H300/joint\endcsname{$+0.9$}
\expandafter\def\csname res@ours/rft/vs-grpo/H300/joint/ci\endcsname{[-0.1, +2.0]}
\expandafter\def\csname res@ours/rft/vs-grpo/H300/joint/pts\endcsname{+0.9}
\expandafter\def\csname res@ours/rft/vs-grpo/H300/recall\endcsname{$-0.8^{*}$}
\expandafter\def\csname res@ours/rft/vs-grpo/H300/recall/ci\endcsname{[-1.4, -0.2]}
\expandafter\def\csname res@ours/rft/vs-grpo/H300/recall/pts\endcsname{-0.8}
\expandafter\def\csname res@ours/rft/vs-grpo/H400/acc\endcsname{$-0.1$}
\expandafter\def\csname res@ours/rft/vs-grpo/H400/acc/ci\endcsname{[-1.1, +0.9]}
\expandafter\def\csname res@ours/rft/vs-grpo/H400/acc/pts\endcsname{-0.1}
\expandafter\def\csname res@ours/rft/vs-grpo/H400/joint\endcsname{$-0.3$}
\expandafter\def\csname res@ours/rft/vs-grpo/H400/joint/ci\endcsname{[-1.2, +0.7]}
\expandafter\def\csname res@ours/rft/vs-grpo/H400/joint/pts\endcsname{-0.3}
\expandafter\def\csname res@ours/rft/vs-grpo/H400/recall\endcsname{$-0.7^{*}$}
\expandafter\def\csname res@ours/rft/vs-grpo/H400/recall/ci\endcsname{[-1.3, -0.1]}
\expandafter\def\csname res@ours/rft/vs-grpo/H400/recall/pts\endcsname{-0.7}
\expandafter\def\csname res@ours/rft/vs-sft/H100/acc\endcsname{$+1.1$}
\expandafter\def\csname res@ours/rft/vs-sft/H100/acc/ci\endcsname{[-0.1, +2.4]}
\expandafter\def\csname res@ours/rft/vs-sft/H100/acc/pts\endcsname{+1.1}
\expandafter\def\csname res@ours/rft/vs-sft/H100/joint\endcsname{$+1.6^{*}$}
\expandafter\def\csname res@ours/rft/vs-sft/H100/joint/ci\endcsname{[+0.5, +2.9]}
\expandafter\def\csname res@ours/rft/vs-sft/H100/joint/pts\endcsname{+1.6}
\expandafter\def\csname res@ours/rft/vs-sft/H100/recall\endcsname{$+3.3^{*}$}
\expandafter\def\csname res@ours/rft/vs-sft/H100/recall/ci\endcsname{[+2.3, +4.3]}
\expandafter\def\csname res@ours/rft/vs-sft/H100/recall/pts\endcsname{+3.3}
\expandafter\def\csname res@ours/rft/vs-sft/H1000/acc\endcsname{$+1.1$}
\expandafter\def\csname res@ours/rft/vs-sft/H1000/acc/ci\endcsname{[-0.1, +2.4]}
\expandafter\def\csname res@ours/rft/vs-sft/H1000/acc/pts\endcsname{+1.1}
\expandafter\def\csname res@ours/rft/vs-sft/H1000/joint\endcsname{$+1.6^{*}$}
\expandafter\def\csname res@ours/rft/vs-sft/H1000/joint/ci\endcsname{[+0.4, +2.8]}
\expandafter\def\csname res@ours/rft/vs-sft/H1000/joint/pts\endcsname{+1.6}
\expandafter\def\csname res@ours/rft/vs-sft/H1000/recall\endcsname{$+4.0^{*}$}
\expandafter\def\csname res@ours/rft/vs-sft/H1000/recall/ci\endcsname{[+3.0, +5.0]}
\expandafter\def\csname res@ours/rft/vs-sft/H1000/recall/pts\endcsname{+4.0}
\expandafter\def\csname res@ours/rft/vs-sft/H300/acc\endcsname{$+2.4^{*}$}
\expandafter\def\csname res@ours/rft/vs-sft/H300/acc/ci\endcsname{[+1.0, +3.8]}
\expandafter\def\csname res@ours/rft/vs-sft/H300/acc/pts\endcsname{+2.4}
\expandafter\def\csname res@ours/rft/vs-sft/H300/joint\endcsname{$+2.7^{*}$}
\expandafter\def\csname res@ours/rft/vs-sft/H300/joint/ci\endcsname{[+1.4, +4.0]}
\expandafter\def\csname res@ours/rft/vs-sft/H300/joint/pts\endcsname{+2.7}
\expandafter\def\csname res@ours/rft/vs-sft/H300/recall\endcsname{$+4.0^{*}$}
\expandafter\def\csname res@ours/rft/vs-sft/H300/recall/ci\endcsname{[+2.9, +5.1]}
\expandafter\def\csname res@ours/rft/vs-sft/H300/recall/pts\endcsname{+4.0}
\expandafter\def\csname res@ours/rft/vs-sft/H400/acc\endcsname{$+1.8^{*}$}
\expandafter\def\csname res@ours/rft/vs-sft/H400/acc/ci\endcsname{[+0.5, +3.2]}
\expandafter\def\csname res@ours/rft/vs-sft/H400/acc/pts\endcsname{+1.8}
\expandafter\def\csname res@ours/rft/vs-sft/H400/joint\endcsname{$+2.1^{*}$}
\expandafter\def\csname res@ours/rft/vs-sft/H400/joint/ci\endcsname{[+0.9, +3.4]}
\expandafter\def\csname res@ours/rft/vs-sft/H400/joint/pts\endcsname{+2.1}
\expandafter\def\csname res@ours/rft/vs-sft/H400/recall\endcsname{$+3.9^{*}$}
\expandafter\def\csname res@ours/rft/vs-sft/H400/recall/ci\endcsname{[+2.9, +4.9]}
\expandafter\def\csname res@ours/rft/vs-sft/H400/recall/pts\endcsname{+3.9}
\expandafter\def\csname res@ours/rft16/H100/N\endcsname{974}
\expandafter\def\csname res@ours/rft16/H100/acc\endcsname{23.3}
\expandafter\def\csname res@ours/rft16/H100/by/L1\endcsname{20.5}
\expandafter\def\csname res@ours/rft16/H100/by/L2\endcsname{23.0}
\expandafter\def\csname res@ours/rft16/H100/by/L3\endcsname{39.6}
\expandafter\def\csname res@ours/rft16/H100/by/L4\endcsname{9.3}
\expandafter\def\csname res@ours/rft16/H100/by/mstream\endcsname{26.8}
\expandafter\def\csname res@ours/rft16/H100/by/mvideo\endcsname{32.8}
\expandafter\def\csname res@ours/rft16/H100/by/neg\endcsname{22.4}
\expandafter\def\csname res@ours/rft16/H100/by/nonrgb\endcsname{27.1}
\expandafter\def\csname res@ours/rft16/H100/joint\endcsname{23.1}
\expandafter\def\csname res@ours/rft16/H100/recall\endcsname{93.5}
\expandafter\def\csname res@ours/rft16/H100/valid\endcsname{97.7}
\expandafter\def\csname res@ours/rft16/H1000/N\endcsname{974}
\expandafter\def\csname res@ours/rft16/H1000/acc\endcsname{21.5}
\expandafter\def\csname res@ours/rft16/H1000/by/L1\endcsname{17.4}
\expandafter\def\csname res@ours/rft16/H1000/by/L2\endcsname{24.3}
\expandafter\def\csname res@ours/rft16/H1000/by/L3\endcsname{35.9}
\expandafter\def\csname res@ours/rft16/H1000/by/L4\endcsname{7.4}
\expandafter\def\csname res@ours/rft16/H1000/by/mstream\endcsname{24.2}
\expandafter\def\csname res@ours/rft16/H1000/by/mvideo\endcsname{29.4}
\expandafter\def\csname res@ours/rft16/H1000/by/neg\endcsname{27.6}
\expandafter\def\csname res@ours/rft16/H1000/by/nonrgb\endcsname{25.1}
\expandafter\def\csname res@ours/rft16/H1000/joint\endcsname{20.6}
\expandafter\def\csname res@ours/rft16/H1000/recall\endcsname{93.2}
\expandafter\def\csname res@ours/rft16/H1000/valid\endcsname{99.9}
\expandafter\def\csname res@ours/rft16/H300/N\endcsname{974}
\expandafter\def\csname res@ours/rft16/H300/acc\endcsname{22.6}
\expandafter\def\csname res@ours/rft16/H300/by/L1\endcsname{20.5}
\expandafter\def\csname res@ours/rft16/H300/by/L2\endcsname{23.0}
\expandafter\def\csname res@ours/rft16/H300/by/L3\endcsname{37.0}
\expandafter\def\csname res@ours/rft16/H300/by/L4\endcsname{9.3}
\expandafter\def\csname res@ours/rft16/H300/by/mstream\endcsname{24.9}
\expandafter\def\csname res@ours/rft16/H300/by/mvideo\endcsname{28.9}
\expandafter\def\csname res@ours/rft16/H300/by/neg\endcsname{25.4}
\expandafter\def\csname res@ours/rft16/H300/by/nonrgb\endcsname{24.9}
\expandafter\def\csname res@ours/rft16/H300/joint\endcsname{22.0}
\expandafter\def\csname res@ours/rft16/H300/recall\endcsname{94.1}
\expandafter\def\csname res@ours/rft16/H300/valid\endcsname{98.0}
\expandafter\def\csname res@ours/rft16/H400/N\endcsname{974}
\expandafter\def\csname res@ours/rft16/H400/acc\endcsname{22.9}
\expandafter\def\csname res@ours/rft16/H400/by/L1\endcsname{22.1}
\expandafter\def\csname res@ours/rft16/H400/by/L2\endcsname{23.8}
\expandafter\def\csname res@ours/rft16/H400/by/L3\endcsname{37.0}
\expandafter\def\csname res@ours/rft16/H400/by/L4\endcsname{8.5}
\expandafter\def\csname res@ours/rft16/H400/by/mstream\endcsname{24.4}
\expandafter\def\csname res@ours/rft16/H400/by/mvideo\endcsname{31.1}
\expandafter\def\csname res@ours/rft16/H400/by/neg\endcsname{26.1}
\expandafter\def\csname res@ours/rft16/H400/by/nonrgb\endcsname{24.6}
\expandafter\def\csname res@ours/rft16/H400/joint\endcsname{22.4}
\expandafter\def\csname res@ours/rft16/H400/recall\endcsname{94.3}
\expandafter\def\csname res@ours/rft16/H400/valid\endcsname{99.3}
\expandafter\def\csname res@ours/rft16/delta/acc\endcsname{$-1.8$}
\expandafter\def\csname res@ours/rft16/delta/acc/ci\endcsname{[-3.8, +0.1]}
\expandafter\def\csname res@ours/rft16/delta/acc/pts\endcsname{-1.8}
\expandafter\def\csname res@ours/rft16/delta/joint\endcsname{$-2.5^{*}$}
\expandafter\def\csname res@ours/rft16/delta/joint/ci\endcsname{[-4.4, -0.5]}
\expandafter\def\csname res@ours/rft16/delta/joint/pts\endcsname{-2.5}
\expandafter\def\csname res@ours/rft16/delta/recall\endcsname{$-0.3$}
\expandafter\def\csname res@ours/rft16/delta/recall/ci\endcsname{[-1.7, +1.1]}
\expandafter\def\csname res@ours/rft16/delta/recall/pts\endcsname{-0.3}
\expandafter\def\csname res@ours/sftv5/H100/acc\endcsname{22.5}
\expandafter\def\csname res@ours/sftv5/H100/active/acc\endcsname{24.8}
\expandafter\def\csname res@ours/sftv5/H100/active/frames\endcsname{6.7}
\expandafter\def\csname res@ours/sftv5/H100/active/joint\endcsname{23.5}
\expandafter\def\csname res@ours/sftv5/H100/active/looks\endcsname{2.2}
\expandafter\def\csname res@ours/sftv5/H100/active/n\endcsname{739}
\expandafter\def\csname res@ours/sftv5/H100/active/recall\endcsname{86.9}
\expandafter\def\csname res@ours/sftv5/H100/frames\endcsname{5.9}
\expandafter\def\csname res@ours/sftv5/H100/joint\endcsname{21.5}
\expandafter\def\csname res@ours/sftv5/H100/lookframes\endcsname{5.4}
\expandafter\def\csname res@ours/sftv5/H100/looks\endcsname{1.78}
\expandafter\def\csname res@ours/sftv5/H100/recall\endcsname{89.6}
\expandafter\def\csname res@ours/sftv5/H100/supplied/acc\endcsname{16.9}
\expandafter\def\csname res@ours/sftv5/H100/supplied/n\endcsname{166}
\expandafter\def\csname res@ours/sftv5/H100/valid\endcsname{98.5}
\expandafter\def\csname res@ours/sftv5/H1000/acc\endcsname{20.6}
\expandafter\def\csname res@ours/sftv5/H1000/active/acc\endcsname{23.2}
\expandafter\def\csname res@ours/sftv5/H1000/active/frames\endcsname{6.5}
\expandafter\def\csname res@ours/sftv5/H1000/active/joint\endcsname{20.3}
\expandafter\def\csname res@ours/sftv5/H1000/active/looks\endcsname{2.3}
\expandafter\def\csname res@ours/sftv5/H1000/active/n\endcsname{721}
\expandafter\def\csname res@ours/sftv5/H1000/active/recall\endcsname{80.4}
\expandafter\def\csname res@ours/sftv5/H1000/frames\endcsname{5.7}
\expandafter\def\csname res@ours/sftv5/H1000/joint\endcsname{18.4}
\expandafter\def\csname res@ours/sftv5/H1000/lookframes\endcsname{5.2}
\expandafter\def\csname res@ours/sftv5/H1000/looks\endcsname{1.81}
\expandafter\def\csname res@ours/sftv5/H1000/recall\endcsname{85.0}
\expandafter\def\csname res@ours/sftv5/H1000/supplied/acc\endcsname{13.3}
\expandafter\def\csname res@ours/sftv5/H1000/supplied/n\endcsname{166}
\expandafter\def\csname res@ours/sftv5/H1000/valid\endcsname{99.1}
\expandafter\def\csname res@ours/sftv5/H300/acc\endcsname{21.0}
\expandafter\def\csname res@ours/sftv5/H300/active/acc\endcsname{23.4}
\expandafter\def\csname res@ours/sftv5/H300/active/frames\endcsname{6.6}
\expandafter\def\csname res@ours/sftv5/H300/active/joint\endcsname{21.3}
\expandafter\def\csname res@ours/sftv5/H300/active/looks\endcsname{2.2}
\expandafter\def\csname res@ours/sftv5/H300/active/n\endcsname{726}
\expandafter\def\csname res@ours/sftv5/H300/active/recall\endcsname{83.6}
\expandafter\def\csname res@ours/sftv5/H300/by/L1\endcsname{17.4}
\expandafter\def\csname res@ours/sftv5/H300/by/L2\endcsname{23.4}
\expandafter\def\csname res@ours/sftv5/H300/by/L3\endcsname{36.3}
\expandafter\def\csname res@ours/sftv5/H300/by/L4\endcsname{6.3}
\expandafter\def\csname res@ours/sftv5/H300/by/mstream\endcsname{24.9}
\expandafter\def\csname res@ours/sftv5/H300/by/mvideo\endcsname{28.9}
\expandafter\def\csname res@ours/sftv5/H300/by/neg\endcsname{22.4}
\expandafter\def\csname res@ours/sftv5/H300/by/nonrgb\endcsname{25.7}
\expandafter\def\csname res@ours/sftv5/H300/ds/4D-OR\endcsname{9.4}
\expandafter\def\csname res@ours/sftv5/H300/ds/Assembly101\endcsname{18.8}
\expandafter\def\csname res@ours/sftv5/H300/ds/CaptainCook4D\endcsname{14.3}
\expandafter\def\csname res@ours/sftv5/H300/ds/Drive-Act\endcsname{20.3}
\expandafter\def\csname res@ours/sftv5/H300/ds/EPIC-KITCHENS\endcsname{14.6}
\expandafter\def\csname res@ours/sftv5/H300/ds/Ego-Exo4D\endcsname{19.4}
\expandafter\def\csname res@ours/sftv5/H300/ds/FLIR-ADAS\endcsname{31.4}
\expandafter\def\csname res@ours/sftv5/H300/ds/HoloAssist\endcsname{26.1}
\expandafter\def\csname res@ours/sftv5/H300/ds/IndEgo\endcsname{16.2}
\expandafter\def\csname res@ours/sftv5/H300/ds/LasHeR\endcsname{16.2}
\expandafter\def\csname res@ours/sftv5/H300/ds/MECCANO\endcsname{6.1}
\expandafter\def\csname res@ours/sftv5/H300/ds/MMHA-28\endcsname{27.5}
\expandafter\def\csname res@ours/sftv5/H300/ds/MVOR\endcsname{16.7}
\expandafter\def\csname res@ours/sftv5/H300/ds/NTU-RGB-D\endcsname{30.5}
\expandafter\def\csname res@ours/sftv5/H300/ds/PKU-MMD\endcsname{16.7}
\expandafter\def\csname res@ours/sftv5/H300/ds/ThermEval\endcsname{24.6}
\expandafter\def\csname res@ours/sftv5/H300/ds/Thermal-IM\endcsname{8.9}
\expandafter\def\csname res@ours/sftv5/H300/ds/TimeRFT\endcsname{10.7}
\expandafter\def\csname res@ours/sftv5/H300/ds/Toyota-Smarthome\endcsname{21.8}
\expandafter\def\csname res@ours/sftv5/H300/ds/VTUAV\endcsname{29.6}
\expandafter\def\csname res@ours/sftv5/H300/ds/VidChapters\endcsname{28.6}
\expandafter\def\csname res@ours/sftv5/H300/ds/multi-source\endcsname{50.0}
\expandafter\def\csname res@ours/sftv5/H300/ds/nuScenes\endcsname{25.0}
\expandafter\def\csname res@ours/sftv5/H300/ds/unlabeled\endcsname{13.3}
\expandafter\def\csname res@ours/sftv5/H300/frames\endcsname{5.9}
\expandafter\def\csname res@ours/sftv5/H300/joint\endcsname{19.5}
\expandafter\def\csname res@ours/sftv5/H300/lookframes\endcsname{5.3}
\expandafter\def\csname res@ours/sftv5/H300/looks\endcsname{1.77}
\expandafter\def\csname res@ours/sftv5/H300/recall\endcsname{87.3}
\expandafter\def\csname res@ours/sftv5/H300/supplied/acc\endcsname{14.3}
\expandafter\def\csname res@ours/sftv5/H300/supplied/n\endcsname{168}
\expandafter\def\csname res@ours/sftv5/H300/valid\endcsname{97.7}
\expandafter\def\csname res@ours/sftv5/H400/acc\endcsname{21.6}
\expandafter\def\csname res@ours/sftv5/H400/active/acc\endcsname{24.4}
\expandafter\def\csname res@ours/sftv5/H400/active/frames\endcsname{6.7}
\expandafter\def\csname res@ours/sftv5/H400/active/joint\endcsname{22.6}
\expandafter\def\csname res@ours/sftv5/H400/active/looks\endcsname{2.2}
\expandafter\def\csname res@ours/sftv5/H400/active/n\endcsname{730}
\expandafter\def\csname res@ours/sftv5/H400/active/recall\endcsname{84.3}
\expandafter\def\csname res@ours/sftv5/H400/frames\endcsname{5.9}
\expandafter\def\csname res@ours/sftv5/H400/joint\endcsname{20.2}
\expandafter\def\csname res@ours/sftv5/H400/lookframes\endcsname{5.3}
\expandafter\def\csname res@ours/sftv5/H400/looks\endcsname{1.81}
\expandafter\def\csname res@ours/sftv5/H400/recall\endcsname{87.7}
\expandafter\def\csname res@ours/sftv5/H400/supplied/acc\endcsname{13.9}
\expandafter\def\csname res@ours/sftv5/H400/supplied/n\endcsname{165}
\expandafter\def\csname res@ours/sftv5/H400/valid\endcsname{99.2}
\expandafter\def\csname res@ours/sftv5/delta/acc\endcsname{$-1.8$}
\expandafter\def\csname res@ours/sftv5/delta/acc/ci\endcsname{[-3.9, 0.2]}
\expandafter\def\csname res@ours/sftv5/delta/acc/pts\endcsname{1.8}
\expandafter\def\csname res@ours/sftv5/delta/joint\endcsname{$-3.1^{*}$}
\expandafter\def\csname res@ours/sftv5/delta/joint/ci\endcsname{[-5.1, -1.2]}
\expandafter\def\csname res@ours/sftv5/delta/joint/pts\endcsname{3.1}
\expandafter\def\csname res@ours/sftv5/delta/recall\endcsname{$-4.6^{*}$}
\expandafter\def\csname res@ours/sftv5/delta/recall/ci\endcsname{[-5.9, -3.3]}
\expandafter\def\csname res@ours/sftv5/delta/recall/pts\endcsname{4.6}
\expandafter\def\csname res@ours/sftv5/vs-paravt/H1000/acc\endcsname{$+9.2^{*}$}
\expandafter\def\csname res@ours/sftv5/vs-paravt/H1000/acc/ci\endcsname{[6.7, 11.9]}
\expandafter\def\csname res@ours/sftv5/vs-paravt/H1000/acc/pts\endcsname{9.2}
\expandafter\def\csname res@ours/sftv5/vs-paravt/H1000/joint\endcsname{$+7.9^{*}$}
\expandafter\def\csname res@ours/sftv5/vs-paravt/H1000/joint/ci\endcsname{[5.4, 10.4]}
\expandafter\def\csname res@ours/sftv5/vs-paravt/H1000/joint/pts\endcsname{7.9}
\expandafter\def\csname res@ours/sftv5/vs-paravt/H300/acc\endcsname{$+7.2^{*}$}
\expandafter\def\csname res@ours/sftv5/vs-paravt/H300/acc/ci\endcsname{[4.4, 10.0]}
\expandafter\def\csname res@ours/sftv5/vs-paravt/H300/acc/pts\endcsname{7.2}
\expandafter\def\csname res@ours/sftv5/vs-paravt/H300/joint\endcsname{$+5.8^{*}$}
\expandafter\def\csname res@ours/sftv5/vs-paravt/H300/joint/ci\endcsname{[3.2, 8.5]}
\expandafter\def\csname res@ours/sftv5/vs-paravt/H300/joint/pts\endcsname{5.8}
\expandafter\def\csname res@ours/sftv5/vs-qwen8b/H100/acc\endcsname{$+7.8^{*}$}
\expandafter\def\csname res@ours/sftv5/vs-qwen8b/H100/acc/ci\endcsname{[5.0, 10.6]}
\expandafter\def\csname res@ours/sftv5/vs-qwen8b/H100/acc/pts\endcsname{7.8}
\expandafter\def\csname res@ours/sftv5/vs-qwen8b/H100/joint\endcsname{$+17.9^{*}$}
\expandafter\def\csname res@ours/sftv5/vs-qwen8b/H100/joint/ci\endcsname{[15.4, 20.3]}
\expandafter\def\csname res@ours/sftv5/vs-qwen8b/H100/joint/pts\endcsname{17.9}
\expandafter\def\csname res@ours/sftv5/vs-qwen8b/H300/acc\endcsname{$+9.9^{*}$}
\expandafter\def\csname res@ours/sftv5/vs-qwen8b/H300/acc/ci\endcsname{[7.2, 12.5]}
\expandafter\def\csname res@ours/sftv5/vs-qwen8b/H300/acc/pts\endcsname{9.9}
\expandafter\def\csname res@ours/sftv5/vs-qwen8b/H300/joint\endcsname{$+17.4^{*}$}
\expandafter\def\csname res@ours/sftv5/vs-qwen8b/H300/joint/ci\endcsname{[15.0, 19.9]}
\expandafter\def\csname res@ours/sftv5/vs-qwen8b/H300/joint/pts\endcsname{17.4}
\expandafter\def\csname res@ours/sftv5/vs-qwen8b/H400/acc\endcsname{$+9.0^{*}$}
\expandafter\def\csname res@ours/sftv5/vs-qwen8b/H400/acc/ci\endcsname{[6.4, 11.8]}
\expandafter\def\csname res@ours/sftv5/vs-qwen8b/H400/acc/pts\endcsname{9.0}
\expandafter\def\csname res@ours/sftv5/vs-qwen8b/H400/joint\endcsname{$+18.2^{*}$}
\expandafter\def\csname res@ours/sftv5/vs-qwen8b/H400/joint/ci\endcsname{[15.7, 20.8]}
\expandafter\def\csname res@ours/sftv5/vs-qwen8b/H400/joint/pts\endcsname{18.2}
\expandafter\def\csname res@ours/skim/H100/N\endcsname{974}
\expandafter\def\csname res@ours/skim/H100/acc\endcsname{22.6}
\expandafter\def\csname res@ours/skim/H100/by/L1\endcsname{21.5}
\expandafter\def\csname res@ours/skim/H100/by/L2\endcsname{22.2}
\expandafter\def\csname res@ours/skim/H100/by/L3\endcsname{38.5}
\expandafter\def\csname res@ours/skim/H100/by/L4\endcsname{7.8}
\expandafter\def\csname res@ours/skim/H100/by/mstream\endcsname{25.4}
\expandafter\def\csname res@ours/skim/H100/by/mvideo\endcsname{31.1}
\expandafter\def\csname res@ours/skim/H100/by/neg\endcsname{20.1}
\expandafter\def\csname res@ours/skim/H100/by/nonrgb\endcsname{25.7}
\expandafter\def\csname res@ours/skim/H100/frames\endcsname{6.0}
\expandafter\def\csname res@ours/skim/H100/joint\endcsname{21.7}
\expandafter\def\csname res@ours/skim/H100/lookframes\endcsname{5.4}
\expandafter\def\csname res@ours/skim/H100/looks\endcsname{1.75}
\expandafter\def\csname res@ours/skim/H100/recall\endcsname{89.5}
\expandafter\def\csname res@ours/skim/H100/valid\endcsname{97.8}
\expandafter\def\csname res@ours/skim/H1000/N\endcsname{974}
\expandafter\def\csname res@ours/skim/H1000/acc\endcsname{20.6}
\expandafter\def\csname res@ours/skim/H1000/by/L1\endcsname{16.4}
\expandafter\def\csname res@ours/skim/H1000/by/L2\endcsname{23.4}
\expandafter\def\csname res@ours/skim/H1000/by/L3\endcsname{34.1}
\expandafter\def\csname res@ours/skim/H1000/by/L4\endcsname{7.8}
\expandafter\def\csname res@ours/skim/H1000/by/mstream\endcsname{23.4}
\expandafter\def\csname res@ours/skim/H1000/by/mvideo\endcsname{28.5}
\expandafter\def\csname res@ours/skim/H1000/by/neg\endcsname{23.9}
\expandafter\def\csname res@ours/skim/H1000/by/nonrgb\endcsname{24.0}
\expandafter\def\csname res@ours/skim/H1000/frames\endcsname{5.8}
\expandafter\def\csname res@ours/skim/H1000/joint\endcsname{19.2}
\expandafter\def\csname res@ours/skim/H1000/lookframes\endcsname{5.2}
\expandafter\def\csname res@ours/skim/H1000/looks\endcsname{1.70}
\expandafter\def\csname res@ours/skim/H1000/recall\endcsname{88.3}
\expandafter\def\csname res@ours/skim/H1000/valid\endcsname{98.9}
\expandafter\def\csname res@ours/skim/H300/N\endcsname{974}
\expandafter\def\csname res@ours/skim/H300/acc\endcsname{21.1}
\expandafter\def\csname res@ours/skim/H300/by/L1\endcsname{21.5}
\expandafter\def\csname res@ours/skim/H300/by/L2\endcsname{20.5}
\expandafter\def\csname res@ours/skim/H300/by/L3\endcsname{34.8}
\expandafter\def\csname res@ours/skim/H300/by/L4\endcsname{7.8}
\expandafter\def\csname res@ours/skim/H300/by/mstream\endcsname{23.9}
\expandafter\def\csname res@ours/skim/H300/by/mvideo\endcsname{27.2}
\expandafter\def\csname res@ours/skim/H300/by/neg\endcsname{21.6}
\expandafter\def\csname res@ours/skim/H300/by/nonrgb\endcsname{24.3}
\expandafter\def\csname res@ours/skim/H300/ds/4D-OR\endcsname{3.1}
\expandafter\def\csname res@ours/skim/H300/ds/Assembly101\endcsname{21.9}
\expandafter\def\csname res@ours/skim/H300/ds/CaptainCook4D\endcsname{20.0}
\expandafter\def\csname res@ours/skim/H300/ds/Drive-Act\endcsname{27.1}
\expandafter\def\csname res@ours/skim/H300/ds/EPIC-KITCHENS\endcsname{19.5}
\expandafter\def\csname res@ours/skim/H300/ds/Ego-Exo4D\endcsname{25.0}
\expandafter\def\csname res@ours/skim/H300/ds/FLIR-ADAS\endcsname{20.0}
\expandafter\def\csname res@ours/skim/H300/ds/HoloAssist\endcsname{28.3}
\expandafter\def\csname res@ours/skim/H300/ds/IndEgo\endcsname{16.2}
\expandafter\def\csname res@ours/skim/H300/ds/LasHeR\endcsname{18.9}
\expandafter\def\csname res@ours/skim/H300/ds/MECCANO\endcsname{18.2}
\expandafter\def\csname res@ours/skim/H300/ds/MMHA-28\endcsname{22.5}
\expandafter\def\csname res@ours/skim/H300/ds/MVOR\endcsname{8.3}
\expandafter\def\csname res@ours/skim/H300/ds/NTU-RGB-D\endcsname{28.1}
\expandafter\def\csname res@ours/skim/H300/ds/PKU-MMD\endcsname{22.2}
\expandafter\def\csname res@ours/skim/H300/ds/ThermEval\endcsname{24.6}
\expandafter\def\csname res@ours/skim/H300/ds/Thermal-IM\endcsname{10.7}
\expandafter\def\csname res@ours/skim/H300/ds/TimeRFT\endcsname{0.0}
\expandafter\def\csname res@ours/skim/H300/ds/Toyota-Smarthome\endcsname{23.6}
\expandafter\def\csname res@ours/skim/H300/ds/VTUAV\endcsname{27.8}
\expandafter\def\csname res@ours/skim/H300/ds/VidChapters\endcsname{25.0}
\expandafter\def\csname res@ours/skim/H300/ds/multi-source\endcsname{0.0}
\expandafter\def\csname res@ours/skim/H300/ds/nuScenes\endcsname{18.8}
\expandafter\def\csname res@ours/skim/H300/ds/unlabeled\endcsname{13.3}
\expandafter\def\csname res@ours/skim/H300/frames\endcsname{5.9}
\expandafter\def\csname res@ours/skim/H300/joint\endcsname{20.1}
\expandafter\def\csname res@ours/skim/H300/lookframes\endcsname{5.3}
\expandafter\def\csname res@ours/skim/H300/looks\endcsname{1.69}
\expandafter\def\csname res@ours/skim/H300/recall\endcsname{89.8}
\expandafter\def\csname res@ours/skim/H300/valid\endcsname{98.0}
\expandafter\def\csname res@ours/skim/H400/N\endcsname{974}
\expandafter\def\csname res@ours/skim/H400/acc\endcsname{20.3}
\expandafter\def\csname res@ours/skim/H400/by/L1\endcsname{16.4}
\expandafter\def\csname res@ours/skim/H400/by/L2\endcsname{22.2}
\expandafter\def\csname res@ours/skim/H400/by/L3\endcsname{33.7}
\expandafter\def\csname res@ours/skim/H400/by/L4\endcsname{8.1}
\expandafter\def\csname res@ours/skim/H400/by/mstream\endcsname{23.7}
\expandafter\def\csname res@ours/skim/H400/by/mvideo\endcsname{28.1}
\expandafter\def\csname res@ours/skim/H400/by/neg\endcsname{20.9}
\expandafter\def\csname res@ours/skim/H400/by/nonrgb\endcsname{23.7}
\expandafter\def\csname res@ours/skim/H400/frames\endcsname{5.9}
\expandafter\def\csname res@ours/skim/H400/joint\endcsname{19.5}
\expandafter\def\csname res@ours/skim/H400/lookframes\endcsname{5.4}
\expandafter\def\csname res@ours/skim/H400/looks\endcsname{1.73}
\expandafter\def\csname res@ours/skim/H400/recall\endcsname{90.2}
\expandafter\def\csname res@ours/skim/H400/valid\endcsname{99.3}
\expandafter\def\csname res@ours/skim/delta/acc\endcsname{$-2.0$}
\expandafter\def\csname res@ours/skim/delta/acc/ci\endcsname{[-3.9, 0.0]}
\expandafter\def\csname res@ours/skim/delta/acc/pts\endcsname{2.0}
\expandafter\def\csname res@ours/skim/delta/joint\endcsname{$-2.5^{*}$}
\expandafter\def\csname res@ours/skim/delta/joint/ci\endcsname{[-4.3, -0.6]}
\expandafter\def\csname res@ours/skim/delta/joint/pts\endcsname{2.5}
\expandafter\def\csname res@ours/skim/delta/recall\endcsname{$-1.2$}
\expandafter\def\csname res@ours/skim/delta/recall/ci\endcsname{[-2.5, 0.1]}
\expandafter\def\csname res@ours/skim/delta/recall/pts\endcsname{1.2}
\expandafter\def\csname res@ours/skim/vs-paravt/H1000/acc\endcsname{$+9.2^{*}$}
\expandafter\def\csname res@ours/skim/vs-paravt/H1000/acc/ci\endcsname{[6.7, 11.9]}
\expandafter\def\csname res@ours/skim/vs-paravt/H1000/acc/pts\endcsname{9.2}
\expandafter\def\csname res@ours/skim/vs-paravt/H1000/joint\endcsname{$+8.7^{*}$}
\expandafter\def\csname res@ours/skim/vs-paravt/H1000/joint/ci\endcsname{[6.2, 11.1]}
\expandafter\def\csname res@ours/skim/vs-paravt/H1000/joint/pts\endcsname{8.7}
\expandafter\def\csname res@ours/skim/vs-paravt/H300/acc\endcsname{$+7.3^{*}$}
\expandafter\def\csname res@ours/skim/vs-paravt/H300/acc/ci\endcsname{[4.5, 10.1]}
\expandafter\def\csname res@ours/skim/vs-paravt/H300/acc/pts\endcsname{7.3}
\expandafter\def\csname res@ours/skim/vs-paravt/H300/joint\endcsname{$+6.5^{*}$}
\expandafter\def\csname res@ours/skim/vs-paravt/H300/joint/ci\endcsname{[3.8, 9.2]}
\expandafter\def\csname res@ours/skim/vs-paravt/H300/joint/pts\endcsname{6.5}
\expandafter\def\csname res@ours/skim/vs-qwen8b/H100/acc\endcsname{$+7.9^{*}$}
\expandafter\def\csname res@ours/skim/vs-qwen8b/H100/acc/ci\endcsname{[5.0, 10.8]}
\expandafter\def\csname res@ours/skim/vs-qwen8b/H100/acc/pts\endcsname{7.9}
\expandafter\def\csname res@ours/skim/vs-qwen8b/H100/joint\endcsname{$+18.0^{*}$}
\expandafter\def\csname res@ours/skim/vs-qwen8b/H100/joint/ci\endcsname{[15.6, 20.6]}
\expandafter\def\csname res@ours/skim/vs-qwen8b/H100/joint/pts\endcsname{18.0}
\expandafter\def\csname res@ours/skim/vs-qwen8b/H1000/acc\endcsname{$+13.7^{*}$}
\expandafter\def\csname res@ours/skim/vs-qwen8b/H1000/acc/ci\endcsname{[11.0, 16.4]}
\expandafter\def\csname res@ours/skim/vs-qwen8b/H1000/acc/pts\endcsname{13.7}
\expandafter\def\csname res@ours/skim/vs-qwen8b/H1000/joint\endcsname{$+18.8^{*}$}
\expandafter\def\csname res@ours/skim/vs-qwen8b/H1000/joint/ci\endcsname{[16.3, 21.2]}
\expandafter\def\csname res@ours/skim/vs-qwen8b/H1000/joint/pts\endcsname{18.8}
\expandafter\def\csname res@ours/skim/vs-qwen8b/H300/acc\endcsname{$+10.0^{*}$}
\expandafter\def\csname res@ours/skim/vs-qwen8b/H300/acc/ci\endcsname{[7.2, 12.7]}
\expandafter\def\csname res@ours/skim/vs-qwen8b/H300/acc/pts\endcsname{10.0}
\expandafter\def\csname res@ours/skim/vs-qwen8b/H300/joint\endcsname{$+18.1^{*}$}
\expandafter\def\csname res@ours/skim/vs-qwen8b/H300/joint/ci\endcsname{[15.7, 20.5]}
\expandafter\def\csname res@ours/skim/vs-qwen8b/H300/joint/pts\endcsname{18.1}
\expandafter\def\csname res@ours/skim/vs-qwen8b/H400/acc\endcsname{$+7.8^{*}$}
\expandafter\def\csname res@ours/skim/vs-qwen8b/H400/acc/ci\endcsname{[5.0, 10.6]}
\expandafter\def\csname res@ours/skim/vs-qwen8b/H400/acc/pts\endcsname{7.8}
\expandafter\def\csname res@ours/skim/vs-qwen8b/H400/joint\endcsname{$+17.5^{*}$}
\expandafter\def\csname res@ours/skim/vs-qwen8b/H400/joint/ci\endcsname{[15.1, 20.0]}
\expandafter\def\csname res@ours/skim/vs-qwen8b/H400/joint/pts\endcsname{17.5}
\expandafter\def\csname res@ours/skim/vs-qwen8b/mean/joint/pts\endcsname{17.9}
\expandafter\def\csname res@ours/skim/vs-zs8/H100/acc\endcsname{$+5.5^{*}$}
\expandafter\def\csname res@ours/skim/vs-zs8/H100/acc/ci\endcsname{[2.7, 8.4]}
\expandafter\def\csname res@ours/skim/vs-zs8/H100/acc/pts\endcsname{5.5}
\expandafter\def\csname res@ours/skim/vs-zs8/H100/joint\endcsname{$+5.1^{*}$}
\expandafter\def\csname res@ours/skim/vs-zs8/H100/joint/ci\endcsname{[2.3, 7.9]}
\expandafter\def\csname res@ours/skim/vs-zs8/H100/joint/pts\endcsname{5.1}
\expandafter\def\csname res@ours/skim/vs-zs8/H1000/acc\endcsname{$+5.1^{*}$}
\expandafter\def\csname res@ours/skim/vs-zs8/H1000/acc/ci\endcsname{[2.4, 7.8]}
\expandafter\def\csname res@ours/skim/vs-zs8/H1000/acc/pts\endcsname{5.1}
\expandafter\def\csname res@ours/skim/vs-zs8/H1000/joint\endcsname{$+4.5^{*}$}
\expandafter\def\csname res@ours/skim/vs-zs8/H1000/joint/ci\endcsname{[1.9, 7.1]}
\expandafter\def\csname res@ours/skim/vs-zs8/H1000/joint/pts\endcsname{4.5}
\expandafter\def\csname res@ours/skim/vs-zs8/H300/acc\endcsname{$+5.5^{*}$}
\expandafter\def\csname res@ours/skim/vs-zs8/H300/acc/ci\endcsname{[2.8, 8.3]}
\expandafter\def\csname res@ours/skim/vs-zs8/H300/acc/pts\endcsname{5.5}
\expandafter\def\csname res@ours/skim/vs-zs8/H300/joint\endcsname{$+5.7^{*}$}
\expandafter\def\csname res@ours/skim/vs-zs8/H300/joint/ci\endcsname{[3.1, 8.4]}
\expandafter\def\csname res@ours/skim/vs-zs8/H300/joint/pts\endcsname{5.7}
\expandafter\def\csname res@ours/skim/vs-zs8/H400/acc\endcsname{$+5.4^{*}$}
\expandafter\def\csname res@ours/skim/vs-zs8/H400/acc/ci\endcsname{[2.7, 8.1]}
\expandafter\def\csname res@ours/skim/vs-zs8/H400/acc/pts\endcsname{5.4}
\expandafter\def\csname res@ours/skim/vs-zs8/H400/joint\endcsname{$+5.1^{*}$}
\expandafter\def\csname res@ours/skim/vs-zs8/H400/joint/ci\endcsname{[2.4, 7.7]}
\expandafter\def\csname res@ours/skim/vs-zs8/H400/joint/pts\endcsname{5.1}
\expandafter\def\csname res@public/full_v4/CVBench/N\endcsname{1000}
\expandafter\def\csname res@public/full_v4/CrossVid/N\endcsname{4383}
\expandafter\def\csname res@public/full_v4/MVU-Eval/N\endcsname{1824}
\expandafter\def\csname res@public/full_v4/evi_grpo_v4/CVBench/acc\endcsname{63.5}
\expandafter\def\csname res@public/full_v4/evi_grpo_v4/CrossVid/acc\endcsname{42.2}
\expandafter\def\csname res@public/full_v4/evi_grpo_v4/MVU-Eval/acc\endcsname{54.4}
\expandafter\def\csname res@public/full_v4/qwen32b/CVBench/acc\endcsname{63.3}
\expandafter\def\csname res@public/full_v4/qwen32b/CrossVid/acc\endcsname{43.5}
\expandafter\def\csname res@public/full_v4/qwen32b/MVU-Eval/acc\endcsname{52.8}
\expandafter\def\csname res@public/full_v4/qwen8b/CVBench/acc\endcsname{58.6}
\expandafter\def\csname res@public/full_v4/qwen8b/CrossVid/acc\endcsname{40.0}
\expandafter\def\csname res@public/full_v4/qwen8b/MVU-Eval/acc\endcsname{47.4}
\expandafter\def\csname res@public/full_v4/vs-qwen8b/CVBench/acc\endcsname{+4.9}
\expandafter\def\csname res@public/full_v4/vs-qwen8b/CrossVid/acc\endcsname{+2.2}
\expandafter\def\csname res@public/full_v4/vs-qwen8b/MVU-Eval/acc\endcsname{+7.0}
\expandafter\def\csname res@public/grpo31/CVBench/acc\endcsname{57.8}
\expandafter\def\csname res@public/grpo31/CVBench/looks\endcsname{5.96}
\expandafter\def\csname res@public/grpo31/CrossVid/acc\endcsname{36.5}
\expandafter\def\csname res@public/grpo31/CrossVid/looks\endcsname{5.03}
\expandafter\def\csname res@public/grpo31/MVU-Eval/acc\endcsname{47.6}
\expandafter\def\csname res@public/grpo31/MVU-Eval/looks\endcsname{5.08}
\expandafter\def\csname res@public/grpo31/vs-os8/CVBench/acc\endcsname{$-0.8$}
\expandafter\def\csname res@public/grpo31/vs-os8/CVBench/acc/ci\endcsname{[-3.2, +1.6]}
\expandafter\def\csname res@public/grpo31/vs-os8/CVBench/acc/pts\endcsname{-0.8}
\expandafter\def\csname res@public/grpo31/vs-os8/CrossVid/acc\endcsname{$-3.5^{*}$}
\expandafter\def\csname res@public/grpo31/vs-os8/CrossVid/acc/ci\endcsname{[-4.9, -2.1]}
\expandafter\def\csname res@public/grpo31/vs-os8/CrossVid/acc/pts\endcsname{-3.5}
\expandafter\def\csname res@public/grpo31/vs-os8/MVU-Eval/acc\endcsname{$+0.2$}
\expandafter\def\csname res@public/grpo31/vs-os8/MVU-Eval/acc/ci\endcsname{[-1.8, +2.1]}
\expandafter\def\csname res@public/grpo31/vs-os8/MVU-Eval/acc/pts\endcsname{+0.2}
\expandafter\def\csname res@public/matched_v4/CVBench/N\endcsname{402}
\expandafter\def\csname res@public/matched_v4/CrossVid/N\endcsname{4375}
\expandafter\def\csname res@public/matched_v4/MVU-Eval/N\endcsname{1290}
\expandafter\def\csname res@public/matched_v4/evi_grpo_v4/CVBench/acc\endcsname{51.5}
\expandafter\def\csname res@public/matched_v4/evi_grpo_v4/CrossVid/acc\endcsname{42.1}
\expandafter\def\csname res@public/matched_v4/evi_grpo_v4/MVU-Eval/acc\endcsname{46.1}
\expandafter\def\csname res@public/matched_v4/qwen32b/CVBench/acc\endcsname{53.5}
\expandafter\def\csname res@public/matched_v4/qwen32b/CrossVid/acc\endcsname{43.5}
\expandafter\def\csname res@public/matched_v4/qwen32b/MVU-Eval/acc\endcsname{45.4}
\expandafter\def\csname res@public/matched_v4/qwen8b/CVBench/acc\endcsname{49.5}
\expandafter\def\csname res@public/matched_v4/qwen8b/CrossVid/acc\endcsname{39.9}
\expandafter\def\csname res@public/matched_v4/qwen8b/MVU-Eval/acc\endcsname{40.9}
\expandafter\def\csname res@public/matched_v4/vs-qwen8b/CVBench/acc\endcsname{+2.0}
\expandafter\def\csname res@public/matched_v4/vs-qwen8b/CVBench/ci\endcsname{[-2.7, +6.7]}
\expandafter\def\csname res@public/matched_v4/vs-qwen8b/CrossVid/acc\endcsname{+2.2}
\expandafter\def\csname res@public/matched_v4/vs-qwen8b/CrossVid/ci\endcsname{[+0.6, +3.9]}
\expandafter\def\csname res@public/matched_v4/vs-qwen8b/MVU-Eval/acc\endcsname{+5.2}
\expandafter\def\csname res@public/matched_v4/vs-qwen8b/MVU-Eval/ci\endcsname{[+2.6, +7.8]}
\expandafter\def\csname res@public/os32/CVBench/acc\endcsname{63.3}
\expandafter\def\csname res@public/os32/CVBench/strict\endcsname{29.0}
\expandafter\def\csname res@public/os32/CrossVid/acc\endcsname{43.5}
\expandafter\def\csname res@public/os32/CrossVid/strict\endcsname{18.9}
\expandafter\def\csname res@public/os32/MVU-Eval/acc\endcsname{52.8}
\expandafter\def\csname res@public/os32/MVU-Eval/strict\endcsname{25.3}
\expandafter\def\csname res@public/os8/CVBench/acc\endcsname{58.6}
\expandafter\def\csname res@public/os8/CVBench/strict\endcsname{58.6}
\expandafter\def\csname res@public/os8/CrossVid/acc\endcsname{40.0}
\expandafter\def\csname res@public/os8/CrossVid/strict\endcsname{40.0}
\expandafter\def\csname res@public/os8/MVU-Eval/acc\endcsname{47.4}
\expandafter\def\csname res@public/os8/MVU-Eval/strict\endcsname{47.3}
\expandafter\def\csname res@qwen8b/H100/fits\endcsname{974}
\expandafter\def\csname res@qwen8b/H100/tokens\endcsname{51--93K}
\expandafter\def\csname res@qwen8b/H1000/fits\endcsname{0}
\expandafter\def\csname res@qwen8b/H1000/tokens\endcsname{515--648K}
\expandafter\def\csname res@qwen8b/H300/fits\endcsname{974}
\expandafter\def\csname res@qwen8b/H300/tokens\endcsname{117--251K}
\expandafter\def\csname res@qwen8b/H400/fits\endcsname{688}
\expandafter\def\csname res@qwen8b/H400/tokens\endcsname{174--308K}
\expandafter\def\csname res@sft/b4-lr2.5e-7/H100/acc\endcsname{17.2}
\expandafter\def\csname res@sft/b4-lr2.5e-7/H100/joint\endcsname{16.4}
\expandafter\def\csname res@sft/b4-lr2.5e-7/H100/looks\endcsname{2.05}
\expandafter\def\csname res@sft/b4-lr2.5e-7/H100/recall\endcsname{92.7}
\expandafter\def\csname res@sft/b4-lr2.5e-7/H100/valid\endcsname{94.9}
\expandafter\def\csname res@sft/b4-lr2.5e-7/H300/acc\endcsname{17.9}
\expandafter\def\csname res@sft/b4-lr2.5e-7/H300/joint\endcsname{16.8}
\expandafter\def\csname res@sft/b4-lr2.5e-7/H300/looks\endcsname{2.11}
\expandafter\def\csname res@sft/b4-lr2.5e-7/H300/recall\endcsname{90.1}
\expandafter\def\csname res@sft/b4-lr2.5e-7/H300/valid\endcsname{94.9}
\expandafter\def\csname res@sft/b8-lr2.5e-7/H100/acc\endcsname{18.8}
\expandafter\def\csname res@sft/b8-lr2.5e-7/H100/joint\endcsname{17.7}
\expandafter\def\csname res@sft/b8-lr2.5e-7/H100/looks\endcsname{2.00}
\expandafter\def\csname res@sft/b8-lr2.5e-7/H100/recall\endcsname{92.4}
\expandafter\def\csname res@sft/b8-lr2.5e-7/H100/valid\endcsname{95.0}
\expandafter\def\csname res@sft/b8-lr2.5e-7/H300/acc\endcsname{17.2}
\expandafter\def\csname res@sft/b8-lr2.5e-7/H300/joint\endcsname{15.9}
\expandafter\def\csname res@sft/b8-lr2.5e-7/H300/looks\endcsname{2.09}
\expandafter\def\csname res@sft/b8-lr2.5e-7/H300/recall\endcsname{90.3}
\expandafter\def\csname res@sft/b8-lr2.5e-7/H300/valid\endcsname{94.9}
\expandafter\def\csname res@sft/b8-lr3.5e-7/H100/acc\endcsname{17.9}
\expandafter\def\csname res@sft/b8-lr3.5e-7/H100/joint\endcsname{17.0}
\expandafter\def\csname res@sft/b8-lr3.5e-7/H100/looks\endcsname{2.02}
\expandafter\def\csname res@sft/b8-lr3.5e-7/H100/recall\endcsname{92.3}
\expandafter\def\csname res@sft/b8-lr3.5e-7/H100/valid\endcsname{94.4}
\expandafter\def\csname res@sft/b8-lr3.5e-7/H300/acc\endcsname{19.0}
\expandafter\def\csname res@sft/b8-lr3.5e-7/H300/joint\endcsname{17.8}
\expandafter\def\csname res@sft/b8-lr3.5e-7/H300/looks\endcsname{2.09}
\expandafter\def\csname res@sft/b8-lr3.5e-7/H300/recall\endcsname{90.2}
\expandafter\def\csname res@sft/b8-lr3.5e-7/H300/valid\endcsname{95.4}
\expandafter\def\csname res@sft/b8-lr5e-7/H100/acc\endcsname{17.9}
\expandafter\def\csname res@sft/b8-lr5e-7/H100/joint\endcsname{17.1}
\expandafter\def\csname res@sft/b8-lr5e-7/H100/looks\endcsname{2.05}
\expandafter\def\csname res@sft/b8-lr5e-7/H100/recall\endcsname{92.4}
\expandafter\def\csname res@sft/b8-lr5e-7/H100/valid\endcsname{95.4}
\expandafter\def\csname res@sft/b8-lr5e-7/H300/acc\endcsname{17.4}
\expandafter\def\csname res@sft/b8-lr5e-7/H300/joint\endcsname{16.0}
\expandafter\def\csname res@sft/b8-lr5e-7/H300/looks\endcsname{2.11}
\expandafter\def\csname res@sft/b8-lr5e-7/H300/recall\endcsname{90.0}
\expandafter\def\csname res@sft/b8-lr5e-7/H300/valid\endcsname{95.5}
\expandafter\def\csname res@sft/best\endcsname{batch 8, learning rate $3.5\times10^{-7}$}
\expandafter\def\csname res@sft/delta-full/acc\endcsname{3.2}
\expandafter\def\csname res@sft/delta-full/joint\endcsname{2.7}
\expandafter\def\csname res@sol/H100/L1\endcsname{89.0}
\expandafter\def\csname res@sol/H100/L2\endcsname{78.9}
\expandafter\def\csname res@sol/H100/L3\endcsname{78.9}
\expandafter\def\csname res@sol/H100/L4\endcsname{84.5}
\expandafter\def\csname res@sol/H100/acc\endcsname{82.9}
\expandafter\def\csname res@sol/H100/correct\endcsname{237}
\expandafter\def\csname res@sol/H100/joint\endcsname{63.1}
\expandafter\def\csname res@sol/H100/prec\endcsname{100.0}
\expandafter\def\csname res@sol/H100/recall\endcsname{76.3}
\expandafter\def\csname res@sol/H1000/L1\endcsname{89.0}
\expandafter\def\csname res@sol/H1000/L2\endcsname{73.2}
\expandafter\def\csname res@sol/H1000/L3\endcsname{77.5}
\expandafter\def\csname res@sol/H1000/L4\endcsname{84.5}
\expandafter\def\csname res@sol/H1000/acc\endcsname{81.1}
\expandafter\def\csname res@sol/H1000/correct\endcsname{232}
\expandafter\def\csname res@sol/H1000/joint\endcsname{62.0}
\expandafter\def\csname res@sol/H1000/prec\endcsname{100.0}
\expandafter\def\csname res@sol/H1000/recall\endcsname{75.8}
\expandafter\def\csname res@sol/H300/L1\endcsname{86.3}
\expandafter\def\csname res@sol/H300/L2\endcsname{77.5}
\expandafter\def\csname res@sol/H300/L3\endcsname{77.5}
\expandafter\def\csname res@sol/H300/L4\endcsname{88.7}
\expandafter\def\csname res@sol/H300/acc\endcsname{82.5}
\expandafter\def\csname res@sol/H300/correct\endcsname{236}
\expandafter\def\csname res@sol/H300/joint\endcsname{63.5}
\expandafter\def\csname res@sol/H300/prec\endcsname{100.0}
\expandafter\def\csname res@sol/H300/recall\endcsname{77.0}
\expandafter\def\csname res@sol/H400/L1\endcsname{89.0}
\expandafter\def\csname res@sol/H400/L2\endcsname{78.9}
\expandafter\def\csname res@sol/H400/L3\endcsname{78.9}
\expandafter\def\csname res@sol/H400/L4\endcsname{80.3}
\expandafter\def\csname res@sol/H400/acc\endcsname{81.8}
\expandafter\def\csname res@sol/H400/correct\endcsname{234}
\expandafter\def\csname res@sol/H400/joint\endcsname{65.6}
\expandafter\def\csname res@sol/H400/prec\endcsname{100.0}
\expandafter\def\csname res@sol/H400/recall\endcsname{78.0}
\expandafter\def\csname res@sol/delta/acc\endcsname{$-1.7$}
\expandafter\def\csname res@sol/delta/acc/ci\endcsname{[-5.2, +2.1]}
\expandafter\def\csname res@sol/delta/joint\endcsname{$-1.1$}
\expandafter\def\csname res@sol/delta/joint/ci\endcsname{[-4.3, +2.0]}
\expandafter\def\csname res@sol/delta/recall\endcsname{$-0.5$}
\expandafter\def\csname res@sol/delta/recall/ci\endcsname{[-2.6, +1.5]}
\expandafter\def\csname res@terra/H100/L1\endcsname{86.3}
\expandafter\def\csname res@terra/H100/L2\endcsname{70.4}
\expandafter\def\csname res@terra/H100/L3\endcsname{67.6}
\expandafter\def\csname res@terra/H100/L4\endcsname{67.6}
\expandafter\def\csname res@terra/H100/acc\endcsname{73.1}
\expandafter\def\csname res@terra/H100/joint\endcsname{54.1}
\expandafter\def\csname res@terra/H100/mstream\endcsname{71.4}
\expandafter\def\csname res@terra/H100/mvideo\endcsname{66.7}
\expandafter\def\csname res@terra/H100/neg\endcsname{78.9}
\expandafter\def\csname res@terra/H100/nonrgb\endcsname{73.5}
\expandafter\def\csname res@terra/H100/prec\endcsname{99.7}
\expandafter\def\csname res@terra/H100/recall\endcsname{72.0}
\expandafter\def\csname res@terra/H100/valid\endcsname{283}
\expandafter\def\csname res@terra/H1000/L1\endcsname{82.2}
\expandafter\def\csname res@terra/H1000/L2\endcsname{57.7}
\expandafter\def\csname res@terra/H1000/L3\endcsname{64.8}
\expandafter\def\csname res@terra/H1000/L4\endcsname{64.8}
\expandafter\def\csname res@terra/H1000/acc\endcsname{67.5}
\expandafter\def\csname res@terra/H1000/joint\endcsname{47.0}
\expandafter\def\csname res@terra/H1000/mstream\endcsname{60.7}
\expandafter\def\csname res@terra/H1000/mvideo\endcsname{63.3}
\expandafter\def\csname res@terra/H1000/neg\endcsname{65.8}
\expandafter\def\csname res@terra/H1000/nonrgb\endcsname{62.2}
\expandafter\def\csname res@terra/H1000/prec\endcsname{99.3}
\expandafter\def\csname res@terra/H1000/recall\endcsname{69.1}
\expandafter\def\csname res@terra/H1000/valid\endcsname{283}
\expandafter\def\csname res@terra/H300/L1\endcsname{87.7}
\expandafter\def\csname res@terra/H300/L2\endcsname{70.4}
\expandafter\def\csname res@terra/H300/L3\endcsname{69.0}
\expandafter\def\csname res@terra/H300/L4\endcsname{66.2}
\expandafter\def\csname res@terra/H300/acc\endcsname{73.4}
\expandafter\def\csname res@terra/H300/correct\endcsname{210}
\expandafter\def\csname res@terra/H300/incomplete\endcsname{88}
\expandafter\def\csname res@terra/H300/joint\endcsname{52.6}
\expandafter\def\csname res@terra/H300/mstream\endcsname{72.3}
\expandafter\def\csname res@terra/H300/mvideo\endcsname{71.7}
\expandafter\def\csname res@terra/H300/neg\endcsname{76.3}
\expandafter\def\csname res@terra/H300/nonrgb\endcsname{75.5}
\expandafter\def\csname res@terra/H300/prec\endcsname{99.0}
\expandafter\def\csname res@terra/H300/recall\endcsname{69.5}
\expandafter\def\csname res@terra/H300/valid\endcsname{284}
\expandafter\def\csname res@terra/H400/L1\endcsname{87.7}
\expandafter\def\csname res@terra/H400/L2\endcsname{70.4}
\expandafter\def\csname res@terra/H400/L3\endcsname{64.8}
\expandafter\def\csname res@terra/H400/L4\endcsname{56.3}
\expandafter\def\csname res@terra/H400/acc\endcsname{69.9}
\expandafter\def\csname res@terra/H400/joint\endcsname{52.7}
\expandafter\def\csname res@terra/H400/mstream\endcsname{67.0}
\expandafter\def\csname res@terra/H400/mvideo\endcsname{66.7}
\expandafter\def\csname res@terra/H400/neg\endcsname{71.1}
\expandafter\def\csname res@terra/H400/nonrgb\endcsname{68.4}
\expandafter\def\csname res@terra/H400/prec\endcsname{100.0}
\expandafter\def\csname res@terra/H400/recall\endcsname{71.5}
\expandafter\def\csname res@terra/H400/valid\endcsname{284}
\expandafter\def\csname res@terra/delta/acc\endcsname{$-5.6^{*}$}
\expandafter\def\csname res@terra/delta/joint\endcsname{$-7.1^{*}$}
\expandafter\def\csname res@terra/delta/recall\endcsname{$-2.9^{*}$}
\expandafter\def\csname res@terra974/H100/N\endcsname{974}
\expandafter\def\csname res@terra974/H100/acc\endcsname{74.7}
\expandafter\def\csname res@terra974/H100/joint\endcsname{52.2}
\expandafter\def\csname res@terra974/H100/prec\endcsname{99.6}
\expandafter\def\csname res@terra974/H100/recall\endcsname{68.3}
\expandafter\def\csname res@terra974/H1000/N\endcsname{974}
\expandafter\def\csname res@terra974/H1000/acc\endcsname{68.0}
\expandafter\def\csname res@terra974/H1000/joint\endcsname{45.5}
\expandafter\def\csname res@terra974/H1000/prec\endcsname{99.5}
\expandafter\def\csname res@terra974/H1000/recall\endcsname{65.2}
\expandafter\def\csname res@terra974/H300/N\endcsname{974}
\expandafter\def\csname res@terra974/H300/acc\endcsname{71.7}
\expandafter\def\csname res@terra974/H300/joint\endcsname{49.9}
\expandafter\def\csname res@terra974/H300/prec\endcsname{99.5}
\expandafter\def\csname res@terra974/H300/recall\endcsname{67.4}
\expandafter\def\csname res@terra974/H400/N\endcsname{974}
\expandafter\def\csname res@terra974/H400/acc\endcsname{70.8}
\expandafter\def\csname res@terra974/H400/joint\endcsname{49.4}
\expandafter\def\csname res@terra974/H400/prec\endcsname{99.5}
\expandafter\def\csname res@terra974/H400/recall\endcsname{67.5}
\expandafter\def\csname res@terra974/delta/acc\endcsname{$-6.8^{*}$}
\expandafter\def\csname res@terra974/delta/acc/ci\endcsname{[-9.5, -4.0]}
\expandafter\def\csname res@terra974/delta/acc/pts\endcsname{-6.8}
\expandafter\def\csname res@terra974/delta/joint\endcsname{$-6.7^{*}$}
\expandafter\def\csname res@terra974/delta/joint/ci\endcsname{[-8.7, -4.6]}
\expandafter\def\csname res@terra974/delta/joint/pts\endcsname{-6.7}
\expandafter\def\csname res@terra974/delta/recall\endcsname{$-3.1^{*}$}
\expandafter\def\csname res@terra974/delta/recall/ci\endcsname{[-4.5, -1.8]}
\expandafter\def\csname res@terra974/delta/recall/pts\endcsname{-3.1}
\expandafter\def\csname res@zs/qwen3vl32b/H100/acc\endcsname{33.9}
\expandafter\def\csname res@zs/qwen3vl32b/H100/frames\endcsname{6.4}
\expandafter\def\csname res@zs/qwen3vl32b/H100/invalid\endcsname{20}
\expandafter\def\csname res@zs/qwen3vl32b/H100/joint\endcsname{32.1}
\expandafter\def\csname res@zs/qwen3vl32b/H100/lookframes\endcsname{5.9}
\expandafter\def\csname res@zs/qwen3vl32b/H100/looks\endcsname{1.96}
\expandafter\def\csname res@zs/qwen3vl32b/H100/recall\endcsname{90.5}
\expandafter\def\csname res@zs/qwen3vl32b/H100/valid\endcsname{97.9}
\expandafter\def\csname res@zs/qwen3vl32b/H1000/acc\endcsname{33.2}
\expandafter\def\csname res@zs/qwen3vl32b/H1000/frames\endcsname{6.5}
\expandafter\def\csname res@zs/qwen3vl32b/H1000/invalid\endcsname{55}
\expandafter\def\csname res@zs/qwen3vl32b/H1000/joint\endcsname{31.0}
\expandafter\def\csname res@zs/qwen3vl32b/H1000/lookframes\endcsname{5.8}
\expandafter\def\csname res@zs/qwen3vl32b/H1000/looks\endcsname{1.84}
\expandafter\def\csname res@zs/qwen3vl32b/H1000/recall\endcsname{87.4}
\expandafter\def\csname res@zs/qwen3vl32b/H1000/valid\endcsname{94.4}
\expandafter\def\csname res@zs/qwen3vl32b/H300/acc\endcsname{33.9}
\expandafter\def\csname res@zs/qwen3vl32b/H300/frames\endcsname{6.3}
\expandafter\def\csname res@zs/qwen3vl32b/H300/invalid\endcsname{19}
\expandafter\def\csname res@zs/qwen3vl32b/H300/joint\endcsname{32.1}
\expandafter\def\csname res@zs/qwen3vl32b/H300/lookframes\endcsname{5.7}
\expandafter\def\csname res@zs/qwen3vl32b/H300/looks\endcsname{1.92}
\expandafter\def\csname res@zs/qwen3vl32b/H300/recall\endcsname{90.2}
\expandafter\def\csname res@zs/qwen3vl32b/H300/valid\endcsname{98.0}
\expandafter\def\csname res@zs/qwen3vl32b/H400/acc\endcsname{35.5}
\expandafter\def\csname res@zs/qwen3vl32b/H400/frames\endcsname{6.2}
\expandafter\def\csname res@zs/qwen3vl32b/H400/invalid\endcsname{14}
\expandafter\def\csname res@zs/qwen3vl32b/H400/joint\endcsname{33.4}
\expandafter\def\csname res@zs/qwen3vl32b/H400/lookframes\endcsname{5.7}
\expandafter\def\csname res@zs/qwen3vl32b/H400/looks\endcsname{1.90}
\expandafter\def\csname res@zs/qwen3vl32b/H400/recall\endcsname{90.5}
\expandafter\def\csname res@zs/qwen3vl32b/H400/valid\endcsname{98.6}
\expandafter\def\csname res@zs/qwen3vl32b/vs-oneshot/H300/acc\endcsname{$+18.3^{*}$}
\expandafter\def\csname res@zs/qwen3vl32b/vs-oneshot/H300/acc/ci\endcsname{[15.2, 21.4]}
\expandafter\def\csname res@zs/qwen3vl32b/vs-oneshot/H300/acc/pts\endcsname{18.3}
\expandafter\def\csname res@zs/qwen3vl32b/vs-oneshot/H300/joint\endcsname{$+23.3^{*}$}
\expandafter\def\csname res@zs/qwen3vl32b/vs-oneshot/H300/joint/ci\endcsname{[20.5, 26.2]}
\expandafter\def\csname res@zs/qwen3vl32b/vs-oneshot/H300/joint/pts\endcsname{23.3}
\expandafter\def\csname res@zs/qwen3vl8b/H100/acc\endcsname{17.0}
\expandafter\def\csname res@zs/qwen3vl8b/H100/frames\endcsname{6.6}
\expandafter\def\csname res@zs/qwen3vl8b/H100/invalid\endcsname{26}
\expandafter\def\csname res@zs/qwen3vl8b/H100/joint\endcsname{16.6}
\expandafter\def\csname res@zs/qwen3vl8b/H100/lookframes\endcsname{6.1}
\expandafter\def\csname res@zs/qwen3vl8b/H100/looks\endcsname{2.12}
\expandafter\def\csname res@zs/qwen3vl8b/H100/recall\endcsname{90.2}
\expandafter\def\csname res@zs/qwen3vl8b/H100/valid\endcsname{97.3}
\expandafter\def\csname res@zs/qwen3vl8b/H1000/acc\endcsname{15.5}
\expandafter\def\csname res@zs/qwen3vl8b/H1000/frames\endcsname{7.0}
\expandafter\def\csname res@zs/qwen3vl8b/H1000/invalid\endcsname{43}
\expandafter\def\csname res@zs/qwen3vl8b/H1000/joint\endcsname{14.7}
\expandafter\def\csname res@zs/qwen3vl8b/H1000/lookframes\endcsname{6.5}
\expandafter\def\csname res@zs/qwen3vl8b/H1000/looks\endcsname{2.06}
\expandafter\def\csname res@zs/qwen3vl8b/H1000/recall\endcsname{87.5}
\expandafter\def\csname res@zs/qwen3vl8b/H1000/valid\endcsname{95.6}
\expandafter\def\csname res@zs/qwen3vl8b/H300/acc\endcsname{15.6}
\expandafter\def\csname res@zs/qwen3vl8b/H300/frames\endcsname{6.6}
\expandafter\def\csname res@zs/qwen3vl8b/H300/invalid\endcsname{40}
\expandafter\def\csname res@zs/qwen3vl8b/H300/joint\endcsname{9.8}
\expandafter\def\csname res@zs/qwen3vl8b/H300/lookframes\endcsname{6.1}
\expandafter\def\csname res@zs/qwen3vl8b/H300/looks\endcsname{2.14}
\expandafter\def\csname res@zs/qwen3vl8b/H300/recall\endcsname{60.4}
\expandafter\def\csname res@zs/qwen3vl8b/H300/valid\endcsname{95.9}
\expandafter\def\csname res@zs/qwen3vl8b/H400/acc\endcsname{14.9}
\expandafter\def\csname res@zs/qwen3vl8b/H400/frames\endcsname{6.6}
\expandafter\def\csname res@zs/qwen3vl8b/H400/invalid\endcsname{40}
\expandafter\def\csname res@zs/qwen3vl8b/H400/joint\endcsname{14.4}
\expandafter\def\csname res@zs/qwen3vl8b/H400/lookframes\endcsname{6.1}
\expandafter\def\csname res@zs/qwen3vl8b/H400/looks\endcsname{2.15}
\expandafter\def\csname res@zs/qwen3vl8b/H400/recall\endcsname{89.5}
\expandafter\def\csname res@zs/qwen3vl8b/H400/valid\endcsname{95.9}
\expandafter\def\csname res@zs/qwen3vl8b/vs-oneshot/H300/acc\endcsname{$+4.4^{*}$}
\expandafter\def\csname res@zs/qwen3vl8b/vs-oneshot/H300/acc/ci\endcsname{[2.0, 6.9]}
\expandafter\def\csname res@zs/qwen3vl8b/vs-oneshot/H300/acc/pts\endcsname{4.4}
\expandafter\def\csname res@zs/qwen3vl8b/vs-oneshot/H300/joint\endcsname{$+12.4^{*}$}
\expandafter\def\csname res@zs/qwen3vl8b/vs-oneshot/H300/joint/ci\endcsname{[10.3, 14.5]}
\expandafter\def\csname res@zs/qwen3vl8b/vs-oneshot/H300/joint/pts\endcsname{12.4}
\expandafter\def\csname st@claude\endcsname{All four haystack sizes complete,974 questions each; failed requests0/2/13/3}
\expandafter\def\csname st@gemini\endcsname{200 questions per setting; low-resolution auxiliary diagnostic; gateway caveats retained}
\expandafter\def\csname st@gemma4\endcsname{H100 failed; H300 dropped; H400 dropped; H1000 dropped}
\expandafter\def\csname st@gpt56\endcsname{286-question subset; full run stopped at 2{,}293 of 7{,}792 requests}
\expandafter\def\csname st@internvl35\endcsname{H100 done; H300 failed; H400 failed; H1000 failed}
\expandafter\def\csname st@longvideoagent\endcsname{H100 failed; H300 dropped; H400 dropped; H1000 dropped}
\expandafter\def\csname st@longvt\endcsname{all four accuracy cells complete; H400 evidence unavailable}
\expandafter\def\csname st@omniagent\endcsname{all four conditions complete}
\expandafter\def\csname st@ours-grpo150\endcsname{H300 complete; intermediate checkpoint after 150 updates}
\expandafter\def\csname st@ours-post\endcsname{GRPO417 and RFT518 complete; both 4/6/8 and 8/12/16 evaluated}
\expandafter\def\csname st@paravt\endcsname{H100/H300/H400/H1000 complete}
\expandafter\def\csname st@pyvision\endcsname{H100 queued; H300 dropped; H400 dropped; H1000 dropped}
\expandafter\def\csname st@qwen25vl72b\endcsname{H100 dropped; H300 dropped; H400 dropped; H1000 dropped}
\expandafter\def\csname st@qwen38\endcsname{H100 done; H300 failed; H400 failed; H1000 dropped}
\expandafter\def\csname st@qwen3vl32b\endcsname{all four one-shot conditions complete; H1000 YaRN x2}
\expandafter\def\csname st@qwen3vl32b-loop\endcsname{H100/H300/H400/H1000 complete; no adapter, skim verified}
\expandafter\def\csname st@qwen3vl8b\endcsname{H100/H300/H400 complete; H1000 complete with YaRN x2}
\expandafter\def\csname st@qwen3vl8b-loop\endcsname{H100/H300/H400/H1000 complete; no adapter, skim verified}
\expandafter\def\csname st@sage\endcsname{H100 dropped; H300 dropped; H400 dropped; H1000 dropped}
\expandafter\def\csname st@videochat\endcsname{all four accuracy cells complete; evidence unavailable}
\expandafter\def\csname st@videomind\endcsname{H100 queued; H300 at 598/974; H400 at 609/974; H1000 dropped}
\expandafter\def\csname st@videor2\endcsname{H100 done; H300 dropped; H400 done; H1000 queued}
\expandafter\def\csname st@videozoomer\endcsname{all four conditions complete}
\expandafter\def\csname res@public/aligned/evi_grpo_v4/CVBench/OA\endcsname{61.3}
\expandafter\def\csname res@public/aligned/evi_grpo_v4/CVBench/EA\endcsname{64.6}
\expandafter\def\csname res@public/aligned/evi_grpo_v4/CVBench/CR\endcsname{63.9}
\expandafter\def\csname res@public/aligned/qwen8b/CVBench/OA\endcsname{57.7}
\expandafter\def\csname res@public/aligned/qwen8b/CVBench/EA\endcsname{61.9}
\expandafter\def\csname res@public/aligned/qwen8b/CVBench/CR\endcsname{56.0}
\expandafter\def\csname res@public/aligned/qwen32b/CVBench/OA\endcsname{63.7}
\expandafter\def\csname res@public/aligned/qwen32b/CVBench/EA\endcsname{66.2}
\expandafter\def\csname res@public/aligned/qwen32b/CVBench/CR\endcsname{60.2}
\expandafter\def\csname res@public/aligned/evi_grpo_v4/MVU-Eval/Overall\endcsname{54.4}
\expandafter\def\csname res@public/aligned/qwen8b/MVU-Eval/Overall\endcsname{47.4}
\expandafter\def\csname res@public/aligned/qwen32b/MVU-Eval/Overall\endcsname{52.8}
\expandafter\def\csname res@public/aligned/evi_grpo_v4/CrossVid/NC\endcsname{43.5}
\expandafter\def\csname res@public/aligned/evi_grpo_v4/CrossVid/CC\endcsname{49.5}
\expandafter\def\csname res@public/aligned/evi_grpo_v4/CrossVid/PEA\endcsname{38.2}
\expandafter\def\csname res@public/aligned/evi_grpo_v4/CrossVid/PI\endcsname{74.9}
\expandafter\def\csname res@public/aligned/evi_grpo_v4/CrossVid/MSR\endcsname{27.6}
\expandafter\def\csname res@public/aligned/evi_grpo_v4/CrossVid/MOC\endcsname{36.4}
\expandafter\def\csname res@public/aligned/evi_grpo_v4/CrossVid/MCmean\endcsname{45.0}
\expandafter\def\csname res@public/aligned/qwen8b/CrossVid/NC\endcsname{41.0}
\expandafter\def\csname res@public/aligned/qwen8b/CrossVid/CC\endcsname{50.9}
\expandafter\def\csname res@public/aligned/qwen8b/CrossVid/PEA\endcsname{34.1}
\expandafter\def\csname res@public/aligned/qwen8b/CrossVid/PI\endcsname{62.5}
\expandafter\def\csname res@public/aligned/qwen8b/CrossVid/MSR\endcsname{25.1}
\expandafter\def\csname res@public/aligned/qwen8b/CrossVid/MOC\endcsname{38.0}
\expandafter\def\csname res@public/aligned/qwen8b/CrossVid/MCmean\endcsname{41.9}
\expandafter\def\csname res@public/aligned/qwen32b/CrossVid/NC\endcsname{47.7}
\expandafter\def\csname res@public/aligned/qwen32b/CrossVid/CC\endcsname{58.1}
\expandafter\def\csname res@public/aligned/qwen32b/CrossVid/PEA\endcsname{31.4}
\expandafter\def\csname res@public/aligned/qwen32b/CrossVid/PI\endcsname{74.1}
\expandafter\def\csname res@public/aligned/qwen32b/CrossVid/MSR\endcsname{25.3}
\expandafter\def\csname res@public/aligned/qwen32b/CrossVid/MOC\endcsname{39.6}
\expandafter\def\csname res@public/aligned/qwen32b/CrossVid/MCmean\endcsname{46.0}
\expandafter\def\csname res@public/aligned/published/gpt4o/CrossVid/MCmean\endcsname{41.1}
\expandafter\def\csname res@public/aligned/published/gemini25/CrossVid/MCmean\endcsname{49.7}
\expandafter\def\csname res@public/aligned/published/qwen25_7b/CrossVid/MCmean\endcsname{24.9}
\expandafter\def\csname res@public/aligned/published/qwen25_72b/CrossVid/MCmean\endcsname{39.9}
\expandafter\def\csname res@public/aligned/published/videollama3/CrossVid/MCmean\endcsname{19.9}
\expandafter\def\csname res@public/aligned/published/doubao15/CrossVid/MCmean\endcsname{50.1}
\expandafter\def\csname res@ours/rft16/vs-qwen8b/H100/joint/pts\endcsname{+19.4}
\expandafter\def\csname res@ours/rft16/H100/negative_rate\endcsname{38.1}
\expandafter\def\csname res@ours/rft16/vs-qwen8b/H300/joint/pts\endcsname{+19.9}
\expandafter\def\csname res@ours/rft16/H300/negative_rate\endcsname{44.4}
\expandafter\def\csname res@ours/rft16/vs-qwen8b/H400/joint/pts\endcsname{+20.4}
\expandafter\def\csname res@ours/rft16/H400/negative_rate\endcsname{44.4}
\expandafter\def\csname res@ours/rft16/vs-qwen8b/H1000/joint/pts\endcsname{+20.2}
\expandafter\def\csname res@ours/rft16/H1000/negative_rate\endcsname{54.0}
\expandafter\def\csname res@ours/rft16/vs-qwen8b/mean/joint/pts\endcsname{19.9}
\expandafter\def\csname res@ours/rft16/vs-qwen8b/mean4/joint/pts\endcsname{20.0}
\expandafter\def\csname res@ours/rft16/vs-paravt/H300/joint/pts\endcsname{+17.3}
\expandafter\def\csname res@ours/rft16/vs-paravt/H300/joint/ci\endcsname{[+14.7, +19.9]}

\expandafter\def\csname res@public/strict_v4/CVBench/N\endcsname{148}
\expandafter\def\csname res@public/strict_v4/CrossVid/N\endcsname{4225}
\expandafter\def\csname res@public/strict_v4/MVU-Eval/N\endcsname{538}
\expandafter\def\csname res@public/strict_v4/evi_grpo_v4/CVBench/CR\endcsname{47.1}
\expandafter\def\csname res@public/strict_v4/evi_grpo_v4/CVBench/EA\endcsname{50.0}
\expandafter\def\csname res@public/strict_v4/evi_grpo_v4/CVBench/OA\endcsname{59.5}
\expandafter\def\csname res@public/strict_v4/evi_grpo_v4/CVBench/acc\endcsname{51.4}
\expandafter\def\csname res@public/strict_v4/evi_grpo_v4/CrossVid/MCmean\endcsname{44.8}
\expandafter\def\csname res@public/strict_v4/evi_grpo_v4/CrossVid/acc\endcsname{42.2}
\expandafter\def\csname res@public/strict_v4/evi_grpo_v4/MVU-Eval/acc\endcsname{56.9}
\expandafter\def\csname res@public/strict_v4/qwen8b/CVBench/CR\endcsname{37.3}
\expandafter\def\csname res@public/strict_v4/qwen8b/CVBench/EA\endcsname{55.0}
\expandafter\def\csname res@public/strict_v4/qwen8b/CVBench/OA\endcsname{54.1}
\expandafter\def\csname res@public/strict_v4/qwen8b/CVBench/acc\endcsname{48.6}
\expandafter\def\csname res@public/strict_v4/qwen8b/CrossVid/MCmean\endcsname{41.8}
\expandafter\def\csname res@public/strict_v4/qwen8b/CrossVid/acc\endcsname{40.0}
\expandafter\def\csname res@public/strict_v4/qwen8b/MVU-Eval/acc\endcsname{48.3}
\expandafter\def\csname res@public/strict_v4/vs-qwen8b/CVBench/acc\endcsname{+2.7}
\expandafter\def\csname res@public/strict_v4/vs-qwen8b/CVBench/ci\endcsname{[-4.7, +10.8]}
\expandafter\def\csname res@public/strict_v4/vs-qwen8b/CrossVid/acc\endcsname{+2.2}
\expandafter\def\csname res@public/strict_v4/vs-qwen8b/CrossVid/ci\endcsname{[+0.5, +3.9]}
\expandafter\def\csname res@public/strict_v4/vs-qwen8b/MVU-Eval/acc\endcsname{+8.6}
\expandafter\def\csname res@public/strict_v4/vs-qwen8b/MVU-Eval/ci\endcsname{[+4.6, +12.5]}
\expandafter\def\csname res@claude974/H1000/acc\endcsname{60.0}
\expandafter\def\csname res@claude974/H1000/recall\endcsname{29.1}
\expandafter\def\csname res@claude974/H1000/prec\endcsname{50.8}
\expandafter\def\csname res@claude974/H1000/joint\endcsname{22.1}
\expandafter\def\csname res@claude974/H1000/N\endcsname{974}
\expandafter\def\csname res@claude974/H1000/invalid\endcsname{166}
\expandafter\def\csname res@claude974/H1000/failures\endcsname{3}
\expandafter\def\csname res@claude974/H1000/negative_N\endcsname{134}
\expandafter\def\csname res@claude974/H1000/negative_joint\endcsname{22.5}
\expandafter\def\csname res@luna974/H100/L2\endcsname{54.4}
\expandafter\def\csname res@luna974/H100/L3/off1\endcsname{73.5}
\expandafter\def\csname res@luna974/H1000/L2\endcsname{40.2}
\expandafter\def\csname res@luna974/H1000/L3/off1\endcsname{62.6}
\expandafter\def\csname res@luna974/H1000/L4/code_err\endcsname{104}
\expandafter\def\csname res@luna974/H1000/L4/code_err_letters_ok\endcsname{55}
\expandafter\def\csname res@luna974/H1000/L4/err\endcsname{143}
\expandafter\def\csname res@luna974/H1000/acc_given_complete\endcsname{62.6}
\expandafter\def\csname res@luna974/H1000/complete_wrong\endcsname{18.6}
\expandafter\def\csname res@luna974/drop/L2\endcsname{14.2}
\expandafter\def\csname res@luna974/drop/nonrgb\endcsname{8.8}
\expandafter\def\csname res@lv/32b/mlvu/all\endcsname{78.0}
\expandafter\def\csname res@lv/32b/mlvu/mavg\endcsname{76.7}
\expandafter\def\csname res@lv/32b/vmme/all\endcsname{72.4}
\expandafter\def\csname res@lv/32b/vmme/long\endcsname{60.6}
\expandafter\def\csname res@lv/32b/vmme/medium\endcsname{75.2}
\expandafter\def\csname res@lv/32b/vmme/short\endcsname{81.3}
\expandafter\def\csname res@ours/sftv5/delta/mstream_1video/ci\endcsname{[-2.2, 7.8]}
\expandafter\def\csname res@ours/sftv5/delta/mstream_1video/pts\endcsname{+2.8}
\expandafter\def\csname res@sol974/negative_joint/max\endcsname{78.7}
\expandafter\def\csname res@sol974/negative_joint/min\endcsname{72.6}
\expandafter\def\csname res@terra974/H100/L2\endcsname{71.5}
\expandafter\def\csname res@terra974/H100/L3/off1\endcsname{80.0}
\expandafter\def\csname res@terra974/H100/mstream_1video\endcsname{69.8}
\expandafter\def\csname res@terra974/H1000/L2\endcsname{60.3}
\expandafter\def\csname res@terra974/H1000/L3/off1\endcsname{85.2}
\expandafter\def\csname res@terra974/H1000/L4/code_err\endcsname{62}
\expandafter\def\csname res@terra974/H1000/L4/code_err_letters_ok\endcsname{32}
\expandafter\def\csname res@terra974/H1000/L4/err\endcsname{92}
\expandafter\def\csname res@terra974/H1000/acc_given_complete\endcsname{72.4}
\expandafter\def\csname res@terra974/H1000/complete_wrong\endcsname{13.3}
\expandafter\def\csname res@terra974/H1000/mstream_1video\endcsname{59.8}
\expandafter\def\csname res@terra974/drop/L2\endcsname{11.3}
\expandafter\def\csname res@terra974/drop/mstream_1video\endcsname{10.1}
\expandafter\def\csname res@terra974/drop/nonrgb\endcsname{8.2}
\expandafter\def\csname res@terra974/drop/rgb\endcsname{6.0}
\expandafter\def\csname res@terra974/drop/sstream\endcsname{5.2}
\expandafter\def\csname res@lv/27b/vmme/short\endcsname{83.8}
\expandafter\def\csname res@lv/27b/vmme/medium\endcsname{76.9}
\expandafter\def\csname res@lv/27b/vmme/long\endcsname{64.3}
\expandafter\def\csname res@lv/27b/vmme/all\endcsname{75.0}
\expandafter\def\csname res@lv/27b/mlvu/mavg\endcsname{81.4}
\expandafter\def\csname res@lv/27b/mlvu/all\endcsname{82.1}
\expandafter\def\csname res@terra974/H300/full_share\endcsname{52.4}
\expandafter\def\csname res@luna974/H300/full_share\endcsname{50.1}
\expandafter\def\csname res@terra974/H1000/acc_given_partial\endcsname{63.8}
\expandafter\def\csname res@luna974/H1000/acc_given_partial\endcsname{43.1}
\expandafter\def\csname res@terra974/H1000/correct_partial_of_correct\endcsname{48.5}
\expandafter\def\csname res@luna974/H1000/correct_partial_of_correct\endcsname{41.1}
\expandafter\def\csname res@terra974/H1000/full_share\endcsname{48.4}
\expandafter\def\csname res@luna974/H1000/full_share\endcsname{49.7}
\expandafter\def\csname res@terra974/H1000/L4/wrongseg_pct\endcsname{20.0}
\expandafter\def\csname res@luna974/H1000/L4/wrongseg_pct\endcsname{35.2}
\expandafter\def\csname res@terra974/H1000/L4/rightseg_pct\endcsname{10.7}
\expandafter\def\csname res@luna974/H1000/L4/rightseg_pct\endcsname{14.1}
\expandafter\def\csname res@terra974/H1000/L4/wrongseg_of_err\endcsname{58.7}
\expandafter\def\csname res@luna974/H1000/L4/wrongseg_of_err\endcsname{66.4}
\expandafter\def\csname res@terra974/H1000/L4/wrongseg_letters_ok_pct\endcsname{11.9}
\expandafter\def\csname res@luna974/H1000/L4/wrongseg_letters_ok_pct\endcsname{20.4}

\def\confName{CVPR}
\def\confYear{2027}
\title{Look Before You Answer: Active Evidence Seeking\\for Multi-Video, Multi-Stream Reasoning}
\author{Anonymous CVPR submission}  %

\usepackage[colorinlistoftodos]{todonotes}

\author{%
Yuanhao Zou$^{2,}$\thanks{This work was carried out during the internship of Yuanhao Zou, Chaoyi Zhou and Sihan Lyu at United Imaging Intelligence, Boston, MA, USA.}\quad
Benjamin Planche$^{1,}$\thanks{Corresponding author.}\quad
Zhongpai Gao$^{1}$\quad Chaoyi Zhou$^{3,}$\footnotemark[1]\quad Sihan Lyu$^{4,}$\footnotemark[1]\\
Anwesa Choudhuri$^{1}$\quad Meng Zheng$^{1}$\quad Terrence Chen$^{1}$\quad Chen Chen$^{2}$\quad Ziyan Wu$^{1}$\\[0.2em]
{\small $^{1}$United Imaging Intelligence, Boston, MA, USA\quad $^{2}$University of Central Florida, Orlando, FL, USA}\\
{\small $^{3}$Clemson University, Clemson, SC, USA\quad $^{4}$Duke University, Durham, NC, USA}
}
\hypersetup{pdfsubject={ISC License Copyright (c) 2026 Lucide Icons and Contributors Permission to use, copy, modify, and/or distribute this software for any purpose with or without fee is hereby granted, provided that the above copyright notice and this permission notice appear in all copies. THE SOFTWARE IS PROVIDED "AS IS" AND THE AUTHOR DISCLAIMS ALL WARRANTIES WITH REGARD TO THIS SOFTWARE INCLUDING ALL IMPLIED WARRANTIES OF MERCHANTABILITY AND FITNESS. IN NO EVENT SHALL THE AUTHOR BE LIABLE FOR ANY SPECIAL, DIRECT, INDIRECT, OR CONSEQUENTIAL DAMAGES OR ANY DAMAGES WHATSOEVER RESULTING FROM LOSS OF USE, DATA OR PROFITS, WHETHER IN AN ACTION OF CONTRACT, NEGLIGENCE OR OTHER TORTIOUS ACTION, ARISING OUT OF OR IN CONNECTION WITH THE USE OR PERFORMANCE OF THIS SOFTWARE. --- The following Lucide icons are derived from the Feather project: airplay, alert-circle, alert-octagon, alert-triangle, aperture, arrow-down-circle, arrow-down-left, arrow-down-right, arrow-down, arrow-left-circle, arrow-left, arrow-right-circle, arrow-right, arrow-up-circle, arrow-up-left, arrow-up-right, arrow-up, at-sign, calendar, cast, check, chevron-down, chevron-left, chevron-right, chevron-up, chevrons-down, chevrons-left, chevrons-right, chevrons-up, circle, clipboard, clock, code, columns, command, compass, corner-down-left, corner-down-right, corner-left-down, corner-left-up, corner-right-down, corner-right-up, corner-up-left, corner-up-right, crosshair, database, divide-circle, divide-square, dollar-sign, download, external-link, feather, frown, hash, headphones, help-circle, info, italic, key, layout, life-buoy, link-2, link, loader, lock, log-in, log-out, maximize, meh, minimize, minimize-2, minus-circle, minus-square, minus, monitor, moon, more-horizontal, more-vertical, move, music, navigation-2, navigation, octagon, pause-circle, percent, plus-circle, plus-square, plus, power, radio, rss, search, server, share, shopping-bag, sidebar, smartphone, smile, square, table-2, tablet, target, terminal, trash-2, trash, triangle, tv, type, upload, x-circle, x-octagon, x-square, x, zoom-in, zoom-out The MIT License (MIT) (for the icons listed above) Copyright (c) 2013-present Cole Bemis Permission is hereby granted, free of charge, to any person obtaining a copy of this software and associated documentation files (the "Software"), to deal in the Software without restriction, including without limitation the rights to use, copy, modify, merge, publish, distribute, sublicense, and/or sell copies of the Software, and to permit persons to whom the Software is furnished to do so, subject to the following conditions: The above copyright notice and this permission notice shall be included in all copies or substantial portions of the Software. THE SOFTWARE IS PROVIDED "AS IS", WITHOUT WARRANTY OF ANY KIND, EXPRESS OR IMPLIED, INCLUDING BUT NOT LIMITED TO THE WARRANTIES OF MERCHANTABILITY, FITNESS FOR A PARTICULAR PURPOSE AND NONINFRINGEMENT. IN NO EVENT SHALL THE AUTHORS OR COPYRIGHT HOLDERS BE LIABLE FOR ANY CLAIM, DAMAGES OR OTHER LIABILITY, WHETHER IN AN ACTION OF CONTRACT, TORT OR OTHERWISE, ARISING FROM, OUT OF OR IN CONNECTION WITH THE SOFTWARE OR THE USE OR OTHER DEALINGS IN THE SOFTWARE.}}

\hypersetup{pdftitle={Look Before You Answer: Active Evidence Seeking for Multi-Video, Multi-Stream Reasoning},pdfauthor={Yuanhao Zou; Benjamin Planche; Zhongpai Gao; Chaoyi Zhou; Sihan Lyu; Anwesa Choudhuri; Meng Zheng; Terrence Chen; Chen Chen; Ziyan Wu}}
\begin{document}
\maketitle
\begin{abstract}
Multimodal large language models (MLLMs) have made rapid progress in video semantic understanding, yet real-world scenes are often recorded as multiple videos, each with multiple streams from different cameras and sensors (e.g., RGB, thermal and depth), and only a few frames carry the evidence that a question requires. A model must therefore actively seek the evidence by choosing which video, stream and moment to look at. To evaluate this ability, we build \bench{}, a benchmark of 974 questions in four tasks, each asked over a haystack of 100 to 1{,}000 frames in which the evidence can lie in any stream with look-alike scenes; we evaluate both answer accuracy and evidence recall. We further propose \agent{}, an agent that skims thumbnails of every stream, plans which evidence to look for, calls a tool to inspect one stream at full resolution, and verifies each observation, correcting its search until it has enough evidence to answer. It is trained with reinforcement learning under evidence rewards, which reward a correct answer in proportion to the evidence found. On \bench{}, \agent{} raises the joint score of answer accuracy and evidence recall over its baselines by 20.2\% to 45.6\% at haystack size 1{,}000 and performs comparably to proprietary MLLMs; on external cross-video benchmarks, it outperforms the previous state of the art.
\end{abstract}

\section{Introduction}
\label{sec:intro}

\begin{figure*}[t]
  \centering
  \includegraphics[width=\textwidth]{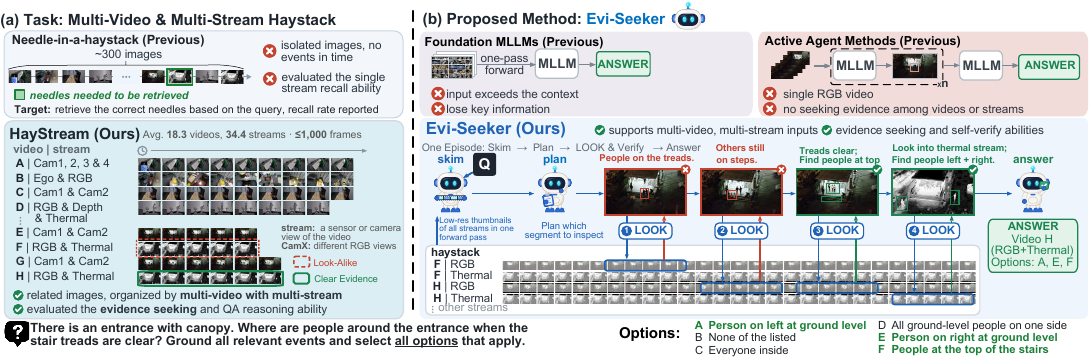}
  \caption{\textbf{(a)}~\bench{} extends needle retrieval from isolated images to multi-video, multi-stream evidence seeking and question answering. \textbf{(b)}~Given a question at bottom of the figure that requires both Multi-event temporal grounding and reasoning QA, compared with one-pass MLLMs and previous video agents, \agent{} skims, plans and verifies its \texttt{LOOK} observations. Of the four calls, the first two reject occupied-stair windows and the last two combine RGB and thermal evidence from Video~H to select A, E and F.}
  \label{fig:teaser}
  \vspace{-6pt}%
\end{figure*}

Multimodal large language models (MLLMs)~\cite{qwen3vl,wang2025internvl35,zhang2024longva,gemmateam2026gemma4} have advanced video semantic understanding across video question answering~\cite{fu2025videomme,wu2024longvideobench}, temporal grounding~\cite{gao2017tall,krishna2017dense,timerft} and counting~\cite{zhou2025mlvu,zhao2024videoniah}, on videos from a few minutes~\cite{mangalam2023egoschema} to hour-long~\cite{fu2025videomme,wu2024longvideobench,chandrasegaran2024hourvideo}. Most MLLMs sample frames uniformly from RGB videos and reason over them in one pass~\cite{fu2025videomme}, while recent video agents~\cite{wang2024videoagent,longvt2025,videozoomer2025,jain2026sage,yang2026paravt} call tools to retrieve, crop or zoom into the relevant frames, so that sampling does not skip the key evidence.

However, video understanding in the real world goes beyond semantic understanding of RGB video. An operating room, a road junction or a monitored public area is recorded from several camera views and by different sensors, such as RGB, thermal, depth and eye-gaze~\cite{ozsoy2022_4dor,caesar2020nuscenes,zhang2022vtuav,grauman2024egoexo4d}. We call the recording of one scene a \emph{video} and the footage of each of its cameras or sensors a \emph{stream}: an ordinary RGB video has one stream, whereas a scene recorded from multiple camera views, or by an RGB-Depth camera, is one video with several streams. Video understanding of such scenes is challenging, because MLLMs need to seek evidence in an archive of multiple videos with multiple streams, in which only a few frames carry the key information. In Fig.~\ref{fig:teaser}(a), when asked where people stand around a building entrance at night when its stair treads are clear, the model must reject look-alike segments (e.g., people are still on the stairs), and verify that the key evidence lies in both the RGB and thermal streams of one video. \textbf{Therefore, in real-world scenarios, a model needs not only semantic understanding but also evidence seeking}: it has to decide which video, stream and moment to look at before it reasons.

How well MLLMs seek evidence in this setting is underexplored. Long-video benchmarks~\cite{fu2025videomme,wu2024longvideobench,zhou2025mlvu} ask about one video and cross-video benchmarks~\cite{mvueval2025,cvbench2025,crossvid2025} about several RGB videos; to our knowledge, none asks questions over multiple videos with multiple streams. We therefore build \textbf{\bench{}} (Fig.~\ref{fig:teaser}(a)), a benchmark of 974 questions over videos with RGB, multi-camera, thermal, depth and eye-gaze streams. To simulate real-world applications, each question is asked over a \emph{haystack}~\cite{zhao2024videoniah,wang2024mmniah,wu2025visualhaystacks,xu2026multihaystack,chowdhury2025magnet}: concatenated videos and their streams with 100 to 1{,}000 frames (18 videos and 34 streams on average at the largest size), among which the frames that answer the question are the \emph{needles} (Fig.~\ref{fig:teaser}(a)). Unlike needle-in-a-haystack benchmarks with isolated images in one stream, the needles of \bench{} are events in multiple videos and streams. Three properties make \bench{} challenging. \textbf{(i)}~The evidence can lie in any stream or span several streams. \textbf{(ii)}~The haystack contains look-alike distractor segments, and 134 negative questions test whether the model recognizes that the queried target is absent. \textbf{(iii)}~Every question is annotated with its evidence, and our joint Acc$\,\times\,$Recall metric credits a correct answer only in proportion to the evidence retrieved, so a correct answer without evidence still scores zero. It covers video-QA, event grounding, event counting and a fourth task combining grounding with video-QA~\cite{xiao2024nextgqa}.

Evaluating existing methods on \bench{} exposes two limitations (Sec.~\ref{sec:exp}). First, one-pass MLLMs~\cite{qwen3vl,wang2025internvl35,qwenteam2026qwen38} take all frames in a single forward pass, so a large haystack exceeds their context: they must subsample the frames or lower their resolution, and both options risk losing the few frames that carry the evidence~\cite{longvt2025,videozoomer2025,qiu2026agentcvr,zhang2026sama}. As shown in Fig.~\ref{fig:scaling}, the joint Acc$\,\times\,$Recall of Qwen3-VL-8B~\cite{qwen3vl} falls from \res{os/qwen3vl8b/H100/joint}\% to \res{os/qwen3vl8b/H1000/joint}\% as the haystack grows from 100 to 1{,}000 frames. Second, video agents avoid this trade-off by seeking frames with tools~\cite{wang2024videoagent,zhang2025deepvideodiscovery,wang2026activevideoperception,gao2025agenticvideointelligence,yang2025vca,tao2025omniagent,zou2025air, zhang2025vital,yuan2025videoexplorer,longvt2025,videozoomer2025,yan2025videochatr15,jain2026sage,yang2026paravt,xing2026omniagent}. However, they are designed for a single RGB video or few RGB videos~\cite{qiu2026agentcvr,zhang2026sama,meng2025videoforest,chowdhury2025magnet} and do not seek evidence across videos or streams; on \bench{} they gather only part of the evidence, least when it spans several streams: at haystack size 300, ParaVT~\cite{yang2026paravt} and VideoChat-R1.5~\cite{yan2025videochatr15} recall \res{ag/paravt/H300/recall}\% and \res{ag/videochat/H300/recall}\% of the evidence, and 24.1\% and 32.2\% on multi-stream questions (Sec.~\ref{sec:supp:analysis:main} in the supplement).

Seeking evidence and answering correctly can fail separately, so we propose \textbf{\agent{}} (Fig.~\ref{fig:teaser}(b)), which seeks evidence across multiple videos with multiple streams and verifies each observation. Instead of taking the whole haystack as input, \agent{} first \emph{skims} a few low-resolution thumbnails of every stream. It then \emph{plans}: before any tool call, it states which evidence the question requires and which videos and streams may contain it. Following the plan, it calls the \texttt{LOOK} tool, which takes a video, a stream and a time interval and returns the frames at full resolution. It verifies whether the returned frames contain the evidence; if not, it rejects them and looks elsewhere, until it has gathered enough evidence to answer. Two designs go beyond the common agent loop of calling a tool and reading its result. First, \texttt{LOOK} selects a stream: unlike a tool that crops or zooms within one RGB video, it lets the agent turn to another camera or sensor of the same scene, \eg, to thermal when RGB frames are too dark (from RGB to thermal in Fig.~\ref{fig:teaser}(b)). Second, the training rewards the evidence and not only the answer: a reward on the final answer alone does not tell the agent which call was useful, so our \emph{evidence rewards} credit each call for the evidence that it retrieves and reward a correct answer in proportion to the evidence found. Our contributions are:
\begin{itemize}[topsep=0pt,partopsep=0pt,itemsep=0pt,parsep=0pt]
  \item \textbf{Benchmark.} We build \bench{} to evaluate both evidence seeking and reasoning over multiple videos with multiple streams from different cameras and sensors. 
  \item \textbf{Method.} We propose \agent{}, which learns to actively seek evidence: it plans over a skim of all streams, chooses the video, stream and moment to inspect through tool calls, verifies each observation, and corrects its search before it answers. Our \textit{evidence rewards} enable this by crediting each tool call for the evidence it retrieves.
  \item \textbf{Experimental results.} On \bench{}, \agent{} raises the joint Acc$\,\times\,$Recall of its baselines by 20.2\% to 45.6\% at haystack size 1{,}000 and performs comparably to proprietary MLLMs; on existing cross-video benchmarks, it also exceeds the previous state of the art.
\end{itemize}

\vspace{-6pt}
\section{Related Work}
\label{sec:related}

\noindent\textbf{Video understanding.} MLLMs~\cite{qwen3vl,wang2025internvl35,gemmateam2026gemma4} are evaluated on several video tasks: question answering on videos from a few minutes to an hour or more~\cite{mangalam2023egoschema,fu2025videomme,wu2024longvideobench,chandrasegaran2024hourvideo}, temporal grounding~\cite{gao2017tall,krishna2017dense,xiao2024nextgqa}, counting~\cite{zhou2025mlvu}, and needle-in-a-haystack tests, which hide a small piece of key information in a long context~\cite{zhao2024videoniah,wang2024mmniah,wu2025visualhaystacks,wang2025mmneedle,xu2026multihaystack}. Recent benchmarks extend question answering from one video to several~\cite{cvbench2025,mvueval2025,crossvid2025,ghazanfari2026syncr}, and multi-view and multi-sensor datasets record one scene with several cameras~\cite{grauman2024egoexo4d,sener2022assembly101,yeh2026allangles} or with thermal and depth sensors~\cite{li2021lasher,zhang2022vtuav,zhu2025rgbdt500,mmha28}. \bench{} combines these settings as they occur in real-world applications: it assembles videos from such sources into archives of frames and defines four diverse tasks over them to evaluate both evidence seeking and long-context reasoning.

\noindent\textbf{Active evidence seeking.} One-pass MLLMs read frames sampled independently of the question, so they can miss sparse evidence in a long input~\cite{zhang2024longva,longvt2025,videozoomer2025}. Active perception instead lets the model select what to observe next according to its current hypothesis. One line of work uses an off-the-shelf model as a controller that calls retrieval, captioning or zooming tools on a long video~\cite{wang2024videoagent,wang2025videotree,zhang2025deepvideodiscovery,wang2026activevideoperception,gao2025agenticvideointelligence,yang2025vca,zou2025air,tao2025omniagent}. Another line trains the model itself, in most cases with RL, to clip or zoom into the segments it needs~\cite{liu2025videomind,zhang2025vital,yuan2025videoexplorer,longvt2025,videozoomer2025,yan2025videochatr15,jain2026sage,yang2026paravt,zhao2026pyvisionrl,xing2026omniagent}. These agents seek within a single video, while cross-video agents seek evidence among a limited number of RGB videos~\cite{qiu2026agentcvr,zhang2026sama,meng2025videoforest,chowdhury2025magnet}. \agent{} extends active evidence seeking to long multi-video, multi-stream haystacks, learning to choose the video, stream and moment to inspect through tool calls and to reason over them.

\begin{figure*}[ht]
 \centering\includegraphics[width=\textwidth]{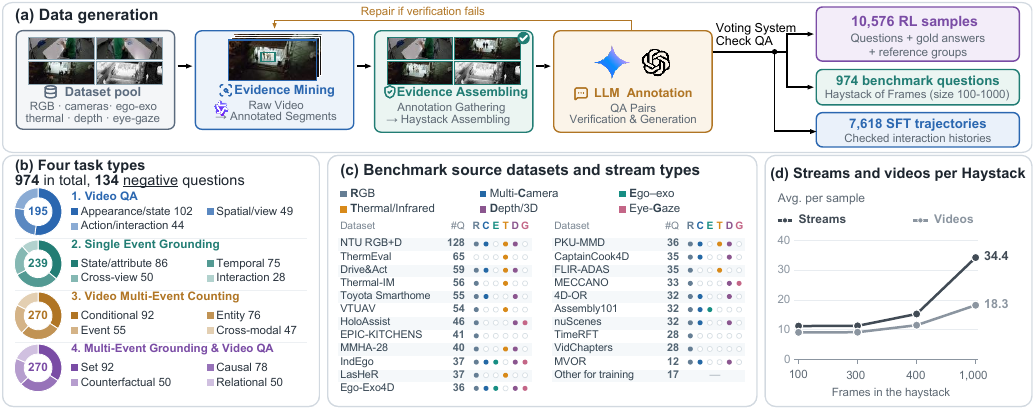}
 \caption{\textbf{Overview of \bench{}.} (a)~Data generation: evidence is mined from a pool of public datasets, assembled into haystacks, and annotated and checked by LLM agents. The pipeline yields the benchmark questions and the training data for SFT and RL. (b)~The four tasks and their numbers of questions, which include 134 negatives with absent target in the haystack. (c)~Questions per source dataset, with dots marking the available input types. (d)~Average number of videos and streams in a haystack at each haystack size.}
 \label{fig:benchmark}
 \label{fig:stats}
\end{figure*}

\section{The \bench{} Benchmark}
\label{sec:bench}
\bench{} evaluates whether a model can seek evidence and reason over it in multiple videos with multiple streams. It contains 974 questions over videos from 22 public datasets. Tab.~\ref{tab:compare} in the supplement compares it with the existing benchmarks.

\subsection{Task taxonomy}
\label{sec:bench:task}
\label{sec:bench:ladder}

A question is asked over a \emph{haystack}: a set of videos, each with one or more streams, in which every frame is identified by its video, stream and timestamp. The segments that a question may refer to (\emph{candidate segments}), which the question lists with their locations, carry randomly generated \emph{frame reference codes} (codes for short) embedded in their frames, so grounding is evaluated by comparing the codes that the model returns with the annotated ones. The list reveals where the candidates lie but not which of them match (Sec.~\ref{sec:supp:protocol} in the supplement). We define four tasks by the output that a question requires (Fig.~\ref{fig:benchmark}(b); example questions are in Tab.~\ref{tab:supp:examples} in the supplement).
\textbf{Video QA} (VQA) selects every correct option of a multiple-choice question about attributes, states, positions or actions.
\textbf{Single Event Grounding} (SEG) returns the codes of all candidate segments that show one queried event or state.
\textbf{Video Multi-Event Counting} (MEC) counts the people, objects or events that satisfy a condition.
\textbf{Multi-Event Grounding \& Video QA} (MEG-QA) grounds the queried events and then selects every option that applies; both the codes and the options must be correct.

A \emph{negative} question tests whether the model recognizes that what is asked for is not there. \bench{} has 134 negative questions across the four tasks (Sec.~\ref{sec:supp:sources} in the supplement), and we report the results comparison in Tab. \ref{tab:negative}.

\subsection{Benchmark construction}
\label{sec:bench:build}
\label{sec:bench:sources}
Fig.~\ref{fig:benchmark}(a) shows the pipeline, in which LLM agents annotate and check the data (details in Sec.~\ref{sec:supp:construction} in the supplement).

\textbf{Dataset pool.} We use videos from 22 public datasets~\cite{shahroudy2016ntu,liu2019ntu120,thermeval,martin2019driveact,thermalim,das2019toyota,zhang2022vtuav,wang2023holoassist,damen2022epic,mmha28,indego,li2021lasher,liu2017pkummd,grauman2024egoexo4d,flir_adas,peddi2024captaincook4d,ragusa2021meccano,ragusa2023meccano,ozsoy2022_4dor,sener2022assembly101,caesar2020nuscenes,yang2023vidchapters,timerft,srivastav2018mvor} covering daily activities, egocentric procedures, driving, tracking and surgery, with RGB, multi-camera, ego-exo, thermal, depth and gaze streams. For 36\% of questions, the evidence includes a non-RGB stream.

\textbf{Evidence mining.} We locate events in the source videos and take their action labels from the annotations of the source datasets; where a dataset provides no such label, a foundation MLLM~\cite{qwen3vl} writes it. Two independent checkers~\cite{openai2026gpt56, comanici2025gemini2.5} inspect each candidate event with its label: the event is kept if both accept it, repaired once if they disagree, and dropped if both reject it. The evidence is thus always a natural event in a source video, never a synthesized one.

\textbf{Haystack assembly.} The verified evidence is placed in the haystack with two kinds of distractors. The first kind is \emph{look-alike} segments: candidate segments are mined with the evidence as a group of related clips with similar action labels. The second kind is \emph{filler}: frames drawn at random from unrelated videos, which make up most of the haystack. The codes by which the model refers to the candidate segments are then embedded in their frames.

\textbf{LLM annotation} has two stages. Annotation agents~\cite{openai2026gpt56, comanici2025gemini2.5} first write the question and its answer. From each question--answer pair, another agent then writes the reasoning trajectory with its tool calls for the SFT data, and, for the RL data, only the tool calls that the evidence rewards use. For self-correction trajectories, we randomly pick hard samples with distractors and ask the agent to write a trajectory in which a \texttt{LOOK} first misses the evidence and a later one finds it. For negative questions, a dedicated prompt asks the agent to write a question whose target is absent. The same two checkers review each annotation; a sample with a logical flaw or wrong label is re-annotated with feedback. The data are too large to verify item by item, so we spot-check their quality by hand: 81\% of 100 audited SFT items passed, and the revised pipeline reached 85\% before batch generation (Sec.~\ref{sec:supp:construction} in the supplement).

\textbf{Statistics.} From the 22 source datasets, the pipeline yields the 974 benchmark questions, 10{,}576 RL questions with answers and reference evidence, and 7{,}618 SFT trajectories, about one fifth with a self-correction (Fig.~\ref{fig:benchmark}). The haystack size is its total number of frames, and every question is evaluated at 100, 300, 400 and 1{,}000 frames. Size 300 only samples the videos of size 100 more densely, whereas sizes 400 and 1{,}000 add videos and streams, up to \res{hay/H1000/videos} videos and \res{hay/H1000/pairs} streams on average (Fig.~\ref{fig:benchmark}(d)). The reference evidence spans several streams in 414 questions and several videos in 235.

\subsection{Metrics}
\label{sec:bench:metrics}
We report three metrics. \emph{Accuracy} is the share of exactly correct answers. \emph{Evidence recall} is the fraction of a question's reference evidence returned by the model's tool calls, together with any reference frames that the question supplies; a one-pass model has no tool, so it returns the evidence that it used with its answer. Accuracy is thus scored identically for all models, whereas recall counts the frames an agent acquires but only those a one-pass model cites, so we always report both. \emph{Joint Acc$\,\times\,$Recall} (A$\times$R) multiplies correctness and recall per question before averaging, so a correct answer earns credit in proportion to the evidence found and none without it (Eq.~\ref{eq:supp:joint} in the supplement). The reference evidence includes the look-alike candidates, which must be inspected to be excluded. We also report the joint Acc$\,\times\,$Recall on the 134 negative questions (Tab.~\ref{tab:negative}).

\section{\agent{}}
\label{sec:method}

\begin{figure*}[t]
  \centering
  \includegraphics[width=\textwidth]{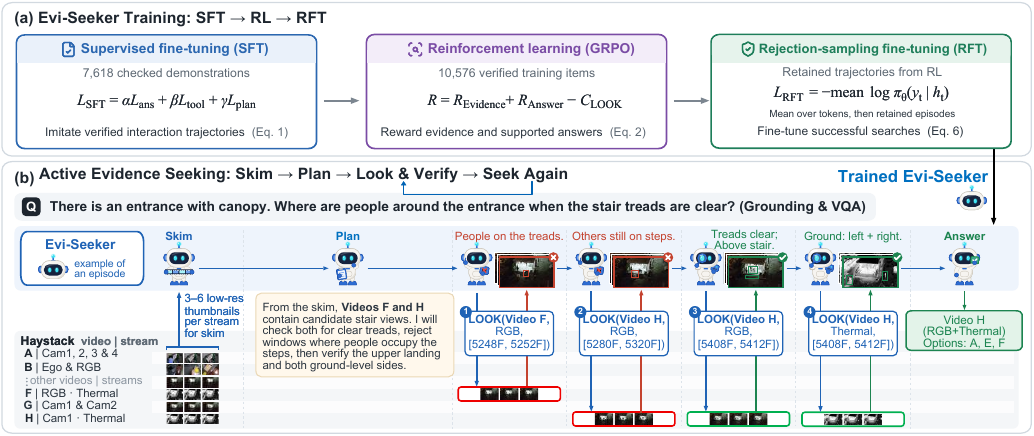}
  \caption{\textbf{Training and inference of \agent{}.} (a)~SFT imitates checked interaction trajectories (Eq.~\ref{eq:sft}); RL rewards the evidence found and the answers that it supports (Eq.~\ref{eq:return}); RFT fine-tunes the agent on its own episodes that answer correctly and retrieve the evidence (Eq.~\ref{eq:rft}). (b)~Inference on one question, which is one episode: the agent skims the haystack, plans, and calls \texttt{LOOK} on a video, a stream and a time interval; each call is one step. It rejects the first two observations, corrects its search, and answers from the last two.}
  \label{fig:method}
\end{figure*}

\agent{} seeks evidence actively (Fig.~\ref{fig:method}(b)): it skims every stream, plans which evidence to look for, calls \texttt{LOOK} to retrieve frames, verifies each observation, and corrects its search when the frames lack the evidence. An \textbf{\emph{episode}} is one complete attempt at a question, from the skim to the final answer. A \textbf{\emph{step}} is one \texttt{LOOK} call with the reasoning that leads to it: the agent reads everything retrieved so far, decides where to look next and issues the call. An episode with $K$ calls thus has $K$ steps, followed by the final answer. Three training stages build this behavior (Fig.~\ref{fig:method}(a)): SFT teaches the interaction, RL rewards correct evidence and answers, and rejection-sampling fine-tuning (RFT)~\cite{singh2024restem,guo2025deepseekr1} reinforces the agent's own evidence-supported episodes.

\subsection{Active evidence seeking}
\label{sec:method:agent}
A large haystack at full resolution does not fit in the context of the model, so as shown in Fig. \ref{fig:method}(b), \agent{} first receives the question, the list of videos and streams, and a \emph{skim}: three to six low-resolution thumbnails per stream, each labeled with its video, stream and timestamp in the haystack. Before a call, the agent reasons over the skim and states its plan: all the potential evidence that it expects to inspect. It then either answers or calls $\texttt{LOOK}(v,s,[t_0,t_1])$, where $v$ is a video, $s$ is one of its streams, and $[t_0,t_1]$ is the requested time interval. The call returns the frames of this stream within $[t_0,t_1]$ at full resolution, which stay in the context. The agent reasons over them to verify whether they contain the evidence, and then decides where to look next or what to answer. A fixed budget limits the number of calls and the number of frames per call (Sec.~\ref{sec:supp:protocol}). Fig.~\ref{fig:supp:prompt} in the supplement shows the input format.

\subsection{Supervised fine-tuning}
\label{sec:method:sft}
The base MLLM has not been trained to call \texttt{LOOK}, so the first stage teaches it to seek evidence by imitation, fine-tuning the model on tool-use trajectories before RL~\cite{longvt2025,videozoomer2025}. We fine-tune on the 7{,}618 trajectories of Sec.~\ref{sec:bench:build} generated by MLLMs~\cite{openai2026gpt56, comanici2025gemini2.5}. Each trajectory holds the question, the skim, a sequence of \texttt{LOOK} calls with the frames that each call returns, and the final answer. From these trajectories, the model learns to choose the video, stream and time interval of the next call from the question and the frames seen so far, and to give the answer in the required format. Every call was executed in the environment, so the frames that follow a call are exactly those that it returns. The SFT loss is a token-level cross-entropy weighted by role:
\begin{equation}
 \mathcal L_{\rm SFT}=\alpha\mathcal L_{\rm ans}+\beta\mathcal L_{\rm tool}+\gamma\mathcal L_{\rm plan},
 \label{eq:sft}
\end{equation}
where $\mathcal L_{\rm ans}$, $\mathcal L_{\rm tool}$ and $\mathcal L_{\rm plan}$ are the cross-entropy losses on the tokens of the final answer, of the tool calls and of the plans that precede them, and $\alpha$, $\beta$ and $\gamma$ are fixed weights. Their values and the balancing of answer types are in Sec.~\ref{sec:supp:training} in the supplement.

\subsection{Reinforcement learning with evidence rewards}
\label{sec:method:rl}
SFT imitates fixed trajectories; the second stage lets the agent learn from its own episodes with group relative policy optimization (GRPO)~\cite{shao2024deepseekmath}. A reward on the final answer alone does not indicate which \texttt{LOOK} was useful, and it can be earned without the evidence: video reasoning models can rely on language priors instead of the visual content~\cite{maaz2025videor2}. Our reward therefore has three components: an evidence reward, an answer reward and a tool cost. Together they credit each call for the reference evidence that it retrieves and a correct answer in proportion to the evidence found:
\begin{equation}
 R=R_{\rm Evidence}+R_{\rm Answer}-C_{\rm LOOK}.
 \label{eq:return}
\end{equation}

\textbf{Evidence reward.} Let $S_k$ be the set of reference frames retrieved up to the $k$-th call. The \emph{coverage} $\mathrm{Cov}(S_k)\in[0,1]$ is the recall of the reference evidence, \ie, the fraction that $S_k$ contains, which reaches one only when all of it is retrieved (Eq.~\ref{eq:supp:hm} in the supplement). The evidence reward sums two gains over the calls and adds a proximity credit:
\begin{equation}
\scalebox{0.9}{$\displaystyle
\begin{aligned}
 R_{\rm Evidence}&=\sum_{k}\big(\lambda_1\,r^{\rm cov}_k+\lambda_2\,r^{\rm info}_k\big)+\Pi,\\
 r^{\rm cov}_k&=\mathrm{Cov}(S_k)-\mathrm{Cov}(S_{k-1}),\\
 r^{\rm info}_k&=\tanh\!\big(\big[\mathrm{CE}_\phi(y^*\mid h_{k-1})-\mathrm{CE}_\phi(y^*\mid h_k)\big]/\eta\big).
\end{aligned}
\label{eq:seek}
$}
\end{equation}
The coverage gain $r^{\rm cov}_k$ is the recall that the $k$-th call adds; it is zero for distractors and for frames already retrieved. The information gain $r^{\rm info}_k$ is the drop in the cross-entropy ($\mathrm{CE}$) of a frozen critic $\phi$ (Qwen3-VL-32B~\cite{qwen3vl}) on the reference answer $y^*$ when the frames of the $k$-th call are added to the history ($h_{k-1}$ without them, $h_k$ with them), bounded by $\tanh$ with scale $\eta$. Evidence that helps to settle the answer thus earns more than evidence that only helps to navigate. The proximity credit $\Pi$ rewards retrieved frames that are \textit{close in time} to the evidence in the right stream (Eq.~\ref{eq:supp:prox} in the supplement), and $\lambda_{1}$ and $\lambda_{2}$ are fixed weights. The exact form of each term is in Sec.~\ref{sec:supp:reward} in the supplement.

\textbf{Answer reward.} As in Sec.~\ref{sec:bench:metrics}, a correct answer earns nothing without evidence. For a well-formed answer $\hat y$,
\begin{equation}
 \scalebox{0.9}{$\displaystyle
 R_{\rm Answer}=\mathrm{Cov}(S_K)\cdot\big[\mu_1\cdot1_{[\hat{y}=y^*]}+\mu_2\,e^{-\mathrm{CE}_\phi(y^*\mid h_K)}\big],
 $}
 \label{eq:answer}
\end{equation}
where $K$ is the number of calls in the episode, so $S_K$ and $h_K$ hold everything that the episode has retrieved. The indicator $1_{[\hat y=y^*]}$ is one if the answer matches the reference answer $y^*$ and zero otherwise (for sets of codes and for counts, a graded score replaces it: the F1 and a score that decays with the relative error), $e^{-\mathrm{CE}_\phi(y^*\mid h_K)}$ is the likelihood that the critic assigns to the reference answer given all retrieved frames, and $\mu_1$ and $\mu_2$ are fixed weights. Sec.~\ref{sec:supp:reward} in the supplement gives the graded scores.

\textbf{Tool cost reward.}
A uniform cost on every call would push the agent to stop before it finds the evidence, whereas calls at no cost would let it repeat requests until the budget runs out. The tool cost $C_{\rm LOOK}=\sum_k\rho_k$ therefore charges the $k$-th call according to what the call returns:
\begin{equation}
 \rho_k=c_0+
 \begin{cases}
  c_{\rm inv}, & \text{if the call is invalid},\\
  c_{\rm idle}, & \text{if the call is valid but } r^{\rm cov}_k=0,\\
  0, & \text{otherwise}.
 \end{cases}
 \label{eq:cost}
\end{equation}
A call is invalid if it requests a video or a stream that is not in the haystack, or an interval that holds no frame. A call that retrieves new evidence pays only the base cost $c_0$. A valid call that adds no evidence, because its frames are distractors or were already retrieved, also pays $c_{\rm idle}$, and an invalid call pays $c_{\rm inv}$. With the values that we use (Sec.~\ref{sec:supp:impl} in the supplement), a useful call is almost free, and an invalid call costs ten times as much as a wasted valid one.

\textbf{GRPO.}
\label{sec:method:optimization}
For each question, the agent generates $G$ episodes (the rollouts of GRPO). GRPO with one reward per episode gives every token of an episode the same advantage, so a call that finds evidence is reinforced no more than the other calls of its episode. We therefore compute one advantage per step. Let $R_{i,k}$ be the part of the reward of Eq.~\ref{eq:return} that episode $i$ collects from its $k$-th step to its end. The advantage of this step compares $R_{i,k}$ with the same quantity in the other episodes of the same question:
\begin{equation*}
 A_{i,k}=\frac{1}{\sigma}\Big(R_{i,k}-\frac{1}{G-1}\sum_{j\neq i}R_{j,k}\Big),
\end{equation*}
where $\sigma$ is the standard deviation of the returns $R$ of the $G$ episodes. A step thus has a positive advantage when its episode earns more from this step onward than the other episodes earn from their $k$-th step onward. Sec.~\ref{sec:supp:reward} in the supplement gives the policy objective in which these advantages weight the generated tokens.

\subsection{Rejection-sampling fine-tuning after RL}
\label{sec:method:impl}
After RL, the episodes of the agent still include failed evidence seeking and answers that the retrieved frames do not support. The third stage stabilizes successful behavior by turning the agent's own successful episodes into training data~\cite{singh2024restem,guo2025deepseekr1,longvt2025}. The agent after RL generates episodes on the training questions, and we keep an episode only if its answer is exactly correct, all its \texttt{LOOK} calls are valid, and its final coverage $\mathrm{Cov}(S_K)$ is at least 0.8. We keep the first such episode of each question, which gives a set $\mathcal D_{\rm RFT}$ of 4{,}142 episodes. \agent{} is then fine-tuned on $\mathcal D_{\rm RFT}$ as in SFT, with the cross-entropy on its own tokens:
\begin{equation}
 \mathcal L_{\rm RFT}=-\mathbb E_{\tau\sim\mathcal D_{\rm RFT}}\!\left[\frac{1}{|Y_\tau|}\sum_{t\in Y_\tau}\log\pi_\theta(y_t\mid h_t)\right],
 \label{eq:rft}
\end{equation}
where $Y_\tau$ is the set of tokens that the agent generated in episode $\tau$ (its plans, \texttt{LOOK} calls, reasoning and answer), $y_t$ is one such token, $h_t$ is the context before it, and $\pi_\theta$ is the policy. Sec.~\ref{sec:supp:training} in the supplement gives the details.

\section{Experiments}
\label{sec:exp}
We compare \agent{} with MLLMs and video agents on \bench{} and three cross-video benchmarks (Sec.~\ref{sec:exp:main}), then ablate it and analyze an example (Sec.~\ref{sec:exp:ablation}).

\begin{table*}[t]
\centering
\begin{minipage}[t]{0.615\textwidth}
\vspace{0pt}
\def\pairedresulttables{1}
\captionsetup{font=footnotesize,skip=4pt}
\ifdefined\pairedresulttables
\centering\fontsize{7.2}{8.3}\selectfont
\setlength{\tabcolsep}{3.15pt}%
\else
\begin{table*}[t]
\centering\small
\setlength{\tabcolsep}{3.6pt}
\fi
\begin{tabular}{@{}l ccc ccc ccc ccc@{}}
\toprule
 & \multicolumn{12}{c}{Haystack size (frames)} \\
 & \multicolumn{3}{c}{100} & \multicolumn{3}{c}{300} & \multicolumn{3}{c}{400} & \multicolumn{3}{c}{1{,}000} \\
\cmidrule(lr){2-4}\cmidrule(lr){5-7}\cmidrule(lr){8-10}\cmidrule(lr){11-13}
Model & A & R & A$\times$R & A & R & A$\times$R & A & R & A$\times$R & A & R & A$\times$R \\
\midrule
\multicolumn{13}{@{}l}{\emph{Foundation MLLMs}} \\
GPT-5.6 Sol~\cite{openai2026gpt56} & \res{sol/H100/acc} & \res{sol/H100/recall} & \res{sol/H100/joint} & \res{sol/H300/acc} & \res{sol/H300/recall} & \res{sol/H300/joint} & \res{sol/H400/acc} & \res{sol/H400/recall} & \res{sol/H400/joint} & \res{sol/H1000/acc} & \res{sol/H1000/recall} & \res{sol/H1000/joint} \\
GPT-5.6 Terra~\cite{openai2026gpt56} & \res{terra974/H100/acc} & \res{terra974/H100/recall} & \res{terra974/H100/joint} & \res{terra974/H300/acc} & \res{terra974/H300/recall} & \res{terra974/H300/joint} & \res{terra974/H400/acc} & \res{terra974/H400/recall} & \res{terra974/H400/joint} & \res{terra974/H1000/acc} & \res{terra974/H1000/recall} & \res{terra974/H1000/joint} \\
GPT-5.6 Luna~\cite{openai2026gpt56} & \res{luna974/H100/acc} & \res{luna974/H100/recall} & \res{luna974/H100/joint} & \res{luna974/H300/acc} & \res{luna974/H300/recall} & \res{luna974/H300/joint} & \res{luna974/H400/acc} & \res{luna974/H400/recall} & \res{luna974/H400/joint} & \res{luna974/H1000/acc} & \res{luna974/H1000/recall} & \res{luna974/H1000/joint} \\
Claude Sonnet 5.5~\cite{anthropic2026sonnet55} & \res{claude974/H100/acc} & \res{claude974/H100/recall} & \res{claude974/H100/joint} & \res{claude974/H300/acc} & \res{claude974/H300/recall} & \res{claude974/H300/joint} & \res{claude974/H400/acc} & \res{claude974/H400/recall} & \res{claude974/H400/joint} & \res{claude974/H1000/acc} & \res{claude974/H1000/recall} & \res{claude974/H1000/joint} \\ %
Gemini 3.8 Flash~\cite{googledeepmind2026gemini38flash} & \res{gemini200/H100/acc} & \res{gemini200/H100/recall} & \res{gemini200/H100/joint} & \res{gemini200/H300/acc} & \res{gemini200/H300/recall} & \res{gemini200/H300/joint} & \res{gemini200/H400/acc} & \res{gemini200/H400/recall} & \res{gemini200/H400/joint} & \res{gemini200/H1000/acc} & \res{gemini200/H1000/recall} & \res{gemini200/H1000/joint} \\
InternVL3.5-8B~\cite{wang2025internvl35} & \res{os/internvl35/H100/acc} & \res{os/internvl35/H100/recall} & \res{os/internvl35/H100/joint} & -- & -- & -- & -- & -- & -- & -- & -- & -- \\
\rowcolor{backboneEight}
Qwen3-VL-8B~\cite{qwen3vl} & \res{os/qwen3vl8b/H100/acc} & \res{os/qwen3vl8b/H100/recall} & \res{os/qwen3vl8b/H100/joint} & \res{os/qwen3vl8b/H300/acc} & \res{os/qwen3vl8b/H300/recall} & \res{os/qwen3vl8b/H300/joint} & \res{os/qwen3vl8b/H400/acc} & \res{os/qwen3vl8b/H400/recall} & \res{os/qwen3vl8b/H400/joint} & \res{os/qwen3vl8b/H1000/acc} & \res{os/qwen3vl8b/H1000/recall} & \res{os/qwen3vl8b/H1000/joint} \\
\rowcolor{backboneThirtyTwo}
Qwen3-VL-32B~\cite{qwen3vl} & \res{os/qwen3vl32b/H100/acc} & \res{os/qwen3vl32b/H100/recall} & \res{os/qwen3vl32b/H100/joint} & \res{os/qwen3vl32b/H300/acc} & \res{os/qwen3vl32b/H300/recall} & \res{os/qwen3vl32b/H300/joint} & \res{os/qwen3vl32b/H400/acc} & \res{os/qwen3vl32b/H400/recall} & \res{os/qwen3vl32b/H400/joint} & \res{os/qwen3vl32b/H1000/acc} & \res{os/qwen3vl32b/H1000/recall} & \res{os/qwen3vl32b/H1000/joint} \\
\rowcolor{backboneTwentySeven}
Qwen3.8-27B~\cite{qwenteam2026qwen38} & \res{os/qwen38/H100/acc} & \res{os/qwen38/H100/recall} & \res{os/qwen38/H100/joint} & 35.1 & 66.2 & 24.1 & 34.7 & 66.6 & 23.7 & 23.3 & 56.6 & 14.9 \\
\midrule
\multicolumn{13}{@{}l}{\emph{Video agents methods}} \\
LongVT~\cite{longvt2025} & \res{ag/longvt/H100/acc} & \res{ag/longvt/H100/recall} & \res{ag/longvt/H100/joint} & \res{ag/longvt/H300/acc} & \res{ag/longvt/H300/recall} & \res{ag/longvt/H300/joint} & \res{ag/longvt/H400/acc} & \res{ag/longvt/H400/recall} & \res{ag/longvt/H400/joint} & \res{ag/longvt/H1000/acc} & \res{ag/longvt/H1000/recall} & \res{ag/longvt/H1000/joint} \\
VideoChat-R1.5~\cite{yan2025videochatr15} & \res{ag/videochat/H100/acc} & \res{ag/videochat/H100/recall} & \res{ag/videochat/H100/joint} & \res{ag/videochat/H300/acc} & \res{ag/videochat/H300/recall} & \res{ag/videochat/H300/joint} & \res{ag/videochat/H400/acc} & \res{ag/videochat/H400/recall} & \res{ag/videochat/H400/joint} & \res{ag/videochat/H1000/acc} & \res{ag/videochat/H1000/recall} & \res{ag/videochat/H1000/joint} \\
VideoZoomer~\cite{videozoomer2025} & \res{ag/videozoomer/H100/acc} & \res{ag/videozoomer/H100/recall} & \res{ag/videozoomer/H100/joint} & \res{ag/videozoomer/H300/acc} & \res{ag/videozoomer/H300/recall} & \res{ag/videozoomer/H300/joint} & \res{ag/videozoomer/H400/acc} & \res{ag/videozoomer/H400/recall} & \res{ag/videozoomer/H400/joint} & \res{ag/videozoomer/H1000/acc} & \res{ag/videozoomer/H1000/recall} & \res{ag/videozoomer/H1000/joint} \\
ParaVT~\cite{yang2026paravt} & \res{ag/paravt/H100/acc} & \res{ag/paravt/H100/recall} & \res{ag/paravt/H100/joint} & \res{ag/paravt/H300/acc} & \res{ag/paravt/H300/recall} & \res{ag/paravt/H300/joint} & \res{ag/paravt/H400/acc} & \res{ag/paravt/H400/recall} & \res{ag/paravt/H400/joint} & \res{ag/paravt/H1000/acc} & \res{ag/paravt/H1000/recall} & \res{ag/paravt/H1000/joint} \\
OmniAgent~\cite{xing2026omniagent} & \res{ag/omniagent/H100/acc} & \res{ag/omniagent/H100/recall} & \res{ag/omniagent/H100/joint} & \res{ag/omniagent/H300/acc} & \res{ag/omniagent/H300/recall} & \res{ag/omniagent/H300/joint} & \res{ag/omniagent/H400/acc} & \res{ag/omniagent/H400/recall} & \res{ag/omniagent/H400/joint} & \res{ag/omniagent/H1000/acc} & \res{ag/omniagent/H1000/recall} & \res{ag/omniagent/H1000/joint} \\
\midrule
\multicolumn{13}{@{}l}{\emph{Our Methods}} \\
\rowcolor{backboneEight}
\agent{}-8B & 23.3 & 93.5 & 23.1 & 22.6 & 94.1 & 22.0 & 22.9 & 94.3 & 22.4 & 21.5 & 93.2 & 20.6 \\
\rowcolor{backboneThirtyTwo}
\agent{}-32B & 43.0 & 98.1 & 42.6 & 42.7 & 97.9 & 42.2 & 42.0 & 97.9 & 41.5 & 40.8 & 96.1 & 40.0 \\
\rowcolor{backboneTwentySeven}
\agent{}-27B* & \textbf{60.7} & \textbf{99.1} & \textbf{60.2} & \textbf{60.5} & \textbf{98.9} & \textbf{60.0} & \textbf{61.3} & \textbf{99.2} & \textbf{60.7} & \textbf{61.1} & \textbf{99.3} & \textbf{60.5} \\
\bottomrule\end{tabular}
\caption{\textbf{\bench{} results} (\%). A: accuracy, R: Evidence recall. A$\times$R is the mean of Accuracy $\times$ Recall per sample; \textbf{bold} marks the best open-model results. Dashes denote unavailable results. * means \mbox{Qwen3.8-27B}, otherwise Qwen3-VL; same in other tables.}
\label{tab:main}
\ifdefined\pairedresulttables\else\end{table*}\fi

\end{minipage}\hfill
\begin{minipage}[t]{0.365\textwidth}
\vspace{0pt}
\def\pairedresulttables{1}
\captionsetup{font=footnotesize,skip=4pt}
\ifdefined\pairedresulttables
\centering\fontsize{7.2}{8.3}\selectfont
\setlength{\tabcolsep}{2.50pt}%
\else
\begin{table*}[t]
\centering\small
\setlength{\tabcolsep}{6pt}
\fi
\begin{tabular}{@{}lccccc@{}}\toprule
 & \multicolumn{3}{c}{CVBench} & MVU-Eval & CrossVid \\
\cmidrule(lr){2-4}\cmidrule(lr){5-5}\cmidrule(lr){6-6}
Model & OA & EA & CR & Acc. & Acc. \\\midrule
\multicolumn{6}{@{}l}{\emph{Foundation MLLMs}} \\
GPT-4o & 66.9 & 70.8 & 69.1 & 55.9 & \res{public/aligned/published/gpt4o/CrossVid/MCmean} \\
Gemini 2.0 Flash & 64.5 & 67.0 & 69.4 & 56.3 & -- \\
Gemini 2.5 Pro & -- & -- & -- & 58.4 & \res{public/aligned/published/gemini25/CrossVid/MCmean} \\
Qwen2.5-VL-72B & -- & -- & -- & 57.1 & \res{public/aligned/published/qwen25_72b/CrossVid/MCmean} \\
VideoLLaMA3-7B & 53.6 & 60.3 & 57.6 & 47.5 & \res{public/aligned/published/videollama3/CrossVid/MCmean} \\
InternVL2.5-78B & -- & -- & -- & 48.7 & -- \\
\rowcolor{backboneEight}
Qwen3-VL-8B & \res{public/aligned/qwen8b/CVBench/OA} & \res{public/aligned/qwen8b/CVBench/EA} & \res{public/aligned/qwen8b/CVBench/CR} & \res{public/aligned/qwen8b/MVU-Eval/Overall} & \res{public/aligned/qwen8b/CrossVid/MCmean} \\
\rowcolor{backboneThirtyTwo}
Qwen3-VL-32B & \res{public/aligned/qwen32b/CVBench/OA} & \res{public/aligned/qwen32b/CVBench/EA} & \res{public/aligned/qwen32b/CVBench/CR} & \res{public/aligned/qwen32b/MVU-Eval/Overall} & \res{public/aligned/qwen32b/CrossVid/MCmean} \\
\rowcolor{backboneTwentySeven}
Qwen3.8-27B~\cite{qwenteam2026qwen38} & 66.1 & 70.0 & 62.3 & 54.0 & 51.7 \\
\midrule
\multicolumn{6}{@{}l}{\emph{Video reasoning and agents}} \\
Video-R1-7B~\cite{feng2025videor1} & 54.4 & 61.6 & 49.2 & -- & -- \\
PolyV~\cite{wu2026modelingcrossvisionsynergyunified} & -- & -- & 59.1 & -- & -- \\
AdSeek-8B~\cite{zhao2026singlevideosbenchmarkingactive} & -- & -- & -- & -- & 38.9 \\
SAMA~\cite{zhang2026sama} & -- & -- & -- & $50.2^{\dagger}$ & -- \\
AgentCVR-8B~\cite{qiu2026agentcvr} & -- & -- & -- & -- & 48.9 \\
\midrule
\multicolumn{6}{@{}l}{\emph{Our Methods}} \\
\rowcolor{backboneEight}
\agent{}-8B & 59.7 & 64.9 & 63.4 & 54.8 & 46.2 \\
\rowcolor{backboneThirtyTwo}
\agent{}-32B & 71.4 & 73.5 & 68.3 & 59.4 & 51.7 \\
\rowcolor{backboneTwentySeven}
\agent{}-27B* & \textbf{75.0} & \textbf{74.3} & \textbf{73.6} & \textbf{62.8} & \textbf{57.6} \\
\bottomrule\end{tabular}
\caption{\textbf{Cross-video benchmark results} (\%). CVBench~\cite{cvbench2025}: object association (OA), event association (EA) and complex reasoning (CR). Published results are from the original papers. $\dagger$: 500 questions evaluated.}
\label{tab:public-latest}
\ifdefined\pairedresulttables\else\end{table*}\fi

\end{minipage}
\end{table*}

\begin{table}[!t]
  \centering
  \captionsetup{type=figure,font=footnotesize,skip=4pt}
  \includegraphics[width=\columnwidth]{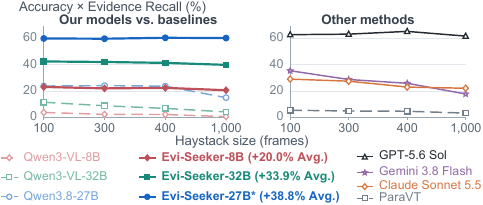}
  \caption{\textbf{Haystack-size trends on \bench{}.} Joint Acc$\,\times\,$Recall; Avg.\ is the mean gain over the matched baseline across the four haystack sizes.}
  \label{fig:scaling}
  \par\vspace{8pt}
  \begin{minipage}{\columnwidth}
    \def\stackedbreakdown{1}
    \captionsetup{type=table,font=small,skip=4pt}
    \ifdefined\stackedbreakdown\else\begin{table}[t]\fi
  \centering\fontsize{7.2}{8.3}\selectfont
  \setlength{\tabcolsep}{2pt}
  \begin{tabular}{@{}lccccccc@{}}
    \toprule
    Model & VQA & SEG & MEC & MEG-QA & MS & MV & Non-RGB \\
    \# questions & \res{n974/L1} & \res{n974/L2} & \res{n974/L3} & \res{n974/L4} & \res{n974/mstream} & \res{n974/mvideo} & \res{n974/nonrgb} \\
    \midrule
    GPT-5.6 Luna & 73.8 & 43.5 & 60.7 & 50.0 & 52.9 & 58.7 & 59.3 \\
    Gemini 3.8 Flash & 36.0 & 34.0 & 60.0 & 24.0 & 39.7 & 50.0 & 40.9 \\
    ParaVT & \res{ag/paravt/H300/by/L1} & \res{ag/paravt/H300/by/L2} & \res{ag/paravt/H300/by/L3} & \res{ag/paravt/H300/by/L4} & \res{ag/paravt/H300/by/mstream} & \res{ag/paravt/H300/by/mvideo} & \res{ag/paravt/H300/by/nonrgb} \\
    \rowcolor{backboneEight}
    Qwen3-VL-8B & \res{os/qwen3vl8b/H300/by/L1} & \res{os/qwen3vl8b/H300/by/L2} & \res{os/qwen3vl8b/H300/by/L3} & \res{os/qwen3vl8b/H300/by/L4} & \res{os/qwen3vl8b/H300/by/mstream} & \res{os/qwen3vl8b/H300/by/mvideo} & \res{os/qwen3vl8b/H300/by/nonrgb} \\
    \rowcolor{backboneThirtyTwo}
    Qwen3-VL-32B & \res{os/qwen3vl32b/H300/by/L1} & \res{os/qwen3vl32b/H300/by/L2} & \res{os/qwen3vl32b/H300/by/L3} & \res{os/qwen3vl32b/H300/by/L4} & \res{os/qwen3vl32b/H300/by/mstream} & \res{os/qwen3vl32b/H300/by/mvideo} & \res{os/qwen3vl32b/H300/by/nonrgb} \\
    \rowcolor{backboneTwentySeven}
    Qwen3.8-27B & 39.0 & 28.0 & 53.0 & 20.7 & 34.8 & 38.3 & 33.3 \\
    \midrule
    \rowcolor{backboneEight}
    \agent{}-8B & 20.5 & 23.0 & 37.0 & 9.3 & 24.9 & 28.9 & 24.9 \\
    \rowcolor{backboneThirtyTwo}
    \agent{}-32B & 51.3 & 46.0 & 56.3 & 20.0 & 48.6 & 51.1 & 46.6 \\
    \rowcolor{backboneTwentySeven}
    \agent{}-27B* & \textbf{59.0} & \textbf{75.3} & \textbf{69.6} & \textbf{39.3} & \textbf{65.5} & \textbf{65.1} & \textbf{58.8} \\
    \bottomrule
  \end{tabular}
  \caption{\textbf{Accuracy by task and evidence type} (haystack size 300). VQA, SEG, MEC and MEG-QA follow Sec.~\ref{sec:bench:task}. MS/MV denote questions whose evidence spans multiple streams/videos; Non-RGB denotes questions whose evidence includes a non-RGB stream. Bold marks the best open-weight result.}
  \label{tab:breakdown}
\ifdefined\stackedbreakdown\else\end{table}\fi

  \end{minipage}
\end{table}

\subsection{Implementation details}
\label{sec:exp:setup}
We build \agent{} on Qwen3-VL-8B and Qwen3-VL-32B~\cite{qwen3vl}, and Qwen3.8-27B~\cite{qwenteam2026qwen38}. Our training pipeline combines SFT, reinforcement learning with GRPO, and RFT, using LoRA adapters~\cite{hu2022lora}. Each training run uses a single fixed seed, and we test the main differences with 95\% paired bootstrap confidence intervals over the questions (Sec.~\ref{sec:supp:significance} in the supplement). We train and evaluate on B200 GPUs, and the RL pipeline processes about 250 to 300 questions per hour on six B200 GPUs (Sec.~\ref{sec:method:system} in the supplement). For tool calling efficiency, every model with \texttt{LOOK} is capped at 8/12/16 (successful calls/attempts/frames per call), \ie, at most 128 returned frames per question at any haystack size. \bench{} contains 974 questions evaluated at four haystack sizes, with prompts fixed within each evaluation setting. We adjust frame resolution to fit each model's context window. For evaluation, video agents receive frames with their locations, or videos assembled from them, and use their released checkpoints and native inference. All hyperparameters, model-specific settings, baseline configurations and evaluation protocols are in Sec.~\ref{sec:supp:impl} in the supplement.

\subsection{Comparison with existing methods}
\label{sec:exp:main}
Tab.~\ref{tab:main} reports the results on \bench{}, with haystack-size trends in Fig.~\ref{fig:scaling}; Tab.~\ref{tab:public-latest} reports results on three cross-video benchmarks. Sec.~\ref{sec:supp:analysis:main} in the supplement gives the full analysis. Each one-pass baseline and the \agent{} model trained from it share a row color.

\textbf{With our interface and training, \agent{} surpasses its baseline by a large margin.}
In Tab.~\ref{tab:main}, \agent{}-27B raises the joint Acc$\,\times\,$Recall of Qwen3.8-27B from 23.7\% to 60.7\% at haystack size 400 ($+37.0\%$) and its accuracy from 34.7\% to 61.3\%, and \agent{}-32B gains $+36.0\%$ at haystack size 1{,}000. Even the smallest gain, $+19.5\%$ for \agent{}-8B at haystack size 100, raises its baseline from \res{os/qwen3vl8b/H100/joint}\% to \res{ours/rft16/H100/joint}\%. \agent{}-27B is more accurate than its baseline in every task and evidence type, e.g., from 28.0\% to 75.3\% on SEG (Tab.~\ref{tab:breakdown}). 

\textbf{A stronger baseline gives a stronger agent}: although smaller, Qwen3.8-27B beats Qwen3-VL-32B (24.1\% vs. \res{os/qwen3vl32b/H300/joint}\% joint Acc$\,\times\,$Recall at haystack size 300), and after training, \agent{}-27B exceeds \agent{}-32B (60.0\% vs. 42.2\%) and gains more at every haystack size.

\textbf{After training, \agent{} reaches the level of proprietary MLLMs.} At haystack size 1{,}000, \agent{}-27B reaches 60.5\% joint Acc$\,\times\,$Recall, above GPT-5.6 Terra (\res{terra974/H1000/joint}\%) and Luna (\res{luna974/H1000/joint}\%) on the same questions and close to GPT-5.6 Sol (\res{sol/H1000/joint}\%); \agent{}-32B (40.0\%) also exceeds Luna. \agent{}-27B also exceeds Sonnet (\res{claude974/H1000/joint}\% at size 1{,}000) and Gemini in joint Acc$\,\times\,$Recall at every size; on all 974 questions at size 1{,}000, Sonnet is about as accurate (\res{claude974/H1000/acc}\% vs.\ 61.1\%) but recalls only \res{claude974/H1000/recall}\% of the evidence. In accuracy, \agent{}-27B (61.1\%) lies between Terra (\res{terra974/H1000/acc}\%) and Luna (\res{luna974/H1000/acc}\%), and outperforms both once recall is counted.

\textbf{\agent{} also leads on existing cross-video benchmarks, indicating strong generalization.} In Tab.~\ref{tab:public-latest}, all three \agent{} models improve on their baselines, while \agent{}-27B has the highest score in every column, 3.5\% to 8.1\% above the best published result on CVBench~\cite{cvbench2025}, MVU-Eval~\cite{mvueval2025} and CrossVid~\cite{crossvid2025}. In the supplement Sec.~\ref{sec:supp:single-video} we compare \textbf{results of long-video benchmarks} Video-MME \cite{fu2025videomme} and MLVU \cite{zhou2025mlvu}, on which \agent{} also beats most methods; \agent{}-8B and \agent{}-27B raise the average accuracy from 61.5\% to 68.8\% and from 70.3\% to 78.6\%.

\textbf{High accuracy does not imply that the evidence was found; \agent{} achieves both.} At size 300, Sonnet and Terra are more accurate than \agent{}-27B (\res{claude974/H300/acc}\% and \res{terra974/H300/acc}\% vs.\ 60.5\%), yet cite only \res{claude974/H300/recall}\% and \res{terra974/H300/recall}\% of the evidence. \agent{}-27B retrieves 98.9\% and leads in joint Acc$\,\times\,$Recall (60.0\% vs.\ \res{claude974/H300/joint}\% and \res{terra974/H300/joint}\%).

\textbf{\agent{} finds nearly all the evidence, and its lead grows on the hardest questions.}
\label{sec:exp:breakdown}
At size 300, the four citing video agents recall \mbox{10.9--37.7\%} of the evidence and \agent{}-8B \res{ours/rft16/H300/recall}\% (Tab.~\ref{tab:main}). In Tab.~\ref{tab:breakdown}, \agent{}-27B is more accurate on multi-stream and multi-video questions than overall (65.5\% and 65.1\% vs.\ 60.5\%), whereas its baseline changes little (34.8\% and 38.3\% vs.\ 35.1\%); with only 27B parameters, it exceeds GPT-5.6 Luna on these questions (52.9\% and 58.7\%) and on SEG (75.3\% vs.\ 43.5\%). On MEG-QA, which requires both the codes and the options, it reaches 39.3\%, almost twice its baseline (20.7\%), but stays below Luna (50.0\%).

\begin{table}[t]
\centering\fontsize{7.2}{8.3}\selectfont
\setlength{\tabcolsep}{3pt}\renewcommand{\arraystretch}{0.92}%
\begin{tabular}{@{}>{\raggedright\arraybackslash}p{\dimexpr\linewidth-136pt-8\tabcolsep\relax}*{4}{>{\raggedleft\arraybackslash}p{34pt}}@{}}\toprule
Haystack size & 100 & 300 & 400 & 1{,}000 \\\midrule
GPT-5.6 Sol & 72.6 & 78.7 & 78.7 & 72.6 \\
GPT-5.6 Terra & 52.7 & 49.7 & 50.3 & 47.9 \\
GPT-5.6 Luna & 44.4 & 47.7 & 45.5 & 37.7 \\
Claude Sonnet 5.5 & 28.8 & 28.5 & 18.7 & \res{claude974/H1000/negative_joint} \\ %
Gemini 3.8 Flash & 59.7 & 46.9 & 44.4 & 44.4 \\
\rowcolor{backboneEight}
Qwen3-VL-8B & 0.0 & 0.0 & 0.0 & 0.0 \\
\rowcolor{backboneThirtyTwo}
Qwen3-VL-32B & 6.8 & 7.0 & 5.7 & 15.8 \\
\rowcolor{backboneTwentySeven}
Qwen3.8-27B & 15.2 & 15.8 & 17.1 & 8.6 \\
\midrule
LongVT & 3.7 & 1.5 & 0.7 & 0.1 \\
VideoChat-R1.5 & 10.3 & 12.2 & 12.4 & 6.2 \\ %
VideoZoomer & 2.1 & 1.6 & 2.4 & 2.0 \\ %
ParaVT & 1.5 & 0.7 & 0.7 & 0.0 \\
\midrule
\rowcolor{backboneEight}
\agent{}-8B & 21.3 & 23.4 & 23.1 & 21.4 \\
\rowcolor{backboneThirtyTwo}
\agent{}-32B & 36.9 & 37.0 & 36.9 & 37.0 \\
\rowcolor{backboneTwentySeven}
\agent{}-27B* & 55.7 & 57.9 & 56.4 & 57.9 \\
\bottomrule\end{tabular}
\caption{\textbf{Negative recognition results} (\%, joint Acc$\,\times\,$Recall on the 134 negative questions).}
\label{tab:negative}
\end{table}

\textbf{\agent{} recognizes absent targets better than every other open model.}
\label{sec:exp:negative}
On negative questions (Tab.~\ref{tab:negative}), \agent{}-27B reaches 55.7\% to 57.9\% joint Acc$\,\times\,$Recall, against 8.6\% to 17.1\% for its baseline. It also exceeds Terra, Luna and Sonnet at every size.

\subsection{Ablation and qualitative analysis}
\label{sec:exp:ablation}
\begin{table}[t]
\centering\footnotesize
\renewcommand{\arraystretch}{0.96}
\setlength{\tabcolsep}{2.6pt}
\begin{tabular}{@{}>{\raggedright\arraybackslash}p{\dimexpr\columnwidth-87pt-6\tabcolsep\relax}*{3}{>{\raggedleft\arraybackslash}p{29pt}}@{}}
\toprule
Setting & Acc & Recall & A$\times$R \\
\midrule
\rowcolor{black!4}
\multicolumn{4}{@{}l@{}}{\textbf{Training stages (cumulative)}} \\
Qwen3-VL-8B & \res{os/qwen3vl8b/H300/acc} & \res{os/qwen3vl8b/H300/recall} & \res{os/qwen3vl8b/H300/joint} \\
+ Skim and \texttt{LOOK} (no training) & 15.6 & 60.4 & 9.8 \\
+ SFT & 21.1 & 89.8 & 20.1 \\
+ RL (GRPO) & 22.1 & 93.8 & 21.4 \\
\rowcolor{backboneEight}
+ RFT (\textbf{\agent{}-8B}) & 22.6 & 94.1 & 22.0 \\
\midrule
\rowcolor{black!4}
\multicolumn{4}{@{}l@{}}{\textbf{Reward ablations} (separate)} \\
w/o evidence reward & 17.5 & 40.8 & 9.6 \\
w/o information gain & 20.3 & 88.7 & 19.3 \\
w/o proximity credit & 21.7 & 91.8 & 20.0 \\
w/o tool cost & 22.1 & 93.4 & 20.8 \\
w/o step-level advantage & 19.7 & 88.3 & 18.9 \\
\bottomrule
\end{tabular}
\caption{\textbf{Training and reward ablations} (8B; haystack size 300). Training stages are cumulative. Reward variants use the full GRPO reward as reference. A$\times$R is joint Acc$\,\times\,$Recall.}
\label{tab:ablation}
\end{table}

Tab.~\ref{tab:ablation} isolates the training stages and the reward components of the 8B model. Further ablations, such as those of the hyperparameters, are in Sec.~\ref{sec:supp:ablations} in the supplement.

\textbf{SFT, RL and RFT each improve \agent{}.} Without training, the skim and \texttt{LOOK} already raise the joint Acc$\,\times\,$Recall of Qwen3-VL-8B from \res{os/qwen3vl8b/H300/joint}\% to 9.8\%. SFT raises the accuracy from 15.6\% to 21.1\%, GRPO raises the recall from 89.8\% to 93.8\% and the joint Acc$\,\times\,$Recall from 20.1\% to 21.4\%, and RFT raises it further to 22.0\%. Sec.~\ref{sec:supp:significance} in the supplement gives paired bootstrap CIs for these stages.

\textbf{Every reward component contributes, and the evidence reward matters most.} Compared with the full GRPO reward (21.4\% joint Acc$\,\times\,$Recall), removing the evidence reward lowers the recall from 93.8\% to 40.8\% and the joint Acc$\,\times\,$Recall to 9.6\%, below that of the SFT model. Removing information gain, proximity credit or tool cost lowers it to 19.3\%, 20.0\% and 20.8\%, and an episode-level instead of a step-level advantage lowers it to 18.9\%. 

\begin{figure}[t]
 \centering\includegraphics[width=\columnwidth]{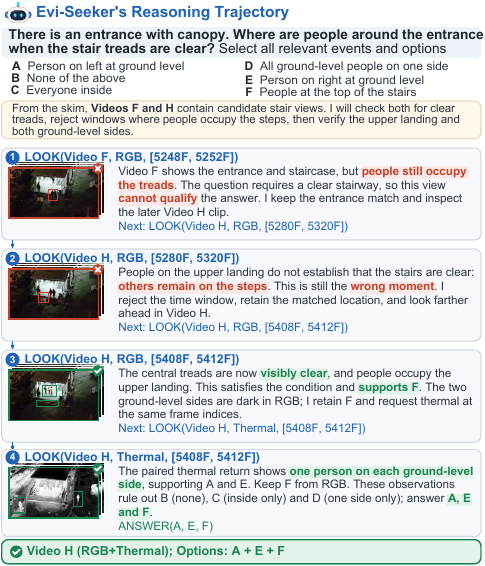}
 \caption{\textbf{Evidence seeking at the entrance.} Expanding the overview in Fig.~\ref{fig:teaser}(b), \agent{} rejects two occupied-tread windows, locates a clear-tread segment in Video H, and combines \textbf{RGB} evidence with \textbf{thermal} evidence. The answer identifies two streams and selects A, E and F. }
 \label{fig:qualitative}
\end{figure}

\textbf{Qualitative analysis.} Fig.~\ref{fig:qualitative} shows how \textbf{the skim, the plan, verification and the evidence rewards work together}. The agent plans its windows from the skim, rejects two windows with people still on the treads, and turns to the thermal stream where RGB is too dark. Figs.~\ref{fig:supp:additional-one} and~\ref{fig:supp:additional-two} in the supplement show the other tasks.
\vspace{-4pt}
\section{Conclusion}
\label{sec:conclusion}
We introduced \bench{} to evaluate evidence seeking and reasoning in multi-video, multi-stream haystacks, and \agent{}, which is trained with evidence rewards to seek and verify evidence. It far exceeds its baselines and is comparable to proprietary MLLMs on \bench{} and public cross-video benchmarks. Limitation is in Sec. \ref{sec:supp:limits}.

\iffinalversion\else\clearpage\fi  %
\label{maintext:end}
\section*{LLM Usage Statement}
We use LLM agent (e.g., GPT-6.1-sol and Claude Code with Claude Opus 5.5) to build the software framework and to run model training. The APIs of MLLMs (GPT-5.6, Gemini 3.8 Flash and Claude Sonnet 5.5) are used to build the dataset, e.g., for annotation. We write the manuscript ourselves and polish it with LLMs.
{\small
\bibliographystyle{ieeenat_fullname}
\bibliography{refs}
}
\clearpage
\maketitlesupplementary
\appendix
\setcounter{equation}{0}
\setcounter{table}{0}
\setcounter{figure}{0}
\renewcommand{\theHequation}{supp.\arabic{equation}}
\renewcommand{\theHtable}{supp.\arabic{table}}
\renewcommand{\theHfigure}{supp.\arabic{figure}}
\renewcommand{\thesection}{S\arabic{section}}
\renewcommand{\theequation}{S\arabic{equation}}
\renewcommand{\thetable}{S\arabic{table}}
\renewcommand{\thefigure}{S\arabic{figure}}
\section{Overview}
\label{sec:supp:guide}
This supplement follows the order of the main text. Sec.~\ref{sec:supp:sources} details the benchmark: source datasets, tasks, negative questions and the construction pipeline. Sec.~\ref{sec:supp:impl} collects the implementation details: evaluation protocol and metrics, reward, training, asynchronous system, and evaluation settings and baselines. Sec.~\ref{sec:supp:analysis} complements the comparison with existing methods, including the \textbf{long-video benchmark comparison}, and Sec.~\ref{sec:supp:ablations} the ablation study. Secs.~\ref{sec:supp:teaser} and~\ref{sec:supp:additional-analysis} present the running example and additional qualitative cases, and Sec.~\ref{sec:supp:limits} discusses limitations and future work.

\section{Source datasets, tasks and construction}
\label{sec:supp:sources}

Questions are built on 22 public datasets that cover daily activities, egocentric procedures, driving, aerial and ground tracking, and surgery (Fig.~\ref{fig:stats}c):
NTU RGB+D~\cite{shahroudy2016ntu,liu2019ntu120}, ThermEval~\cite{thermeval}, Drive\&Act~\cite{martin2019driveact}, Thermal-IM~\cite{thermalim}, Toyota Smarthome~\cite{das2019toyota}, VTUAV~\cite{zhang2022vtuav}, HoloAssist~\cite{wang2023holoassist}, EPIC-KITCHENS~\cite{damen2022epic}, MMHA-28~\cite{mmha28}, IndEgo~\cite{indego}, LasHeR~\cite{li2021lasher}, PKU-MMD~\cite{liu2017pkummd}, Ego-Exo4D~\cite{grauman2024egoexo4d}, FLIR ADAS~\cite{flir_adas}, CaptainCook4D~\cite{peddi2024captaincook4d}, MECCANO~\cite{ragusa2021meccano,ragusa2023meccano}, 4D-OR~\cite{ozsoy2022_4dor}, Assembly101~\cite{sener2022assembly101}, nuScenes~\cite{caesar2020nuscenes}, VidChapters~\cite{yang2023vidchapters}, TimeRFT~\cite{timerft} and MVOR~\cite{srivastav2018mvor}.
Fig.~\ref{fig:stats}(c) marks the input types available in the source datasets. The reference evidence includes RGB frames for 783 questions, thermal or infrared frames for 239, depth or 3D frames for 76, and structured streams such as skeleton tables and rendered sensor readings for 47.
Some questions cannot be answered from one modality: in a dark scene a person may be visible only in thermal, while the color of their clothing is visible only in RGB.

\paragraph{Example questions.}
The four tasks are defined by output form, and we do not divide a task into subtypes. Tab.~\ref{tab:supp:examples} quotes example questions of each task to show the range of content. The examples are not categories: one question can combine several of the aspects that they show.

\paragraph{Negative questions.}
\bench{} has 134 negative questions: 42 in Video QA, 27 in SEG, 36 in MEC and 29 in MEG-QA. As in Sec.~\ref{sec:bench:task}, a negative question tests whether the model recognizes that what is asked for is not there: its target is absent. In SEG and MEC, a question is negative exactly when its correct answer is an empty set of codes or a count of zero (63 questions). All 134 negative questions form the negative-recognition evaluation (Sec.~\ref{sec:exp:negative}). A prediction is correct only if its native answer matches the reference answer; invalid outputs count as errors. In Video QA and MEG-QA, negative questions are tagged during annotation. A SEG or MEC question that contains a negated condition (e.g., ``no hand appears in the frame'') but has a non-empty answer is not negative. To author a negative question, a dedicated prompt asks the annotation agent to write a question whose target is absent; an object that is cropped or occluded is not observable and does not count as absent. A negative answer key is never obtained by complementing a positive one. Absence is judged over the declared candidate scope, not over the whole haystack (Sec.~\ref{sec:supp:protocol}): the reference evidence of a negative question includes the frames of all its candidate segments, which a model must inspect to conclude that none matches.

\begin{table*}[t]
\centering\footnotesize
\setlength{\tabcolsep}{5pt}
\begin{tabular}{@{}>{\raggedright\arraybackslash}p{.20\textwidth}r>{\raggedright\arraybackslash}p{.72\textwidth}@{}}\toprule
Task & \# & Example questions \\
\midrule
\textbf{Video QA}\newline Output: every correct option & 195 & \textbullet~Select every supplied camera image in which a yellow taxi is visibly present. \newline \textbullet~Which statements are visibly true? ``A wooden desk is at image-left.'' \newline \textbullet~Which action is shown across the ordered observations? ``Portioning green pasta from the pan into two food containers.'' \\
\midrule
\textbf{Single Event Grounding (SEG)}\newline Output: frame reference codes of all matching segments & 239 & \textbullet~Return every code where the driver visibly wears a light-colored jacket. \newline \textbullet~Return every evidence code for which the person is seated in every supplied frame under that code. \newline \textbullet~Which supplied depth observation depicts the same sampled scene moment as the uncoded RGB reference image? \newline \textbullet~Return every code where both hands visibly hold the same rectangular mesh basket above the table. \\
\midrule
\textbf{Video Multi-Event Counting (MEC)}\newline Output: a count & 270 & \textbullet~How many of the supplied RGB frames show a roadway whose visible surface is clearly cobblestone rather than asphalt? \newline \textbullet~How many cordless drills are clearly visible on the tabletop? \newline \textbullet~Across the ordered frames, how many completed standing-to-seated transitions occur? Count the continuous lowering sequence once, not each seated frame. \newline \textbullet~Across all supplied observations, how many distinct sampled scene moments remain after matching RGB/depth observations that visibly depict the same moment? \\
\midrule
\textbf{Multi-Event Grounding \& Video QA (MEG-QA)}\newline Output: frame reference codes and every correct option & 270 & \textbullet~Locate the observation where an opened newspaper spans the driver's chest. In that grounded observation, which statements are visibly true? \newline \textbullet~Which visible interaction best accounts for the lens being seated on the camera in the final observation? \newline \textbullet~Locate the procedure whose initial visible configuration matches the reference image. If it were replaced with the other complete recorded procedure, which visible changes or endpoint statements would be supported? \newline \textbullet~Locate the paired group whose thermal view shows both hands holding one object near the chest. In that paired group, which statements are visibly true? ``The held object is blue in RGB.'' \\
\midrule Total & 974 & \\
\bottomrule\end{tabular}
\caption{Example questions of the four tasks of \bench{}, quoted from the benchmark (some in shortened form or followed by one of their options). The examples show the range of content within a task; they are not a classification of the questions.}
\label{tab:supp:examples}
\end{table*}

\begin{table*}[t]
\centering\small
\newcommand{\cmpyes}{\ding{51}}
\newcommand{\cmpno}{\textcolor{black!35}{\ding{55}}}
\setlength{\tabcolsep}{6pt}
\begin{tabular}{@{}llcccc@{}}
\toprule
Setting & Inputs & \shortstack{Multi-\\video} & \shortstack{Thermal/\\depth} & \shortstack{Evidence\\retrieval} & \shortstack{Evidence\\scored} \\
\midrule
Long-video QA~\cite{fu2025videomme,wu2024longvideobench,zhou2025mlvu} & One RGB video, optional audio/subtitles & \cmpno & \cmpno & \cmpno & \cmpno \\
Cross-video QA~\cite{cvbench2025,mvueval2025,crossvid2025} & Several RGB videos or views & \cmpyes & \cmpno & \cmpno & $\triangle$ \\
AVHaystacks/MAGNET~\cite{chowdhury2025magnet} & Audio and video & \cmpyes & \cmpno & \cmpyes & \cmpyes \\
MultiHaystack~\cite{xu2026multihaystack} & Images, videos, documents & \cmpyes & \cmpno & \cmpyes & \cmpyes \\
\rowcolor{black!4}
\bench{} (ours) & RGB, multi-cameras, thermal/IR, depth/3D & \cmpyes & \cmpyes & \cmpyes & \cmpyes \\
\bottomrule
\end{tabular}
\caption{\textbf{Comparison with existing benchmarks.} $\triangle$: CrossVid scores temporal intervals for one task. Evidence retrieval and scoring predate this work; \bench{} adds thermal, depth and structured streams, a budgeted \texttt{LOOK} tool, and replayable calls that supervise how the evidence is acquired.}
\label{tab:compare}
\end{table*}

\subsection{Construction pipeline}
\label{sec:supp:construction}
Fig.~\ref{fig:benchmark}(a) shows the pipeline: evidence mining from the source pool, haystack assembly and LLM annotation. Its outputs are the benchmark questions, the RL questions and the SFT trajectories; the steps are detailed below.

\paragraph{Source observations and evidence mining.}
Recordings are grouped by source capture; the streams of one capture belong to one video. The pool includes RGB, multiple camera views, depth, thermal or infrared and gaze streams. Captures that come with labels enter evidence mining directly. Captures without labels first receive automatic labels, which are treated as candidates and not as ground truth. Evidence mining locates the events in the source videos that can support a visual question. Every piece of evidence is an event observed in the source media, not a synthetic image inserted into a video.

\paragraph{Evidence indexing and verification.}
The annotations and coordinates of each source dataset are converted to a common index of video, stream and time. Each candidate event is stored with the frames that show it and with their image hashes. Two independent LLM checkers inspect each candidate against its frames. If both accept, the candidate is kept; if they disagree, the candidate is revised once and both checks run again; if both reject, it is dropped. A candidate that is still unresolved after one revision is excluded. This step checks the mined candidates before any question is written; the later checks cover the questions and the trajectories.

\paragraph{Haystack assembly and question writing.}
The accepted evidence and further source frames are assembled into multi-video, multi-stream haystacks. LLM annotation agents write questions of the four tasks about this evidence: the question, the options and the typed answer, from the annotations and the frames. Each reference frame is stored with its video, stream, timestamp and image hash.

\paragraph{Trajectory generation and checks.}
Trajectory generation produces, for each question, a plan, executed \texttt{LOOK} calls with their returned frames, and an answer. Three automatic checks follow. An independent LLM solver answers the question from the inputs of the model, without the answer key. An LLM reviewer compares the question, the options, the answer and the reference frames with the frames themselves. A replay of the \texttt{LOOK} calls must return every reference frame byte for byte. A failed item is repaired and rechecked once, and dropped if it fails again. Only the questions and trajectories that pass enter the data.

\paragraph{Human quality audit.}
The data are too large to verify every item, so we spot-checked their quality by hand before batch generation. Annotators reviewed 100 items of the SFT data, each a question with its reference evidence, on two criteria: the question is valid and sufficiently difficult, and its reference evidence is reasonable, unambiguous and complete. 81\% of the items passed. Failed items went through the repair step of the pipeline and a second human check before entering the data. After the pipeline was revised, the pass rate rose to 85\%, and the data were then generated in batch.

\paragraph{Distractors and haystack sizes.}
Each question is evaluated at haystack sizes 100, 300, 400 and 1{,}000, measured by the total number of frames.
The haystacks are nested: every frame of a smaller haystack is also in every larger one (verified by image hash for all 974 questions), so the question, answer and reference evidence are identical and only distractors are added.
A haystack contains two kinds of distractors.
\emph{Look-alike candidates} lie inside the scope of the question. Evidence mining groups related clips, and every clip in a group becomes a coded candidate segment, although only some satisfy the query. A SEG question has 6.3 candidate segments on average, of which 1.5 match; a MEG-QA question has 7.2, of which 1.4 match; and a MEC question counts over 6.1 coded candidates. The candidates of a question come from 1.2 (SEG) to 1.7 (MEC) videos on average, so most look-alikes are other moments or streams of the videos that hold the matching segments; in 46 grounding questions, a non-matching candidate comes from a different video than every matching one. Because a candidate can be excluded only by inspecting it, the frames of all candidates are part of the reference evidence.
\emph{Filler} lies outside the scope. The filler videos are drawn at random, with a seed fixed by the question identifier, from a pool of videos unrelated to the question, and each contributes evenly spaced frames. This selection uses no answer or reference label, and filler frames never count as evidence.
Going from haystack size 100 to 300 samples the same filler videos more densely, while sizes 400 and 1{,}000 add 100 and a further 600 frames from videos and streams not used before. The haystack thus grows from 9.2 videos and 11.3 streams per question on average at size 100 to 18.3 videos and 34.4 streams at size 1{,}000 (Fig.~\ref{fig:stats}d). Every haystack therefore contains several videos and streams, even when the evidence of a question lies in one stream; the multi-stream, multi-video and non-RGB subsets (414, 235 and 354 questions) are defined by where the reference evidence lies.
The target sizes are met approximately: the haystacks hold 80--120, 200--400, 300--500 and 900--1{,}100 frames, with means of 100.0, 299.9, 399.9 and 999.9.
A question has a median of 6 and at most 24 reference frames.
Haystack size 300 is the reference condition; size 1{,}000 exceeds the native context of the open models we evaluate in the one-pass protocol.

\paragraph{SFT trajectories.}
The 7{,}618 SFT trajectories are demonstrations: an annotation agent generates each one from a checked question and its reference evidence, in the interaction format of \agent{} (skim, \texttt{LOOK} calls with their returned frames, and a typed answer). All 29{,}323 \texttt{LOOK} calls are executed in the haystack, and their returned frames are verified against the stored image hashes. The calls are not restricted to the reference evidence: 1{,}618 trajectories (21\%) contain a self-correction, in which a call that returns no reference frame is followed by a call that returns one.
By the origin of the question and of its check, 5{,}264 trajectories are generated directly from the reference evidence; 1{,}214 come from questions that a solver answered with \texttt{LOOK} and without the answer key; 300 come from negative questions; 755 come from two-attempt records, in which a first answer (given by a solver or taken from a distractor option) is checked against further \texttt{LOOK} returns and then kept or corrected; and 85 are replays or re-checks of earlier items. In every trajectory, all turns before the final answer are \texttt{LOOK} calls, so the first answer of a two-attempt record is not a training target.

\section{Implementation details}
\label{sec:supp:impl}
\label{sec:supp:external-overlap}
This section collects the settings summarized in Sec.~\ref{sec:exp:setup}: the input and scoring protocols, reward coefficients, training hyperparameters, implementation of the training system, and model-specific baseline settings. Each training run uses a single fixed seed, and prompts are fixed within each evaluation setting.

\paragraph{Key hyperparameters.}
The SFT role weights are $(\alpha,\beta,\gamma)=(0.5,0.4,0.1)$. The evidence and answer weights are $(\lambda_1,\lambda_2)=(0.45,0.20)$, $\eta=2$ and $(\mu_1,\mu_2)=(1.2,0.2)$. The call-cost parameters are $c_0=0.005/B$, $c_{\rm idle}=0.02$ and $c_{\rm inv}=0.20$, where $B$ is the allowed number of successful \texttt{LOOK} calls. The definitions, optimizer settings and differences between model sizes are specified below.

\subsection{Evaluation protocol and metrics}
\label{sec:supp:protocol}
\begin{figure*}[t]
\centering
\newcommand{\pbtext}{\fontencoding{T1}\fontfamily{pcr}\fontsize{6}{7}\selectfont\raggedright\frenchspacing\hyphenchar\font=-1 }
\newcommand{\pbnote}[1]{{\normalfont\sffamily\itshape\fontsize{6}{7}\selectfont\color{black!55}[#1]}}
\newcommand{\pbhead}[1]{\par\vspace{2.5pt}\noindent\colorbox{black!10}{\parbox{\dimexpr\linewidth-2\fboxsep\relax}{\normalfont\sffamily\bfseries\fontsize{6.5}{7.5}\selectfont #1}}\par\vspace{1.5pt}}
\setlength{\fboxsep}{2pt}
\fbox{%
\begin{minipage}[t]{0.485\textwidth}\vspace{0pt}\setlength{\parindent}{0pt}
\pbhead{System instruction}
\pbtext Solve this PUBLIC question using actual visual observations. Keep every previous observation and tool result in this same-{}question context. Your native final answer must have this key structure:\allowbreak{} \{\allowbreak{}\textquotedbl{}codes\textquotedbl{}:\allowbreak{}[\allowbreak{}\textquotedbl{}selected question-{}facing codes\textquotedbl{}]\}. \pbnote{...} If unable to answer,{}\allowbreak{} return \textquotedbl{}ABSTAIN\textquotedbl{}. Do not emit an internal reasoning transcript. An action is intermediate,{}\allowbreak{} not a final answer. For an action emit exactly one complete <{}tool\_\allowbreak{}call>{}\allowbreak{}\{\allowbreak{}\textquotedbl{}name\textquotedbl{}:\allowbreak{}\textquotedbl{}look\textquotedbl{},{}\allowbreak{}\textquotedbl{}arguments\textquotedbl{}:\allowbreak{}\{\allowbreak{}\textquotedbl{}video\textquotedbl{}:\allowbreak{}\textquotedbl{}canonical video\textquotedbl{},{}\allowbreak{}\textquotedbl{}stream\textquotedbl{}:\allowbreak{}\textquotedbl{}canonical stream\textquotedbl{},{}\allowbreak{}\textquotedbl{}start\textquotedbl{}:\allowbreak{}0,{}\allowbreak{}\textquotedbl{}end\textquotedbl{}:\allowbreak{}0\}\}<{}/\allowbreak{}tool\_\allowbreak{}call>{}\allowbreak{},{}\allowbreak{} then wait. \pbnote{...} After a tool result arrives,{}\allowbreak{} use its actual images plus previous images to decide whether to inspect another range,{}\allowbreak{} recheck an earlier interpretation,{}\allowbreak{} or finalize. \pbnote{...} Budget:\allowbreak{}8 successful LOOKs,{}\allowbreak{}12 attempts,{}\allowbreak{}at most16frames per LOOK. Narrow requested ranges. Failed actions consume attempts and return their real errors. \pbnote{...} You MUST acquire actual target observations with at least one successful LOOK before a final answer is valid. Choose the video,{}\allowbreak{} stream and range yourself from the PUBLIC catalog. Continue to inspect/\allowbreak{}recheck only when necessary,{}\allowbreak{} then answer. If unable to obtain adequate evidence within budget,{}\allowbreak{} return ABSTAIN; do not guess from code names. \pbnote{... definition of the \texttt{look} tool}\par
\pbhead{User turn, part 1: skim}
\pbtext Initial gold-{}blind SKIM:\allowbreak{} several stored observations per video/\allowbreak{}stream,{}\allowbreak{} sampled evenly across each stream and shown in coordinate order (3-{}6 tiles per stream),{}\allowbreak{} all streams covered. Footer a=\allowbreak{} is the exact original archive coordinate,{}\allowbreak{} not necessarily seconds. Retrieve original images with LOOK before answering. \newline [\allowbreak{}\{\allowbreak{}\textquotedbl{}video\textquotedbl{}:\allowbreak{}\textquotedbl{}video\_\allowbreak{}2cbec4d4b8ce\textquotedbl{},{}\allowbreak{}\textquotedbl{}stream\textquotedbl{}:\allowbreak{}\textquotedbl{}cam2\textquotedbl{},{}\allowbreak{}\textquotedbl{}available\_\allowbreak{}coordinates\textquotedbl{}:\allowbreak{}[\allowbreak{}0.0,{}\allowbreak{}76.6],{}\allowbreak{}\textquotedbl{}observations\textquotedbl{}:\allowbreak{}19,{}\allowbreak{}\textquotedbl{}coordinate\_\allowbreak{}kind\textquotedbl{}:\allowbreak{}\textquotedbl{}original\_\allowbreak{}archive\_\allowbreak{}coordinate\_\allowbreak{}no\_\allowbreak{}unit\_\allowbreak{}conversion\textquotedbl{},{}\allowbreak{}\textquotedbl{}tiles\textquotedbl{}:\allowbreak{}6\},{}\allowbreak{} \pbnote{... four streams} \{\allowbreak{}\textquotedbl{}video\textquotedbl{}:\allowbreak{}\textquotedbl{}video\_\allowbreak{}8f09dcb01133\textquotedbl{},{}\allowbreak{}\textquotedbl{}stream\textquotedbl{}:\allowbreak{}\textquotedbl{}rgb\textquotedbl{},{}\allowbreak{}\textquotedbl{}available\_\allowbreak{}coordinates\textquotedbl{}:\allowbreak{}[\allowbreak{}107.0,{}\allowbreak{}2074.0],{}\allowbreak{}\textquotedbl{}observations\textquotedbl{}:\allowbreak{}5,{}\allowbreak{}\textquotedbl{}coordinate\_\allowbreak{}kind\textquotedbl{}:\allowbreak{}\textquotedbl{}original\_\allowbreak{}archive\_\allowbreak{}coordinate\_\allowbreak{}no\_\allowbreak{}unit\_\allowbreak{}conversion\textquotedbl{},{}\allowbreak{}\textquotedbl{}tiles\textquotedbl{}:\allowbreak{}6\},{}\allowbreak{} \pbnote{... three streams} ] \pbnote{five skim sheets as images; the third is shown on the right}\par
\pbhead{User turn, part 2: question, haystack and candidate frames}
\pbtext \{\allowbreak{}\textquotedbl{}sample\_\allowbreak{}id\textquotedbl{}:\allowbreak{} \textquotedbl{}b600\_\allowbreak{}test\_\allowbreak{}000254\textquotedbl{},{}\allowbreak{} \textquotedbl{}haystack\_\allowbreak{}profile\textquotedbl{}:\allowbreak{} \{\allowbreak{}\textquotedbl{}sample\_\allowbreak{}id\textquotedbl{}:\allowbreak{} \textquotedbl{}b600\_\allowbreak{}test\_\allowbreak{}000254\textquotedbl{},{}\allowbreak{} \textquotedbl{}videos\textquotedbl{}:\allowbreak{} [\allowbreak{} \pbnote{... three videos} \{\allowbreak{}\textquotedbl{}video\textquotedbl{}:\allowbreak{} \textquotedbl{}video\_\allowbreak{}8f09dcb01133\textquotedbl{},{}\allowbreak{} \textquotedbl{}streams\textquotedbl{}:\allowbreak{} [\allowbreak{}\{\allowbreak{}\textquotedbl{}stream\textquotedbl{}:\allowbreak{} \textquotedbl{}rgb\textquotedbl{},{}\allowbreak{} \textquotedbl{}available\_\allowbreak{}coordinate\textquotedbl{}:\allowbreak{} [\allowbreak{}107.0,{}\allowbreak{} 2074.0],{}\allowbreak{} \textquotedbl{}available\_\allowbreak{}stored\_\allowbreak{}coordinates\textquotedbl{}:\allowbreak{} [\allowbreak{}107.0,{}\allowbreak{} 599.0,{}\allowbreak{} 1091.0,{}\allowbreak{} 1583.0,{}\allowbreak{} 2074.0],{}\allowbreak{} \textquotedbl{}coordinate\_\allowbreak{}types\textquotedbl{}:\allowbreak{} [\allowbreak{}\textquotedbl{}native\_\allowbreak{}frame\_\allowbreak{}index\textquotedbl{}],{}\allowbreak{} \textquotedbl{}stored\_\allowbreak{}observations\textquotedbl{}:\allowbreak{} 5,{}\allowbreak{} \textquotedbl{}cross\_\allowbreak{}stream\_\allowbreak{}synchronization\_\allowbreak{}asserted\textquotedbl{}:\allowbreak{} false\}],{}\allowbreak{} \textquotedbl{}stored\_\allowbreak{}observations\textquotedbl{}:\allowbreak{} 5\} \pbnote{... three videos} \textquotedbl{}question\textquotedbl{}:\allowbreak{} \textquotedbl{}Which supplied segment shows the white car isolated near the center of the open tiled plaza,{}\allowbreak{} with no person touching it and no side door visibly open?\textquotedbl{} \pbnote{...} \textquotedbl{}limits\textquotedbl{}:\allowbreak{} \{\allowbreak{}\textquotedbl{}successful\_\allowbreak{}looks\textquotedbl{}:\allowbreak{} 8,{}\allowbreak{} \textquotedbl{}attempts\textquotedbl{}:\allowbreak{} 12,{}\allowbreak{} \textquotedbl{}frames\_\allowbreak{}per\_\allowbreak{}look\textquotedbl{}:\allowbreak{} 16\} \pbnote{...} \textquotedbl{}reference\_\allowbreak{}aliases\textquotedbl{}:\allowbreak{} [\allowbreak{}\{\allowbreak{}\textquotedbl{}legacy\_\allowbreak{}video\textquotedbl{}:\allowbreak{} \textquotedbl{}view\_\allowbreak{}a\textquotedbl{},{}\allowbreak{} \textquotedbl{}legacy\_\allowbreak{}archive\_\allowbreak{}video\textquotedbl{}:\allowbreak{} \textquotedbl{}v01\textquotedbl{},{}\allowbreak{} \textquotedbl{}legacy\_\allowbreak{}stream\textquotedbl{}:\allowbreak{} \textquotedbl{}rgb\textquotedbl{},{}\allowbreak{} \textquotedbl{}legacy\_\allowbreak{}coordinate\textquotedbl{}:\allowbreak{} 107.0,{}\allowbreak{} \textquotedbl{}frame\_\allowbreak{}uid\textquotedbl{}:\allowbreak{} \textquotedbl{}fr000001\textquotedbl{},{}\allowbreak{} \pbnote{...} \textquotedbl{}video\textquotedbl{}:\allowbreak{} \textquotedbl{}video\_\allowbreak{}8f09dcb01133\textquotedbl{},{}\allowbreak{} \textquotedbl{}stream\textquotedbl{}:\allowbreak{} \textquotedbl{}rgb\textquotedbl{},{}\allowbreak{} \textquotedbl{}coordinate\textquotedbl{}:\allowbreak{} 107.0,{}\allowbreak{} \textquotedbl{}coordinate\_\allowbreak{}type\textquotedbl{}:\allowbreak{} \textquotedbl{}native\_\allowbreak{}frame\_\allowbreak{}index\textquotedbl{},{}\allowbreak{} \pbnote{... four more frames of this stream: 599.0, 1091.0, 1583.0, 2074.0} \textquotedbl{}response\_\allowbreak{}contract\textquotedbl{}:\allowbreak{} \{\allowbreak{}\textquotedbl{}default\_\allowbreak{}wire\_\allowbreak{}format\textquotedbl{}:\allowbreak{} \{\allowbreak{}\textquotedbl{}codes\textquotedbl{}:\allowbreak{} [\allowbreak{}\textquotedbl{}CODE\textquotedbl{}]\},{}\allowbreak{} \textquotedbl{}rule\textquotedbl{}:\allowbreak{} \textquotedbl{}Return exactly one JSON object with only key codes. codes is the complete unique subset of legal PUBLIC answer codes in PUBLIC order; return an empty array when none.\textquotedbl{} \pbnote{...}\par
\end{minipage}\hspace{0.012\textwidth}%
\begin{minipage}[t]{0.485\textwidth}\vspace{0pt}\setlength{\parindent}{0pt}
\pbhead{User turn, skim sheet 3 of 5}
\includegraphics[width=\linewidth]{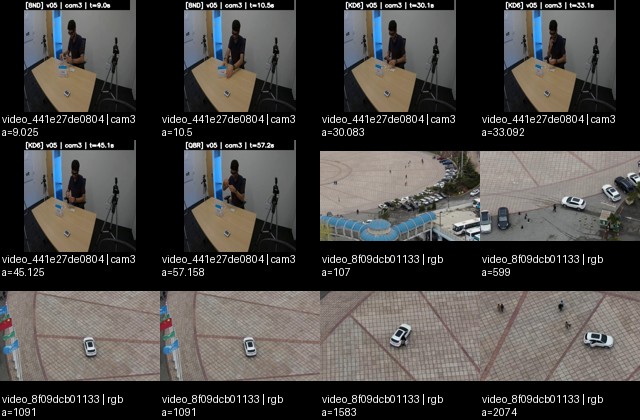}\par
\pbhead{Agent: first \texttt{LOOK} call}
\pbtext <{}tool\_\allowbreak{}call>{}\allowbreak{}\newline \{\allowbreak{}\textquotedbl{}name\textquotedbl{}:\allowbreak{}\textquotedbl{}look\textquotedbl{},{}\allowbreak{}\textquotedbl{}arguments\textquotedbl{}:\allowbreak{}\{\allowbreak{}\textquotedbl{}video\textquotedbl{}:\allowbreak{}\textquotedbl{}video\_\allowbreak{}8f09dcb01133\textquotedbl{},{}\allowbreak{}\textquotedbl{}start\textquotedbl{}:\allowbreak{}107.0,{}\allowbreak{}\textquotedbl{}end\textquotedbl{}:\allowbreak{}107.0,{}\allowbreak{}\textquotedbl{}stream\textquotedbl{}:\allowbreak{}\textquotedbl{}rgb\textquotedbl{}\}\}\newline <{}/\allowbreak{}tool\_\allowbreak{}call>{}\allowbreak{}\par
\pbhead{Environment: tool response, appended to the context}
\pbtext <{}tool\_\allowbreak{}response>{}\allowbreak{}\newline \{\allowbreak{}\textquotedbl{}tool\textquotedbl{}:\allowbreak{} \textquotedbl{}look\textquotedbl{},{}\allowbreak{} \textquotedbl{}native\_\allowbreak{}coordinates\_\allowbreak{}unchanged\textquotedbl{}:\allowbreak{} true,{}\allowbreak{} \textquotedbl{}observations\textquotedbl{}:\allowbreak{} [\allowbreak{}\{\allowbreak{}\textquotedbl{}archive\_\allowbreak{}coordinate\textquotedbl{}:\allowbreak{} 107.0,{}\allowbreak{} \pbnote{...} \textquotedbl{}coordinate\_\allowbreak{}type\textquotedbl{}:\allowbreak{} \textquotedbl{}native\_\allowbreak{}frame\_\allowbreak{}index\textquotedbl{},{}\allowbreak{} \textquotedbl{}evidence\_\allowbreak{}group\_\allowbreak{}code\textquotedbl{}:\allowbreak{} \textquotedbl{}B7M\textquotedbl{},{}\allowbreak{} \textquotedbl{}frame\_\allowbreak{}uid\textquotedbl{}:\allowbreak{} \textquotedbl{}fr000001\textquotedbl{},{}\allowbreak{} \textquotedbl{}native\_\allowbreak{}frame\_\allowbreak{}index\textquotedbl{}:\allowbreak{} 107,{}\allowbreak{} \textquotedbl{}observation\_\allowbreak{}code\textquotedbl{}:\allowbreak{} \textquotedbl{}B7M\textquotedbl{},{}\allowbreak{} \pbnote{...} \textquotedbl{}vid\textquotedbl{}:\allowbreak{} \textquotedbl{}video\_\allowbreak{}8f09dcb01133\textquotedbl{},{}\allowbreak{} \pbnote{...} \}]\} \pbnote{the frame at full resolution} \newline <{}/\allowbreak{}tool\_\allowbreak{}response>{}\allowbreak{}\par
\pbhead{Agent: four more \texttt{LOOK} calls, each answered with one frame}
\pbtext <{}tool\_\allowbreak{}call>{}\allowbreak{}\newline \{\allowbreak{}\textquotedbl{}name\textquotedbl{}:\allowbreak{}\textquotedbl{}look\textquotedbl{},{}\allowbreak{}\textquotedbl{}arguments\textquotedbl{}:\allowbreak{}\{\allowbreak{}\textquotedbl{}video\textquotedbl{}:\allowbreak{}\textquotedbl{}video\_\allowbreak{}8f09dcb01133\textquotedbl{},{}\allowbreak{}\textquotedbl{}start\textquotedbl{}:\allowbreak{}599.0,{}\allowbreak{}\textquotedbl{}end\textquotedbl{}:\allowbreak{}599.0,{}\allowbreak{}\textquotedbl{}stream\textquotedbl{}:\allowbreak{}\textquotedbl{}rgb\textquotedbl{}\}\}\newline <{}/\allowbreak{}tool\_\allowbreak{}call>{}\allowbreak{} \pbnote{tool response with the frame} \newline <{}tool\_\allowbreak{}call>{}\allowbreak{}\newline \{\allowbreak{}\textquotedbl{}name\textquotedbl{}:\allowbreak{}\textquotedbl{}look\textquotedbl{},{}\allowbreak{}\textquotedbl{}arguments\textquotedbl{}:\allowbreak{}\{\allowbreak{}\textquotedbl{}video\textquotedbl{}:\allowbreak{}\textquotedbl{}video\_\allowbreak{}8f09dcb01133\textquotedbl{},{}\allowbreak{}\textquotedbl{}start\textquotedbl{}:\allowbreak{}1091.0,{}\allowbreak{}\textquotedbl{}end\textquotedbl{}:\allowbreak{}1091.0,{}\allowbreak{}\textquotedbl{}stream\textquotedbl{}:\allowbreak{}\textquotedbl{}rgb\textquotedbl{}\}\}\newline <{}/\allowbreak{}tool\_\allowbreak{}call>{}\allowbreak{} \pbnote{tool response with the frame} \newline <{}tool\_\allowbreak{}call>{}\allowbreak{}\newline \{\allowbreak{}\textquotedbl{}name\textquotedbl{}:\allowbreak{}\textquotedbl{}look\textquotedbl{},{}\allowbreak{}\textquotedbl{}arguments\textquotedbl{}:\allowbreak{}\{\allowbreak{}\textquotedbl{}video\textquotedbl{}:\allowbreak{}\textquotedbl{}video\_\allowbreak{}8f09dcb01133\textquotedbl{},{}\allowbreak{}\textquotedbl{}start\textquotedbl{}:\allowbreak{}1583.0,{}\allowbreak{}\textquotedbl{}end\textquotedbl{}:\allowbreak{}1583.0,{}\allowbreak{}\textquotedbl{}stream\textquotedbl{}:\allowbreak{}\textquotedbl{}rgb\textquotedbl{}\}\}\newline <{}/\allowbreak{}tool\_\allowbreak{}call>{}\allowbreak{} \pbnote{tool response with the frame} \newline <{}tool\_\allowbreak{}call>{}\allowbreak{}\newline \{\allowbreak{}\textquotedbl{}name\textquotedbl{}:\allowbreak{}\textquotedbl{}look\textquotedbl{},{}\allowbreak{}\textquotedbl{}arguments\textquotedbl{}:\allowbreak{}\{\allowbreak{}\textquotedbl{}video\textquotedbl{}:\allowbreak{}\textquotedbl{}video\_\allowbreak{}8f09dcb01133\textquotedbl{},{}\allowbreak{}\textquotedbl{}start\textquotedbl{}:\allowbreak{}2074.0,{}\allowbreak{}\textquotedbl{}end\textquotedbl{}:\allowbreak{}2074.0,{}\allowbreak{}\textquotedbl{}stream\textquotedbl{}:\allowbreak{}\textquotedbl{}rgb\textquotedbl{}\}\}\newline <{}/\allowbreak{}tool\_\allowbreak{}call>{}\allowbreak{} \pbnote{tool response with the frame}\par
\pbhead{Agent: final answer}
\pbtext \{\allowbreak{}\textquotedbl{}codes\textquotedbl{}:\allowbreak{}[\allowbreak{}\textquotedbl{}K8D\textquotedbl{}]\}\par
\end{minipage}}
\caption{\textbf{Examplary input of \agent{} and its interaction.} One SEG question of \bench{} at haystack size 100 (118 frames in seven videos and nine streams), under the budget of eight successful calls, twelve attempts and sixteen frames per call. Typewriter text is copied verbatim from the prompt and the episode; gray text in brackets marks our omissions and the positions of images. The first user turn holds the skim, the list of streams with the coordinates of their frames, the question, and the list of the frames of the candidate segments. The agent calls \texttt{LOOK} on the five candidate frames one by one and returns the code of the matching frame, which is the correct answer. The reference answer is never part of the input.}
\label{fig:supp:prompt}
\end{figure*}

Fig.~\ref{fig:supp:prompt} shows a real input of the agent, with its first \texttt{LOOK} call, the response of the environment and the final answer. Formally, a question item is $(q,\mathcal H,\Omega_q,y^*,E^*)$: the question $q$, the haystack $\mathcal H$, the declared candidate scope $\Omega_q$, the typed answer $y^*$ and the reference evidence $E^*$. The model receives $q$, the profile of $\mathcal H$ (videos, streams and the coordinates of their frames) and $\Omega_q$. The reference answer $y^*$ is never part of the input. $E^*$ is used only for training rewards and scoring, although the frames of the candidate segments, which belong to $E^*$, are listed in $\Omega_q$ without a mark of which candidates match. A video groups the streams of one source capture. The \emph{location} of a frame is its video, its stream and its coordinate in the native time or frame index of that stream. Streams keep separate clocks unless their synchronization is verified, and the membership of a reference group is declared explicitly, not inferred from equal timestamps in different streams. The candidate scope lists the segments that a question may refer to, with the locations of their frames (the list of candidate frames in Fig.~\ref{fig:supp:prompt}): grounding, counting and negative answers are judged over it, and the filler added at larger haystack sizes does not change it. The scope lists every candidate segment, matching or look-alike, without marking which ones match, so no part of the input reveals the answer or which candidates hold it. The model decides from the question, the scope and its own skim which candidates, streams and moments to inspect with \texttt{LOOK}, and must verify each of them, since a look-alike candidate can be excluded only by inspection. The frame reference codes are random identifiers that carry no information about the answer; they only make grounding answers comparable by exact match.

\paragraph{Skim.}
For each stream the protocol uses $N_{\rm skim}=\mathrm{clip}_{[3,6]}(\mathrm{round}(\log_2\mathrm{span}+1))$ low-resolution thumbnails, evenly spaced over the frames of the stream and labeled with their coordinates; at most 120 thumbnails are shown per question. Here $N_{\rm skim}$ is the thumbnail count for one stream, $\mathrm{span}$ is the stream-length value used by the sampler, $\mathrm{round}$ rounds to an integer, and $\mathrm{clip}_{[3,6]}$ limits the count to three through six. The thumbnails are selected from the list of frames alone, independently of the question and the answer. Skim thumbnails are part of the model input but do not count as retrieved frames in evidence recall. The reported number of input frames includes both the skim and the frames returned by \texttt{LOOK}.

\paragraph{LOOK budget and errors.}
The untrained baseline with \texttt{LOOK} uses four successful calls, six attempts and at most eight frames per call (4/6/8). The main result of \agent{} uses eight successful calls, twelve attempts and at most sixteen frames per call (8/12/16). On \bench{}, a call whose interval holds more frames than the cap is refused and does not count as a successful call. With the 8/12/16 budget, the prompts of the Qwen3-VL models with \texttt{LOOK} on \bench{} also contain a tool description and a short system text on the task, which their training prompts do not contain; Qwen3.8-27B is evaluated without them, as in its training. An unknown video or stream name, an out-of-range coordinate and an empty interval return an error message. Evidence recall is computed from the frames actually returned, including any full-resolution frames supplied with the question. The input of about a quarter of the questions contains such frames, two on average. At haystack size 300, they are all the reference frames for \res{ours/sftv5/H300/supplied/n} of the 974 questions, whose recall is therefore one without a call. On the \res{ours/sftv5/H300/active/n} questions whose input contains no reference frame, the model after SFT, with the text list as its initial view, retrieves \res{ours/sftv5/H300/active/recall}\% of the evidence, against \res{ours/sftv5/H300/recall}\% on all the questions. All returned frames remain in the history. Every model with \texttt{LOOK} is capped at 8/12/16, so it receives at most 128 returned frames per question at any haystack size, in addition to at most 120 skim thumbnails, whereas a one-pass model reads every frame of the haystack. On the public benchmarks, the protocol supplies 128 initial frames and a dense pool of frames for \texttt{LOOK}; an interval that contains more than sixteen frames returns sixteen evenly spaced ones. Tool messages have the same format as in training, and the agent must answer after its last successful \texttt{LOOK}. The rest of the input of \agent{} is also converted to its training format (system text, answer format and list of videos and streams). The same answer extractor is used for the agent and the one-pass baselines, except that one outer code fence is first removed from the answers of Gemini 3.8 Flash (Sec.~\ref{sec:supp:gemini}).

\paragraph{Scoring and metrics.}
Video QA requires an exact set of option letters, SEG an exact set of frame reference codes, MEC an integer and MEG-QA both codes and letters. Let $\mathrm{Acc}_i\in\{0,1\}$ indicate whether the answer to question $i$ is exactly correct, $E_i^*$ be its reference evidence, and $\hat E_i$ be the frames returned by the model's \texttt{LOOK} calls together with the full-resolution frames that the question supplies in its input (for a one-pass model, the existing frames that it cites). Here $i$ indexes questions and $N$ is the number evaluated. The sets $E_i^*$ and $\hat E_i$ contain frame identities, $|\cdot|$ counts their members, and $\cap$ denotes their intersection. Over the $N$ questions, accuracy is the mean of $\mathrm{Acc}_i$, evidence recall is the mean of the per-question recall $\mathrm{Rec}_i$, and joint Acc$\,\times\,$Recall is $J$:
\begin{equation}
 \mathrm{Rec}_i=\frac{|\hat E_i\cap E_i^*|}{|E_i^*|},\qquad
 J=\frac{1}{N}\sum_{i=1}^{N} \mathrm{Acc}_i\,\mathrm{Rec}_i.
 \label{eq:supp:joint}
\end{equation}
Joint Acc$\,\times\,$Recall ($J$; A$\times$R in the tables) is the mean of the per-question product, not the product of accuracy and recall. Invalid or missing answers remain among the $N$ questions with $\mathrm{Acc}_i=0$, and therefore contribute zero to joint Acc$\,\times\,$Recall. Recall is scored separately from the recorded acquisition trace or valid explicit citations. Invalid citations earn zero recall. Besides recall, evidence precision $P_i=|\hat E_i\cap E_i^*|/|\hat E_i|$ measures the fraction of the returned or cited frames that belong to the reference set; we define $P_i=0$ when $\hat E_i$ is empty; precision and the \texttt{LOOK} budget describe how selectively a model gathers its evidence. The coverage used in training (Sec.~\ref{sec:supp:reward}) and the recall used in evaluation differ on purpose: in training, one frame completes a group of alternative frames, whereas recall counts every reference frame. Accuracy is scored identically for every model; recall is not. An interactive model is credited for the reference frames that it acquires, whether or not it uses them, and a one-pass model only for those that it cites, so the recall gap between the two paradigms combines acquisition with reporting. Every table therefore reports accuracy next to recall and joint Acc$\,\times\,$Recall.

\subsection{Reward and optimization}
\label{sec:supp:reward}
The main text defines the return $R=R_{\rm Evidence}+R_{\rm Answer}-C_{\rm LOOK}$ and its terms in Eqs.~\ref{eq:return}--\ref{eq:cost}; the values of their weights and costs are listed under Key hyperparameters above. This section details the coverage and the proximity credit, which the main text describes in words (Eqs.~\ref{eq:supp:hm} and~\ref{eq:supp:prox}), and briefly summarizes the other terms.

\paragraph{Reference evidence.}
The reference evidence of a question is divided into $m$ groups, $\{M_1,\ldots,M_m\}$, where $j\in\{1,\ldots,m\}$ indexes groups. Each group $M_j$ is a set of reference frames with a mode: an \textsc{any} group is complete once one of its frames is retrieved (\eg, any frame that shows the object), while an \textsc{all} group (jointly required frames) needs every member (\eg, all the events to count).
Let $S_k$ be the set of reference frames available after the $k$-th call, matched exactly by video, stream, timestamp and image hash. $S_0$ contains any full-resolution reference frames supplied with the question; the skim is excluded.

\paragraph{Evidence reward: coverage gain.}
The main text describes the coverage $\mathrm{Cov}(S)$ in Eq.~\ref{eq:seek}, and we further elaborate it here. For an available reference-frame set $S$, $c_j(S)\in[0,1]$ measures completion of group $M_j$. It is $c_j(S)=\mathbf{1}[M_j\cap S\neq\emptyset]$ for \textsc{any} groups and $c_j(S)=|M_j\cap S|/|M_j|$ for \textsc{all} groups. The indicator $\mathbf{1}[\cdot]$ is one when its condition is true and zero otherwise; $|M_j|$ is the number of reference frames in group $j$.
We aggregate groups with a smoothed harmonic mean, which reaches one only when every group is complete and gives partial credit otherwise:
\begin{equation}
\begin{aligned}
  \mathrm{Cov}(S) &= \mathrm{clip}_{[0,1]}\!\Big(\frac{\bar c(S)-\epsilon}{1-\epsilon}\Big),\\
  \bar c(S) &= \frac{m}{\sum_{j=1}^{m}\big(\epsilon+(1-\epsilon)\,c_j(S)\big)^{-1}},
\end{aligned}
  \label{eq:supp:hm}
\end{equation}
Here $\mathrm{Cov}(S)$ is the combined coverage score, $\bar c(S)$ is the harmonic mean of the smoothed group completions, $m$ is the number of groups, and the fixed smoothing constant $\epsilon=0.05$ prevents division by zero for an empty group. The subtraction of $\epsilon$ and division by $1-\epsilon$ restore scores of zero and one for empty and complete coverage. The operator $\mathrm{clip}_{[0,1]}$ bounds its argument to this interval. For two \textsc{all} groups, completions $(1,0)$ give $\mathrm{Cov}\approx0.048$ while $(0.5,0.5)$ give $\mathrm{Cov}=0.5$: covering both groups in part earns more than completing one and ignoring the other.
The coverage gain $r^{\rm cov}_k$ of Eq.~\ref{eq:seek} is the increase of this score from $S_{k-1}$ to $S_k$.

\paragraph{Evidence reward: information gain.}
The information gain $r^{\rm info}_k$ follows Eq.~\ref{eq:seek}. $\mathrm{CE}_\phi$ averages the critic's token log-probabilities of the reference answer within each answer field (\eg, the codes and the letters of a MEG-QA answer) and then over the fields, so that a long field does not dominate. The history $h_{k-1}$ keeps the $k$-th call and replaces only its returned frames with a placeholder, so that the difference isolates the contribution of these frames.

\paragraph{Evidence reward: proximity credit $\Pi$.}
Coverage and information gain are both zero for a call that opens the right stream but misses the reference moment, exactly as for a call into the wrong video. On hard questions, all episodes of a question may then earn the same evidence reward, which leaves no signal to learn from.
The proximity credit $\Pi$ of Eq.~\ref{eq:seek} is a small graded credit computed from the locations of the reference frames alone. Let $P$ be the set of distinct reference (video, stream) pairs and $\mathcal Q$ the set of reference keys $\kappa=(v_\kappa,s_\kappa,t_\kappa)$, specifying a video, stream and coordinate. The cardinalities $|P|$ and $|\mathcal Q|$ normalize credit across pairs and keys. Call $k$ requests video $v^k$, stream $s^k$ and interval $[t_0^k,t_1^k]$, and $\mathcal C_\kappa$ is the set of valid calls into the video and stream of key $\kappa$, \ie, the calls with $(v^k,s^k)=(v_\kappa,s_\kappa)$ that return at least one frame. The credit is defined as
\begin{equation}
 \begin{aligned}
  \Pi&=\sum_{\kappa\in\mathcal Q}\pi_\kappa+\frac{0.08}{|P|}\sum_{p\in P}\mathbf{1}[p\text{ opened}],\\
  \pi_\kappa&=\frac{0.20}{|\mathcal Q|}\max_{k\in\mathcal C_\kappa}\exp\!\Big(-\frac{d_{\kappa,k}}{\omega_\kappa}\Big),\\
  d_{\kappa,k}&=\max\big(0,\;t^k_0-t_\kappa,\;t_\kappa-t^k_1\big),\\
  \omega_\kappa&=\begin{cases}0.1\,L_\kappa,&L_\kappa>0,\\ \max(1,\,0.1\,|t_\kappa|),&L_\kappa=0.\end{cases}
 \end{aligned}
  \label{eq:supp:prox}
\end{equation}
Here $\Pi$ is the total proximity credit of the episode and $\pi_\kappa$ is the credit for key $\kappa$. The indicator $\mathbf{1}[p\text{ opened}]$ is one if any valid call requested reference pair $p$, so the first valid call into a reference pair earns $0.08/|P|$. The maximum selects the closest valid call in the video and stream of the key; $\pi_\kappa=0$ if $\mathcal C_\kappa$ is empty. The distance $d_{\kappa,k}$ is zero when $t_\kappa$ lies inside the requested interval and otherwise is the distance from $t_\kappa$ to the nearest endpoint. The bandwidth $\omega_\kappa$ controls how quickly the credit decays, in the coordinate units of the stream: it is 10\% of $L_\kappa$, the length of the coordinate range of that stream, or $\max(1,0.1|t_\kappa|)$ when the stream holds a single coordinate. The credit $\pi_\kappa$ is attached to the call that comes closest. $\Pi$ is at most 0.28 and is paid only if the episode ends in a well-formed answer.

\paragraph{Answer reward.}
The answer reward follows Eq.~\ref{eq:answer}. For labels, the match $1_{[\hat y=y^*]}$ is exact; for a set of codes, the graded score is the F1 between the returned and the reference set, and for a count it is $\exp(-|\hat y-y^*|/\max(1,y^*))$. For an answer with several fields, as in MEG-QA, the field scores are combined by their harmonic mean.

\paragraph{Clipped policy objective.}
Let $\pi_\theta$ be the policy of Eq.~\ref{eq:rft}, with trainable parameters $\theta$, and $\pi_{\theta_{\rm old}}$ the fixed model version that generated episode $i$. For the $t$-th generated token $y_t$ of episode $i$, with the context $h_t$ before it as in Eq.~\ref{eq:rft}, the ratio $w_{i,t}(\theta)=\pi_\theta(y_t\mid h_t)/\pi_{\theta_{\rm old}}(y_t\mid h_t)$ compares the current and the rollout policy. The update minimizes the clipped objective of PPO~\cite{schulman2017ppo} with a KL penalty that keeps the policy close to the SFT policy,
\begin{equation}
\mathcal L_{\rm RL}=-\mathbb E\!\left[\min\!\left(w_{i,t}A,\operatorname{clip}(w_{i,t},0.8,1.2)A\right)\right]+0.02\,\mathcal L_{\rm KL},
\label{eq:supp:policy}
\end{equation}
where $A$ is the advantage $A_{i,k}$ of Sec.~\ref{sec:method:rl} for the step that generated the token, computed over $G=8$ episodes per question. The expectation averages over generated token positions in the collected episodes. The bounds 0.8 and 1.2 clip the probability ratio in the surrogate objective. The regularizer $\mathcal L_{\rm KL}$ compares the current policy with the fixed SFT policy on the same histories; its weight is 0.02. Each update makes one pass over its episodes. When the episodes of a question make different numbers of calls, a step that an episode does not reach contributes a return of zero to the baseline of Sec.~\ref{sec:method:rl}, and the final answer is compared only with the final answers of the other episodes. The critic is not a value baseline: it only supplies reward scores.

\paragraph{Properties of the reward.}
\label{sec:supp:mechanism}
The coverage gains of an episode sum to its final coverage minus the initial one. Retrieving a frame again adds no coverage. The harmonic mean favors the groups that are still incomplete. The critic ranks the calls that retrieve evidence by how much they support the answer, and the proximity credit gives a bounded signal before the first exact hit.

\subsection{Training details}
\label{sec:supp:training}
\paragraph{Data and settings.}
\agent{} is initialized from Qwen3-VL-8B-Instruct~\cite{qwen3vl}. SFT trajectories and RL episodes start from the same skim.
SFT trains LoRA adapters~\cite{hu2022lora} (rank 16, adapter scaling parameter $\alpha_{\rm LoRA}=32$) on every linear projection of the language model for one epoch over the 7{,}618 trajectories with batch size 8 and learning rate $10^{-4}$. \agent{}-32B and \agent{}-27B are fine-tuned on the same trajectories with the same rank, batch size and learning rate; the remaining settings of this section describe \agent{}-8B. The training of \agent{}-32B differs as follows. In GRPO, an over-wide call is refused during training as at evaluation; the budget is 4/6/8 for the first 92 updates and 8/12/16 afterwards, although the prompt states 4/6/8 until update 188; and training stops after 404 updates. The full interaction history, including every image, stays in context without truncation.
GRPO starts from the model after SFT with a new optimizer, AdamW (learning rate $10^{-6}$, no weight decay), gradient clipping at 1.0 and the 4/6/8 budget (4 successful \texttt{LOOK}s, 6 attempts, 8 frames per call, 4{,}096 generated tokens) over the RL questions.

\paragraph{SFT objective.}
The role weights of Eq.~\ref{eq:sft} are $(\alpha,\beta,\gamma)=(0.5,0.4,0.1)$; they are separate from the adapter scaling parameter $\alpha_{\rm LoRA}$. When a trajectory has no plan, the tool weight becomes 0.5.
For MEG-QA questions the grounding code and the answer letters receive equal weight inside $\mathcal{L}_{\mathrm{ans}}$, and each example is weighted by the inverse frequency of its answer type (letters, codes, counts, or codes with letters), so that rarer answer types are not drowned out.

\paragraph{Rejection-sampling fine-tuning.}
RFT is the final training stage (Eq.~\ref{eq:rft}). It continues from the model after GRPO and fine-tunes the policy on its own successful episodes. For each question we keep the first episode that has an exactly correct, well-formed answer, a final coverage of at least 0.8 and only valid \texttt{LOOK} calls. At evaluation, a call whose interval holds more frames than the cap is refused (Sec.~\ref{sec:supp:protocol}), whereas in the RL of \agent{}-8B such a call returned eight of the frames, the cap of the training budget. This rewarded wider intervals: the median interval of the calls in RL grew from about 8 seconds in the first 100 updates to 10 to 13 seconds after update 125.

In Eq.~\ref{eq:rft}, $\tau$ is an accepted episode in $\mathcal D_{\rm RFT}$, $Y_\tau$ is the set of its assistant-token positions, and $|Y_\tau|$ is their count. At position $t$, $y_t$ is the recorded token, $h_t$ its preceding multimodal history, and $\pi_\theta(y_t\mid h_t)$ its probability under the trainable policy. Prompt, image and tool-return positions are not targets. The loss is averaged over the tokens of an episode before it is averaged over the episodes, so a longer episode does not receive a greater weight. RFT uses a new AdamW optimizer without a KL penalty, learning rate $5\times10^{-7}$, batch size 8, one epoch, a 5\% linear warm-up followed by a constant rate, no weight decay and gradient clipping at 1.0. The run completes 518 updates.

\paragraph{Training time.}
Tab.~\ref{tab:supp:training-time} reports the time of each training stage on B200 GPUs. SFT completes one epoch (952 updates) on two, four and six data-parallel GPUs for \agent{}-8B, \agent{}-32B and \agent{}-27B, respectively; the two larger models pack several trajectories into one sequence. GRPO runs on the asynchronous pipeline of Sec.~\ref{sec:method:system} for 417, 404 and 272 updates. RFT completes 518, 113 and 73 updates on two, two and six GPUs, respectively.
\begin{table}[t]
  \centering
  \small
  \setlength{\tabcolsep}{5pt}
  \begin{tabular}{lrrr}
    \toprule
    Model & SFT (h) & GRPO (h) & RFT (h) \\
    \midrule
    \agent{}-8B & 30.4 & 55.1 & 1.6 \\
    \agent{}-32B & 9.0 & 92.2 & 5.1 \\
    \agent{}-27B & 4.7 & 69.2 & 0.7 \\
    \bottomrule
  \end{tabular}
  \caption{\textbf{Training time.} SFT sums the logged step durations. GRPO measures elapsed time from the first rollout to the final update, including pipeline pauses. RFT measures the interval between its first and last logged updates.}
  \label{tab:supp:training-time}
\end{table}

\subsection{Asynchronous training system}
\label{sec:method:system}
Evidence rewards are expensive: every call that retrieves evidence needs two passes of a 32B critic over the full multimodal history, and episodes of a multi-turn agent vary widely in length.
Run synchronously, the critic and the slowest episode would leave most GPUs idle. We therefore organize reinforcement learning as a pipeline with four parts.
\emph{(i) Disaggregated roles.} Episodes run on vLLM~\cite{kwon2023vllm} engines that load the newest adapter after each update; a dedicated GPU holds the frozen critic; four data-parallel learners sum their gradients; and exact replicas of the critic run on the learner and episode GPUs when these are idle, pausing during optimizer steps.
\emph{(ii) Bounded asynchrony.} Episode generation, reward computation and learning overlap on waves of 16 questions; an episode may lag the learner by at most three updates, and the clipped ratio is taken against the policy that generated it.
\emph{(iii) Fewer and cheaper critic passes.} The critic is queried only for calls that add reference evidence and for final answers that have some; all critic queries of one question are batched and prefetched together, long histories are routed to replicas by length, and an exact cache reuses a value only for an identical token and image input.
\emph{(iv) A strict but informative interface.} Every \texttt{LOOK} is validated before execution against the declared streams and coordinate ranges; an invalid call returns a public type error that says what is malformed but never repairs the call or hints at the evidence, and the first failure is kept in the history.
On six B200 GPUs the pipeline processes about 250 to 300 questions per hour with eight episodes each, and about three quarters of the questions give a learning signal. Over the complete 8B GRPO run, 12{,}039 questions are processed in 55.1 hours, averaging about 220 questions per hour including pipeline pauses.

\subsection{Evaluation settings and baselines}
\label{sec:supp:agents}

\paragraph{Foundation MLLMs.}
Each request holds the profile, the question and every stored frame in the evaluated haystack, each preceded by its location. The model is asked for the typed answer object of the question's task type and for the locations of the frames it used; the answer is decoded with a JSON grammar, and a request that exceeds the context window is counted as wrong without truncation. Qwen3-VL uses YaRN$\times$2 at haystack size 1{,}000; InternVL3.5 uses YaRN$\times$16 at haystack size 100. On the public benchmarks, Qwen3.8-27B is asked for option letters with thinking disabled and at most sixteen generated tokens. The scoring rule is unchanged. Model-specific image preprocessing and decoding configurations are documented in the accompanying experiment record.

\paragraph{Context limits of one-pass models.}
A one-pass request holds every frame of the haystack, so its length grows with the haystack size, and haystack size 1{,}000 exceeds the native context of the open models. YaRN$\times$2 doubles the 262{,}144-token window of Qwen3-VL to 524{,}288 tokens, but generation degrades beyond the trained range: at haystack size 1{,}000, only \res{os/qwen3vl8b/H1000/valid}\% and \res{os/qwen3vl32b/H1000/valid}\% of the answers of Qwen3-VL-8B and Qwen3-VL-32B are well formed, against at least \res{os/qwen3vl8b/H400/valid}\% at the smaller sizes. InternVL3.5-8B already needs YaRN$\times$16 at haystack size 100, and its larger haystacks would need a further three- to ten-fold extension, so we report it at haystack size 100 only. The row of OmniAgent in Tab.~\ref{tab:main} is incomplete for a different reason: its released framework fixes its own output format and cannot follow our prompt to cite the frames it used, so we report only its accuracy. Qwen3.8-27B does not fit 1{,}000 frames even at 224$\times$224 pixels: it receives a uniform, evidence-blind subsample (a median of 577 of the 1{,}000 frames), which removes 25.6\% of the reference frames, and its recall is still scored against the full reference evidence.
These limits cannot be removed within the one-pass protocol. A longer extension moves the positions further outside the trained range, where a two-fold extension already lowers the share of well-formed answers; a lower resolution would make the frame codes and small objects harder to read; and choosing which frames to keep cannot use the reference evidence without leaking the answer, whereas any evidence-blind choice drops reference frames. A request that still exceeds the window is therefore counted as wrong rather than truncated. \agent{} avoids the limit by design: it holds at most 120 skim thumbnails and 128 returned frames per question, however large the haystack is.

\paragraph{Gemini 3.8 Flash settings.}
\label{sec:supp:gemini}
Gemini 3.8 Flash~\cite{googledeepmind2026gemini38flash} uses medium reasoning effort. Images keep the full field of view and the source order and are resized to a longest edge of 224 pixels (JPEG quality 95). Failed requests remain in the denominator.

\paragraph{Video agents.}
LongVT, VideoZoomer, ParaVT, VideoChat-R1.5 and OmniAgent use their released checkpoints and native inference loops. The input bridge supplies the frames with their locations, or videos assembled from them, and parses each final answer into the task's native format. ParaVT, VideoZoomer and VideoChat-R1.5 receive frames of the haystack before their first tool call (64 frames for ParaVT, 30 for VideoZoomer and the initial sample of VideoChat-R1.5), so, as for the one-pass models, they are scored on the frames that they cite. LongVT is also scored on its citations. Besides, the native output format of OmniAgent \textbf{has no evidence field}, so its citation recall is not reported. Invalid answers count as errors.

\paragraph{Published results.}
\label{sec:supp:published}
The published results in Tab.~\ref{tab:public-latest} are taken from the cited papers and follow their own protocols; the rows of Qwen3-VL, Qwen3.8-27B and \agent{} are our runs.

\section{Comparison with existing methods}
\label{sec:supp:analysis}
This section complements Sec.~\ref{sec:exp:main} of the main text. Sec.~\ref{sec:supp:significance} gives the significance tests, Sec.~\ref{sec:supp:analysis:main} discusses the comparison on \bench{} and on the cross-video benchmarks, Sec.~\ref{sec:supp:single-video} adds two long-video benchmarks, and Sec.~\ref{sec:supp:diagnostics} analyzes the errors of two proprietary models.

\subsection{Statistical significance}
\label{sec:supp:significance}
\begin{table}[t]
\centering\footnotesize
\setlength{\tabcolsep}{3.5pt}
\begin{tabular}{@{}llrl@{}}
\toprule
Comparison & Metric & $\Delta$ & 95\% CI \\
\midrule
\multicolumn{4}{@{}l}{\emph{Stages of the 8B model (haystack size 300)}} \\
One-pass $\to$ untrained with \texttt{LOOK} & Acc & $+\res{zs/qwen3vl8b/vs-oneshot/H300/acc/pts}$ & $\res{zs/qwen3vl8b/vs-oneshot/H300/acc/ci}$ \\
Untrained $\to$ SFT & Acc & $+\res{ours/skim/vs-zs8/H300/acc/pts}$ & $\res{ours/skim/vs-zs8/H300/acc/ci}$ \\
SFT $\to$ GRPO (150 updates) & Acc & $+\res{ours/grpo150/vs-sft/H300/acc/pts}$ & $\res{ours/grpo150/vs-sft/H300/acc/ci}$ \\
 & Recall & $+\res{ours/grpo150/vs-sft/H300/recall/pts}$ & $\res{ours/grpo150/vs-sft/H300/recall/ci}$ \\
 & A$\times$R & $+\res{ours/grpo150/vs-sft/H300/joint/pts}$ & $\res{ours/grpo150/vs-sft/H300/joint/ci}$ \\
\midrule
\multicolumn{4}{@{}l}{\emph{Against a video agent (haystack size 300)}} \\
ParaVT $\to$ \agent{}-8B & A$\times$R & $\res{ours/rft16/vs-paravt/H300/joint/pts}$ & $\res{ours/rft16/vs-paravt/H300/joint/ci}$ \\
\midrule
\multicolumn{4}{@{}l}{\emph{Haystack size 100 $\to$ 1{,}000, same model}} \\
\agent{}-8B & Acc & $\res{ours/rft16/delta/acc/pts}$ & $\res{ours/rft16/delta/acc/ci}$ \\
 & Recall & $\res{ours/rft16/delta/recall/pts}$ & $\res{ours/rft16/delta/recall/ci}$ \\
 & A$\times$R & $\res{ours/rft16/delta/joint/pts}$ & $\res{ours/rft16/delta/joint/ci}$ \\
GPT-5.6 Terra & Acc & $\res{terra974/delta/acc/pts}$ & $\res{terra974/delta/acc/ci}$ \\
 & Recall & $\res{terra974/delta/recall/pts}$ & $\res{terra974/delta/recall/ci}$ \\
 & A$\times$R & $\res{terra974/delta/joint/pts}$ & $\res{terra974/delta/joint/ci}$ \\
GPT-5.6 Luna & Acc & $\res{luna974/delta/acc/pts}$ & $\res{luna974/delta/acc/ci}$ \\
 & Recall & $\res{luna974/delta/recall/pts}$ & $\res{luna974/delta/recall/ci}$ \\
 & A$\times$R & $\res{luna974/delta/joint/pts}$ & $\res{luna974/delta/joint/ci}$ \\
\bottomrule
\end{tabular}
\caption{\textbf{Paired bootstrap tests} (differences in \%, all 974 questions). A difference is significant when its CI excludes zero. A$\times$R is the joint Acc$\,\times\,$Recall.}
\label{tab:supp:significance}
\end{table}

We test the main differences of Sec.~\ref{sec:exp} with 95\% confidence intervals (CIs) from 10{,}000 paired bootstrap resamples of the questions: both systems are scored on the same resampled questions, and a difference is significant when its CI excludes zero. The CIs cover the sampling of the questions, not the variation between training runs, which use one seed each. Tab.~\ref{tab:supp:significance} lists the tests.

\paragraph{Training stages.}
The skim with \texttt{LOOK} and SFT each give a significant gain in accuracy. The RL stage adds a further significant gain in recall and in joint Acc$\,\times\,$Recall after 150 GRPO updates: RL mainly improves which frames the agent retrieves, and its accuracy gain is within the CI. We have no CI for the RFT stage.

\paragraph{Haystack size.}
From haystack size 100 to 1{,}000, neither the accuracy nor the recall of \agent{}-8B changes significantly; only their per-question product does, by $\res{ours/rft16/delta/joint/pts}$\%. GPT-5.6 Terra and Luna lose two to three times as much joint Acc$\,\times\,$Recall over the same range, and their loss is in accuracy: the recall of Luna is unchanged, and that of Terra falls by less than half as much as its accuracy.

\subsection{Analysis of the comparison}
\label{sec:supp:analysis:main}
The results discussed here are in Tabs.~\ref{tab:main}--\ref{tab:ablation} of the main text; the tables of this section add the quantities that the main text has no room for.

\paragraph{One-pass models.}
A one-pass model receives every frame of the haystack with the question, and still reports little of the evidence. At haystack size 300, Qwen3-VL-8B cites \res{os/qwen3vl8b/H300/recall}\% of the reference frames, and GPT-5.6 Terra, GPT-5.6 Luna and Claude Sonnet 5.5 cite \res{terra974/H300/recall}\%, \res{luna974/H300/recall}\% and \res{claude974/H300/recall}\% (Tab.~\ref{tab:main}). Having the evidence in the input is thus not the same as finding it.

The two families then react differently to a larger haystack. The Qwen3-VL models lose recall and accuracy together: from haystack size 100 to 1{,}000, the recall of Qwen3-VL-8B falls from \res{os/qwen3vl8b/H100/recall}\% to \res{os/qwen3vl8b/H1000/recall}\% and its accuracy from \res{os/qwen3vl8b/H100/acc}\% to \res{os/qwen3vl8b/H1000/acc}\%. Part of this loss is a formatting failure. At haystack size 1{,}000, their context window is extended beyond the trained range (Sec.~\ref{sec:supp:agents}), and \res{os/qwen3vl8b/H1000/valid}\% and \res{os/qwen3vl32b/H1000/valid}\% of their answers are well formed, against at least \res{os/qwen3vl8b/H400/valid}\% at the smaller sizes (Tab.~\ref{tab:supp:valid}). Terra and Luna keep most of their recall and lose accuracy (Tab.~\ref{tab:supp:significance}). Since the candidate scope of a question is the same at every size and only filler is added (Sec.~\ref{sec:supp:construction}), the loss comes from the longer input itself: these models still cite most of the same evidence but answer less accurately from it. Qwen3.8-27B is stable up to haystack size 400 and drops at 1{,}000, but there it receives a downscaled subsample that lacks 25.6\% of the reference frames (Sec.~\ref{sec:supp:agents}), so its drop mixes the effect of the haystack with that of the input reduction.

\begin{table}[t]
\centering\footnotesize
\setlength{\tabcolsep}{2.9pt}
\begin{tabular}{@{}l rr rr rr rr@{}}
\toprule
 & \multicolumn{2}{c}{100} & \multicolumn{2}{c}{300} & \multicolumn{2}{c}{400} & \multicolumn{2}{c}{1{,}000} \\
\cmidrule(lr){2-3}\cmidrule(lr){4-5}\cmidrule(lr){6-7}\cmidrule(l){8-9}
Model & A & A$\times$R & A & A$\times$R & A & A$\times$R & A & A$\times$R \\
\midrule
\agent{}-8B & 8.6 & 19.5 & 11.4 & 19.9 & 10.4 & 20.4 & 14.5 & 20.2 \\
\agent{}-32B & 24.0 & 31.2 & 27.1 & 33.5 & 29.0 & 34.8 & 32.0 & 36.0 \\
\agent{}-27B & 23.5 & 36.4 & 25.4 & 35.9 & 26.6 & 37.0 & 37.8$^\dagger$ & 45.6$^\dagger$ \\
\bottomrule
\end{tabular}
\caption{\textbf{Gain of each \agent{} model over its one-pass baseline} by haystack size (differences of the entries of Tab.~\ref{tab:main}, in \%). A: accuracy; A$\times$R: joint Acc$\,\times\,$Recall. $^\dagger$: at this size the baseline receives a downscaled subsample of the frames that lacks 25.6\% of the reference frames (Sec.~\ref{sec:supp:agents}).}
\label{tab:supp:gain}
\end{table}

\paragraph{\agent{} across haystack sizes.}
\agent{} reads at most 120 thumbnails and 128 returned frames per question, whatever the haystack size. The recall of \agent{}-8B stays between \res{ours/rft16/H1000/recall}\% and 94.3\%, and those of \agent{}-32B and \agent{}-27B stay above 96\% and 98\%. The joint Acc$\,\times\,$Recall of \agent{}-8B still falls from \res{ours/rft16/H100/joint}\% to \res{ours/rft16/H1000/joint}\% (Tab.~\ref{tab:supp:significance}), and that of \agent{}-32B from 42.6\% to 40.0\%, whereas \agent{}-27B does not lose (60.2\% and 60.5\%). The small loss likely comes from the skim, whose thumbnails are spread over about three times as many streams at haystack size 1{,}000 as at 100 (34.4 against 11.3 on average, Sec.~\ref{sec:supp:construction}).

\paragraph{Gain over the one-pass baseline.}
Tab.~\ref{tab:supp:gain} gives the gain of each \agent{} model over its baseline. Three points stand out.
First, accuracy rises as well as joint Acc$\,\times\,$Recall, at every size and for every backbone. Accuracy is scored identically for both paradigms, whereas recall is not (frames held by the agent against frames cited by the one-pass model, Sec.~\ref{sec:supp:protocol}), so the gain is not an effect of how the recall is counted.
Second, the gain grows with the strength of the baseline: about 20\% joint Acc$\,\times\,$Recall for the 8B model, 31\% to 36\% for the 32B model and 36\% to 37\% for the 27B model up to haystack size 400. At haystack size 1{,}000, the 45.6\% of the 27B model also reflects the reduced input of its baseline. For the 32B model, the gain grows with the haystack size because the baseline degrades (from \res{os/qwen3vl32b/H100/joint}\% to \res{os/qwen3vl32b/H1000/joint}\%) while the agent nearly holds its level.
Third, the three agents retrieve almost the same evidence and differ in what they make of it. At haystack size 300, they retrieve \res{ours/rft16/H300/recall}\%, 97.9\% and 98.9\% of the evidence and answer \res{ours/rft16/H300/acc}\%, 42.7\% and 60.5\% of the questions correctly; for each of them, the joint Acc$\,\times\,$Recall is within one point of the accuracy. After training, every backbone finds nearly all the evidence, and a stronger backbone turns the same evidence into more correct answers. This is also why Qwen3.8-27B gives a stronger agent than the larger Qwen3-VL-32B: it is the more accurate one-pass model at every size (Tab.~\ref{tab:main}).

\begin{table}[t]
\centering\footnotesize
\setlength{\tabcolsep}{4pt}
\begin{tabular}{@{}llrrr@{}}
\toprule
Model & Input & Acc & Recall & A$\times$R \\
\midrule
Qwen3-VL-8B, one-pass & Full & \res{os/qwen3vl8b/H300/acc} & \res{os/qwen3vl8b/H300/recall} & \res{os/qwen3vl8b/H300/joint} \\
 & No list, no frames & 12.7 & 20.1 & 2.2 \\
\midrule
SFT model with \texttt{LOOK} & Full & 21.1 & 89.8 & 20.1 \\
 & No list, no frames & 17.5 & 72.2 & 16.1 \\
\bottomrule
\end{tabular}
\caption{\textbf{Removing the candidate list} (8B; haystack size 300, 4/6/8 budget, \%). ``No list, no frames'' removes, at test time only, the list of candidate segments and the full-resolution frames supplied with the question.}
\label{tab:supp:scope-control}
\end{table}

\paragraph{Interface and training.}
Tab.~\ref{tab:ablation} separates the two at haystack size 300. Without training, Qwen3-VL-8B with the skim and \texttt{LOOK} reaches \res{zs/qwen3vl8b/H300/acc}\% accuracy and \res{zs/qwen3vl8b/H300/joint}\% joint Acc$\,\times\,$Recall, between the one-pass model (\res{os/qwen3vl8b/H300/acc}\% and \res{os/qwen3vl8b/H300/joint}\%) and \agent{}-8B (\res{ours/rft16/H300/acc}\% and \res{ours/rft16/H300/joint}\%). The interface thus provides about two fifths of each gain and training the rest; the split is approximate, because the untrained model is evaluated with the 4/6/8 budget and \agent{}-8B with 8/12/16. Training changes where the calls go more than how many are made: with the same 4/6/8 budget, the untrained model retrieves \res{zs/qwen3vl8b/H300/recall}\% of the evidence with \res{zs/qwen3vl8b/H300/looks} successful calls per question, and the model after SFT \res{ours/skim/H300/recall}\% with \res{ours/skim/H300/looks}.

\paragraph{Role of the candidate list.}
Each question lists its candidate segments without marking which ones match (Sec.~\ref{sec:supp:protocol}), which tells a model where the look-alikes are. Tab.~\ref{tab:supp:scope-control} removes this list and the frames supplied with the question at test time. The SFT model then retrieves 72.2\% of the evidence instead of 89.8\%, and its accuracy falls from 21.1\% to 17.5\%. The list guides the search but does not solve it: without it, a model that was trained with it still finds most of the evidence from the skim alone and stays well ahead of its one-pass baseline, which reaches 12.7\% accuracy and 2.2\% joint Acc$\,\times\,$Recall with the same reduced input.

\begin{table}[t]
\centering\footnotesize
\setlength{\tabcolsep}{3.2pt}
\begin{tabular}{@{}l rrrr rr@{}}
\toprule
 & \multicolumn{4}{c}{Well-formed answers} & \multicolumn{2}{c}{Recall at 300} \\
\cmidrule(lr){2-5}\cmidrule(l){6-7}
Model & 100 & 300 & 400 & 1{,}000 & MS & Other \\
\midrule
Qwen3-VL-8B & \res{os/qwen3vl8b/H100/valid} & \res{os/qwen3vl8b/H300/valid} & \res{os/qwen3vl8b/H400/valid} & \res{os/qwen3vl8b/H1000/valid} & -- & -- \\
Qwen3-VL-32B & \res{os/qwen3vl32b/H100/valid} & \res{os/qwen3vl32b/H300/valid} & \res{os/qwen3vl32b/H400/valid} & \res{os/qwen3vl32b/H1000/valid} & -- & -- \\
\midrule
LongVT & \res{ag/longvt/H100/valid} & \res{ag/longvt/H300/valid} & \res{ag/longvt/H400/valid} & \res{ag/longvt/H1000/valid} & 3.5 & 16.4 \\
VideoChat-R1.5 & \res{ag/videochat/H100/valid} & \res{ag/videochat/H300/valid} & \res{ag/videochat/H400/valid} & \res{ag/videochat/H1000/valid} & 32.2 & 41.8 \\
VideoZoomer & \res{ag/videozoomer/H100/valid} & \res{ag/videozoomer/H300/valid} & \res{ag/videozoomer/H400/valid} & \res{ag/videozoomer/H1000/valid} & 10.8 & 17.0 \\
ParaVT & \res{ag/paravt/H100/valid} & \res{ag/paravt/H300/valid} & \res{ag/paravt/H400/valid} & \res{ag/paravt/H1000/valid} & 24.1 & 28.1 \\
OmniAgent & \res{ag/omniagent/H100/valid} & \res{ag/omniagent/H300/valid} & \res{ag/omniagent/H400/valid} & \res{ag/omniagent/H1000/valid} & -- & -- \\
\midrule
\agent{}-8B & \res{ours/rft16/H100/valid} & \res{ours/rft16/H300/valid} & \res{ours/rft16/H400/valid} & \res{ours/rft16/H1000/valid} & 96.1 & 92.6 \\
\bottomrule
\end{tabular}
\caption{\textbf{Well-formed answers and recall by evidence layout} (\%). Left: share of the 974 answers that are well formed, by haystack size; an answer that is not well formed counts as wrong. Right: evidence recall at haystack size 300 on the 414 questions whose evidence spans several streams (MS) and on the other 560. OmniAgent cites no frames.}
\label{tab:supp:valid}
\end{table}

\paragraph{Video agents.}
The video agents run their released checkpoints and native loops and are not trained on our data. At haystack size 300, they answer \res{ag/omniagent/H300/acc}\% to \res{ag/paravt/H300/acc}\% of the questions correctly, and the four that cite frames cite \res{ag/longvt/H300/recall}\% to \res{ag/videochat/H300/recall}\% of the evidence (Tab.~\ref{tab:main}). Three separate factors lie behind these scores.

\emph{Output format.} LongVT and OmniAgent give a well-formed answer to about half of the questions at haystack size 300 and to \res{ag/longvt/H1000/valid}\% and \res{ag/omniagent/H1000/valid}\% at 1{,}000, and VideoChat-R1.5 to about two thirds (Tab.~\ref{tab:supp:valid}). An answer that is not well formed counts as wrong, so for these three agents the scores measure compliance with the typed answer format as much as video understanding. ParaVT and VideoZoomer are above 91\% up to haystack size 400, and their scores reflect their answers.

\emph{Access to the evidence.} ParaVT receives 64 frames before its first tool call. In the 417 of 974 episodes without a successful tool call, these frames contain 93.6\% of the reference frames, yet ParaVT cites \res{ag/paravt/H300/recall}\% of the evidence overall. The evidence is in its input and it does not single it out, which is the failure of the one-pass models, not a failure to reach the frames.

\emph{Evidence across streams.} These agents were designed for a single RGB video, and all four recall less when the evidence spans several streams (Tab.~\ref{tab:supp:valid}); the gap is largest for LongVT (3.5\% against 16.4\%). \agent{}-8B recalls slightly more on these questions than on the others. Evidence that spans several videos shows no consistent pattern: ParaVT recalls more of it (34.7\% against 23.8\%), and VideoChat-R1.5 and VideoZoomer about the same.

ParaVT is the most accurate of these agents (\res{ag/paravt/H300/acc}\%). It is below the untrained Qwen3-VL-8B with the skim and \texttt{LOOK} (\res{zs/qwen3vl8b/H300/acc}\%, no CI) and above \agent{}-8B on VQA only (\res{ag/paravt/H300/by/L1}\% against \res{ours/rft16/H300/by/L1}\%, Tab.~\ref{tab:breakdown}). The joint Acc$\,\times\,$Recall of \agent{}-8B is \res{ours/rft16/vs-paravt/H300/joint/pts}\% higher (Tab.~\ref{tab:supp:significance}), and most of its accuracy margin appears only after training. This comparison does not isolate the interface, because the systems also differ in their base model and tools.

\paragraph{Proprietary models.}
Accuracy and recall dissociate in both directions. At haystack size 300, Claude Sonnet 5.5 and GPT-5.6 Terra answer more questions correctly than \agent{}-27B (\res{claude974/H300/acc}\% and \res{terra974/H300/acc}\% against 60.5\%) while citing \res{claude974/H300/recall}\% and \res{terra974/H300/recall}\% of the evidence, of which \agent{}-27B retrieves 98.9\%. Of the 698 questions that Terra answers correctly, 307 (44.0\%) cite only part of the reference evidence. In joint Acc$\,\times\,$Recall, \agent{}-27B is therefore above Terra, Luna, Sonnet and Gemini 3.8 Flash at every haystack size (60.5\% against \res{terra974/H1000/joint}\% for Terra at 1{,}000), and \agent{}-32B lies between Terra and Luna. It is close to GPT-5.6 Sol, the strongest model of Tab.~\ref{tab:main} (\res{sol/H1000/joint}\% at 1{,}000). Against Luna, \agent{}-27B is higher in accuracy as well as in recall at every size.

The recall of a one-pass model is what it reports, whereas that of the agent is what it acquires (Sec.~\ref{sec:supp:protocol}). The answers of \agent{} thus come with a record of nearly all the evidence, which the one-pass models do not provide, and this is why we report the joint Acc$\,\times\,$Recall next to the accuracy. Sec.~\ref{sec:supp:diagnostics} quantifies both directions of the dissociation for Terra and Luna.

\paragraph{Tasks and evidence types.}
Tab.~\ref{tab:breakdown} breaks the accuracy at haystack size 300 down by task and by evidence type. \agent{}-8B is more accurate than its baseline in every column (no CI per column), and its margin is smallest on MEG-QA (\res{os/qwen3vl8b/H300/by/L4}\% and \res{ours/rft16/H300/by/L4}\%).

The gains follow what each task demands. A SEG answer is the set of matching candidates, so inspecting the candidates one by one with \texttt{LOOK} is most of the task. For the 27B model, SEG shows the largest gain (from 28.0\% to 75.3\%) and the largest lead over GPT-5.6 Luna (43.5\%), and it is also the task on which the one-pass models lose most when the haystack grows (Sec.~\ref{sec:supp:diagnostics}). VQA and MEG-QA depend more on reading the frames once they are found, and there Luna stays ahead (73.8\% against 59.0\%, and 50.0\% against 39.3\%). MEG-QA requires both the codes and the options and is the hardest task for every model of Tab.~\ref{tab:breakdown} except Luna, whose hardest task is SEG; the 8B models and ParaVT stay below 10\% on it.

The evidence types show the same contrast. \agent{}-27B is more accurate on the questions whose evidence spans several streams or videos than overall (65.5\% and 65.1\% against 60.5\%), whereas its baseline is not (34.8\% and 38.3\% against 35.1\%). Scattered evidence is not harder for a model that fetches each piece separately. On non-RGB evidence, \agent{}-27B and Luna are level (58.8\% and 59.3\%).

\paragraph{Negative questions.}
Tab.~\ref{tab:negative} reports the joint Acc$\,\times\,$Recall on the 134 negative questions (Sec.~\ref{sec:supp:sources}). Every model, including GPT-5.6 Sol, Gemini 3.8 Flash and Claude Sonnet 5.5, is scored on all 134 negative questions at every haystack size. The reference evidence of a negative question holds the frames of all its candidate segments, so an answer earns credit only if the model says that the target is absent and has inspected the candidates.

One-pass Qwen3-VL-8B scores zero at every size: none of its answers to these questions is both correct and supported by a cited reference frame. Every \agent{} model is above its baseline at every size, and its score hardly moves with the haystack size (21.3\% to 23.4\%, 36.9\% to 37.0\% and 55.7\% to 57.9\%), as expected for questions whose candidate scope does not change. Among the video agents, VideoChat-R1.5 is the highest with at most 12.4\%. \agent{}-27B is above Terra, Luna and Sonnet at every size; Sol is higher at every size (\res{sol974/negative_joint/min}\% to \res{sol974/negative_joint/max}\%), and Gemini 3.8 Flash at haystack size 100 only (59.7\% against 55.7\%).

\begin{table}[t]
\centering\footnotesize
\setlength{\tabcolsep}{4pt}
\begin{tabular}{@{}lrrrrr@{}}
\toprule
 & \multicolumn{3}{c}{CVBench} & MVU-Eval & CrossVid \\
\cmidrule(lr){2-4}
Model & OA & EA & CR & Acc. & Acc. \\
\midrule
\agent{}-8B & 2.0 & 3.0 & 7.4 & 7.4 & 4.3 \\
\agent{}-32B & 7.7 & 7.3 & 8.1 & 6.6 & 5.7 \\
\agent{}-27B & 8.9 & 4.3 & 11.3 & 8.8 & 5.9 \\
\bottomrule
\end{tabular}
\caption{\textbf{Gain over the one-pass baseline on the cross-video benchmarks} (differences of the entries of Tab.~\ref{tab:public-latest}, in \%). OA, EA and CR: object association, event association and complex reasoning.}
\label{tab:supp:public-gain}
\end{table}

\paragraph{Cross-video benchmarks.}
Tab.~\ref{tab:public-latest} reports CVBench~\cite{cvbench2025}, MVU-Eval~\cite{mvueval2025} and CrossVid~\cite{crossvid2025}; the input formats and baseline protocols are in Sec.~\ref{sec:supp:impl}. Every \agent{} model improves on its baseline in every column (Tab.~\ref{tab:supp:public-gain}). Complex reasoning is the largest or joint-largest gain of every model (7.4\% to 11.3\%). For the 8B model, object and event association gain least (2.0\% and 3.0\%); the 32B model gains evenly. Each model we evaluate starts from the same 128 frames, and \agent{} can query a denser pool through \texttt{LOOK}. \agent{}-27B also exceeds the best published result in every column: GPT-4o by 8.1\% (OA) and 3.5\% (EA), Gemini 2.0 Flash by 4.2\% (CR), and Gemini 2.5 Pro by 4.4\% on MVU-Eval and 7.9\% on CrossVid. The published results follow their own protocols (Sec.~\ref{sec:supp:published}).

\subsection{Long-video benchmarks evaluation}
\label{sec:supp:single-video}
\begin{table}[t]
\centering\fontsize{7.2}{8.3}\selectfont
\setlength{\tabcolsep}{3.6pt}
\begin{tabular}{@{}lcccccc@{}}
\toprule
 & \multicolumn{4}{c}{Video-MME} & \multicolumn{2}{c}{MLVU} \\
\cmidrule(lr){2-5}\cmidrule(l){6-7}
Model & Short & Medium & Long & All & M-Avg & All \\
\midrule
\multicolumn{7}{@{}l}{\emph{Published results (own protocols and frame budgets)}} \\
GPT-4o & 80.0 & 70.3 & 65.3 & 71.9 & 64.6 & -- \\
Gemini 1.5 Pro & 81.7 & 74.3 & 67.4 & 75.0 & -- & -- \\
Qwen2.5-VL-7B~\cite{qwen25vl} & -- & -- & -- & 65.1 & 70.2 & -- \\
Qwen2.5-VL-72B~\cite{qwen25vl} & -- & -- & -- & 73.3 & 74.6 & -- \\
InternVL3.5-8B~\cite{wang2025internvl35} & -- & -- & -- & 66.0 & 70.2 & -- \\
LLaVA-Video-7B & -- & -- & -- & 63.3 & 70.8 & -- \\
VideoLLaMA3-7B & 80.1 & 63.7 & 54.9 & 66.2 & 73.0 & -- \\
LongVA-7B~\cite{zhang2024longva} & 61.1 & 50.4 & 46.2 & 52.6 & 56.3 & -- \\
Qwen3-VL-8B~\cite{qwen3vl} & -- & -- & -- & 71.4 & 78.1 & -- \\
Qwen3-VL-32B~\cite{qwen3vl} & -- & -- & -- & 76.6 & 82.1 & -- \\
Video-R1-7B~\cite{feng2025videor1} & -- & -- & -- & 61.4 & -- & -- \\
VideoMind-7B$^\dagger$~\cite{liu2025videomind} & -- & -- & 49.2 & 58.2 & 64.4 & -- \\
VideoChat-R1.5-7B$^\dagger$~\cite{yan2025videochatr15} & -- & -- & -- & 67.1 & 70.9 & -- \\
VideoZoomer-7B$^\dagger$~\cite{videozoomer2025} & -- & -- & 55.8 & 65.2 & 68.8 & -- \\
ParaVT-8B$^\dagger$~\cite{yang2026paravt} & -- & -- & -- & 62.1 & 65.0 & -- \\
OmniAgent-7B$^\ddagger$~\cite{xing2026omniagent} & -- & -- & 59.6 & 67.8 & 71.1 & -- \\
\midrule
\multicolumn{7}{@{}l}{\emph{Our runs (128 initial frames at 360 pixels)}} \\
\rowcolor{backboneEight}
Qwen3-VL-8B & 69.3 & 56.8 & 50.4 & 58.9 & 62.5 & 64.0 \\
\rowcolor{backboneThirtyTwo}
Qwen3-VL-32B & 74.3 & 62.7 & 56.2 & 64.4 & 65.2 & 65.7 \\
\rowcolor{backboneTwentySeven}
Qwen3.8-27B & 79.0 & 68.0 & 61.6 & 69.5 & 68.4 & 71.0 \\
\rowcolor{backboneEight}
\agent{}-8B & 77.7 & 66.1 & 57.0 & 66.9 & 69.2 & 70.7 \\
\rowcolor{backboneThirtyTwo}
\agent{}-32B & \res{lv/32b/vmme/short} & \res{lv/32b/vmme/medium} & \res{lv/32b/vmme/long} & \res{lv/32b/vmme/all} & \res{lv/32b/mlvu/mavg} & \res{lv/32b/mlvu/all} \\
\rowcolor{backboneTwentySeven}
\agent{}-27B & \res{lv/27b/vmme/short} & \res{lv/27b/vmme/medium} & \res{lv/27b/vmme/long} & \res{lv/27b/vmme/all} & \res{lv/27b/mlvu/mavg} & \res{lv/27b/mlvu/all} \\
\bottomrule
\end{tabular}
\caption{\textbf{Long-video benchmarks} (accuracy, \%). Video-MME~\cite{fu2025videomme} without subtitles (2{,}700 questions on short, medium and long videos) and MLVU~\cite{zhou2025mlvu} dev (2{,}174 multiple-choice questions; M-Avg is the mean over its seven tasks, All the accuracy over all questions). Published results are taken from the original reports and follow their own protocols and frame budgets, often well above 128 frames; most report MLVU as M-Avg without naming the split. --: not reported. $^\dagger$: the source does not fully specify the subtitle setting or the MLVU metric. $^\ddagger$: also uses audio. In our runs, the one-pass models receive 128 frames, and \agent{} starts from the same frames and can request denser frames with \texttt{LOOK}.}
\label{tab:supp:single-video}
\end{table}

Tab.~\ref{tab:supp:single-video} evaluates the models on Video-MME and MLVU with the 128-frame protocol of Tab.~\ref{tab:public-latest} (Sec.~\ref{sec:supp:protocol}): each one-pass model receives 128 frames sampled uniformly over the video at a longest side of 360 pixels, and \agent{} starts from the same frames and can request up to 512 denser frames per video with \texttt{LOOK}. Answers are scored with the same lenient letter matching, and missing or invalid answers count as wrong. Qwen3.8-27B is asked for option letters with at most sixteen generated tokens (Sec.~\ref{sec:supp:agents}); 59 of its 2{,}174 MLVU answers exceed this limit and count as wrong, which costs it at most 2.7\% of MLVU accuracy.

\paragraph{Gain over the baseline.}
The three \agent{} models improve on their baselines on both benchmarks: on Video-MME from 58.9\%, 64.4\% and 69.5\% to 66.9\%, \res{lv/32b/vmme/all}\% and \res{lv/27b/vmme/all}\%, and in MLVU M-Avg from 62.5\%, 65.2\% and 68.4\% to 69.2\%, \res{lv/32b/mlvu/mavg}\% and \res{lv/27b/mlvu/mavg}\%. \agent{}-8B exceeds the one-pass Qwen3-VL-32B on both benchmarks and the one-pass Qwen3.8-27B in MLVU M-Avg, but stays below Qwen3.8-27B on Video-MME (66.9\% against 69.5\%).

\paragraph{Video length.}
On Video-MME, the gain depends on the video length in the same way for the three backbones. It is largest on medium videos (9.3\%, 12.5\% and 8.9\% for the 8B, 32B and 27B models) and smallest on long videos (6.6\%, 4.4\% and 2.7\%), with short videos in between. The 128 initial frames likely explain this pattern: on a short video they already cover most of the content, and on a long video they are sparse, so the same \texttt{LOOK} budget covers a smaller part of the video.

\begin{table}[t]
\centering\footnotesize
\setlength{\tabcolsep}{5pt}
\begin{tabular}{@{}lrrr@{}}
\toprule
MLVU task & Qwen3-VL-8B & \agent{}-8B & $\Delta$ \\
\midrule
Ordering & 51.0 & 64.1 & $+13.1$ \\
Counting & 35.9 & 47.6 & $+11.7$ \\
Egocentric & 52.3 & 63.1 & $+10.8$ \\
Anomaly recognition & 71.0 & 68.0 & $-3.0$ \\
\midrule
M-Avg (seven tasks) & 62.5 & 69.2 & $+6.7$ \\
\bottomrule
\end{tabular}
\caption{\textbf{MLVU tasks with the largest changes} (8B, accuracy in \%): the three largest gains and the task whose accuracy drops.}
\label{tab:supp:mlvu-tasks}
\end{table}

\paragraph{MLVU tasks.}
Tab.~\ref{tab:supp:mlvu-tasks} lists the MLVU tasks on which the 8B model changes most. Ordering, counting and egocentric questions gain more than 10\%. These are the tasks whose answers depend on specific moments, which \texttt{LOOK} can retrieve at a higher density. Anomaly recognition is the exception, with a loss of 3.0\%; it asks for a judgment on the video as a whole, to which additional local frames add little.

\paragraph{Comparison with published results.}
The upper part of Tab.~\ref{tab:supp:single-video} lists published results, which follow their own protocols and frame budgets. Because 128 frames at 360 pixels is far below the official budgets, our one-pass baselines score below their published results: Qwen3-VL-8B reports 71.4\% on Video-MME with up to 2{,}048 frames, against 58.9\% in our runs. With \texttt{LOOK}, \agent{}-8B recovers most of this gap on Video-MME (66.9\%) from the same 128 initial frames.

\agent{}-8B is on par with the published video agents of its size: it is above Video-R1, VideoMind, ParaVT and VideoZoomer on Video-MME and below VideoChat-R1.5 (67.1\%) and OmniAgent (67.8\%), which also uses audio. In MLVU M-Avg, it is above VideoMind, ParaVT and VideoZoomer and below VideoChat-R1.5 (70.9\%) and OmniAgent (71.1\%).

\subsection{Error analysis}
\label{sec:supp:diagnostics}
\begin{figure*}[t]
 \centering\includegraphics[width=\textwidth]{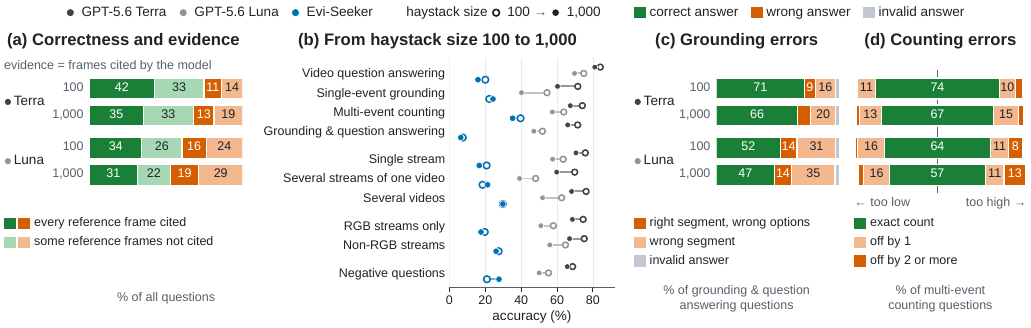}
 \caption{\textbf{Where the one-pass models fail.} Answers of GPT-5.6 Terra and Luna on all 974 questions at haystack sizes 100 and 1{,}000. Every number is a percentage. (a) Share of the questions answered correctly (green) or wrongly (orange), with every reference frame cited (dark) or with some reference frames not cited (light); a model's evidence is the set of frames that it cites. (b) Accuracy at haystack size 100 (open circle) and 1{,}000 (filled circle) for each task and each kind of evidence; a long line means a large change. \agent{} is shown after supervised fine-tuning, with the text list of videos and streams as its initial view. (c) Answers on the grounding and question answering task: correct, right segment but wrong options, wrong segment, or invalid. (d) Answers on the multi-event counting task: the exact count in the middle, counts that are too low on the left and too high on the right.}
 \label{fig:diag}
\end{figure*}
\begin{table}[t]
\centering\footnotesize
\setlength{\tabcolsep}{4pt}
\begin{tabular}{@{}lrr@{}}
\toprule
 & Terra & Luna \\
\midrule
\multicolumn{3}{@{}l}{\emph{Evidence and correctness (all questions)}} \\
Accuracy & \res{terra974/H1000/acc} & \res{luna974/H1000/acc} \\
Joint Acc$\,\times\,$Recall & \res{terra974/H1000/joint} & \res{luna974/H1000/joint} \\
Cited frames that are reference frames & \res{terra974/H1000/prec} & \res{luna974/H1000/prec} \\
Questions with full evidence & \res{terra974/H1000/full_share} & \res{luna974/H1000/full_share} \\
Accuracy with full evidence & \res{terra974/H1000/acc_given_complete} & \res{luna974/H1000/acc_given_complete} \\
Accuracy with partial evidence & \res{terra974/H1000/acc_given_partial} & \res{luna974/H1000/acc_given_partial} \\
Correct answers with partial evidence & \res{terra974/H1000/correct_partial_of_correct} & \res{luna974/H1000/correct_partial_of_correct} \\
Full evidence, wrong answer & \res{terra974/H1000/complete_wrong} & \res{luna974/H1000/complete_wrong} \\
\midrule
\multicolumn{3}{@{}l}{\emph{MEG-QA (share of its questions)}} \\
Wrong segment & \res{terra974/H1000/L4/wrongseg_pct} & \res{luna974/H1000/L4/wrongseg_pct} \\
\quad of which options correct & \res{terra974/H1000/L4/wrongseg_letters_ok_pct} & \res{luna974/H1000/L4/wrongseg_letters_ok_pct} \\
Right segment, wrong options & \res{terra974/H1000/L4/rightseg_pct} & \res{luna974/H1000/L4/rightseg_pct} \\
Errors with a wrong segment (share of errors) & \res{terra974/H1000/L4/wrongseg_of_err} & \res{luna974/H1000/L4/wrongseg_of_err} \\
\midrule
\multicolumn{3}{@{}l}{\emph{MEC: errors that are off by one (share of errors)}} \\
Haystack size 100 & \res{terra974/H100/L3/off1} & \res{luna974/H100/L3/off1} \\
Haystack size 1{,}000 & \res{terra974/H1000/L3/off1} & \res{luna974/H1000/L3/off1} \\
\midrule
\multicolumn{3}{@{}l}{\emph{Accuracy lost from haystack size 100 to 1{,}000}} \\
SEG & \res{terra974/drop/L2} & \res{luna974/drop/L2} \\
Evidence in several streams of one video & \res{terra974/drop/mstream_1video} & -- \\
Evidence in a single stream & \res{terra974/drop/sstream} & -- \\
Non-RGB evidence & \res{terra974/drop/nonrgb} & \res{luna974/drop/nonrgb} \\
RGB-only evidence & \res{terra974/drop/rgb} & -- \\
\bottomrule
\end{tabular}
\caption{\textbf{Diagnostics of GPT-5.6 Terra and Luna} (\%, all 974 questions; haystack size 1{,}000 unless stated). The evidence of a one-pass model is the set of frames that it cites; it is \emph{full} when every reference frame is cited. ``Correct answers with partial evidence'' is a share of the correct answers, and ``Full evidence, wrong answer'' a share of all questions. --: not computed.}
\label{tab:supp:diagnostics}
\end{table}

This section examines where the one-pass models GPT-5.6 Terra and Luna go wrong on \bench{}, on all 974 questions at haystack sizes 100 and 1{,}000. Fig.~\ref{fig:diag} shows the distributions of their answers, and Tab.~\ref{tab:supp:diagnostics} gives the numbers discussed below; their aggregate results are in Tab.~\ref{tab:main}, and the configuration of each run is given in the accompanying experiment record. For a one-pass model, the retrieved evidence is the set of frames that it cites, and an answer has \emph{full evidence} when every reference frame of the question is cited. Panel (b) also shows \agent{} after SFT with the text list as initial view (Sec.~\ref{sec:supp:preview}).

\paragraph{Evidence and correctness (Fig.~\ref{fig:diag}a).}
At haystack size 1{,}000, both models cite every reference frame on about half of the questions, and almost every frame that they cite is a reference frame. Their recall is thus limited by omission, not by wrong citations.

Correctness and evidence are only loosely coupled. Nearly half of Terra's correct answers and two fifths of Luna's cite only part of the evidence, which is why their joint Acc$\,\times\,$Recall lies far below their accuracy. Conversely, with full evidence, Terra answers \res{terra974/H1000/acc_given_complete}\% of the questions correctly and Luna \res{luna974/H1000/acc_given_complete}\%: on \res{terra974/H1000/complete_wrong}\% and \res{luna974/H1000/complete_wrong}\% of all questions, they cite every reference frame and still answer wrongly. Finding the evidence and interpreting it are separate steps, and a model can fail at either, which is why \bench{} reports accuracy and evidence recall together.

The two models differ in how much they depend on the evidence that they cite. The accuracy of Luna falls from \res{luna974/H1000/acc_given_complete}\% with full evidence to \res{luna974/H1000/acc_given_partial}\% with partial evidence, and that of Terra only from \res{terra974/H1000/acc_given_complete}\% to \res{terra974/H1000/acc_given_partial}\%. Terra more often answers correctly without citing everything, and accuracy alone would hide this difference.

\paragraph{Effect of the haystack size (Fig.~\ref{fig:diag}b).}
From haystack size 100 to 1{,}000, the accuracy falls most on SEG: from \res{terra974/H100/L2}\% to \res{terra974/H1000/L2}\% for Terra and from \res{luna974/H100/L2}\% to \res{luna974/H1000/L2}\% for Luna. The candidates of a question are the same at both sizes, and only the filler around them grows (Sec.~\ref{sec:supp:construction}). SEG has the least tolerance for it: the answer is the exact set of matching codes, so one accepted look-alike or one missed match makes the whole answer wrong.

The loss also depends on where the evidence lies. On the questions whose evidence lies in several streams of one video, Terra loses about twice as much accuracy as on single-stream questions, and both models lose more on non-RGB evidence than Terra does on RGB-only evidence. These questions require matching frames across streams, or reading a thermal, depth or gaze stream, among many more frames. \agent{} reads only the frames that it requests with \texttt{LOOK}, so the filler never enters its context at full resolution; on the multi-stream questions of one video, its accuracy changes by $\res{ours/sftv5/delta/mstream_1video/pts}$\% (95\% CI $\res{ours/sftv5/delta/mstream_1video/ci}$), which is not a measurable loss.

\paragraph{MEG-QA errors (Fig.~\ref{fig:diag}c).}
An answer to a MEG-QA question is correct only if both the segment codes and the option letters are correct. At haystack size 1{,}000, a wrong segment accounts for about three fifths of Terra's errors on this task and two thirds of Luna's, so grounding, not question answering, is the main failure. In more than half of these wrong-segment answers, the options are nevertheless correct: the model selects the right options without locating the event that they describe. A score on the letters alone would count these answers as correct and overstate the MEG-QA accuracy of Terra and Luna by \res{terra974/H1000/L4/wrongseg_letters_ok_pct}\% and \res{luna974/H1000/L4/wrongseg_letters_ok_pct}\%. This is the amount that the grounded score of \bench{} removes.

\paragraph{MEC errors (Fig.~\ref{fig:diag}d).}
Most counting errors are near misses: answers that are off by one make up \res{terra974/H100/L3/off1}\% of Terra's errors at haystack size 100 and \res{terra974/H1000/L3/off1}\% at 1{,}000. An error of one is what a single missed or double-counted instance produces, for example a person who is seen in two streams. For Luna, the share falls from \res{luna974/H100/L3/off1}\% to \res{luna974/H1000/L3/off1}\%, so a larger haystack makes its errors larger as well as more frequent. A correct count requires seeing every relevant frame and recognizing the same instance across frames and streams; the coverage reward of Sec.~\ref{sec:method:rl} addresses the first requirement by crediting every evidence group.

\section{Ablation study}
\label{sec:supp:ablations}
\label{sec:supp:preview}

\subsection{SFT hyperparameters and initial view}
The ablations of this section use the 8B model after SFT, the 4/6/8 budget and all 974 questions. Tab.~\ref{tab:supp:preview} compares two initial views, Tab.~\ref{tab:supp:sft} varies the SFT recipe with the text list as initial view, and Tab.~\ref{tab:supp:skim-recipes} varies it under the skim.
\begin{table}[h]
  \centering\small
  \setlength{\tabcolsep}{4pt}
  \begin{tabular}{@{}llrrr@{}}
    \toprule
    \shortstack{Haystack\\size} & Initial view & Acc & Recall & A$\times$R \\
    \midrule
    100 & Text list & 22.5 & 89.6 & 21.5 \\
    100 & Skim & 22.6 & 89.5 & 21.7 \\
    300 & Text list & 21.0 & 87.3 & 19.5 \\
    300 & Skim & 21.1 & 89.8 & 20.1 \\
    400 & Text list & 21.6 & 87.7 & 20.2 \\
    400 & Skim & 20.3 & 90.2 & 19.5 \\
    1{,}000 & Text list & 20.6 & 85.0 & 18.4 \\
    1{,}000 & Skim & 20.6 & 88.3 & 19.2 \\
    \bottomrule
  \end{tabular}
  \caption{\textbf{Initial view} for the same SFT checkpoint (\%, 974 questions per row; haystack size in frames). Recall counts the reference frames that the agent holds; A$\times$R is the joint Acc$\,\times\,$Recall, the mean over questions of correctness times recall. All rows are complete evaluations.}
  \label{tab:supp:preview}
\end{table}

\paragraph{Initial view.}
Tab.~\ref{tab:supp:preview} gives the same SFT model either a text list of the videos and streams, without thumbnails, or the thumbnail skim of Sec.~\ref{sec:supp:protocol}, which \agent{} uses. The thumbnails do not help the model answer: the accuracy is the same within 0.1\% at three of the four sizes, and 1.3\% lower with the skim at haystack size 400. They help it search, and more so as the haystack grows. The recall is equal at haystack size 100 and 2.5\%, 2.5\% and 3.3\% higher with the skim at sizes 300, 400 and 1{,}000. From haystack size 100 to 1{,}000, the recall with the text list falls by \res{ours/sftv5/delta/recall/pts}\% (95\% CI $\res{ours/sftv5/delta/recall/ci}$), whereas the change with the skim, $-$\res{ours/skim/delta/recall/pts}\%, is not significant (CI $\res{ours/skim/delta/recall/ci}$). A text list names the streams but says nothing about their content, so every added filler stream is one more place to look, with no cue to rank it; a few thumbnails per stream supply this cue. The joint Acc$\,\times\,$Recall is higher with the skim at three of the four sizes. We keep the skim because it makes the recall robust to the haystack size at a bounded cost of at most 120 thumbnails.

\begin{table*}[t]
  \centering\footnotesize
  \setlength{\tabcolsep}{3pt}
  \begin{tabular}{@{}llcccccc@{}}
    \toprule
    Model & LR & Batch & Acc & Recall & A$\times$R & \texttt{LOOK}s & Final answer \\
    \midrule
    One-pass, all frames (no \texttt{LOOK}) & -- & -- & \res{os/qwen3vl8b/H300/acc} & \res{os/qwen3vl8b/H300/recall} & \res{os/qwen3vl8b/H300/joint} & -- & \res{os/qwen3vl8b/H300/valid} \\
    \midrule
    SFT, r16, query/value & $2.5\times10^{-7}$ & 4 & \res{sft/b4-lr2.5e-7/H300/acc} & \res{sft/b4-lr2.5e-7/H300/recall} & \res{sft/b4-lr2.5e-7/H300/joint} & \res{sft/b4-lr2.5e-7/H300/looks} & \res{sft/b4-lr2.5e-7/H300/valid} \\
    SFT, r16, query/value & $2.5\times10^{-7}$ & 8 & \res{sft/b8-lr2.5e-7/H300/acc} & \res{sft/b8-lr2.5e-7/H300/recall} & \res{sft/b8-lr2.5e-7/H300/joint} & \res{sft/b8-lr2.5e-7/H300/looks} & \res{sft/b8-lr2.5e-7/H300/valid} \\
    SFT, r16, query/value & $3.5\times10^{-7}$ & 8 & \res{sft/b8-lr3.5e-7/H300/acc} & \res{sft/b8-lr3.5e-7/H300/recall} & \res{sft/b8-lr3.5e-7/H300/joint} & \res{sft/b8-lr3.5e-7/H300/looks} & \res{sft/b8-lr3.5e-7/H300/valid} \\
    SFT, r16, query/value & $5.0\times10^{-7}$ & 8 & \res{sft/b8-lr5e-7/H300/acc} & \res{sft/b8-lr5e-7/H300/recall} & \res{sft/b8-lr5e-7/H300/joint} & \res{sft/b8-lr5e-7/H300/looks} & \res{sft/b8-lr5e-7/H300/valid} \\
    \midrule
    SFT, r16, all linear (our recipe) & $10^{-4}$ & 8 & \textbf{\res{ours/sftv5/H300/acc}} & \res{ours/sftv5/H300/recall} & \textbf{\res{ours/sftv5/H300/joint}} & \res{ours/sftv5/H300/looks} & \res{ours/sftv5/H300/valid} \\
    \bottomrule
  \end{tabular}
  \caption{\textbf{SFT recipe with the text list as initial view} (8B; haystack size 300, \%, all 974 questions). Recall counts the reference frames among the frames that a model receives (cited frames for the one-pass row). \texttt{LOOK}s: successful calls per question. Final answer: share of episodes that end in a well-formed answer. The gains of our recipe over the one-pass row in accuracy and joint Acc$\,\times\,$Recall are significant (95\% paired bootstrap CIs $\res{ours/sftv5/vs-qwen8b/H300/acc/ci}$ and $\res{ours/sftv5/vs-qwen8b/H300/joint/ci}$). The SFT model with the skim is in Tab.~\ref{tab:supp:preview}.}
  \label{tab:supp:sft}\label{tab:catalog-controls}
\end{table*}

\paragraph{Adapters and learning rate.}
Tab.~\ref{tab:supp:sft} compares our recipe with an earlier one, rank-16 adapters on the query and value projections at learning rates of order $10^{-7}$. Such adapters change the logits of the base model by at most 0.25, and their four settings of batch size and learning rate lie within one 95\% interval of each other (\res{sft/b8-lr2.5e-7/H300/joint}\% to \res{sft/b8-lr3.5e-7/H300/joint}\% joint Acc$\,\times\,$Recall): in this regime the model is hardly updated, so neither setting matters. Adapters on every linear projection at $10^{-4}$ give the highest accuracy (\res{ours/sftv5/H300/acc}\% against \res{sft/b8-lr2.5e-7/H300/acc}\% to \res{sft/b8-lr3.5e-7/H300/acc}\%), and the gain is in answering, not in retrieval. The full recipe retrieves slightly less evidence (\res{ours/sftv5/H300/recall}\% against about 90\%) with fewer calls (\res{ours/sftv5/H300/looks} against about 2.1 per question), answers more questions correctly, and ends more episodes in a well-formed answer.

\begin{table*}[t]
\centering\footnotesize
\setlength{\tabcolsep}{3.4pt}
\begin{tabular}{@{}ll rrr rrr rrr rrr rr@{}}\toprule
 & & \multicolumn{12}{c}{Haystack size (frames)} & \multicolumn{2}{c}{At size 300} \\
\cmidrule(lr){3-14}\cmidrule(l){15-16}
 & & \multicolumn{3}{c}{100} & \multicolumn{3}{c}{300} & \multicolumn{3}{c}{400} & \multicolumn{3}{c}{1{,}000} & & \\
\cmidrule(lr){3-5}\cmidrule(lr){6-8}\cmidrule(lr){9-11}\cmidrule(lr){12-14}
Rank & Learning rate & Acc & A$\times$R & WF & Acc & A$\times$R & WF & Acc & A$\times$R & WF & Acc & A$\times$R & WF & Recall & \texttt{LOOK}s \\\midrule
16 & $10^{-4}$ (default) & 22.6 & 21.7 & \res{ours/skim/H100/valid} & 21.1 & 20.1 & \res{ours/skim/H300/valid} & 20.3 & 19.5 & \res{ours/skim/H400/valid} & 20.6 & 19.2 & \res{ours/skim/H1000/valid} & \res{ours/skim/H300/recall} & \res{ours/skim/H300/looks} \\
16 & $3\times10^{-5}$ & 14.6 & 14.2 & \res{abl/lr3e5/H100/valid} & 16.1 & 15.7 & \res{abl/lr3e5/H300/valid} & 17.0 & 16.6 & \res{abl/lr3e5/H400/valid} & 19.0 & 18.5 & \res{abl/lr3e5/H1000/valid} & \res{abl/lr3e5/H300/recall} & \res{abl/lr3e5/H300/looks} \\
32 & $10^{-4}$ & 21.9 & 21.6 & \res{abl/r32/H100/valid} & 20.9 & 20.7 & \res{abl/r32/H300/valid} & 22.5 & 22.0 & \res{abl/r32/H400/valid} & 21.3 & 21.0 & \res{abl/r32/H1000/valid} & \res{abl/r32/H300/recall} & \res{abl/r32/H300/looks} \\
32 & $2\times10^{-4}$ & 3.5 & 3.4 & \res{abl/r32lr2e4/H100/valid} & 4.2 & 4.2 & \res{abl/r32lr2e4/H300/valid} & 4.8 & 4.8 & \res{abl/r32lr2e4/H400/valid} & 6.9 & 6.8 & \res{abl/r32lr2e4/H1000/valid} & \res{abl/r32lr2e4/H300/recall} & \res{abl/r32lr2e4/H300/looks} \\
\bottomrule\end{tabular}
\caption{\textbf{SFT recipe under the skim} (8B after SFT, \%, 4/6/8 budget, all 974 questions per cell). A$\times$R: joint Acc$\,\times\,$Recall; WF: share of episodes that end in a well-formed answer; \texttt{LOOK}s: successful calls per question. The default recipe is used for all main results; no recipe is selected per haystack size.}
\label{tab:supp:skim-recipes}
\end{table*}

\paragraph{Sensitivity under the skim.}
Tab.~\ref{tab:supp:skim-recipes} varies the rank and the learning rate with the skim as initial view.

\emph{Lower learning rate.} At $3\times10^{-5}$, the joint Acc$\,\times\,$Recall at haystack size 300 falls by \res{abl/lr3e5/vs-default/H300/joint/pts}\% (95\% CI $\res{abl/lr3e5/vs-default/H300/joint/ci}$). The loss lies in the protocol more than in the reading of the frames: the model makes \res{abl/lr3e5/H300/looks} successful calls per question instead of \res{ours/skim/H300/looks}, and only \res{abl/lr3e5/H300/valid}\% of its episodes end in a well-formed answer. Its accuracy follows this share across the haystack sizes, from 14.6\% with \res{abl/lr3e5/H100/valid}\% well-formed answers at size 100 to 19.0\% with \res{abl/lr3e5/H1000/valid}\% at 1{,}000, where it is close to the default (20.6\%).

\emph{Higher rank.} Rank 32 at $10^{-4}$ cannot be distinguished from the default at haystack size 300 (the CI of the difference in joint Acc$\,\times\,$Recall, $\res{abl/r32/vs-default/H300/joint/ci}$, includes zero). Fewer of its episodes end in a well-formed answer (\res{abl/r32/H100/valid}\% to \res{abl/r32/H400/valid}\%), and it retrieves less evidence (\res{abl/r32/H300/recall}\% against \res{ours/skim/H300/recall}\%), so we keep rank 16.

\emph{Higher learning rate.} Rank 32 at $2\times10^{-4}$ collapses to \res{abl/r32lr2e4/H300/acc}\% accuracy: the model almost stops calling \texttt{LOOK} (\res{abl/r32lr2e4/H300/looks} successful calls per question). At haystack size 300, 794 of its 974 final answers are invalid: 739 are given without a preceding successful \texttt{LOOK}, which the protocol rejects, 52 exhaust the attempt budget, and 3 are invalid for other reasons. These failures stay in the denominator.

The usable range of the learning rate is thus narrow, a factor of three below the default under-trains and a factor of two above it (at rank 32) collapses, and in both failures the interaction protocol breaks first: the number of calls and the share of well-formed answers fall further than the recall. This matters beyond SFT, because the SFT model initializes RL, where an episode earns its proximity credit only if it ends in a well-formed answer (Sec.~\ref{sec:supp:reward}).

\section{Running example}
\label{sec:supp:teaser}
Figs.~\ref{fig:teaser},~\ref{fig:method} and~\ref{fig:qualitative} use source frames from VTUAV pedestrian\_162 to illustrate the same entrance search; the figures are not records of episodes. In Fig.~\ref{fig:teaser}, the agent checks Video E in RGB and thermal before turning to Video H; the calls use the displayed clip interval 18F--22F. Figs.~\ref{fig:method} and~\ref{fig:qualitative} show an alternative search through Videos F and H using native source-frame indices. The later RGB window, 5408--5412F, establishes clear treads and people on the upper landing; thermal provides the two ground-level sides. Both presentations answer A/E/F using Video H.
\iffinalversion\else The supplementary archive includes the example in \texttt{examples/Main\_Paper\_Example}, with a separate verbatim transcription for each figure. The file \texttt{example.json} follows Fig.~\ref{fig:teaser}, including its question, options, plan, four \texttt{LOOK} calls, reasoning and answer, together with the 12 corresponding source images.\fi

\makeatletter
\setlength{\@fptop}{0pt}
\setlength{\@dblfptop}{0pt}
\makeatother
\section{Additional qualitative analysis}
\label{sec:supp:additional-analysis}
\begin{figure*}[p]
\centering
\includegraphics[width=\textwidth,height=.86\textheight,keepaspectratio]{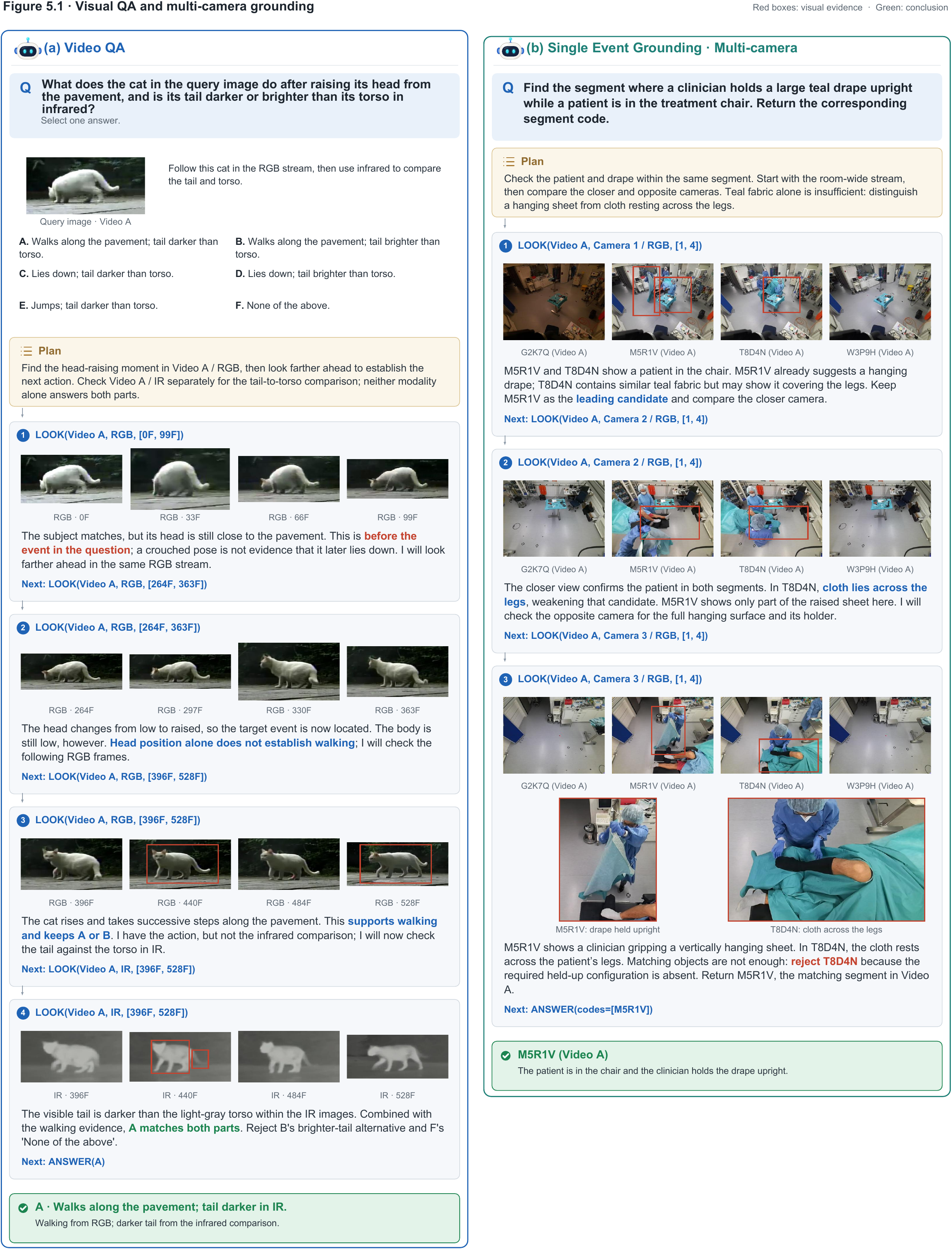}
\caption{\textbf{Visual QA and multi-camera grounding.} (a) RGB locates the cat's head-raising event and subsequent walk; infrared distinguishes its darker tail from the torso. (b) Camera views distinguish a drape held upright from cloth resting across the patient's legs, yielding \texttt{M5R1V} (Video A). Codes are embedded in frames during execution and displayed beside images here. Panel (a) is a LasHeR source-based illustration; panel (b) uses recorded 4D-OR observations.}
\label{fig:supp:additional-one}\label{fig:supp:l1-case}\label{fig:supp:multicamera-case}
\end{figure*}

\begin{figure*}[!t]
\centering
\includegraphics[width=\textwidth,height=.86\textheight,keepaspectratio]{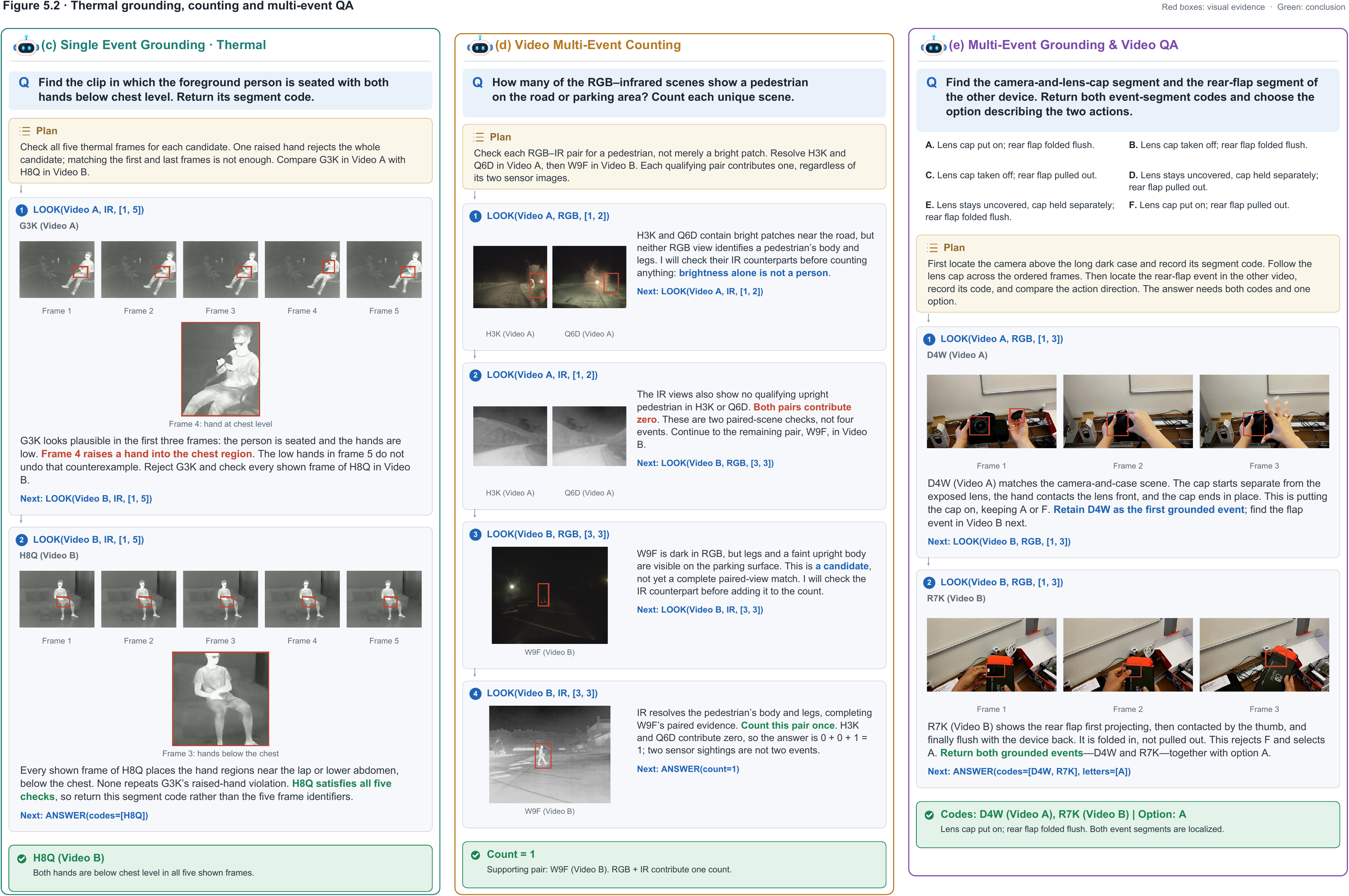}
\caption{\textbf{Thermal grounding, counting and multi-event QA.} (c) A raised hand excludes \texttt{G3K}; all five observations support \texttt{H8Q} (Video B). (d) The pedestrian in \texttt{W9F} is confirmed across RGB and infrared, contributing one paired scene. (e) The model locates lens-cap event \texttt{D4W} (Video A) and rear-flap event \texttt{R7K} (Video B), then selects A from their ordered actions. Codes are embedded in input frames during execution. Panels (c,d) use recorded observations; panel (e) extends the HoloAssist source example to two-code output.}
\label{fig:supp:additional-two}\label{fig:supp:thermal-case}\label{fig:supp:l3-case}\label{fig:supp:l4-case}
\end{figure*}

Figs.~\ref{fig:supp:additional-one} and~\ref{fig:supp:additional-two} illustrate all four task types through a question, plan, successive LOOKs and a typed answer. Red boxes mark decisive image regions; green marks the conclusion. During execution, candidate codes are embedded in the frames and read by the model. The figures place these codes beside the corresponding images for legibility, with the source video in parentheses. Camera streams share a code when they describe the same candidate segment.
\iffinalversion\else The supplementary archive contains the four source benchmark questions underlying Figs.~\ref{fig:supp:additional-one}(b) and~\ref{fig:supp:additional-two}(c)--(e) in the folder \texttt{examples/HayStream\_examples}: for each question, the model input, the answer, the reference evidence and every frame of its haystacks, with the video, stream and timestamp of each frame.\fi

\paragraph{Video QA.}
The LasHeR example first matches the cat, then advances from a head-down window to the head-raising event. Later RGB frames establish walking. Infrared supplies the remaining distinction: the tail is darker than the torso, selecting A. This separates an action from a static posture and an infrared appearance from RGB color.

\paragraph{Single Event Grounding.}
Both \texttt{M5R1V} and \texttt{T8D4N} show a patient and teal fabric. The opposite camera establishes the decisive relation: the clinician holds a vertically hanging drape in \texttt{M5R1V}, whereas the cloth covers the patient's legs in \texttt{T8D4N}. The answer is the matching segment code, not a camera identifier.

\paragraph{Thermal grounding.}
\texttt{G3K} appears compatible in its first three frames, but the fourth raises a hand to chest level. A low-hand fifth frame cannot undo that violation. Every shown frame of \texttt{H8Q} keeps the hands below chest level, so the model returns \texttt{H8Q}, not five frame codes.

\paragraph{Counting.}
The FLIR example checks three RGB--infrared pairs. \texttt{H3K} and \texttt{Q6D} contribute zero; \texttt{W9F} shows a faint pedestrian outline in RGB and a clear human figure in infrared. The answer is 1: two sensor observations support one paired scene.

\paragraph{Multi-Event Grounding \& Video QA.}
The HoloAssist camera sequence shows a separate cap, hand contact at the lens front, and the cap in place. The other sequence shows a projecting rear flap, thumb contact and a flush final position. The answer combines both event codes, \texttt{D4W} and \texttt{R7K}, with option A. Frame order determines whether each part is placed or removed.

The LasHeR and two-code HoloAssist displays are authored source-based extensions. Planning text explains the illustrated decisions; aggregate results use the benchmark's scored tasks.

\section{Limitations and future work}
\label{sec:supp:limits}
\paragraph{Limitations.}
Each training run uses a single seed, so our confidence intervals cover the sampling of the questions but not the variation between runs. The questions and their reference evidence are written and checked by LLM agents (authoring, independent solving, visual review and exact-image replay) and, because the data are too large to verify item by item, humans only spot-checked a sample of them (Sec.~\ref{sec:supp:construction}). The training questions are built by the same pipeline from the same source datasets as the benchmark questions and are not separated from them by source video. Evidence recall measures the coverage of this annotated evidence, which contains the frames that the query and the options refer to and the frames of the look-alike candidates; a frame that supports the answer but lies outside the annotation earns no recall. Each question lists the locations of its candidate segments, and \bench{} contains no audio streams.

\paragraph{Future work.}
Removing planning or self-correction trajectories from SFT would measure how much each behavior contributes. Removing the candidate list would turn the task into open search over the whole haystack, a harder test of evidence seeking. Audio streams and longer or streaming archives would extend \texttt{LOOK} beyond the visual streams and the fixed haystack sizes used here.

\end{document}